\documentclass[phd]{abdnthesis}

\usepackage[round,colon,authoryear]{natbib}
\usepackage[T1]{fontenc}
\usepackage{amsmath}
\usepackage{caption}
\newcommand{\lineacross}{\rule{\linewidth}{1pt}}

\usepackage{subcaption}
\usepackage{tabularx}
\usepackage{booktabs}
\usepackage{multirow}
\usepackage{xcolor}
\usepackage[normalem]{ulem}
\usepackage[table]{colortbl}
\usepackage{array}
\usepackage{adjustbox}
\usepackage{float}
\usepackage{url}
\usepackage{hyperref}
\usepackage{cleveref}
\newcommand{\corrlink}[1]{\hyperref[#1]{Go to correction (p.~\pageref{#1})}}
\usepackage{todonotes}

\crefname{figure}{Figure}{Figures}
\Crefname{figure}{Figure}{Figures}
\crefname{appendix}{Appendix}{Appendices}
\Crefname{appendix}{Appendix}{Appendices}

\usepackage{makecell}

\usepackage{afterpage}
\usepackage{pgfplots}
\pgfplotsset{compat=1.18} % added to address the warning
\usepackage{pgfplotstable}
\usepgfplotslibrary{groupplots}

\usepackage{listings}

\lstdefinestyle{prompt}{
  basicstyle=\ttfamily\small,
  breaklines=true,
  breakatwhitespace=true,
  breakindent=1em,
  breakautoindent=true,
  columns=fullflexible,
  keepspaces=true,
  showstringspaces=false,
  upquote=true,
  frame=single,
  framesep=8pt,
  rulecolor=\color{black},
  xleftmargin=8pt,
  xrightmargin=8pt,
  aboveskip=0pt,
  belowskip=0pt,
  escapeinside={(*}{*)}
}
\usepackage[most,breakable]{tcolorbox}

\newtcolorbox{promptbox}[2][]{
  enhanced,
  colback=gray!2, colframe=black!70, colbacktitle=gray!30,
  coltitle=black, title={#2}, fonttitle=\normalsize\bfseries,
  boxrule=0.8pt, arc=2pt,
  left=8pt, right=8pt, top=6pt, bottom=6pt,
  before skip=10pt, after skip=6pt,
  before upper={\setlength{\parskip}{6pt}},
  #1
}

\lstdefinelanguage{json}{
  basicstyle=\ttfamily\small\color{black},
  stringstyle=\ttfamily\small\color{black},
  commentstyle=\ttfamily\small\color{black},
  numberstyle=\ttfamily\small\color{black},
  keywordstyle=\ttfamily\small\color{black},
  morestring=[b]",
  breaklines=true,
}

\usepackage{soul}
\usepackage{enumitem}  
\usepackage{float}
\usepackage{placeins} 

\definecolor{purple}{HTML}{332288}
\definecolor{green}{HTML}{117733}
\definecolor{teal}{HTML}{44AA99}
\definecolor{lightblue}{HTML}{88CCEE}
\definecolor{beige}{HTML}{DDCC77}
\definecolor{salmon}{HTML}{CC6677}
\definecolor{pink}{HTML}{AA4499}
\definecolor{maroon}{HTML}{882255}
\definecolor{cb-lilac}{RGB}{182, 109, 255}
\definecolor{softeryellow}{HTML}{FFFFCC}

\newcommand{\markerrname}[1]{{\color{pink} \ul{\textbf{#1\textsuperscript{N}}}}}
\newcommand{\markerrnumber}[1]{{\color{purple} \ul{\textbf{#1\textsuperscript{U}}}}}
\newcommand{\markerrwordobj}[1]{{\color{salmon} \ul{\textbf{#1\textsuperscript{Wo}}}}}
\newcommand{\markerrwordsub}[1]{{\color{cb-lilac} \ul{\textbf{#1\textsuperscript{Ws}}}}}
\newcommand{\markerrcontext}[1]{{\color{cb-burgundy} \ul{\textbf{#1\textsuperscript{C}}}}}
\newcommand{\markerrother}[1]{{\color{maroon} \ul{\textbf{#1\textsuperscript{O}}}}}
\newcommand{\markerrnotcheckable}[1]{{\color{maroon} \ul{\textbf{#1\textsuperscript{X}}}}}
\newcommand{\markerraddition}[1]{{\color{lightblue} \ul{\textbf{#1\textsuperscript{A}}}}}

\usepackage{xcolor}
\newcommand{\llamafam}{\textsc{Llama}}
\newcommand{\qwenfam}{\textsc{Qwen}}

\newcommand{\LlamaVer}[2]{\llamafam-#1-#2}  % e.g., Llama-3.1-70B
\newcommand{\QwenVer}[1]{\qwenfam-#1}        % e.g., Qwen2.5-72B

\newcommand{\na}{\texttt{N/A}}

\definecolor{faithblue}{HTML}{0072B2}
\definecolor{hallred}{HTML}{D55E00}

\newcommand{\faith}[1]{\textcolor{faithblue}{#1}}
\newcommand{\hall}[1]{\textcolor{hallred}{#1}}

\definecolor{red}{HTML}{DD0000}

\newenvironment{rqbox}[1]{\begin{quote}\textbf{#1:}\itshape}{\end{quote}}

\definecolor{purple}{HTML}{332288}
\definecolor{green}{HTML}{117733}
\definecolor{teal}{HTML}{44AA99}
\definecolor{cb-lilac}      {RGB}{182, 109, 255}
\definecolor{lightblue}{HTML}{56B4E9}
\definecolor{beige}{HTML}{DDCC77}
\definecolor{salmon}{HTML}{CC6677}
\definecolor{pink}{HTML}{AA4499}
\definecolor{maroon}{HTML}{882255}
\definecolor{rpurple}{HTML}{CC79A7}
\definecolor{orange}{HTML}{E69F00} 
\definecolor{cb-burgundy}   {RGB}{146,   0,   0}
\definecolor{cb-clay}       {RGB}{219, 209,   0}
\definecolor{cb-brown}      {RGB}{146,  73,   0}
\definecolor{cb-green-sea}  {RGB}{  0, 146, 146}
\definecolor{cb-purple}     {RGB}{ 73,   0, 146}
\definecolor{cb-salmon-pink}{RGB}{255, 182, 119}
\definecolor{corrblue}{RGB}{0,0,0}
\newenvironment{corr}{\color{corrblue}}{}

\newcommand{\markerrword}[1]{{\color{salmon} \ul{\textbf{#1\textsuperscript{W}}}}}
\newcommand{\markerrdate}[1]{{\color{cb-purple} \ul{\textbf{#1\textsuperscript{D}}}}}
\newcommand{\markerrnoneng}[1]{{\color{orange} \ul{\textbf{#1\textsuperscript{NE}}}}}
\newcommand{\markerrcorrect}[1]{{\color{green} \ul{\textbf{#1\textsuperscript{R}}}}}
\usepackage{comment}
\usepackage{booktabs}

\usepackage{listings}
\newcommand{\figline}[1][1.0pt]{%
  \par\noindent{\color{black}\rule{\linewidth}{#1}}\par
}

\usepackage{algorithm}
\usepackage{algpseudocode}

\usepackage{array}
\newcolumntype{P}[1]{>{\centering\arraybackslash}p{#1}}
\usepackage[page]{appendix}
\usepackage[justification=raggedright,singlelinecheck=false]{caption}

\newtcolorbox{judgeex}[1]{colback=white, colframe=black!60, colbacktitle=white,
  coltitle=black, fonttitle=\bfseries, title={#1}, boxrule=0.8pt, arc=0pt,
  left=4pt, right=4pt, top=2pt, bottom=2pt, breakable}

\usepackage[utf8]{inputenc}

\usepackage{microtype}

\usepackage{inconsolata}

\usepackage{graphicx}
\usepackage{svg}

\title{The Impact of Input Quality and Structure on Factual Accuracy in Neural Data-to-Text Generation from Complex Data}
\author{Barkavi Sundararajan}
\school{Department of Computing Science}

\date{2026}

\def\sfthing#1#2{\def#1{\mbox{{\small\normalfont\sffamily #2}}}}

\sfthing{\PP}{P}
\sfthing{\FF}{F}

\begin{document}

%%%% Create the title page and standard declaration.

\maketitle
\makedeclaration

%%%% Then the abstract and acknowledgements

\begin{abstract}
\enlargethispage{2\baselineskip}
Data-to-text generation produces natural language text from structured data, such as tables and event logs, and is commonly used in accuracy-critical domains, such as weather forecasts, clinical summaries, and financial reports. Neural language models generate fluent text from such data, but their output can contain hallucinations (factual errors), which are statements that the data does not support. As these models continue to improve, these errors are becoming subtler and harder to detect. Automatic metrics provide a single score for each output and do not identify individual errors. In contrast, human annotators can detect these subtle errors by marking each error span in the output and assigning it to a specific category, which provides a more detailed evaluation of factual accuracy. This error annotation protocol was developed for basketball box score summaries, and it had not been tested on other data-to-text inputs.

Research on improving output quality has focused more on the model’s training and architecture than on its input. A few earlier studies reduced errors by removing noise from input-reference pairs in the training data, but they relied on datasets with a fixed schema, such as the slot-value pairs of the \textit{E2E} dataset. The effect of input quality and structure on factual errors is less understood for complex inputs that are long, varied in their schema, or both.

This thesis keeps the model fixed and examines the input as a source of factual errors in two domains of increasing complexity: \emph{Politics} (Wikipedia tables from the \textit{ToTTo} dataset, which vary in their schema) and \emph{Sports} (NBA basketball play-by-play data, which are also long). In both domains, human annotators marked and categorised factual errors using an adapted annotation protocol, and reached high agreement in specific error categories in all three studies. The detailed error analysis of \textit{ToTTo} \emph{Politics} outputs found that many factual errors occurred on specific inputs with recurring problems, such as non-atomic cells (one cell lists several values) or missing context. A follow-up study applied interventions to improve input quality in the same domain, {\color{corrblue}\label{corr:17a}reducing the error count by 46\% to 76\% across four models on 40 selected challenging samples}. It also revealed a pattern of unresolved errors tied to how inputs were structured, which motivated a study of event-level NBA play-by-play data, a richer input. Two large language models (LLMs) generated 180 paragraph-level game summaries from three input structures: \textit{unstructured}, \textit{row-structured}, and \textit{JSON}. Human error annotation showed that \textit{JSON} input reduced the {\color{corrblue}error rate (errors per 100 words)} by 68\% and 62\% for the two LLMs compared with \textit{unstructured} input, and that input structure had a greater effect on factual errors than the choice of model. A supplementary study found that LLM judges, which followed the same protocol as the human annotators, agreed with them only moderately on error spans and less on error categories. 

These results show that improving the quality and structure of the input reduces factual errors in both domains, without any change to the model. This suggests that the input deserves the same attention as the model. As some factual errors remained, improving the input is a first step towards factual accuracy rather than a full answer to the hallucination problem.

% Across both domains, the thesis adapts a span-level error annotation protocol for high-quality human annotation, so that each error can be located, classified, and traced back to the input. Human annotators reached high agreement using this protocol in all three studies. An error analysis of ToTTo outputs found that many factual errors occurred on inputs with recurring problems, such as non-atomic cells (several values in one cell) or missing context. A follow-up study improved the quality of these inputs, which reduced factual errors by 46\% to 76\% across four models. A study of NBA play-by-play data compared three input structures (unstructured, row-structured, and JSON) for summaries generated by large language models (LLMs). JSON input reduced errors by 68\% and 62\% for the two LLMs compared with unstructured input, and the choice of input structure mattered more than the choice between the two models. A supplementary study found that LLM judges, which followed the same protocol as the human annotators, agreed with them to a moderate extent on error spans and less on error categories.

% Across both domains, the thesis adapts a span-level error annotation protocol for high-quality human annotation, so that each error can be located, classified, and traced back to the input. Human annotators reached high agreement using this protocol in all three studies
% 
\end{abstract}

\begin{acknowledgements}

I would like to thank my PhD supervisors and everyone who supported me while I worked on this thesis. Thank you, Dr Yaji Sripada, for always bringing my focus back to the data, for your results-first approach to writing papers, for the opportunities to work with MSc and BSc students on projects related to my research, and for taking the time to answer my questions on broader topics in NLP. Thank you, Prof. Ehud Reiter, for helping me keep my research scope clear and focused, for your emphasis on high-quality human evaluation, for encouraging me to publish papers, and for your quick support whenever I needed your advice. I am immensely grateful to you both for your constant support and for the opportunity to learn from pioneers of NLG whose rule-based systems showed their real-world impact decades ago. 

I would like to thank Dr Bruce Scharlau, who supervised my MSc IT project at the University of Aberdeen, for encouraging me to apply for a PhD and for suggesting that I contact my supervisors. I also thank Prof. Brian Logan, Dr Ruizhe Li, Dr Marco Palomino, and Dr Lu Yin, the internal examiners for my first- and second-year vivas, for their constructive feedback. I sincerely thank my thesis examiners, Dr Dimitra Gkatzia and Dr Yulong Chen, for taking the time to read my thesis and for the constructive discussion during my final viva. Their detailed feedback helped me strengthen the final version of this thesis.

I have been fortunate to work with many great researchers during my PhD. Thank you, Dr Craig Thomson, for our collaboration on detecting errors in human-authored summaries and verifying reported errors, our discussions on boundary cases in error categories, your detailed feedback on my papers and this thesis, and, most importantly, your time annotating outputs for my studies. Thank you, Adarsa Sivaprasad, for your help with the annotations, our collaboration on a position paper, and your friendship and support. Thank you, Dr David Howcroft, for your valuable feedback on my paper submissions and on a thesis chapter, and for our collaboration on a short paper. I also thank Javier Corbelle González and Chris Moorhead for their time and help with the annotations. I am grateful to Rebecca, Tuanjie, Nikhil, Rahul, and Tejas for their work on the \textit{ToTTo}, \textit{E2E}, NBA, and NHL datasets, and for the constructive discussions we shared along the way.

I am grateful for other opportunities I had during my PhD. I thank the Scottish Informatics and Computer Science Alliance (SICSA) for travel funding to present my work at INLG 2025, and NAACL 2024 for supporting my participation as a student volunteer, which allowed me to present my paper there. As an Alan Turing Institute PhD intern, I collaborated with PhD researchers and experienced data scientists in industry. I thank the Alan Turing Institute for this opportunity to broaden my skills, for the chance to present and discuss my research with other PhD researchers, and for its workshops and events, including sessions with Amazon and Scale AI, coding activities, and AI UK. I also thank the Ministry of Justice for the chance to apply my PhD skills to unstructured offender assessment data, with human validation in the loop to improve the LLM outputs, to present this work to other UK government departments, and to take part in other learning and development activities. Thanks to Dr Yuanyi Zhu, Stephen Jobling, Dr Caroline Tudor, and others at the Ministry of Justice. This experience also shaped my PhD, as it showed me how important the quality of the input data and human validation are in real-world applications. 

I am grateful to the CLAN NLP reading group for our many critical discussions, which helped me understand the field better. I thank everyone who gave me feedback on my paper submissions and reviewed parts of my thesis chapters. I also thank the ML reading group and the postgraduate research team of the School of Natural and Computing Sciences at the University of Aberdeen. I am thankful to the anonymous reviewers of my papers, whose comments helped strengthen this work. I also thank the wider INLG research community, whose papers, discussions, and ideas shaped the qualitative focus of this thesis.

Thank you, Debinal, Ruilin, and Simone, for helping me find my way through the first year of my PhD. To Mengxuan, Yujun, Thompson, Arpita, and other PhD students, thank you for all I have learnt from your work and for your friendship. To my friends outside the PhD, Rozina, Sharika, Charu, Varsha, Alagesh, Shravan, Rahul, and Avril, thank you for the many conversations that made these years easier.

To my late father, my first teacher, thank you for teaching me calculus and trigonometry, nurturing my learning, and always supporting me as I pursued my interests. I miss you dearly. To Amma, thank you for the endless calls that never let me feel far from home, for your unconditional love and support, and for always being my go-to person. To my sister, thank you for being there for me and for encouraging me to achieve my goals. I also want to thank my in-laws for their continued support throughout my PhD.

Finally, to my best friend and partner, Jay, thank you for being there for me for more than a decade, for pushing me to achieve more, and for believing in me more than I believe in myself. This PhD would not have been possible without your support. To my dear son, Kalkin, you have grown up alongside this PhD, from sitting on my lap while I wrote my first paper to the young boy you are today. Thank you for your patience and for reminding me every day what matters most.

\end{acknowledgements}

%%%% It should have a table of contents, but delete the other two as
%%%% necessary.

\tableofcontents

\listoftables
\listoffigures
\chapter*{List of Abbreviations}
\addcontentsline{toc}{chapter}{List of Abbreviations}
\begin{description}[leftmargin=0pt, itemsep=2pt]
% A
\item[ACL] Association for Computational Linguistics
\item[ANOVA] analysis of variance
\item[API] application programming interface
\item[ARR] ACL Rolling Review
% B
\item[BERTScore] Bidirectional Encoder Representations from Transformers Score
\item[BLEU] Bilingual Evaluation Understudy
\item[BLEURT] Bilingual Evaluation Understudy with Representations from Transformers
\item[BPE] byte-pair encoding
% C
\item[chrF] character $n$-gram F-score
\item[CO] content ordering
\item[CNBC] Consumer News and Business Channel
\item[CS] content selection
\item[CSL] Computer Speech \& Language
% D

% E
\item[ESPN] Entertainment and Sports Programming Network
% \item[E2E] End-to-End NLG Challenge dataset (restaurant domain)

%F
\item[F1] harmonic mean of precision and recall
\item[FP32] 32-bit floating point
% G
\item[GB] gigabyte
\item[GEM] Generation, Evaluation, and Metrics
\item[GloVe] Global Vectors for Word Representation
\item[GPS] Global Positioning System
\item[GRU] gated recurrent unit

% H

\item[HEDS] Human Evaluation Datasheet
\item[HSD] Honestly Significant Difference (Tukey's test)
\item[HPC] high-performance computing
\item[HTML] HyperText Markup Language

% I
\item[INLG] International Natural Language Generation
% J
\item[JSON] JavaScript Object Notation

% K

% L
\item[LLM] large language model
\item[LoRA] Low-Rank Adaptation
\item[LSTM] long short-term memory

% M
\item[METEOR] Metric for Evaluation of Translation with Explicit ORdering
\item[MLP] multi-layer perceptron

\item[MQM] Multidimensional Quality Metrics

% N
\item[NBA] National Basketball Association
\item[NFL] National Football League
\item[NHL] National Hockey League
\item[NLG] natural language generation
\item[NLI] natural language inference
\item[NAACL] North American Chapter of the Association for Computational Linguistics
\item[NWP] numerical weather prediction
% O

% P
\item[PARENT] Precision And Recall of Entailed N-grams from the Table
\item[PEFT] parameter-efficient fine-tuning

% Q
\item[QCET] Quality Criteria for Evaluation Taxonomy
% R
\item[RG] relation generation
\item[RLHF] reinforcement learning from human feedback

\item[RNN] recurrent neural network
\item[ROUGE] Recall-Oriented Understudy for Gisting Evaluation
% S
\item[seq2seq] sequence-to-sequence
% T
% \item[ToTTo] open-domain table-to-text benchmark dataset (Wikipedia tables)

% U

% V

% W

% X
\item[XML] Extensible Markup Language
% Y

% Z

\end{description}
\chapter*{List of Datasets and Systems}
\addcontentsline{toc}{chapter}{List of Datasets and Systems}
\begin{description}[leftmargin=0pt, itemsep=2pt]
% A

% B
\item[BabyTalk] rule-based NLG system generating summaries of neonatal intensive care data (clinical domain)
% C
% C
\item[C4] Colossal Clean Crawled Corpus (used to pre-train T5 model)
% D

% E

\item[E2E] End-to-End NLG Challenge dataset (restaurant domain)

%F

% G
\item[GPU] graphics processing unit
% H

% I

% J

% K

% L

% M

% N

% O

% P

% Q

% R
\item[RoadSafe] rule-based NLG system generating road ice weather forecasts for winter road maintenance (weather domain)
\item[RotoWire] dataset of NBA box scores paired with game summaries (basketball domain)
% S
\item[SaferDrive] rule-based NLG system generating weekly driving-feedback reports from telematic data (driving domain)
\item[SportSett] NBA game data paired with human-written summaries, a corrected version of RotoWire (basketball domain)
\item[SUMTIME-METEO] parallel corpus of numerical weather data and human-written marine forecasts (weather domain)
\item[SUMTIME-MOUSAM] rule-based NLG system generating marine weather forecasts (weather domain)
\item[SuperGLUE] benchmark of language understanding tasks, the harder successor to GLUE (General Language Understanding Evaluation)
% T
\item[ToTTo] open-domain table-to-text benchmark dataset (Wikipedia tables)

% U

% V

% W
\item[WebNLG] benchmark dataset of DBpedia RDF triples paired with texts (multiple domains)
\item[WikiBio] dataset of Wikipedia biography infoboxes paired with texts (biography domain)
\item[WMT] Workshop on Statistical Machine Translation (shared-task benchmark for machine translation)
% X

% Y

% Z

\end{description}

\chapter{Introduction\label{chap:introduction}}

\section{Context}
\label{sec:context}

Neural data-to-text generation produces natural language text from non-linguistic input, such as database tables, sensor data, or event logs \citep{gatt2018survey}, using end-to-end neural models \citep{wiseman-etal-2017-challenges}. Earlier rule-based systems controlled the content and wording of the output text through separate modules for document planning, microplanning, and surface realisation \citep{reiter-2007-architecture}, whereas an end-to-end neural model learns to map the input directly to text from pairs of input and reference text in a training dataset, which gives less control over what the model states \citep{puduppully-et-al-2019-planning}. Although neural models remove the need for the hand-crafted rules of earlier systems and generate fluent text, they can produce hallucinations, which misrepresent the input or introduce information not present in the input \citep{maynez-etal-2020-faithfulness}. This thesis uses \textit{factual accuracy} to mean faithfulness to the input data; it refers to \emph{hallucinated content} as a \textit{factual error}, which is a span of the output text that the input does not support, regardless of whether the span is true in the world (\Cref{sec:human_anno_protocol}).

Hallucination is often attributed to the model, but factual errors can also come from the \emph{input}. The principle of ``garbage in, garbage out'' suggests that the quality of the output depends on the quality of the input. \citet{dusek-etal-2019-semantic} showed that semantic noise in the \textit{E2E} training data, where the reference texts did not match the input, led to errors in the output, and that cleaning the data reduced these errors. \citet{wang-2019-revisiting} found that many \textit{RotoWire} reference summaries contained content not grounded in the input box scores, and that training on a purified version of the dataset improved the fidelity of the output. Both studies improved the alignment between the input and the reference texts in the training data. Research using common open-source datasets\footnote{\textit{E2E} and \textit{RotoWire} are open-source datasets (\Cref{subsec:input_types}).} has made it possible to examine and compare data-to-text models, but these datasets often draw their inputs from sources compiled for other purposes, such as Wikipedia tables. As these sources were not designed for data-to-text generation, their input tables may need to be converted into a standard tabular form before a model can express their content faithfully. This thesis uses \textit{input quality} to refer to problems in the input that can lead to factual errors in the output, such as incomplete or non-standard content.

In addition to input quality, the input varies in its \textit{complexity}. Rule-based systems (\Cref{subsec:rule_based}) generated text from complex input, such as numerical weather forecast data in \textit{SumTime} \citep{sripada2002sumtime} and sensor data from neonatal intensive care in \textit{BabyTalk} \citep{portet_automatic_2009-1}, and performed signal analysis and data interpretation before planning the text \citep{reiter-2007-architecture}. While neural models have improved the fluency of generated text, they have been developed and evaluated mainly on datasets with much shorter inputs, such as a few slots in \textit{E2E} \citep{novikova-etal-2017-e2e}, up to seven triples in \textit{WebNLG} \citep{gardent-etal-2017-creating}, and a single table with highlighted cells in \textit{ToTTo} \citep{parikh-etal-2020-totto}. Such datasets require little signal analysis or data interpretation, as the content of the input is largely aligned with the reference text \citep{thomson-2022-thesis}. Although each \textit{ToTTo} input is a single table, the tables vary in their schema, structure, and domain. \textit{Input complexity} here refers to the extent to which the input is long or schema-rich, or both (\Cref{subsec:input_motivation}). \textit{ToTTo} tables are complex in their schema, and NBA play-by-play logs, with hundreds of events per game, are complex in both their length and their schema, as they combine numerical scores with event descriptions from which the model must derive scoring runs and lead changes.

The input also varies in its \textit{structure}. Large language models (LLMs) can now take long input, such as a full NBA play-by-play log, in a single prompt (\Cref{subsec:neural_lm}), so how the input is presented to the model becomes a design choice. Data-to-text datasets use different input representations, such as feature--value pairs, RDF triples, tables, and semi-structured data logs (\Cref{subsec:input_types}), and the same facts can be presented in more than one of these representations. \textit{Input structure} refers to the form in which the input is presented to the model.

\section{Research Questions}
\label{sec:rq}

Text generated from data can improve human decision-making compared with graphical presentations of the same information, especially when text and graphics are combined \citep{gkatzia2016natural}. Such text is often used to inform decisions in accuracy-critical domains, such as road ice weather forecasts for winter road maintenance \citep{turner2008building}, clinical summaries for neonatal intensive care \citep{portet_automatic_2009-1}, and comments on stock market prices \citep{murakami-etal-2017-learning}. An error in a single number, name, or event detail can be misleading even when the rest of the text is correct. The aim of this thesis is to reduce factual errors in neural data-to-text generation by improving the quality of the input and selecting an appropriate input structure, and to evaluate these errors through span-level error annotation. The research questions address how to evaluate these errors reliably (RQ1), how the quality and structure of the input affect them (RQ2 and RQ3), and whether LLM judges agree with human annotation (RQ4).

\subsection{Human Error Annotation Methodology}

\textbf{Motivation:} As neural output has become more fluent, its factual errors have become subtler and more difficult to detect with automatic metrics \citep{sundararajan-etal-2022-error, ito2025referencefreeevaluationmetricstext}. Such metrics, whether reference-based or reference-free, return a single score for the whole output (\Cref{subsec:metric_evaluation}). Human annotators mark each error as a span, which can be a single word, a number, or a phrase, and assign it a category, so that factual errors can be located and classified. The protocol of \citet{thomson2023evaluating} was developed for basketball summaries generated from box scores, which aggregate statistics for each player, and its reliability on other inputs, such as Wikipedia tables in \textit{ToTTo} and event-level NBA play-by-play data, had not been tested.

\begin{rqbox}{RQ1}
How can an error annotation protocol be adapted for human evaluation to reliably identify and categorise factual errors that automatic metrics could miss in data-to-text outputs?
\end{rqbox}

\Cref{chap:methodology} sets out the evaluation methodology of this thesis. \Cref{chap:casestudy,chap:input_problems} apply it in the human evaluation of \textit{ToTTo} outputs, and \Cref{chap:input_nba} applies it in the human evaluation of NBA game summaries.

\subsection{Input Quality} 

\textbf{Motivation:} Earlier work reduced factual errors by cleaning the training data and retraining the models \citep{dusek-etal-2019-semantic, wang-2019-revisiting}. The cleaning of \citet{dusek-etal-2019-semantic} relied on the eight consistent slot types of \textit{E2E}, whereas the 754 \textit{ToTTo} \emph{Politics} validation inputs contain 892 distinct column headers. The human evaluation in \Cref{chap:casestudy} found that many factual errors in \textit{ToTTo} outputs occur on inputs that are not in a standard tabular form, such as non-atomic cells (where one cell lists several values) or missing context (where the input leaves out cells that the output depends on). The effect of transforming such inputs on factual errors had not been examined in this dataset.

\begin{rqbox}{RQ2}
To what extent do input-quality interventions that convert a non-standard input into a standard tabular form reduce factual errors in neural data-to-text outputs? 
\end{rqbox}

These interventions split non-atomic values, complete missing cells, expand uninformative values, and flatten nested headers. \Cref{chap:input_problems} examines this research question on the \textit{ToTTo} \emph{Politics} domain.

\subsection{Input Structure} 

\textbf{Motivation:} The input-quality interventions in \Cref{chap:input_problems} did not remove errors caused by the order of named entities and sentence-form content in the input, as these problems concern the structure of the input rather than its quality. LLMs\footnote{LLMs are also neural models (\Cref{subsec:neural_lm}).} can take the same facts as unstructured text, as rows, or as JSON key--value objects, and the choice of serialisation has been shown to affect the quality of generated text \citep{kawarada-etal-2024-prompting}. The effect of input structure on the number and type of factual errors in summaries generated from complex input, such as NBA play-by-play data, was not known.

\begin{rqbox}{RQ3}
How does the input structure, whether row-structured, JSON, or unstructured, impact the factual error rates and error types in complex data-to-text summaries? 
\end{rqbox}

The main study of \Cref{chap:input_nba} examines this research question on NBA play-by-play data.

\subsection{LLM-as-a-Judge}
    
\textbf{Motivation:} Human error annotation gives detailed insight into factual errors, but it requires considerable time and attention to detail. Each summary of NBA play-by-play data took 30 to 60 minutes to annotate, and up to 90 minutes for some. LLM judges are increasingly used to evaluate generated text \citep{song-etal-2024-finesure, kasner-etal-2026-llms}, which raises the question of whether judges that follow the protocol adapted in RQ1 agree with human annotators on individual error spans and categories in complex data-to-text summaries.

\begin{rqbox}{RQ4}
To what extent do LLM judges agree with human annotation of factual errors in complex data-to-text summaries when they follow the same error annotation protocol as the human annotators?
\end{rqbox}

The supplementary study of \Cref{chap:input_nba} (\Cref{sec:ch6_llm_judge}) examines this research question on NBA summaries generated from play-by-play and box-score data, comparing the judges' agreement with human annotation by error span, error category, and input structure.

\section{Thesis Contributions}
\label{sec:contributions}

The main contributions of this thesis follow the research questions:

\begin{description}
    \item[RQ1] The thesis \textbf{adapts a span-level error annotation protocol} from basketball box-score summaries to Wikipedia tables and NBA play-by-play data (\Cref{chap:methodology}). It shows that human annotators reach high agreement with the adapted protocol in specific error categories across all three studies, and that the marked error spans and categories reveal the input problems behind many factual errors (\Cref{chap:casestudy,chap:input_problems,chap:input_nba}).

    \item[RQ2] The thesis \textbf{identifies input problems in heterogeneous tables}, such as non-atomic cells and missing context (\Cref{chap:casestudy}). It shows that converting the input into a standard tabular form reduces factual errors across several models without retraining them (\Cref{chap:input_problems}).

    \item[RQ3] The thesis \textbf{compares unstructured, row-structured, and JSON input} for summaries of complex NBA play-by-play data (\Cref{chap:input_nba}). It shows that structured input, and JSON in particular, leads to fewer factual errors, and that the choice of input structure affects factual errors more than the choice between the two LLMs. The structured play-by-play data is publicly released.

    \item[RQ4] The thesis \textbf{compares LLM judges with human error annotation} by error span, error category, and input structure (\Cref{chap:input_nba}). It shows that the judges' agree with human annotators moderately on error spans and less on error categories, so they can support human annotation in specific tasks, such as flagging candidate error spans, but cannot yet replace it.
\end{description}

\section{Thesis Overview}
\label{sec:thesis_overview}

The thesis is organised into the background chapter (\Cref{chap:background}), the content chapters (\Cref{chap:methodology,chap:casestudy,chap:input_problems,chap:input_nba}), and the concluding chapter (\Cref{chap:conclusion}). \Cref{tab:thesis_overview} outlines the content chapters.

\begin{table}[ht]
\centering
\begin{tabular}{@{}c >{\raggedright\arraybackslash}p{0.6\textwidth} >{\raggedright\arraybackslash}p{0.22\textwidth}@{}}
\toprule
\textbf{Chapter \#} & \textbf{Paper} & \textbf{Publication} \\
\midrule
3 & Evaluating Factual Accuracy in Complex Data-to-Text \citep{thomson2023evaluating} & CSL, 2023 \\
4 & Error Analysis of ToTTo Table-to-Text Neural NLG Models \citep{sundararajan-etal-2022-error} & GEM, 2022 \\
5 & Improving Factual Accuracy of Neural Table-to-Text Output by Addressing Input Problems in ToTTo \citep{sundararajan-etal-2024-improving} & NAACL, 2024 \\
6 & Input Matters: Evaluating Input Structure's Impact on LLM Summaries of Sports Play-by-Play \citep{sundararajan-etal-2025-input} (main study) & INLG, 2025 \\
6 & LLM judges (supplementary study) & Not published yet \\
\bottomrule
\end{tabular}
\captionsetup{justification=centering}
\caption[Content chapters and the publications]{\textbf{Content chapters and the publications on which they are based.}}
\label{tab:thesis_overview}
\end{table}

\Cref{chap:background} reviews data-to-text generation (rule-based systems, statistical and hybrid systems, and neural models), the characteristics of input (quality, complexity, and structure) and the input representations used in data-to-text datasets, and the evaluation of its output (automatic metrics and human evaluation). \Cref{chap:methodology} sets out the error annotation protocol used throughout the thesis. \Cref{chap:casestudy} analyses the factual errors of neural models on the \textit{ToTTo} \emph{Politics} subset and identifies the input problems behind them. \Cref{chap:input_problems} applies input quality interventions to address these problems and examines their effect on factual errors. These \textit{ToTTo} studies were conducted in 2022 and 2023 with neural models that could take only shorter inputs. \Cref{chap:input_nba} shifts to the more complex NBA play-by-play data, which LLMs can take in a single prompt, and examines the effect of input structure on factual errors, with a supplementary study of LLM judges. \Cref{chap:conclusion} answers the research questions and discusses the implications, limitations, and directions for future work.

\subsection*{Publications}
The content chapters are based on the publications listed in \Cref{tab:thesis_overview}. The author of this thesis is the first author of the papers on which \Cref{chap:casestudy,chap:input_problems,chap:input_nba} are based, and a co-author of \citet{thomson2023evaluating}, which informed the error annotation protocol in \Cref{chap:methodology}. The supplementary study of LLM judges in \Cref{chap:input_nba} has not yet been published.
\chapter{Background}
\label{chap:background}
Natural Language Generation (NLG) systems use artificial intelligence and natural language processing techniques to automatically generate fluent, coherent, and accurate text in natural language (e.g., English, Chinese, Arabic) from underlying representations of information \citep{reiter2000building, reiter2025natural}. NLG systems generate text either from linguistic inputs in \textit{text-to-text tasks}, such as summarisation, machine translation, or from non-linguistic inputs in \textit{data-to-text tasks}, such as generating descriptions from tabular data, structured records, RDF (Resource Description Framework) triples, and multimodal inputs such as image captioning \citep{erdem_neural_2022}. While the boundaries between these settings are not always well-defined \citep{gatt2018survey}, this thesis specifically focuses on data-to-text generation in English.

The structure of this chapter is as follows: \Cref{sec:d2t_scope} reviews the foundations of data-to-text generation, from traditional pipeline architectures to neural generation models. \Cref{sec:datasets_inputs} provides an overview of commonly used tabular datasets in prior work, including the \textit{ToTTo} Wikipedia tabular dataset discussed in \Cref{chap:casestudy} and \Cref{chap:input_problems}. It then introduces the complex NBA\footnote{Throughout this thesis, the terms \textit{National Basketball Association} or \textit{NBA} refer only to the professional basketball league in North America\url{https://www.nba.com/news/about}.} play-by-play data examined in \Cref{chap:input_nba}. It then discusses how inputs are represented in different datasets. \Cref{sec:evaluation} describes approaches to evaluating data-to-text output through automatic metrics, human evaluation, and LLM-as-a-Judge. \Cref{sec:ch2_conclusion} summarises the chapter and positions this thesis within the reviewed work.

\section{Data-to-Text Generation}
\label{sec:d2t_scope}

\subsection{Definitions and Scope}
\label{subsec:d2t_definitions}

Data-to-text generation automatically generates natural-language descriptions from non-linguistic inputs such as database tables, sensor data, or event logs \citep{reiter-2007-architecture, gatt2018survey}. Such structured data is used across numerous application domains, including medical diagnosis \citep{Pauws2018MakingEU}, financial reporting \citep{10.1145/3543873.3587598}, weather forecasting \citep{sripada2002sumtime, upadhyay-massie-2022-content}, and sports summaries \citep{wiseman-etal-2017-challenges,thomson-etal-2020-sportsett, sundararajan-etal-2025-input}. 

\subsubsection{\textbf{Input (Data)}}
Across these application domains, NLG systems represent the information required for decision-making in structured or semi-structured form, serving as inputs to data-to-text generation. The input may be a table, as in \textit{ToTTo}, a set of records such as the NBA box score data in \textit{RotoWire}, slot-value pairs such as the restaurant attributes in \textit{E2E}, or triples that link two entities through a relation, as in \textit{WebNLG}.

 The NLG literature often uses the terms \textit{data-to-text} and \textit{table-to-text} interchangeably, with no universally agreed distinction between them. In practice, \textit{table-to-text} refers to generation from tabular inputs, such as rows and columns describing entities and their attributes, as in the \textit{ToTTo} dataset, an English dataset that pairs highlighted cells in Wikipedia tables with a one-sentence description \citep{parikh-etal-2020-totto}. While \textit{data-to-text} is used more broadly for generation from structured or semi-structured inputs, including graph-based representations such as RDF and knowledge graphs, as well as other meaning representations. For example, the \textit{WebNLG} challenge uses sets of DBpedia triples as input and requires systems to verbalise them as one or more sentences \citep{gardent-etal-2017-webnlg}. Meaning representations encode semantic content in a form suitable for generation. In the \textit{E2E} restaurant domain dataset,  each input is a dialogue act made up of slot-value pairs \citep{novikova-etal-2017-e2e}. The Methodius system \citep{stevens2020neural} works at the discourse level instead: its meaning representations are content plans that encode rhetorical relations. \Cref{sec:datasets_inputs} describes these input types and their datasets in more detail.

In this thesis, \textit{table-to-text} refers specifically to generation from tabular inputs (\Cref{chap:casestudy,chap:input_problems}), whereas \textit{data-to-text} is used as the broader term for other structured or semi-structured inputs.
,

\subsubsection{\textbf{Output (Text)}}

The textual outputs produced by data-to-text systems vary considerably in length and discourse complexity. Some tasks require short, single-sentence descriptions of fewer than 20 words; e.g., restaurant descriptions in the \textit{E2E} dataset \citep{novikova-etal-2017-e2e} and Wikipedia table descriptions in \textit{ToTTo} \citep{parikh-etal-2020-totto} and \textit{HiTab} \citep{cheng-etal-2022-hitab}. More complex settings generate paragraph-level summaries that aggregate across multiple entities and attributes, typically around 300 words long, such as NBA box-score summaries \citep{wiseman-etal-2017-challenges, thomson-etal-2020-sportsett}. Detailed game reports generated from NBA play-by-play event logs may exceed 500 words \citep{sundararajan-etal-2025-input}. 

The longer the output, the more input facts a system has to select, order, and put into words, and the harder it becomes to keep the text coherent across sentences \citep{wiseman-etal-2017-challenges}. In rule-based systems (see \cref{subsec:rule_based}), separate modules handle content selection and discourse planning by deciding what information to include and how to organise it into a coherent text \citep{reiter2000building}. In neural systems (see \cref{subsec:neural_lm}), end-to-end models find this challenging because a single network maps the structured input straight to text, with no separate step for deciding what to say or in what order. These models often struggle with content selection, ordering, and maintaining document-level coherence. These limitations have motivated the development of architectures that incorporate content planning and macro planning for sports game summaries \citep{puduppully-et-al-2019-planning,puduppully2021data}.

\subsection{Rule-based NLG Systems}
\label{subsec:rule_based}

This section examines the architectural paradigms by which NLG systems have traditionally been implemented.

Early data-to-text systems predominantly relied on rule-based approaches. In these systems, generation knowledge is encoded through rules, templates, and domain ontologies to convert structured input data into natural-language text.  Linguists and domain experts help to craft these rules to capture domain-specific knowledge, conventions, and linguistic patterns.

\begin{figure}[htbp]

    \centering
    \lineacross
    \vspace{0.4em}
    \includegraphics[width=\linewidth]{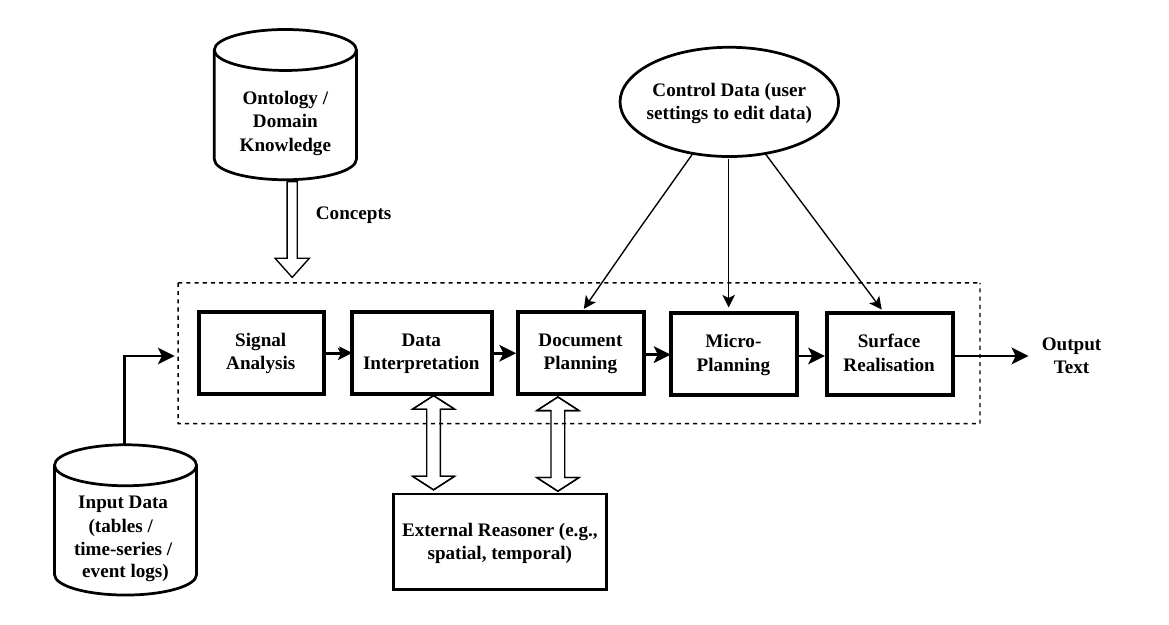}
    \vspace{0.4em}
    
    \caption[Rule-based pipeline]{\textbf{General rule-based data-to-text pipeline architecture} abstracted from example NLG systems such as SumTime \citep{10.5555/3000001.3000161}, RoadSafe \citep{ellis_selecting_2008}, and BabyTalk \citep{portet_automatic_2009-1}.}
    \label{fig:rule_pipeline}
    \lineacross
\end{figure}

Most rule-based NLG systems follow the pipeline architecture described by \citet{reiter-2007-architecture}, which divides the generation process into a sequence of stages. Each stage takes the previous stage's output, from raw data to text, so developers can design and maintain generation logic separately for different linguistic decisions. \Cref{fig:rule_pipeline} shows a schematic overview of this pipeline architecture.

The BabyTalk family of systems \citep{reiter2008importance} generates textual summaries of Neonatal Intensive Care Unit (NICU) data for different audiences, including clinicians, nurses, and parents. These systems include BT-45 \citep{portet_automatic_2009-1}, which produces summaries of the most recent approximately 45 minutes of clinical activity to support real-time decision making by medical staff; BT-Nurse \citep{HUNTER2012157}, which generates structured shift-handover reports for nurses; and BT-Family \citep{mahamood2011generating}, which produces daily summaries intended for parents. All three systems use the same pipeline, but they interpret the input data differently and write for readers with different levels of clinical knowledge. BabyTalk systems process heterogeneous inputs, including time-series physiological signals (e.g., heart rate and blood pressure), structured information about clinical events (e.g., equipment settings and drug administration), and free-text notes written by medical staff. Among these, an extract of BT-45 output reproduced from \citet{reiter2025natural} is shown in \Cref{fig:bt45_example}.

\begin{figure}[htbp]
% \centering
\lineacross
\vspace{0.4em}
\begin{center}
\begin{minipage}{0.9\linewidth}
% \ragged   right
\noindent\emph{By 11:00 the baby had been hand-bagged a number of times causing 2 successive bradycardias. She was successfully re-intubated after 2 attempts. The baby was sucked out twice. At 11:02 FIO2 was raised to 79\%.}
\end{minipage}
\end{center}
\vspace{0.4em}
\caption[BabyTalk NLG system output]{\textbf{Example BT-45 output} reproduced from \citet{reiter2025natural}.\textit{ Bradycardia} denotes an episode of slow heart rate, and \textit{FIO2} refers to the fraction of inspired oxygen setting on the ventilator \citep{portet_automatic_2009-1}.} 
\vspace{0.4em}
\lineacross
\label{fig:bt45_example}
\end{figure}

This example shows that even a short clinical summary needs several stages. To produce it, BT-45 has to identify relevant events (such as the bradycardias) from noisy physiological data, put them in order, and then express them in clinical language. The exact implementation may differ from one system to another; most data-to-text pipelines consist of five components: the first four are responsible for what is said and how it is structured, while the fifth renders those decisions as grammatical text \citep{reiter2025natural}:

\begin{itemize}
     \item \textbf{Signal Analysis} processes raw input data to detect relevant patterns, trends, or events. In the above BT-45 example, the procedure involves filtering noise in physiological time-series data and identifying clinically significant changes. For instance, sensor readings may display spurious spikes or drops due to a temporary loss of contact when an infant kicks or is picked up, momentarily dislodging the sensor from the skin. These anomalies must be identified and removed to ensure the system focuses on genuine physiological changes \citep{reiter2025natural}. After removing noise, the module identifies important patterns and events, for example, detecting a sequence of spikes in mean blood pressure, and computes \textit{importance scores} for each event \citep{portet_automatic_2009-1}, which are then passed to subsequent stages for interpretation.
    
    \item \textbf{Data Interpretation} transforms processed signals into communicable insights by applying domain knowledge to the candidate events identified during signal analysis. Two main operations are performed in \citet{portet_automatic_2009-1}: \textit{abstraction}, which groups related low-level events into higher-level descriptions (e.g., individual spikes grouped into a sequence, or successive intubation and extubation actions interpreted as re-intubation); \textit{linking}, which infers relationships between events, such as causal or temporal associations (e.g., hand-bagging causing successive bradycardias). In BT-45, these operations are implemented using more than one hundred expert rules.
    
    \item \textbf{Document Planning} takes the events and links produced in the previous stage and makes two key decisions: \textit{content selection} (which events to communicate) and \textit{document structuring} (how to organise them into a coherent narrative) \citep{reiter2025natural}. In BT-45 \citep{portet_automatic_2009-1}, the importance scores computed during signal analysis drive content selection: a key-event algorithm identifies the highest-importance events, creates a paragraph around each, and adds explicitly linked or co-temporal events to that paragraph. The output is a document-plan tree: each node represents a selected event, and each edge carries a rhetorical relations such as cause, include, or reason. The algorithm orders events within each paragraph by their relationship to the key event, so directly linked events come before co-temporal ones.
    
    \item \textbf{Microplanning} makes the linguistic decisions that determine how the selected content is expressed in text. Three sub-tasks are distinguished \citep{reiter2025natural}: \textit{lexical choice} selects words to express domain concepts (e.g., mapping a ventilator setting increase to the verb `raised'); \textit{referring expression generation} determines how entities are identified across the discourse (e.g., `the baby' on the first mention and `she' thereafter); and \textit{aggregation} decides how related facts are packaged into sentences. In BabyTalk, these decisions are also sensitive to the target audience, with clinical terminology used for medical staff and simpler language for parents.
    
    \item \textbf{Surface Realisation} generates grammatically correct text from the microplanner's output. It applies syntax such as verb agreement and tense, and it handles morphology and orthography such as pluralisation and punctuation. This stage makes no content or structural decisions and only renders the upstream ones as well-formed text. SimpleNLG \citep{gatt-reiter-2009-simplenlg} is one library built for this stage.
\end{itemize}

The following systems illustrate how the pipeline was adapted to different real-world domains. 
\paragraph{Weather forecast text.} 
\Citet{sripada2002sumtime} developed a rule-based NLG system in the \textit{SumTime} project to generate marine weather forecasts from Numerical Weather Prediction (NWP) data for offshore oilrig staff. To support knowledge acquisition for the SUMTIME-MOUSAM \citep{10.5555/3000001.3000161}, \citet{sripada2002sumtime} analysed a parallel corpus of 1,045 human-written forecasts paired with the corresponding meteorological time-series data. \Cref{tab:sumtime_example} illustrates this process by showing the NWP wind data input to the system for 12 June 2002 alongside the forecast generated from it.

\begin{table}[htbp]
\captionsetup{justification=raggedright, singlelinecheck=false}
\lineacross
\centering
\vspace{0.4em}
\begin{tabular}
{@{\hspace{1em}}l@{\hspace{3em}}c@{\hspace{3em}}c@{\hspace{3em}}c@{\hspace{1em}}}
\toprule
\textbf{Time} & \textbf{Wind Dir} & \textbf{Wind Spd 10m} & \textbf{Wind Spd 50m} \\
\midrule
03:00 & SW  & 9.0  & 11.0 \\
06:00 & W   & 10.0 & 12.0 \\
09:00 & W   & 11.0 & 14.0 \\
12:00 & WSW & 10.0 & 12.0 \\
15:00 & SW  & 7.0  & 9.0  \\
18:00 & SSW & 8.0  & 10.0 \\
21:00 & S   & 9.0  & 11.0 \\
00:00 & S   & 12.0 & 15.0 \\
\bottomrule
\end{tabular}
\vspace{0.8em}

\hspace{0.5em}\textbf{Generated forecast} \\
\hspace{0.5em}\textit{Wind10M: W 8--13 backing SW by mid afternoon and S 10--15 by midnight.} \\
\hspace{0.5em}\textit{Wind50M: W 10--15 backing SW by mid afternoon and S 13--18 by midnight.}

\vspace{0.4em}
\caption[Weather data and wind forecast text from SUMTIME-MOUSAM]{\textbf{Weather data produced by the Numerical Weather Prediction model for 12 June 2002 and the corresponding wind forecast text} generated by SUMTIME-MOUSAM \citep{10.5555/3000001.3000161}. The full dataset includes approximately 40 weather parameters predicted for 72 hours; only the wind speed and direction parameters used to generate the wind forecast fields are shown for brevity. Wind direction abbreviations follow the standard 16-point compass (e.g., SSW denotes south-southwest).}
\label{tab:sumtime_example}
\lineacross
\end{table}

The system follows the pipeline architecture shown in \Cref{fig:rule_pipeline}, with document planning, microplanning, and surface realisation stages. Its rules come from knowledge acquisition work with forecasters, including corpus analysis and think-aloud sessions \citep{10.5555/3000001.3000161}. These rules drive the decisions at each stage. Forecasters change the output through an external control-data source rather than through the system code. Weathernews UK deployed the system operationally and configured three control-data profiles, \textit{fine}, \textit{default}, and \textit{coarse}, which give end users forecasts at different levels of detail \citep{10.5555/3000001.3000161}.

In the document planning stage, a bottom-up segmentation algorithm groups adjacent readings into segments and derives a representative speed range for each segment; for example, in the \textit{Wind10M} forecast in \Cref{tab:sumtime_example}, it summarises the wind direction readings at 06:00--09:00 as \textit{W~8--13}, because forecasters report operationally meaningful trends rather than individual data points. The algorithm also identifies the wind direction changes that are significant enough to mention. In this case, it selects the initial state (W~8--13), the shift to SW by mid-afternoon, and the further change to S~10--15 by midnight.

 In the microplanning stage, corpus-derived rules map these content elements to words. These include rules for selecting change verbs, such as \textit{``backing''} for the directional shift from W to S in \Cref{tab:sumtime_example}, and rules for mapping time steps to time expressions such as \textit{``by mid afternoon''}, \textit{``by midnight''} \citep{sripada2002sumtime}. These deterministic rules address a practical problem revealed by the corpus analysis: individual forecasters used language inconsistently. For example, some used \textit{``in the evening''} to mean 18:00, whereas others used it to mean 21:00, which could confuse end users \citep{10.5555/3000001.3000161}. 

The realisation stage produces text that conforms to the marine-forecast sublanguage, in which constructions such as \textit{`W~8--13 backing SW’} omit standard grammatical elements like inflected verbs, because offshore workers are trained to read this compressed format \citep{reiter2025natural}. The system was operationally deployed to produce 150 draft forecasts per day, and end users preferred its texts to human-written forecasts, largely because its consistent language reduced the ambiguity caused by variation across forecasters \citep{10.5555/3000001.3000161}.

\paragraph{Winter road maintenance application.} \Citet{ellis_selecting_2008} developed a content-selection approach for the \textit{RoadSafe} project, which generated textual summaries of weather prediction data to help local councils decide when to apply salt and grit to roads. Like SumTime \citep{10.5555/3000001.3000161}, \citet{ellis_selecting_2008} grounded RoadSafe in a parallel data-text corpus built from road ice weather forecasts that meteorologists wrote as part of routine operations, paired with the corresponding numerical weather prediction (NWP) data \citep{turner2008building, ellis_selecting_2008}. Analysis of the spatial descriptions in this corpus showed that experts prefer certain frames of reference for certain parameters; for example, they describe road surface temperature events using population (urban/rural), but describe precipitation changes using altitude \citep{turner2008building}.

SumTime \citep{10.5555/3000001.3000161} processed a one-dimensional time series for a single geographic location. By contrast, RoadSafe's underlying GRIP\footnote{Geographical Road Ice Predictor model, developed in collaboration with Aerospace and Marine International.} model processed predictions for nine meteorological parameters across several thousand geographic points every 20 minutes. At each 20-minute interval, the model produced a spatial snapshot of numerical values, such as road surface temperature and wind speed, and the resulting sequence of snapshots was analogous to a video. \Citet{ellis_selecting_2008} based their approach on structural and semantic analysis techniques from video processing. 

In the data analysis stage (corresponding to the signal analysis and data interpretation stages in \Cref{fig:rule_pipeline}), \citeauthor{ellis_selecting_2008} adapted three video-processing techniques to extract events from the data. Spatial segmentation sorts grid points into coherent regions, event detection identifies when conditions in those regions change, and keyframe extraction selects representative timestamps for each detected change, such as which road surface temperature first drops below zero \citep{ellis_selecting_2008}. These methods, however do not explain what the raw numbers mean in meteorological terms or how to express event locations in forms useful to human readers. The remaining pipeline stages address this:

\begin{itemize}
    \item A \textit{data analysis} module addresses the first problem by grounding qualitative concepts, for example, determining whether a wind speed is ``rising'' or a road surface temperature is ``falling''. 
    \item An additional \textit{spatial reasoner} module computes the spatial relationships between events and geographic features, for example, determining that wind speed ``rises on high ground'' \citep{ellis_selecting_2008}.
    \item The document planning stage then maps each event to an abstract event description containing the event type, location, and time. 
    \item The microplanning stage converts these descriptions into syntactic structures, selecting spatial phrases based on the frame of reference with the highest density, and the realisation stage produces the final output text \citep{ellis_selecting_2008}.

\end{itemize}

\Cref{fig:roadsafe_example} shows how the document planning stage produces an abstract event description and how the microplanning and realisation stages transform it into the final output text.

\begin{figure}[htbp]
\lineacross
% \vspace{0.1em}
\begin{center}
\begin{minipage}{0.9\linewidth}
\textbf{Abstract event description (document planning output):}\\[0.5em]
\texttt{\{Event: \{Parameter: road surface temperature,
Type: decrease, Threshold: subzero\},\\
Location: \{Density: 0.014, Relation: inside,
Container: southwest\},\\
Time: 07:20\}}\\[1em]
\textbf{Realised text:}\\[0.5em]
\emph{`Road surface temperature will become subzero on high
ground in the south west by early morning.'}
\end{minipage}
\end{center}
% \vspace{0.1em}
\caption[Document planning output and text from RoadSafe]{\textbf{RoadSafe pipeline example:} an abstract event description produced by the document planning stage and the corresponding natural language output, reproduced from \citet{ellis_selecting_2008}.}
\label{fig:roadsafe_example}
\lineacross
\end{figure}

\paragraph{Significance of BabyTalk.} The BabyTalk family \citep{portet_automatic_2009-1, HUNTER2012157, mahamood2011generating}, whose pipeline architecture is illustrated in \Cref{fig:bt45_example}, is the most complex of these rule-based data-to-text systems. BT-45 was evaluated offline using historical data from a neonatal intensive care unit, BT-Nurse was evaluated in operational use in a neonatal unit, and BT-Family was deployed and used for several years. However, building BabyTalk required over one hundred expert rules for data interpretation alone, illustrating the scalability challenge inherent in rule-based approaches.

\paragraph{Safe driving behaviour report.} Another system that adopted the NLG pipeline architecture is \textit{SaferDrive} \citep{braun_saferdrive_2018}, a behaviour-change support system that generates personalised weekly driving-feedback reports from telematic data, including GPS position and acceleration signals collected via a smartphone application. Its signal analysis stage detects events such as speeding, harsh braking, and harsh acceleration. The data interpretation stage clusters these events (also called violations) and assigns importance values to messages, after which document planning organises positive, negative, and violation-related feedback. Microplanning and realisation produce the textual feedback intended to encourage safer driving behaviour. An evaluation with real drivers showed that participants who received textual feedback improved their driving behaviour, particularly with respect to speeding. 

% In a more recent study on culturally-attuned safe driving feedback for drivers in Nigeria, \citet{2fb3a42e4dda4a7eb7c84b06a3a8b1a5} adopt a hybrid architecture that analyses telematic data with rule-based and statistical components before applying a neural approach; this architecture is discussed in subsequent sections (\Cref{subsec:statistical} and \Cref{subsec:neural_lm}).
 
% Beyond modularised pipeline architectures, traditional NLG systems have also employed \textit{template-based generation}, in which text is produced in a single step by inserting data values into predefined sentence structures, rather than decomposing generation into the five stages of the NLG pipeline described above \citep{reiter2025natural}. 

Traditional NLG systems also use \textit{template-based generation} \citep{reiter2025natural}. These systems fill in data directly into ready-made sentence structures in a single step (bypassing the five pipeline stages). The simplest templates are mail-merge patterns. More expressive scripting frameworks add conditional logic and basic computations, making them more flexible. A simple example is shown below:

\begin{quote}
\textbf{Data values:} \\
\textit{teamA.name: Celtics, teamB.name: Bulls, teamA.score: 102, teamB.score: 96}

\textbf{Template:} \\
\textit{The [teamA.name] defeated the [teamB.name] [teamA.score]--[teamB.score].}

\textbf{Output:} \\
\textit{The Celtics defeated the Bulls 102--96.}
\end{quote}

 \Citet{gatti2018template} applied template-based approach to generate multilingual football match reports by populating templates with structured data from Wikidata. \Citet{sitompul_template-based_2021} used similar templates to verbalise laboratory test results by filling predefined sentence patterns with lab values and qualitative interpretations. In both systems, the template explicitly encodes the mapping between input variables and textual expressions.

Template-based approaches provide developers with direct control over the output and are effective when the schema remains stable and textual variation is limited. However, as domain complexity increases, maintaining such systems becomes challenging; developers must create additional templates to handle new lexical variants and facts introduced into the output.

% evelopers must write a new template for each lexical variant and for each new fact in the output, which becomes much more challenging.

% However, as domain complexity increases, developers find it difficult to maintain and extend the template logic, especially when they must vary lexical choices dynamically or incorporate additional insights. 

While rule-based NLG systems, including template-based approaches, offer strong controllability and transparency, large-scale systems may require thousands of rules, making them expensive and time-consuming to build and maintain \citep{reiter2025natural}. From a \textit{knowledge engineering} perspective, developers must conduct knowledge acquisition studies \citep{sripada2002sumtime, turner2008building}, encode the resulting expert knowledge as domain-specific rules, and maintain those rules as the domain and user needs evolve. These limitations motivated researchers to explore \textit{data-driven} approaches that learn generation decisions from text corpora of aligned input--output\footnote{In a training corpus, the output side of each input--output pair is a human-written reference text.} pairs \citep{gatt2018survey}, rather than relying solely on handcrafted rules.

\subsection{Statistical and Hybrid Approaches}
\label{subsec:statistical}

Early data-driven NLG approaches used statistical models to estimate probabilities over generation decisions from aligned datasets of structured inputs and reference texts. This approach addressed the knowledge-engineering bottleneck by reducing the need for many handcrafted rules. Within this paradigm, some systems were primarily statistical, learning generation decisions directly from data, while others were hybrid approaches that combined probabilistic modelling with explicit rule-based components such as grammars, templates, or content selection rules, as summarised below.

% for surface realisation 
\paragraph{Overgenerate-and-rank.} In one of the earliest examples of this approach, \citet{langkilde-knight-1998-generation} introduced Nitrogen, a surface realisation system that used the \textit{overgenerate-and-rank} paradigm. The aim was to avoid hand-crafted rules for choosing between alternative phrasings. A broad rule-based grammar generated every grammatical sentence for an input meaning representation, and stored them compactly as a word lattice. These candidates were ranked using an \textit{n}-gram language model, specifically a corpus-trained bigram language model.

% Their system uses a symbolic grammar to purposefully overgenerate multiple candidate sentences for a given input meaning representation, which it then encodes compactly as a word lattice. These candidates were ranked using an \textit{n}-gram language model, specifically a corpus-trained bigram language model.

\paragraph{\(n\)-gram}. An \(n\)-gram is a sequence of \(n\) words; a 2-word sequence is a \textit{bigram} and a 3-word sequence is a \textit{trigram}. A language model assigns a probability distribution over possible next-word sequences  \citep{jurafsky2014speech}. By the chain rule of probability, the joint probability of a sequence equals the product of the conditional probability of each word given all the previous words:
\[
P(w_{1:n}) = \prod_{k=1}^{n} P(w_k \mid w_{1:k-1})
\]
Estimating each conditional probability from the full preceding history is impractical because language is creative: new sentences are invented all the time, and any particular context might have never occurred in a corpus before \citep{jurafsky2014speech}. The intuition of the \textit{n}-gram language model is to approximate the full history with just the last \(n-1\) words, an approximation known as the \textit{Markov assumption}:
\[
P(w_n \mid w_{1:n-1}) \approx P(w_n \mid w_{n-N+1:n-1})
\]

A bigram language model (\(n=2\)), for example, conditions each word on only the immediately preceding word: \(P(w_n \mid w_{n-1})\).

 In the Nitrogen system, this bigram language model ranked all candidate sentences by their sequence probability and selected the highest-scoring (most fluent) output. This system demonstrated a hybrid approach: rule-based symbolic grammar generated candidates, while a corpus-based statistical model selected the most fluent output. \Citet{walker_spot_2001} extended this paradigm to sentence planning in the SPoT system, where a simple sentence-plan generator produced multiple alternative sentence plans for a given text plan, and a trainable ranker, trained on ratings from human judges, selected the highest-rated plan. This approach avoided the hand-written rules used by earlier sentence planners, which were difficult to scale and adapt to new applications.

\paragraph{Hybrid probabilistic generation.} \citet{belz-2007-probabilistic} developed pCRU, a hybrid probabilistic generation framework that combined symbolic generation rules with a probability distribution over those rules learned from an unannotated corpus. This allowed the framework to handle the variation in generation decisions that purely rule-based systems fail to capture. Existing approaches came with their own problems: (i) statistical NLG was expensive and did not achieve reliable quality, (ii) handcrafted pipelines required substantial development time and offered limited reusability. pCRU addressed both by estimating rule probabilities directly from corpus data, so probabilistic choice guided generation as it proceeded rather than as a post-hoc reranking step over fully generated candidates, in contrast to the overgenerate-and-rank approaches \citep{langkilde-knight-1998-generation, langkilde2002empirical}. 

In experiments using the SumTime weather forecast corpus \citep{sripada2002sumtime},  pCRU forecasts received language-quality ratings comparable to those of a handcrafted SumTime-Hybrid NLG system. Across two studies where human judges rated forecasts, the combined evidence showed pCRU forecasts were rated higher than those written by expert forecasters. \citet{belz-2007-probabilistic} attributed this to combining the linguistic accuracy of rule-based generation with the robustness of corpus-derived probabilities.

\paragraph{Hybrid statistical template ranking.} \citet{kondadadi_statistical_2013} combined template-based generation with statistical modelling, proposing a \textit{hybrid NLG system} that ranked a bank of templates automatically derived from a corpus using a statistical model based on edit-distance similarity and corpus-derived features, so that document planning, microplanning, and surface realisation were handled jointly by selecting optimal templates. They argued that this hybrid approach reduced development cost compared to rule-based pipelines, and avoided errors propagating across these stages.

\subsection*{Purely Statistical Approaches} In contrast to these hybrid systems, other work introduced models that used \textit{purely statistical} approaches to make generation decisions. \Citet{liang_learning_2009} introduced a probabilistic generative model for \textit{learning correspondences} between database records (input) and segments of output text, addressing grounded language acquisition rather than text generation directly. The motivation was to reduce the amount of training-data supervision required: prior work in learning semantics had focused on aligned sentence-meaning pairs as training data, which are costly to obtain. Rather than requiring such pairs, the model jointly resolves text segmentation, fact identification\footnote{Facts are the meaning representations of the utterances, derived from the records each utterance refers to \citep{liang_learning_2009}.}, and the alignment between utterances and these facts. The model has a hierarchical structure over records, fields within records, and lexical realisation used to describe them, with parameters learned using the Expectation Maximisation algorithm \citep{dempster1977maximum}. \citet{liang_learning_2009} evaluated the model on text-to-record alignment across three domains: Robocup sportscasting, weather forecasts, and NFL recaps, where it improved on previous supervised alignment approaches.

\citet{angeli_simple_2010} extended the model of \citet{liang_learning_2009} into a text generation system. They proposed a domain‑independent probabilistic approach and unified handling of content selection and surface realisation, which are traditionally separated in existing NLG systems. The system decomposed generation into local decisions: record selection, field selection, and template choice. A log‑linear classifier assigned weights to each decision based on weights learned from training data, and the system was comparable to state-of-the-art domain-specific systems on Robocup, SumTime weather forecasts, and WeatherGov.

\paragraph{Statistical lexical choice.} While the statistical approaches discussed so far operated at the level of records, content plans, or templates, \citet{smiley2016plummet} applied the same data-driven principle to verb selection in data-to-text NLG. They claimed that percentage changes better register the magnitude of change than absolute numbers, since the same absolute number can be large or small depending on context: a \$3 rise is only 0.01\% in a \$30{,}000 car but 100\% in \$3 gas. Their verb generator chose verbs that express both the direction and intensity of percentage changes, such as \textit{nudge up} for small increases and \textit{skyrocket} for large ones. The selection algorithm matched verbs to the magnitude of change by computing the interquartile range of percentage changes associated with each verb in a 14 million-article Reuters news corpus. The system's verbs significantly outperformed a random baseline.

\paragraph{Knowledge-light statistical generation.} \citet{mahapatra_statistical_2016} presented a knowledge-light framework for generating text from non-textual tabular data, to reduce the manual feature engineering effort of earlier statistical methods. Using a parallel corpus of wind-speed forecast data \citep{belz-kow-2009-system} derived from the SumTime project \citep{sripada2002sumtime}, their approach generated fluent text from weather-forecast tables through attribute ordering, probabilistic content selection, word-group insertion, and an \textit{n}-gram language model.

However, statistical and hybrid approaches\footnote{In \Cref{subsec:neural_lm}, the term `hybrid' more commonly refers to systems that combine neural models with rule-based or statistical components, rather than to the statistical-rule-based hybrid systems discussed in \Cref{subsec:statistical}.} still required extensive feature engineering and domain-specific alignments between structured inputs and textual outputs \citep{gatt2018survey}. Many models relied on manually designed features or templates to represent generation decisions, which limited their ability to generalise across domains. Subsequent advances in deep learning and the availability of larger datasets have enabled neural models that learn representations and generation behaviour directly from data, as discussed in \Cref{subsec:neural_lm}.

\subsection{Neural Language Models}
\label{subsec:neural_lm}

Neural language models learn distributed representations and next-token probabilities directly from data, mitigating the curse of dimensionality that limits count-based $n$-gram models when modelling sequences over large vocabularies \citep{bengio2003neural}. This section reviews the architectural progression of these models, from the early feedforward network \citep{bengio2003neural} through recurrent neural networks (including LSTM variants) \citep{mikolov10_interspeech, sundermeyer2012lstm} to attention-based architectures \citep{bahdanau2014neural}, and the Transformer architecture \citep{Vaswani-NIPS2017_3f5ee243}. It then discusses the pre-trained language models, fine-tuning, and prompting approaches alongside notable neural data-to-text systems.

% with particular attention to how they replace earlier pipeline-based systems with end-to-end models. 

\subsection*{Early Neural Language Model} \citet{bengio2003neural} proposed a feedforward network that predicts the next word from a fixed-length context window of previous words, using the same chain rule and Markov approximation discussed in \Cref{subsec:statistical}. Unlike the traditional \(n\)-gram language models, the model learns distributed word representations and jointly learns the conditional probability function using a neural network rather than smoothed count-based estimates (e.g., trigram). The model decomposes the conditional probability as:
\[
f(i, w_{t-1}, \ldots, w_{t-n}) = g\big(i, C(w_{t-1}), \ldots, C(w_{t-n})\big),
\]
where $C(\cdot)$ maps each word to a learned \textit{distributed feature vector} (commonly known as word embedding as discussed in the subsequent section), and $g(\cdot)$ is a feedforward neural network with one hidden layer (using a $\tanh$ activation) and a softmax output over the vocabulary. Such networks, generally with one or more hidden layers, are known as \textit{multi-layer perceptrons} (MLPs) \citep{rumelhart1985learning}. The non-linearity is what distinguishes MLPs from the linear models of \Cref{subsec:statistical}, and, given sufficient hidden units, allows MLPs to approximate any continuous function \citep{hornik1989multilayer}. Both $C$ and $g$ are learned jointly during training \footnote{For brevity, we omit detailed discussion of the supporting components used to train neural networks: differentiable non-linear activation functions (e.g., sigmoid, tanh, ReLU), loss functions, gradient-based optimisation, and the backpropagation algorithm \citep{Goodfellow-et-al-2016}.}.

Since $g$ is smooth, small differences in features induce only small differences in the predicted probability. Because semantically and syntactically similar words share similar feature vectors, this enables the model to share parameters across related contexts and generalise to word combinations that did not co-occur in training. For example, after seeing only ``\textit{the cat is walking in the bedroom}'' during training, the model could assign a reasonable probability to the unseen sentence ``\textit{a dog was running in a room}'' \citep{bengio2003neural}. This mitigated the curse of dimensionality that limited traditional \(n\)-gram models. However, the fixed-length context window restricted the model's ability to capture long-range dependencies.

\paragraph{Word embeddings.} Subsequent work trained these representations on larger text corpora and established the term \textit{word embeddings} for these learned distributed feature vectors \citep{mikolov2013efficient}, replacing the sparse \textit{one-hot} encoding used in earlier models. 

\begin{figure}[htbp]
    \centering
    \lineacross

    \begin{minipage}[t]{0.48\textwidth}
        \centering
        \textbf{(a) One-hot encoding}\\[0.3em]
        {\footnotesize $V = \{\texttt{the}, \texttt{a}, \texttt{cat}, \texttt{dog}, \texttt{king}, \texttt{queen}, \texttt{is}, \texttt{walks}\}$}\\[0.5em]
        {\footnotesize
        \begin{tabular}{lcl}
            \texttt{cat} : (0, 0, 1, 0, 0, 0, 0, 0) \\
            \texttt{dog} : (0, 0, 0, 1, 0, 0, 0, 0) \\
            \texttt{king} : (0, 0, 0, 0, 1, 0, 0, 0) \\
            \texttt{queen} : (0, 0, 0, 0, 0, 1, 0, 0) \\
        \end{tabular}
        }
    \end{minipage}%
    \hfill
    \begin{minipage}[t]{0.48\textwidth}
        \centering
        \textbf{(b) Dense word embedding}\\[0.3em]
        {\footnotesize GloVe pre-trained, first 6 of 50 dimensions}\\[0.5em]
        {\footnotesize
        \begin{tabular}{lcl}
            \texttt{cat} : ($+0.45$, $-0.50$, $-0.54$, $-0.02$, $+0.22$, $+0.55$) \\
            \texttt{dog} : ($+0.11$, $-0.39$, $-0.58$, $-0.28$, $+0.71$, $+0.54$) \\
            \texttt{king} : ($+0.50$, $+0.69$, $-0.60$, $-0.02$, $+0.60$, $-0.13$) \\
            \texttt{queen} : ($+0.38$, $+1.82$, $-1.26$, $-0.10$, $+0.36$, $+0.60$) \\
        \end{tabular}
        }
    \end{minipage}

    \vspace{1em}

    \begin{minipage}{\textwidth}
        \centering
        \textbf{(c) Cosine similarities over full 50 dimensions} \\[0.5em]
        \begin{tabular}{l|l}
            \textbf{Semantically related} & \textbf{Semantically unrelated} \\
            $\cos(\text{cat}, \text{dog}) = 0.92$ & $\cos(\text{cat}, \text{king}) = 0.39$ \\
            $\cos(\text{king}, \text{queen}) = 0.78$ & $\cos(\text{dog}, \text{queen}) = 0.43$ \\
        \end{tabular}
    \end{minipage}

    \lineacross

    \caption[One-hot versus dense word embeddings]{\textbf{One-hot versus dense word embedding representations for four example words.} (a) \textit{One-hot encoding} using an illustrative 8-word vocabulary; each word is assigned a unique dimension, and the vector length equals the vocabulary size. (b) \textit{Dense embedding} using pre-trained GloVe (Wikipedia + Gigaword, 50 dimensions); only the first six dimension values are shown to illustrate that embeddings are real-valued vectors of fixed dimensionality. Individual values do not carry interpretable meaning on their own; semantic relationships are captured by the overall pattern across all 50 dimensions and quantified in panel c. (c) \textit{Cosine similarities}, $\cos(\mathbf{a}, \mathbf{b}) = \frac{\mathbf{a} \cdot \mathbf{b}}{\|\mathbf{a}\|\,\|\mathbf{b}\|}$, computed over the full 50-dimensional vectors. Semantically related pairs occupy closer positions in the embedding space than unrelated pairs.}
    \label{fig:sparse_vs_dense}
\end{figure}

% In a one-hot encoding, each word is represented as a vocabulary-length vector with a single 1 at the word's index and 0s elsewhere; its dimensionality is very high, and the representation encodes no semantic relationship between distinct words.

% A word embedding represents each word as a $d$-dimensional dense vector (50--300 dimensions for \textit{word2vec} and \textit{GloVe} pre-trained models as discussed below) where semantically related words occupy nearby positions in the vector space, enabling the model to generalise from observed words to related words it has seen rarely or not at all \citep{10.5555/3176748.3176757}. Two important approaches emerged for learning embeddings in an \textit{unsupervised}\footnote{\textit{Unsupervised} methods learn from raw data without manual labels; \textit{supervised} methods require labelled input-output pairs.} manner from large text corpora:

% to predict the surrounding \textit{context words} from a target word (skip-gram model) or to predict a target word from its context (continuous bag-of-words model). Words appearing in similar contexts end up with similar vectors, reflecting the \textit{distributional hypothesis} that meaning can be inferred from context.

\Cref{fig:sparse_vs_dense} shows the differences between the two encodings. A one-hot encoding gives each word a vocabulary-length vector with a 1 at the word's index and 0s everywhere else. These vectors are very high-dimensional, and every pair of distinct words is equally far apart, so they encode no semantic relationship. A word embedding instead maps each word to a dense $d$-dimensional vector (50--300 dimensions for the pre-trained \textit{word2vec} and \textit{GloVe} models discussed below). Related words end up close together, so what the model learns about a frequent word carries over to related words it has seen rarely or never \citep{10.5555/3176748.3176757}. Two approaches became standard for learning embeddings from large text corpora in an \textit{unsupervised}\footnote{\textit{Unsupervised} methods learn from raw data without manual labels; \textit{supervised} methods require labelled input-output pairs.} way:

\begin{itemize}
    \item \textit{word2vec} \citep{mikolov2013efficient}: trained a shallow neural network\footnote{A \textit{shallow} neural network has a single hidden layer, whereas \textit{deep} networks have multiple hidden layers.} to predict the \textit{context words} around a target word (skip-gram) or the target word from its context (continuous bag-of-words). Words that appear in similar contexts therefore get similar vectors, which follows the \textit{distributional hypothesis} that meaning can be inferred from context.

    \item \textit{GloVe} \citep{pennington-etal-2014-glove}: factorised a global word co-occurrence matrix (each entry counts how often two words appear together) into low-dimensional vectors. Where word2vec sees only a local context window, GloVe uses corpus-wide statistics.
\end{itemize}

These embeddings have been shown to capture rich linguistic regularities, in particular exhibiting linear structure in the vector space. For example, vector arithmetic over learned embeddings yields analogies such as $\textit{king} - \textit{man} + \textit{woman} \approx \textit{queen}$ \citep{mikolov2013linguistic}. Word embeddings became the standard input representations in subsequent neural language models.

\subsection*{Recurrent Neural Network (RNN) and Long Short-Term Memory (LSTM)} To address the fixed-context limitation, \citet{mikolov10_interspeech} used a simple recurrent neural network or Elman network \citep{elman1990finding} for language modelling, presenting the \textit{recurrent neural network language model} (RNN LM). At each time step $t$, the network forms an input $x(t)$ by concatenating a one-hot (1-of-N) encoding of the current word $w(t)$ with its previous hidden state $s(t-1)$, updates the hidden state, and produces a next-word distribution:
\[
x(t) = w(t) + s(t-1), \qquad s_j(t) = f\!\left(\sum_i x_i(t)\, u_{ji}\right), \qquad y_k(t) = g\!\left(\sum_j s_j(t)\, v_{kj}\right)
\]

where ``$+$'' denotes concatenation (following \citet{mikolov10_interspeech}'s notation); the indices $i$, $j$, and $k$ range over the dimensions of the input vector, hidden state, and output vocabulary respectively; $u_{ji}$ and $v_{kj}$ are learned weights; $f$ is the sigmoid activation; and $g$ is the softmax. $s_j(t)$ is the $j$-th element of the hidden state $s(t)$, and $y_k(t)$ is the $k$-th element of the output vector, representing the probability that the next word is word $k$, given the previous word $w(t)$ and the context (or previous hidden state) $s(t-1)$; the softmax ensures $y(t)$ is a valid distribution over the vocabulary. Because the hidden state is updated recursively at every step, $s(t)$ can encode contexts of arbitrary length. This removes the fixed-length context window of the earlier feedforward models. After training a character-level RNN on Wikipedia and other large corpora, \citet{sutskever2011generating} showed that it could generate text with a rich vocabulary, grammatical structure, and balanced parentheses across long contexts.

However, training RNNs with backpropagation through time suffers from the \textit{vanishing gradient} problem, identified earlier by \citet{bengio1994learning}: gradient signals attenuate exponentially over long sequences, so the model fails to learn long-range dependencies. The \textit{Long Short-Term Memory} (LSTM) architecture \citep{hochreiter1997long} was developed in the 1990s as a recurrent neural network architecture specifically designed to address this problem. It replaces the simple recurrent update with a gated memory cell, allowing gradient information to flow over hundreds of time steps. \citet{mikolov10_interspeech}'s RNN LM used the simple Elman network and consequently inherited the vanishing-gradient limitation. Therefore, \citet{sundermeyer2012lstm} adopted the LSTM architecture, demonstrating that LSTM-based language models outperformed feedforward and standard RNN LMs on perplexity benchmarks for speech recognition language modelling. 

\citet{cho-etal-2014-learning} introduced the \textit{Gated Recurrent Unit} (GRU), which simplifies the LSTM by using two gates (\textit{reset} and \textit{update}) instead of three, achieving comparable performance with fewer parameters and lower computational cost \citep{chung2014empirical}. Both LSTMs and GRUs became the standard recurrent architectures for language modelling at that time. However, RNN architectures process tokens sequentially, which limits parallelism during training and inference.

\subsection*{Sequence-to-Sequence (Encoder-Decoder Framework)} While RNN and LSTM language models predict one token at a time from a single recurrent state, many text generation tasks, including data-to-text, require the model to map an entire input sequence (or structured input) to an output sequence. \citet{sutskever2014sequence} formalised this setting with the \textit{sequence-to-sequence} (seq2seq) framework using two LSTMs. The \textit{encoder} LSTM reads the input sequence and produces a fixed-dimensional vector representation $v$, given by its \textit{last hidden state}. The \textit{decoder} LSTM then generates the output sequence using a standard LSTM language model formulation, with its initial hidden state set to $v$:
\[
P(\underbrace{y_1, \ldots, y_{T'}}_{\text{output sequence}} \mid \underbrace{x_1, \ldots, x_T}_{\text{input sequence}}) = \prod_{t=1}^{T'} P(y_t \mid v, y_1, \ldots, y_{t-1})
\]
Each output sequence ends with a special end-of-sentence token (\textit{<EOS>}); the model stops generating when it produces \textit{<EOS>}, which enables the framework to define a distribution over output sequences of any length. The fixed-dimensional vector $v$ creates a representational bottleneck: as the input grows, more information must be compressed into the same vector, degrading performance on long sequences \citep{cho-etal-2014-properties}.

\begin{figure}[t]
    \centering
    \lineacross
    \par\vspace{0.3em}
    \includegraphics[width=0.8\textwidth]{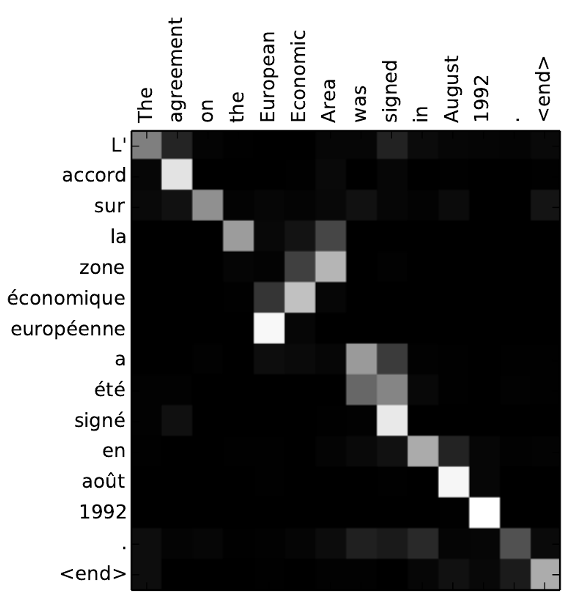}
    \par\vspace{0.3em}
    \lineacross
    \caption[Attention alignment heatmap for English-to-French translation]{\textbf{Sample attention alignment heatmap for English-to-French translation from \citet{bahdanau2014neural}.} Rows correspond to English source words and columns to French target words. Each pixel shows the attention weight. Dark cells indicate higher attention weights. The example shows how the model learns soft alignments between the source and target words, and the non-monotonic reordering between the English phrase \textit{European Economic Area} and its French translation \textit{zone \'{e}conomique europ\'{e}enne}, where the English adjective-noun order is reversed in French.}
    \label{fig:attention_alignment}
\end{figure}
% $\alpha_{ij}$

\subsection*{Soft Attention Mechanism for Neural Machine Translation (Alignment Model)} \citet{bahdanau2014neural} introduced the \textit{attention} mechanism to address the fixed-length bottleneck of the basic encoder-decoder model on the English-to-French translation task. Rather than encoding the entire source sentence into a single fixed-length vector, their proposed model, RNNsearch, performs a (soft-)search over the input words (over a sequence of \textit{annotations} computed by the encoder), when generating each target word. The encoder is implemented as a \textit{bidirectional} RNN that maps the source sentence to annotations $(h_1, \ldots, h_{T_x})$; each $h_i$ contains information about the complete input sequence with a strong focus on the context surrounding the $i$-th source word. The decoder defines each output probability as:
\[
P(y_i \mid y_1, \ldots, y_{i-1}, x) = g(y_{i-1}, s_i, c_i), \qquad c_i = \sum_{j=1}^{T_x} \alpha_{ij}\, h_j,
\]
where $s_i$ is the decoder hidden state, and $c_i$ is a distinct context vector for each target word $y_i$, computed as a weighted sum of the annotations. The attention weights $\alpha_{ij}$ are computed by a softmax over alignment scores produced by a feedforward neural network, referred to as the \textit{alignment model}. 

\Cref{fig:attention_alignment} visualises the annotation weights by showing which source positions the model considers more important at each decoding step. The joint learning of alignment and translation produced substantial improvements over the basic encoder-decoder, especially on long sentences. \citet{bahdanau2014neural} acknowledged that handling unknown or rare words remained difficult. The attention mechanism became a standard component of end-to-end neural NLG. The attention-augmented RNN encoder-decoders evaluated in the \textit{E2E} NLG challenge \citep{novikova-etal-2017-e2e}, a data-to-text benchmark in which systems generate natural language restaurant descriptions from structured meaning representations, were built on the attention mechanism. However, the encoder and decoder still relied on sequential RNN updates and could not be parallelised across the input sequence.

\paragraph{Subword tokenisation.} The poor handling of unknown and rare words (as mentioned above) arises from operating with a fixed word-level vocabulary \citep{sennrich-etal-2016-neural}. Early models used word-level tokenisation \citep{bengio2003neural, mikolov10_interspeech}, which requires very large vocabularies and replaces unseen words with a special \texttt{<UNK>} token. \citet{sutskever2011generating}'s character-level approach avoids this limitation but produces very long sequences. To address both limitations, \citet{sennrich-etal-2016-neural} proposed \textit{subword tokenisation}\footnote{Variants such as WordPiece (used in \textsc{BERT} \citep{devlin2019bert}) and SentencePiece (used in T5 \citep{raffel2020exploring}) became standard in Transformer-based language models.} using \textit{byte-pair encoding} (BPE). Starting from individual characters, BPE iteratively merges the most frequent adjacent pairs until a target vocabulary size is reached, decomposing rare or out-of-vocabulary words into known subwords. BPE produces a compact vocabulary of variable-length subword units that supports open-vocabulary translation. \citet{sennrich-etal-2016-neural} showed that this approach outperformed back-off translation baselines on machine translation tasks (English-to-German and English-to-Russian).

\subsection*{Transformer} 
\begin{figure}[htbp]
    \centering
    \lineacross
    \par\vspace{0.4em}
    \includegraphics[width=0.9\textwidth]{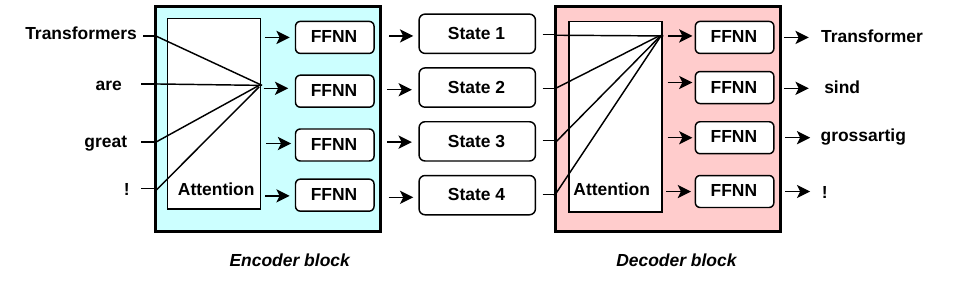}
    \par\vspace{-0.8em}
    \lineacross
    \caption[Encoder-decoder architecture of the original Transformer]{\textbf{Schematic overview of the encoder-decoder architecture of the original Transformer} \citep{Vaswani-NIPS2017_3f5ee243}, adapted from \citet{tunstall2022natural}. The encoder (blue) and decoder (red) each consist of 6 layers in which a \textit{self-attention} mechanism operates on all token positions in the same layer simultaneously, followed by a feedforward neural network (FF NN). Input tokens (left) are mapped through the encoder to intermediate states; the decoder attends to these states to produce output tokens (right).}
    \label{fig:original_transformer}
\end{figure}

RNN-based encoder-decoder models process sequences step by step: the hidden state $h_t$ depends on the previous hidden state $h_{t-1}$ and the current input $x_t$, so computation must proceed one position at a time. This sequential processing limits parallelisation within each training example. Long sequences also increase memory usage, which can restrict the number of examples that can be processed together in a batch \citep{Vaswani-NIPS2017_3f5ee243}. To overcome this limitation, \citet{Vaswani-NIPS2017_3f5ee243} proposed the \textit{Transformer}, an encoder-decoder architecture that replaces recurrence with \textit{self-attention}. In self-attention, each position in a sequence can attend directly to every other position, allowing relationships across the sequence to be computed in parallel rather than carried forward step by step through recurrent hidden states. This mechanism is important for complex data-to-text because the model must consider how different rows and fields interact before deciding what information to include and how to verbalise it. \Cref{fig:original_transformer} shows an overview of this architecture for the machine translation task, adapted from \citet{tunstall2022natural}.

\citet{Vaswani-NIPS2017_3f5ee243} described an attention mechanism as mapping a \textit{query} and a set of \textit{key--value pairs} to an output representation. The output is computed as a weighted sum of the values, where the weight assigned to each value is determined by a compatibility function between the query and the corresponding key. The Transformer uses a specific compatibility function called \textit{scaled dot-product attention}:

\[
\mathrm{Attention}(Q, K, V) = \mathrm{softmax}\!\left(\frac{Q K^\top}{\sqrt{d_k}}\right) V,
\]

where $Q$, $K$, and $V$ are query, key, and value matrices obtained from learned linear projections of the input representations; $d_k$ is the dimensionality of the keys; and the $\sqrt{d_k}$ scaling prevents large dot-product magnitudes, which would otherwise push the softmax function into regions with very small gradients \citep{Vaswani-NIPS2017_3f5ee243}. Rather than applying this function in isolation, the Transformer uses \textit{multi-head attention}, which performs the scaled dot-product attention $h$ times in parallel, where $h$ is the number of attention heads\footnote{This $h$ is distinct from the RNN hidden state vector $h_t$ mentioned earlier.} (set to $h = 8$ in the original Transformer). The $h$ heads use different learned projections of $Q$, $K$, and $V$, and their outputs are concatenated. Multi-head attention is the mechanism used throughout the encoder and decoder layers, allowing the model to attend to information from different representation subspaces simultaneously. Subsequent analysis has shown that individual heads can specialise in specific linguistic patterns, such as syntactic dependencies and coreference relations \citep{clark2019does}. 

% Qualitative attention visualisations in the original paper showed that different heads can capture distinct linguistic phenomena such as long-range dependencies and anaphora resolution \citep{Vaswani-NIPS2017_3f5ee243}; subsequent systematic analyses confirmed that individual heads specialise in specific linguistic patterns such as syntactic dependencies and coreference relations \citep{clark2019does}.

In the decoder, future positions are masked during self-attention so that each token can attend only to previously generated tokens, preserving the autoregressive generation process \citep{Vaswani-NIPS2017_3f5ee243}. Because recurrence has been removed, \textit{positional encodings} are added to the input embeddings to preserve information about token order. This architecture substantially improved both translation quality and training efficiency on the WMT 2014 English-to-German task; the Transformer achieved 28.4 BLEU\footnote{Automatic metric scores are discussed in detail in \Cref{subsec:metric_evaluation}}, more than 2 BLEU points above the previous state-of-the-art, while requiring far less training time (3.5 days on 8 GPUs) \citep{Vaswani-NIPS2017_3f5ee243}. 

\subsection*{Pretrained Language Models} 

The original Transformer was trained from scratch on a large parallel corpus for machine translation \citep{Vaswani-NIPS2017_3f5ee243}. This architecture made sequence modelling far more efficient, but training a transformer from scratch still required a large task-specific corpus. This is a constraint for data-to-text, where labelled input-output pairs are not always available \citep{10.1145/3649449}. This motivated the development of \textit{transfer learning} \citep{tunstall2022natural}: rather than learning a task from scratch, a model is first \textit{pretrained} on large unlabelled corpora using a self-supervised objective, such as next-word prediction, to learn general linguistic patterns without manual labels. 

After pretraining on a general corpus such as Wikipedia, the model can go through an optional \textit{domain adaptation} step: continued pretraining on in-domain text such as IMDb movie reviews, using the same language modelling objective. The model is then \textit{fine-tuned} on a downstream task using a labelled task-specific dataset, for example, sentiment classification of those movie reviews \citep{tunstall2022natural}. ULMFiT, the three-stage paradigm introduced by \citet{howard2018universal} for LSTM-based language models, achieved substantial gains over earlier transfer learning methods on six text classification benchmarks. This \textit{pretraining-then-fine-tuning} paradigm, optionally with an intermediate domain-adaptation step, now underpins the Transformer-based pretrained language models discussed below.

These pretrained language models broadly fall into two architectural families:
 \begin{itemize}
 \item \textit{Encoder-decoder} language models such as \textsc{T5} \citep{raffel2020exploring} and \textsc{Bart} \citep{lewis-etal-2020-bart} explicitly model the conditional probability $P(y \mid x)$ with separate encoder and decoder stacks, and have been widely adapted for data-to-text via task-specific fine-tuning \citep{kale-rastogi-2020-text}. To reduce the computational cost of pretraining encoder-decoders from scratch, \citet{rothe-etal-2020-leveraging} showed that a pretrained encoder (e.g., \textsc{Bert} \citep{devlin2019bert}) and a pretrained decoder (e.g., \textsc{Gpt-2} \citep{radford2019language}) can be combined to form effective sequence-to-sequence models for news summarisation and machine translation tasks\footnote{Encoder-only models such as \textsc{Bert} \citep{devlin2019bert} and \textsc{RoBerta} \citep{liu2019roberta} are not included here as standalone generative models, since they are designed for representation learning and understanding tasks (e.g., classification and named entity recognition) rather than text generation.}.
 
 \item \textit{Decoder-only} (autoregressive) language models include the \textsc{GPT} family \citep{brown2020language}, \textsc{Bloom} \citep{workshop2022bloom}, \textsc{Llama} \citep{touvron2023llama}, \textsc{Mistral} \citep{jiang2024mixtral}, Anthropic's \textsc{Claude} family \citep{TheC3}, and \textsc{Qwen} \citep{qwen2025qwen25technicalreport}. Unlike encoder-decoder models, they have no separate encoder: $x$ and $y$ are concatenated into one causal token sequence, and the joint distribution is factorised autoregressively \citep{radford2018improving}. The conditional $P(y \mid x)$ is therefore learned by ordinary next-token prediction over the concatenated sequence \citep{radford2019language}. At inference time, decoder-only language models receive the task instructions and the input data as part of a single \textit{prompt}, and generate the output as a \textit{completion} of that prompt \citep{brown2020language}. In the last five years, decoder-only LLMs have been further \textit{aligned} with human preferences through reinforcement learning from human feedback (RLHF), in which a reward model trained on human preference comparisons is used to fine-tune the language model \citep{NEURIPS2022_b1efde53}. 

From 2024 onwards, decoder-only LLMs support context windows of hundreds of thousands to over a million tokens (e.g., 128K tokens for \textsc{Llama}~3 \citep{grattafiori2024llama3herdmodels} and \textsc{Qwen}~2.5 \citep{qwen2025qwen25technicalreport}, and up to 1M tokens for extended-context variants such as \textsc{Qwen}~2.5-1M). This means an entire long structured input can be included in the prompt without aggressive truncation or serialisation.

 \end{itemize}

\subsection*{Example Neural Systems} \citet{lebret-etal-2016-neural} adapted a feedforward conditional neural language model \citep{bengio2003neural} to generate biographical sentences from fact tables (the \textit{WikiBio} dataset of Wikipedia biographies), introducing local and global table conditioning along with copy actions to handle out-of-vocabulary tokens. Moving from single-sentence generation to longer-form generation, \citet{wiseman-etal-2017-challenges} trained an attention-based RNN encoder-decoder with a copy mechanism on the \textit{RotoWire} dataset of basketball box-score data paired with multi-paragraph game summaries,  showing that such models find it difficult to produce long descriptions that remain faithful to the complex structured input. Subsequent work attempted to improve faithfulness through complementary approaches. 

\citet{puduppully-et-al-2019-planning} trained an LSTM-based encoder-decoder on \textit{RotoWire} that decomposes generation into the classical pipeline stages of content selection, content planning, and surface realisation \citep{reiter2000building}: their model produces an explicit content plan (a sequence of pointers to input records specifying which records to verbalise and in what order) before generating the description with a decoder and copy mechanism conditioned on the plan. 

\citet{parikh-etal-2020-totto} constrained the task itself, introducing the \textit{ToTTo} dataset, a controlled table-to-text task in which the cells to be summarised are highlighted in the Wikipedia source table and paired with a pre-existing one-sentence description from that Wikipedia page. This performs the content selection step in advance, during the input pre-processing stage, so that only highlighted cells need to be verbalised. However, the highlighted cells are not always complete, i.e., relevant adjacent cells are missing and highlighted cell values are not always atomic, among other problems studied in \Cref{chap:casestudy,chap:input_problems}. \citet{kale-rastogi-2020-text} used pretrained Transformer language models such as \textsc{T5} fine-tuned on the \textit{ToTTo} dataset.

\citet{kasner2022neural} avoided fine-tuning on noisy human-written references and proposed a zero-shot pipeline of general-domain operations (ordering, aggregation, and paragraph compression inspired by the pipeline approach) trained on a synthetic corpus \textit{WikiFluent} based on English Wikipedia, and evaluated on the \textit{WebNLG} and \textit{E2E} datasets. Because the pipeline is trained on clean general-domain lexical operations rather than on natural language, the model does not overfit to training-data noise and produces more semantically consistent output. \citet{kasner2024beyond} analysed open LLMs (\textsc{Llama} 2, \textsc{Mistral}, and \textsc{Zephyr}) on data-to-text generation and collected new structured data records from public APIs instead of using standard benchmarks to avoid training-data contamination \citep{balloccu-etal-2024-leak}. The outputs were fluent in the zero-shot setting, but both human evaluation and a reference-free GPT metric showed that more than 80\% of the outputs contained at least one semantic error.

None of the above approaches completely eliminated the factual errors in the output text, and the automatic metrics (see \Cref{subsec:metric_evaluation}) used to report these improvements do not reliably measure factual accuracy. This thesis takes the \textit{input-side approach} that improves factual accuracy through input quality and structure rather than through architectural modifications to the generation model (\Cref{chap:input_problems,chap:input_nba}). \Cref{sec:datasets_inputs} reviews input representations and datasets across data-to-text in depth, and \Cref{sec:evaluation} reviews evaluation methodology. \Cref{chap:methodology} then introduces the specific evaluation framework adopted in this thesis, which relies primarily on human judgement, complemented by automatic metrics and the LLM-as-a-judge framework applied in \Cref{sec:ch6_llm_judge}\footnote{Detailed reviews of recent neural data-to-text work specific to each contribution appear in the related work section of each subsequent chapter.}.

\section{Datasets and Input Characteristics/Properties}
\label{sec:datasets_inputs}

This section examines the input aspects of data-to-text generation. The structure and quality of input data influence what neural systems can learn and how faithfully they can produce output text conditioned on that data, also referred to as fidelity to data in \citet{thomson2023evaluating}. 

\Cref{subsec:input_motivation} describes three input factors that affect generation, and \Cref{subsec:input_types} reviews important data-to-text datasets with particular attention to the datasets whose input characteristics motivate the interventions developed in \Cref{chap:input_problems,chap:input_nba}.

\subsection{Why Input Quality, Complexity, and Structure Matter}
\label{subsec:input_motivation}

Three properties of the input affect how accurately a neural system can generate text from it: its quality, its complexity, and its structure.

\subsection*{Input Quality} 
The performance of a neural data-to-text system is constrained by the quality and structure of its input. This intuition is the familiar \textit{garbage in, garbage out} problem in machine learning: when the input data or training references contain noise, omissions, or misalignments between input and reference text, the system reproduces these problems as factual errors in its output\footnote{Throughout this thesis, a \textit{factual error} means output that is not faithful to the input. Whether unsupported new information in the output is factually correct against world knowledge is out of scope; such content is annotated \textsc{not-checkable} (see \Cref{chap:methodology}).}. \citet{dusek-etal-2019-semantic} demonstrated the input problems for end-to-end neural NLG by cleaning the \textit{E2E} dataset \citep{novikova-etal-2017-e2e} and showing that the same models trained on the cleaner data produced substantially more faithful output. A similar finding was reported by \citet{wang-2019-revisiting}: approximately 40\% of the content in human-written summaries in \textit{RotoWire} \citep{wiseman-etal-2017-challenges} is not grounded in the input box scores, and training on a purified version of the dataset, \textit{RotoWire-FG (Fact Grounding)}, improved the data fidelity of state-of-the-art models at that time. Together, these studies show that cleaner input-reference alignment in the training data improves the factual accuracy of generated output \citep{dusek-etal-2019-semantic, wang-2019-revisiting}.

% \footnote{\citet{wang-2019-revisiting} used this term, data fidelity, to convey that summary contents (human-written reference data used for training the model) can be grounded in boxscore records (input).}

% while also revealing that omissions remain a persistent error type even with clean data \citep{dusek-etal-2019-semantic}.

\subsection*{Input Complexity} The term `complex' refers to inputs that are long and schema-rich, which require the model to interpret information across many records and attributes to produce accurate summaries. In data-to-text tasks, complexity varies according to the input type within the dataset and comes from a few sources: 

\begin{itemize}

    \item \textbf{Feature-value pairs:} The \textit{E2E} dataset \citep{novikova-etal-2017-e2e} has fewer features (or attributes) with atomic values (e.g., name, eatType, familyFriendly) to describe a restaurant, while basketball box-score data is represented as nested JSON, with game-level metadata, team objects, and player-level statistics \citep{thomson-etal-2020-sportsett}. Both are feature-value data, but the box score requires the model to analyse far more entities and to map each value to the correct entity.

    \item \textbf{Time-series data and amount of data processing:} 
    Among rule-based NLG systems, the SumTime system was built on \textit{SUMTIME-METEO} \citep{sripada2002sumtime}, a parallel corpus that pairs a small number of numeric weather parameters recorded over time with human-written forecasts, whereas the \textit{BabyTalk} systems \citep{portet_automatic_2009-1} go further, processing megabytes of noisy sensor data together with free-text clinical notes, which requires substantial data processing (also called signal analysis) before any text can be generated. Because the physiological data in \textit{BabyTalk} is not publicly available, the NBA play-by-play data studied in this thesis (\Cref{chap:input_nba}) offers a publicly available alternative with similar time-series data, where each record encodes a temporally ordered game event, and the neural model must reason over event sequences rather than independent records.
    
    While the play-by-play data may be less complex than the physiological data in \textit{BabyTalk}, it still requires the model to track game events over time (such as field goals, rebounds, assists, blocks, and steals) and relate them to the players and teams involved by analysing over 450 records per game. 

    \item \textbf{Other complexity factors:} Beyond the input type, complexity also comes from what the model must produce and compute:
    \begin{itemize}

    \item \textbf{Output length:} Longer outputs require the model to select, order, and organise more input records into coherent multi-sentence or paragraph summaries. Producing factually accurate multi-paragraph summaries grounded in NBA box-score data \citep{puduppully-et-al-2019-planning, thomson2023evaluating} or NBA play-by-play data \citep{sundararajan-etal-2025-input} is harder than producing single-sentence \textit{E2E} restaurant descriptions \citep{novikova-etal-2017-e2e}.

    \item \textbf{Arithmetic and numerical reasoning:} Neural models struggle with numeric reasoning \citep{10.1145/3571730}. The model may need to copy a number directly from the input or compute a sum, difference, or average before reporting it in the summary. Some examples include describing a rise or fall in a percentage, such as vote share or shooting percentage \citep{sundararajan-etal-2025-input}, expressing a numerical value in words rather than digits, or identifying statistical alternatives, such as a double-double or triple-double, in basketball summaries \citep{thomson2023evaluating}. This numeric reasoning adds another layer of complexity to the tasks studied in this thesis.
    
    \end{itemize}
\end{itemize}

 % The same data can be represented in different ways: as a relational table, a linearised sequence of field-value records, an RDF graph of subject--relation--object triples, or a semi-structured JSON encoding of nested attributes. 

\subsection*{Input Structure} 
Input structure refers to the form in which the underlying data is presented to the model. A relational table, a linearised sequence of field-value records, an RDF graph of subject--relation--object triples, and a JSON encoding of nested attributes can all encode the same underlying data. The choice of representation can affect faithfulness in the generated output. For example, \citet{kawarada-etal-2024-prompting} showed that Python-style formats, such as dictionaries, nested lists, and row-based representations, outperformed natural language, HTML, and LaTeX formats for stock market comment generation from numerical sequences. {\color{corrblue}\label{corr:1}In contrast, \citet{howcroft-etal-2024-exploring-impact} compared attribute-value pairs with RDF triples as inputs to fine-tuned seq2seq models and LLMs, and found that the choice of representation had little effect on output quality. Neither study examined long inputs with hundreds of records. \Cref{chap:input_nba} addresses this gap by comparing \textit{JSON}, \textit{row-structured}, and \textit{unstructured} representations of NBA play-by-play data, and their effect on factual errors in the generated game summaries.}

% \Cref{chap:input_nba} investigates this aspect by comparing structured \textit{JSON}, structured \textit{row-based}, and \textit{unstructured} NBA play-by-play input representations to understand their impact on the factual accuracy of generated game summaries.

\subsection{Input Representations in Data-to-Text Datasets}
\label{subsec:input_types}

Having briefly discussed these input forms in \Cref{subsec:d2t_definitions}, this section examines each input type and structure in more detail, illustrated with examples. \Cref{tab:input_types} summarises them, which range from simple feature-value pairs to semi-structured data and charts.

\begin{table}[ht]
\centering
\begin{tabular}{p{2.5cm} p{4.2cm} p{6.6cm}}
\toprule
\textbf{Input Type} & \textbf{Description} & \textbf{Example Datasets} \\
\midrule
Feature-value pairs & Slot–value pairs; infobox fields and values & E2E \citep{novikova-etal-2017-e2e}; \newline WikiBio \citep{lebret-etal-2016-neural} \\
\addlinespace
RDF triples & Subject--predicate--object triples encoding entities and relations & WebNLG DBpedia triples \citep{gardent-etal-2017-webnlg}; \newline RDF-to-text generation \citep{gao2021rdf} \\
\addlinespace
Tabular inputs \newline (includes time series) & Rows as entities and columns as attributes; time-series data as rows of time-stamped values, such as sensor data & ToTTo \citep{parikh-etal-2020-totto}; \newline SUMTIME-METEO \citep{sripada2002sumtime}; \newline BabyTalk \citep{portet_automatic_2009-1} \\
\addlinespace
Semi-structured \newline data logs & Nested records (NBA box-score statistics grouped by team and player; temporally ordered play-by-play event logs)  & SportSett \citep{thomson-etal-2020-sportsett}; \newline Play-by-Play NBA logs \citep{sundararajan-etal-2025-input} \\
\addlinespace
Charts & Chart images, or their underlying data tables (bar, line, and pie charts) & Chart-to-text \citep{kantharaj2022chart} \\
\bottomrule
\end{tabular}
\captionsetup{
        justification=raggedright,
        singlelinecheck=false
    }
\caption[Common input types in data-to-text generation]{\textbf{Overview of common input types in data-to-text generation.} Semi-structured data logs are more deeply nested than the other input types, and this nesting can be preserved or flattened when the data is given to a model; \Cref{chap:input_nba} compares row-structured (nesting flattened), JSON (nesting preserved), and unstructured representations of NBA play-by-play data.}
\label{tab:input_types}
\end{table}

\subsection*{Feature-value Pairs} In the \textit{E2E} dataset \citep{novikova-etal-2017-e2e}, each input is a set of slot-value pairs describing a single restaurant, such as its name, food type, and price range, with the number of slots ranging from three to eight. Each input is paired with a short natural-language description, written by crowdworkers who viewed pictures of the restaurant rather than the slot-value input pairs (\Cref{fig:e2e_example}). As a result, some descriptions include details not present in the input, resulting in input-reference misalignment. \citet{dusek-etal-2019-semantic} addressed this misalignment by cleaning the dataset (removing additional input features and correcting the reference text) and showed that models trained on the cleaned data produced more faithful output.

\Cref{fig:wikibio_example} shows an example from the \textit{WikiBio} dataset \citep{lebret-etal-2016-neural}, which also uses feature-value pairs from Wikipedia infoboxes (for example, name, birth date, occupation, and other details), each paired with the opening sentence of the corresponding biography. It is also a noisy dataset: extra information not present in the infobox appears in 62\% of references \citep{dhingra-etal-2019-handling}. In both datasets, the input aligns closely with the output, so the main challenge is not content selection but the quality of the input-reference alignment. Because models are fine-tuned on these reference texts, the noise in the training data is reproduced as unsupported content in the output.

% \citep{filippova2020controlled}
\begin{figure}[ht]
\centering
\lineacross
\vspace{0.4em}
\begin{minipage}{0.92\linewidth}
\begin{tabular}{p{4.5cm} p{8cm}}
\textbf{Input} & \textbf{Reference text(s)} \\[0.4em]
\textit{name[Loch Fyne],} \newline
\textit{eatType[restaurant],} \newline
\textit{food[French],} \newline
\textit{priceRange[less than \pounds20],} \newline
\textit{familyFriendly[yes]}
&
\textit{Loch Fyne is a family-friendly restaurant providing wine and cheese at a low cost.} 

\textit{Loch Fyne is a French family friendly restaurant catering to a budget of below \pounds20.} \\
\end{tabular}
\end{minipage}
\vspace{0.4em}
\lineacross
\caption[An E2E sample with two reference texts]{\textbf{An E2E sample \citep{novikova-etal-2017-e2e} with two of its reference texts.} The first one mentions \textit{wine and cheese}, details absent from the input, illustrating the input-reference misalignment in the dataset.}
\label{fig:e2e_example}
\end{figure}

\begin{figure}[ht]
\centering
\lineacross
\vspace{0.4em}
\begin{minipage}{0.92\linewidth}
\begin{tabular}{p{7.3cm} p{5.5cm}}
\textbf{Input (infobox)} & \textbf{Reference sentence} \\[0.4em]
\textit{Birth name: Michael Dahlquist} \newline
\textit{Born: December 22, 1965, Seattle, Washington} \newline
\textit{Died: July 14, 2005 (aged 39), Skokie, Illinois} \newline
\textit{Genres: Male,} \newline
\textit{Occupation(s): Drummer} \newline
\textit{Instruments: Drums}
&
\textit{Michael Dahlquist (22 December 1965 -- 14 July 2005) was a drummer in the Seattle band Silkworm.} \\
\end{tabular}
\end{minipage}
\vspace{0.4em}
\lineacross
\caption[A WikiBio training data sample]{\textbf{A WikiBio training data sample \citep{lebret-etal-2016-neural}.} The reference mentions the band \textit{Silkworm}, which cannot be inferred from the infobox, illustrating the input-reference misalignment in the dataset \citep{dhingra-etal-2019-handling}. The \textit{Genres: Male} field, where the value is not a musical genre, illustrates the noise present in the input infoboxes.}
\label{fig:wikibio_example}
\end{figure}

\subsection*{RDF Triples} A knowledge graph encodes semantic relations between real-world entities as structured \textit{subject--predicate--object} triples \citep{schneider-etal-2022-decade, lango-dusek-2025-llm}. \textit{WebNLG} \citep{gardent-etal-2017-webnlg} is an English-language dataset designed as a benchmark for the microplanning stage in the NLG pipeline (as discussed in \Cref{subsec:rule_based}). Each input is a set of one to seven DBpedia triples, taken from 15 entity categories and paired with crowdsourced reference texts. Later versions of the \textit{WebNLG} challenge extended the task to Russian language generation \citep{castro-ferreira-etal-2020-2020}. Unlike the depth-one feature-value pairs in \textit{E2E} and \textit{WikiBio} \citep{gardent-etal-2017-creating}, the triples may share a subject, or the object of one triple may be the subject of another, so the input forms a connected graph rather than a flat list. \Cref{fig:webnlg_example} shows an example of aggregation, where three facts about the same person are combined into a single output sentence.

% Generating from such a graph requires microplanning. The system aggregates related triples, decides their order, and chooses referring expressions so that shared entities are not repeated.

\begin{figure}[h]
\centering
\lineacross
\vspace{0.4em}
\begin{minipage}{0.92\linewidth}
\begin{tabular}{p{7.3cm} p{5.5cm}}
\textbf{Input (RDF triples)} & \textbf{Reference text} \\[0.4em]
\textit{(John\_E\_Blaha, birthDate, 1942-08-26)} \newline
\textit{(John\_E\_Blaha, birthPlace, San\_Antonio)} \newline
\textit{(John\_E\_Blaha, occupation, Fighter\_pilot)}
&
\textit{John E Blaha, born in San Antonio on 1942-08-26, worked as a fighter pilot.} \\
\end{tabular}
\end{minipage}
\vspace{0.4em}
\lineacross
\caption[A WebNLG sample]{\textbf{A WebNLG sample \citep{gardent-etal-2017-webnlg}.} The three triples share the subject \textit{John\_E\_Blaha}, which the system merges into a single sentence rather than repeating the name.}
\label{fig:webnlg_example}
\end{figure}
\begin{figure}[ht]
    \setlength{\arrayrulewidth}{0.5pt}
    \setlength\extrarowheight{3pt}
    \lineacross{}
    \small
    \begin{adjustbox}{width=1\textwidth}
    \begin{tabular}{p{0.07\linewidth}|p{0.07\linewidth}|p{0.05\linewidth}|p{0.06\linewidth}|p{0.05\linewidth}|p{0.05\linewidth}|p{0.05\linewidth}|p{0.05\linewidth}|p{0.06\linewidth}|p{0.05\linewidth}|p{0.05\linewidth}|p{0.05\linewidth}}
        \multicolumn{12}{l}{\textbf{Input data from ToTTo (includes metadata such as Title, and highlighted cells in yellow):}} \\
        \multicolumn{12}{l}{\textbf{Table Title:} Robert Craig (American football)} \\
        \multicolumn{12}{l}{\textbf{Section Title:} National Football League statistics} \\
        \hline
        & & \multicolumn{5}{c|}{\textbf{RUSHING}} & \multicolumn{5}{c}{\textbf{RECEIVING}} \\
        \hline
        \textbf{YEAR} & \textbf{TEAM} & \textbf{ATT} & \textbf{YDS} & \textbf{AVG} & \textbf{LNG} & \textbf{TD} & \textbf{NO.} & \textbf{YDS} & \textbf{AVG} & \textbf{LNG} & \textbf{TD} \\
        \hline
        \cellcolor{yellow!40}1983 & SF & 176 & 725 & 4.1 & 71 & 8 & 48 & 427 & 8.9 & 23 & 4 \\
        \hline
        \cellcolor{yellow!40}1984 & SF & 155 & 649 & 4.2 & 28 & 4 & 71 & 675 & 9.5 & 64 & 3 \\
        \hline
        \cellcolor{yellow!40}1985 & SF & 214 & 1050 & 4.9 & 62 & 9 & 92 & 1016 & 11 & 73 & 6 \\
        \hline
        \cellcolor{yellow!40}1986 & SF & 204 & 830 & 4.1 & 25 & 7 & 81 & 624 & 7.7 & 48 & 0 \\
        \hline
        \cellcolor{yellow!40}1987 & SF & 215 & 815 & 3.8 & 25 & 3 & 66 & 492 & 7.5 & 35 & 1 \\
        \hline
        \cellcolor{yellow!40}1988 & SF & 310 & 1502 & 4.8 & 46 & 9 & 76 & 534 & 7.0 & 22 & 1 \\
        \hline
        \cellcolor{yellow!40}1989 & SF & 271 & 1054 & 3.9 & 27 & 6 & 49 & 473 & 9.7 & 44 & 1 \\
        \hline
        \cellcolor{yellow!40}1990 & SF & 141 & 439 & 3.1 & 26 & 1 & 25 & 201 & 8.0 & 31 & 0 \\
        \hline
        \cellcolor{yellow!40}1991 & RAI & 162 & 590 & 3.6 & 15 & 1 & 17 & 136 & 8.0 & 20 & 0 \\
        \hline
        \cellcolor{yellow!40}1992 & MIN & 105 & 416 & 4.0 & 21 & 4 & 22 & 164 & 7.5 & 22 & 0 \\
        \hline
        \cellcolor{yellow!40}1993 & MIN & 38 & 119 & 3.1 & 11 & 1 & 19 & 169 & 8.9 & 31 & 1 \\
        \hline
        \textbf{Totals} & - & 1991 & \cellcolor{yellow!40}8189 & 4.1 & 71 & 56 & \cellcolor{yellow!40}566 & \cellcolor{yellow!40}4911 & 8.7 & 73 & 17 \\
        \hline
    \end{tabular}
    \end{adjustbox}
    \begin{adjustbox}{width=1\textwidth}
    \begin{tabular}{p{0.99\linewidth}}
    \vspace{1px}
        \textbf{Output/Reference Text faithful to the above Input:} \\
        Craig finished his eleven NFL seasons with 8,189 rushing yards and 566 receptions for 4,911 receiving yards. \\
    \end{tabular}
    \end{adjustbox}
    \lineacross{}
    % \vspace{0.1px}
    \captionsetup{
        justification=raggedright,
        singlelinecheck=false
    }
    \caption[A ToTTo example requiring numerical reasoning]{\textbf{An example from the ToTTo dataset} \citep{parikh-etal-2020-totto} where generating the reference text requires numerical reasoning over the highlighted cells, such as counting the eleven seasons and selecting the correct rushing and receiving totals.}
    \label{fig:totto_input_output}
\end{figure}
\subsection*{Tabular Inputs}

Relational tables organise data into rows and columns, where rows typically correspond to entities and columns to their attributes. In rule-based NLG systems for daily weather forecasts, each row corresponds to a time step, while the columns specify attributes such as wind speed, wind direction, and gust \citep{sripada2002sumtime}. The \textit{ToTTo} dataset \citep{parikh-etal-2020-totto} is a widely used table-to-text benchmark that draws its inputs from Wikipedia tables, which may include hierarchical headers and merged cells. As shown in \Cref{fig:totto_input_output}, the input consists of a subset of cells from a single table (highlighted in yellow), paired with a relevant sentence from the same Wikipedia page as the reference text (output). In this example, the statistics columns are grouped under the headers, `Rushing' and `Receiving'\footnote{In American football, \emph{rushing} refers to advancing the ball by running with it, and \emph{receiving} to advancing it by catching a forward pass. The two headers group parallel columns: a count of rushing attempts (ATT) or number of receptions (NO.), followed by yards gained, average yards, longest gain, and touchdowns. Further definitions of football statistics are given in the Pro-Football-Reference glossary, \url{https://www.pro-football-reference.com/about/glossary.htm}.}. Each row corresponds to a single season, identified by the `Year' column, with the `Team' column showing the team Robert Craig played for that season. The task requires not only copying the highlighted cell values correctly but also reasoning over them, such as counting eleven seasons from the highlighted rows, to produce the reference text. This thesis studies the \emph{Politics} domain of \textit{ToTTo}, analysing the factual errors in generated descriptions in \Cref{chap:casestudy} and addressing non-standard input problems in \Cref{chap:input_problems}.

% In a daily For example, in a basketball box-score table, each row corresponds to a player, and each column corresponds to an attribute such as points, rebounds, assists, blocks, steals, or turnovers.  

\begin{figure*}[ht]
    \lineacross{}
    
    \begin{adjustbox}{width=1\textwidth}
        \begin{tabular}{lcccccccccccccccc}
            % \hline
            \textbf{Name} & \textbf{Starter} & \textbf{FG} & \textbf{FGA} & \textbf{FG\%} & \textbf{3P} & \textbf{3PA} & \textbf{3P\%} & \textbf{FT} & \textbf{FTA} & \textbf{FT\%} & \textbf{REB} & \textbf{AST} & \textbf{STL} & \textbf{BLK} & \textbf{TOV} & \textbf{PTS} \\ \hline
            Tobias Harris & Yes & 10 & 17 & 0.588 & 3 & 6 & 0.5 & 1 & 2 & 0.5 & 5 & 4 & 5 & 1 & 0 & 24 \\
            Nikola Vučević & Yes & 10 & 18 & 0.556 & 0 & 0 & - & 5 & 5 & 1 & 14 & 3 & 0 & 0 & 1 & 25 \\
            Victor Oladipo & Yes & 3 & 5 & 0.6 & 1 & 1 & 1 & 4 & 5 & 0.8 & 6 & 3 & 0 & 1 & 4 & 11 \\
            Evan Fournier & Yes & 5 & 13 & 0.385 & 3 & 6 & 0.5 & 1 & 2 & 0.5 & 2 & 8 & 1 & 0 & 4 & 14 \\
            Channing Frye & Yes & 4 & 6 & 0.667 & 4 & 6 & 0.667 & 0 & 0 & - & 5 & 3 & 0 & 0 & 1 & 12 \\ \hline
            Orlando Totals & - & 41 & 79 & 0.519 & 13 & 26 & 0.5 & 12 & 15 & 0.8 & 39 & 33 & 9 & 2 & 11 & 107 \\
        \end{tabular}

    \end{adjustbox}
    \lineacross{}
    \caption[Orlando Magic box score (partial)]{\textbf{Orlando Magic partial player statistics and full team totals \citep{thomson2023evaluating}.}}
    \label{tab:rotowire_example_table_orl}
    
    \lineacross{}
    \begin{adjustbox}{width=1\textwidth}
        \begin{tabular}{lcccccccccccccccc}
            % \hline
            \textbf{Name} & \textbf{Starter} & \textbf{FG} & \textbf{FGA} & \textbf{FG\%} & \textbf{3P} & \textbf{3PA} & \textbf{3P\%} & \textbf{FT} & \textbf{FTA} & \textbf{FT\%} & \textbf{REB} & \textbf{AST} & \textbf{STL} & \textbf{BLK} & \textbf{TOV} & \textbf{PTS} \\ \hline
            Andre Drummond & Yes & 5 & 12 & 0.417 & 0 & 0 &  & 2 & 4 & 0.5 & 10 & 0 & 0 & 3 & 2 & 12 \\
            Caron Butler & No & 5 & 11 & 0.455 & 3 & 5 & 0.6 & 7 & 7 & 1 & 6 & 1 & 0 & 0 & 0 & 20 \\ 
            Detroit Totals & - & 32 & 80 & 0.4 & 11 & 24 & 0.458 & 18 & 24 & 0.75 & 41 & 17 & 5 & 4 & 14 & 93 \\
        \end{tabular}

    \end{adjustbox}
    \lineacross{}
    \caption[Detroit Pistons box score (partial)]{\textbf{Detroit Pistons partial player statistics and full team totals \citep{thomson2023evaluating}.}}
    \label{tab:rotowire_example_table_det}
\end{figure*}

\subsection*{Semi-structured Data}
Inputs may also take semi-structured forms, such as event logs or long time-series data from simulations of physical systems \citep{portet_automatic_2009-1}, or document-style representations such as XML, which serve as structured inputs in data mining and related data-processing tasks \citep{10.5555/1928991.1929002}. These are designed for automated storage, monitoring, and analysis rather than direct human interpretation. Before generating text from such inputs, researchers often apply operations such as filtering, aggregation, and comparison to synthesise these complex data sources and identify the most salient information \citep{Rebuffel2020Hierarchical}.

\citet{wiseman-etal-2017-challenges, thomson-etal-2020-sportsett} represent basketball game statistics as records of player and team data. 
\Cref{tab:rotowire_example_table_orl} and \Cref{tab:rotowire_example_table_det} show these statistics in the tabular layout\footnote{This game is taken from \url{https://www.basketball-reference.com/boxscores/201411170DET.html}.} for readability, but the underlying data is stored in nested form: in the SportSett dataset\footnote{\url{https://huggingface.co/datasets/GEM/sportsett_basketball}}, each record combines game-level metadata with nested team objects containing line scores, team-level attributes, and player-level statistics. To be given to a neural model, each record is linearised into a sequence of key-value pairs, as sequence-to-sequence models require a flat input sequence rather than a nested structure. Prompt-based LLMs do not require this explicit linearisation step, and the box-score data for recent games used in \Cref{chap:input_nba} is passed to the model in \textit{row-structured} or \textit{JSON} form within the prompt, the row-structured form flattening the records into \textit{rows} and the \textit{JSON} preserving the nested structure.

Similarly, NBA play-by-play logs \citep{sundararajan-etal-2025-input} provide another example of semi-structured input, in which each record captures a temporally ordered in-game event, with fields for the period, game clock, player names, play description, event type, action type, outcome, current scores and cumulative scores. With potentially more than 450 records per game, these logs highlight the granularity and sequential nature of play-by-play data (see \cref{tab:ch2_row_example}).

Both data sources describe games played within the structure of the National Basketball Association (NBA), which is organised into two conferences (Eastern and Western), each comprising three divisions of five teams. These groupings can vary across seasons but are fixed within a season. During the regular season, each team plays 41 games at its home stadium and 41 games ``on the road'' as visitors to an opponent's home, after which the conference standings determine which teams advance to the playoffs. Games within a season are numbered sequentially, and seasons usually run from late October to early April. This thesis uses NBA play-by-play data to study input structure in \Cref{chap:input_nba} through human evaluation of the generated summaries, comparing \textit{row-structured}, \textit{JSON}, and \textit{unstructured} representations of the same game data. \Cref{sec:ch6_llm_judge} of \Cref{chap:input_nba} then examines how multiple LLM judges perform on summaries generated from box-score data and from play-by-play data, and assesses their agreement with human annotation.

\begin{figure*}[ht]
\centering
\small
\begin{subtable}[t]{\linewidth}
\centering
\resizebox{\linewidth}{!}{%
\begin{tabular}{@{} l l l l l p{5cm} @{}} 
\toprule
\textbf{Time} & \textbf{Period} & \textbf{Team} & \textbf{Primary Player} & \textbf{Secondary Player} & \textbf{Play Description} \\
\midrule

2:56.0 & OT1 & Los Angeles Lakers & Anthony Davis & N/A & Anthony Davis makes free throw 1 of 2 \\
2:56.0 & OT1 & Los Angeles Lakers & Anthony Davis & N/A & Anthony Davis makes free throw 2 of 2 \\
2:45.0 & OT1 & Atlanta Hawks & De'Andre Hunter & LeBron James & De'Andre Hunter misses 2-pt layup from 10 ft (block by LeBron James) \\
2:44.0 & OT1 & Atlanta Hawks & N/A & N/A & Offensive rebound by Team \\
2:33.0 & OT1 & Atlanta Hawks & Trae Young & N/A & Trae Young makes 2-pt layup from 2 ft \\
2:13.0 & OT1 & Los Angeles Lakers & LeBron James & N/A & LeBron James makes 3-pt jump shot from 25 ft \\

% 12:00.0 & Q1 & Utah Jazz & Walker Kessler & N/A & Jump ball: Walker Kessler vs. Goga Bitadze (Isaiah Collier gains possession) \\
% 11:33.0 & Q1 & Utah Jazz & Micah Potter & N/A & Micah Potter misses 2-pt layup from 4 ft \\
% 11:28.0 & Q1 & Orlando Magic & Goga Bitadze & N/A & Defensive rebound by Goga Bitadze \\
% 11:21.0 & Q1 & Orlando Magic & K. Caldwell & Goga Bitadze & Kentavious Caldwell-Pope makes 2-pt jump shot from 21 ft (assist by Goga Bitadze) \\
\bottomrule
\end{tabular}
}
\subcaption{\textbf{Temporal information, Team and Player details, and Play description in row-structured input.}}
\end{subtable}

\vspace{1em}

\begin{subtable}[t]{\linewidth}
\centering
\resizebox{\linewidth}{!}{%
\begin{tabular}{@{} l l l l l l l @{}}  
\toprule
\textbf{Event Type} & \textbf{Action Type} & \textbf{Outcome} & \textbf{Distance (ft)} & \textbf{Current Points Scored} & \textbf{LAL Cum. Score} & \textbf{ATL Cum. Score} \\
\midrule
Shot & Free Throw & Made & N/A & LAL: 1 & LAL: 123 & ATL: 123 \\
Shot & Free Throw & Made & N/A & LAL: 1 & LAL: 124 & ATL: 123 \\
Shot & Layup & Missed & 10 & No points scored & LAL: 124 & ATL: 123 \\
Rebound & Offensive & N/A & N/A & No points scored & LAL: 124 & ATL: 123 \\
Shot & Layup & Made & 2 & ATL: 2 & LAL: 124 & ATL: 125 \\
Shot & Jump Shot & Made & 25 & LAL: 3 & LAL: 127 & ATL: 125 \\
% \textbf{Event Type} & \textbf{Action Type} & \textbf{Outcome} & \textbf{Distance (ft)} & \textbf{Current Scored} & \textbf{UTA Cum. Score} & \textbf{ORL Cum. Score} \\
% \midrule
% Jump Ball & Jump Ball & N/A & N/A & No points scored & UTA: 0 & ORL: 0 \\
% Shot & Layup & Missed & 4 & No points scored & UTA: 0 & ORL: 0 \\
% Rebound & Defensive & N/A & N/A & No points scored & UTA: 0 & ORL: 0 \\
% Shot & Jump Shot & Made & 21 & ORL: 2 & UTA: 0 & ORL: 2 \\
\bottomrule
\end{tabular}
}
\subcaption{\textbf{Structured event and score details in row-structured input.}}
\end{subtable}
\captionsetup{
        justification=raggedright,
        singlelinecheck=false
    }

\caption[Excerpt of row-structured play-by-play input]{\textbf{Excerpt of row-structured play-by-play input representation (partial game).} This is a \emph{single table} split into upper and lower panels for readability. `N/A' indicates that the attribute does not apply.}
\label{tab:ch2_row_example}
\end{figure*}

\subsection*{Chart-to-text}
\citet{kantharaj2022chart} introduced the chart-to-text benchmark, in which models generate textual summaries of salient trends and comparisons from chart inputs. The benchmark defines two problem variations that differ in what the model receives as input: in one, the model reads the chart's underlying data table, making the task a form of table-to-text generation; in the other, the model receives only the chart image and must extract the data from it before generating the summary. This differs from earlier work in clinical monitoring, where researchers compared graphical trends and textual summaries as alternative outputs for the same underlying time-series data, rather than using charts as inputs to the NLG system \citep{law2005comparison, 10.5555/1605272.1605276, mahamood2014generating}.

This thesis focuses on two input types: tabular inputs from \textit{ToTTo}, and semi-structured NBA play-by-play and box-score logs. Chart inputs are not studied, as they add a visual-perception step (extracting the data from the image), whereas the focus here is faithfulness to the input.

\section{Evaluation of Data-to-Text NLG Systems}
\label{sec:evaluation}

Having discussed how NLG systems generate text in \Cref{sec:d2t_scope} and the different input characteristics on which output summaries are based in \Cref{sec:datasets_inputs}, this section reviews approaches to evaluating data-to-text output. An ideal evaluation should be both valid and reliable: it should measure the intended property rather than a proxy, and produce consistent judgements across annotators or on repeated runs \citep{DBLP:journals/corr/abs-1911-01547}. 

Evaluation in NLG can be intrinsic or extrinsic. Intrinsic evaluation assesses properties of the generated text itself, such as its fluency, grammaticality, and factual accuracy against the input. Extrinsic evaluation (or impact evaluation) measures the effect of the output on a downstream task or user, for example whether it helps users make decisions more quickly or accurately. In practice, extrinsic evaluation is rare in NLG because it is costly to run \citep{reiter2025natural}, and most of the approaches described below are intrinsic. This section reviews automatic metrics (\Cref{subsec:metric_evaluation}), human evaluation (\Cref{subsec:human_evaluation}), and LLM-as-a-judge (\Cref{subsec:llm_judge_evaluation}), in which an LLM is prompted to assess generated text. 

% \footnote{LLM-as-a-judge is also a form of automatic evaluation and has been widely used since 2023 \citep{3666122.3668142}.}

\subsection{Automatic Metric-based Evaluation}
\label{subsec:metric_evaluation}

Automatic metrics evaluate generated text without human intervention, returning a numeric score that is inexpensive to compute and straightforward to reproduce \citep{10.1145/3485766, reiter2025natural}. \Cref{tab:metric_families} groups these metrics by what the output is compared against.

\begin{table}[h]
\centering
\lineacross{}
\begin{tabular}{@{}p{3.2cm} p{3.2cm} p{7.7cm}@{}}
% \toprule
\textbf{Metric family} & \textbf{Compared against} & \textbf{Examples} \\
\midrule
Reference-based & Reference(s) only & Surface-level: BLEU, ROUGE, METEOR, chrF; \newline Embedding-based: BERTScore; \newline  Learned: BLEURT \\
\addlinespace
Input and references & Input context and reference(s) & PARENT, RG, CS, CO \\
\addlinespace
Reference-free & Input only & NLI-based, QA-based \\
% \bottomrule
\end{tabular}
\lineacross{}
\captionsetup{
        justification=raggedright,
        singlelinecheck=false
    }
\caption[Common automatic metrics in NLG]{\textbf{Common automatic metrics.} This is not a complete list; \citet{schmidtova-etal-2024-automatic-metrics} provide a comprehensive survey of automatic metrics used in NLG evaluation.}
\label{tab:metric_families}
\end{table}

\subsection*{Reference-based Metrics} A reference-based automatic metric compares a system output $o$ against one or more human-written reference texts $\{r_1, \dots, r_n\}$, treated as a gold standard, and assigns higher scores when $o$ is more similar to the references \citep{gehrmann_repairing_2023}. These metrics vary in how they measure similarity to the reference text. 

The simplest approach is to compare strings directly using measures such as edit distance, which counts the number of edits needed to match the reference \citep{reiter2025natural}. BLEU \citep{papineni-etal-2002-bleu} and ROUGE \citep{lin-2004-rouge} compute $n$-gram matches (precision and recall) between the output and the references to capture \emph{surface-level similarity}. METEOR \citep{banerjee-lavie-2005-meteor} extends this by incorporating stemming and synonym matching. Character-level metrics such as chrF \citep{popovic-2015-chrf} instead score character $n$-gram overlap, which makes them less sensitive to differences in word form and tokenisation. 

The rise of deep learning models shifted attention toward \emph{embedding-based} metrics such as BERTScore \citep{DBLP:journals/corr/abs-1904-09675}, which measure semantic similarity using contextual word embeddings (see semantically related and unrelated words in \Cref{fig:sparse_vs_dense}), comparing output and reference tokens by meaning rather than exact lexical matches. \emph{Learned} metrics such as BLEURT \citep{sellam-etal-2020-bleurt} are trained on human ratings to predict human judgements directly, building on a \textsc{BERT} model \citep{devlin2019bert} with an added regression layer rather than computing similarity based on $n$-gram matching or embedding distance. Trained metrics generally correlate better with human judgements, but string-based metrics remain more interpretable, which helps developers diagnose why a system receives a poor score \citep{reiter2025natural}.

\subsection*{Metrics using the Input and References}
A generated summary can score well on similarity metrics yet still misrepresent the input data. Some metrics were developed to use the input as context, comparing the output against the input as well as the reference; such metrics are termed context-dependent \citep{10.1145/3485766}. PARENT \citep{dhingra-etal-2019-handling} is a table-to-text metric that compares an output against both the references and the input table, rewarding $n$-grams that are supported by the table even when they are absent from the reference. For basketball box-score summaries, \citet{wiseman-etal-2017-challenges} proposed relation generation (RG), content selection (CS), and content ordering (CO). These metrics are computed by using an information-extraction system to extract records from the generated summary, where each record links an entity to a value of a given type, such as a team and its points scored. RG measures the precision of these records against the input data (whether the records are correct), while CS measures precision and recall against the reference text (which records are selected) and CO measures how well the content ordering matches the reference based on Damerau-Levenshtein distance \citep{brill-moore-2000-improved}. 

\subsection*{Reference-free Metrics} Reference-based metrics require human involvement to create and verify the references, which makes them expensive to obtain. A single reference is not always sufficient because the information in the input can be expressed in many different ways \citep{ito2025referencefreeevaluationmetricstext}. Reference-free metrics avoid human-written references and evaluate the generated output directly against its source input; for example, \citet{mehri-eskenazi-2020-usr} used this approach in dialogue generation. 

In data-to-text, \citet{dusek-kasner-2020-evaluating} used \textit{natural language inference (NLI)}, which takes a premise and a hypothesis and determines whether the premise entails or contradicts the hypothesis, or whether their relation is neutral. They applied NLI in both directions on the \textit{E2E} restaurant-domain task: whether the output entails each input fact to detect omissions, and whether the input entails the output to detect hallucinations. For example, the input contains the facts that \textit{`Blue Spice is a \textbf{pub} and is by the riverside,'} while the generated output reads \textit{`You can bring your \textbf{kids} to Blue Spice in the riverside area.'} The metric detects the omitted fact that Blue Spice is a \textbf{pub} and the hallucinated information about \textbf{kids}. 

In Data-QuestEval, \citet{rebuffel-etal-2021-data} took a question-answering approach, which generates questions from both the structured input and the output and checks whether each can be answered from the other; the metric was evaluated on the \textit{WebNLG} and \textit{WikiBio} datasets. \citet{kasner2024beyond} used a reference-free metric based on \textsc{Gpt-4} to detect errors in data-to-text outputs by checking the facts against the structured input. Using a large language model (LLM) as an evaluator is a reference-free approach, and is discussed further in \Cref{subsec:llm_judge_evaluation}.

\subsection{Human evaluation} 
\label{subsec:human_evaluation}

Human evaluation is one of the most reliable ways to assess NLG systems. It is also expensive, time-consuming, and requires annotators with domain expertise \citep{van-der-lee-etal-2019-best}. \citet{belz-etal-2020-disentangling} classify human evaluation methods by disentangling \textit{what} is evaluated (the aspect of quality called the quality criterion) from \textit{how} it is evaluated (through the evaluation mode and experimental design):

\begin{itemize}
    \item \textbf{What is evaluated.} Papers use the same criterion name with different definitions and different names with the same definition \citep{howcroft-etal-2020-twenty,belz-etal-2020-disentangling,belz-etal-2025-standard}. For example, accuracy was mapped to four different normalised criteria \citep{howcroft-etal-2020-twenty}. Building on this line of work, \citet{belz-etal-2025-standard} organised the quality criteria found in existing NLP evaluations into a taxonomy with standard names and definitions, the Quality Criteria for Evaluation Taxonomy (QCET).
    \item \textbf{How it is evaluated.} In an absolute evaluation, evaluators see outputs from one system at a time. In a relative evaluation, they see outputs from several systems side by side and usually rank them or state a preference \citep{belz-etal-2020-disentangling}. The intrinsic and extrinsic distinction mentioned in \Cref{sec:evaluation} is also part of how an evaluation is carried out  \citep{belz-etal-2020-disentangling}.
\end{itemize}

The common types of human evaluation described in \citet{reiter2025natural} are subjective rating or ranking, error annotation, and task performance. These types are common combinations of the properties above, but other combinations are also possible. Rating can be absolute or relative, ranking is relative, and error annotation is usually absolute. Rating, ranking, and error annotation are intrinsic, while task performance is extrinsic. 

\subsection*{Rating and Ranking} 

In rating, annotators rate outputs from one (absolute) or more (relative) NLG systems against either the input data or reference texts on quality criteria such as fluency and accuracy. Ratings are mostly collected on a Likert scale, typically with five points though the number varies \citep{van-der-lee-etal-2019-best}. For example, \citet{harkous-etal-2020-text} rated fluency on a seven-point scale, presenting multiple NLG system outputs for the same input so annotators scored them relative to one another. In ranking (relative), annotators order outputs from best to worst rather than scoring each in isolation. \citet{tang-etal-2022-investigating} used best-worst scaling on news summarisation datasets and found it to be a more reliable measure of factual consistency than Likert rating.

\subsection*{Error Annotation}
Like rating, error annotation is also an absolute and intrinsic evaluation, but the rating instrument differs. Annotators, often with domain expertise, mark the inaccurate spans of an output and classify them by type, and in some cases by severity level \citep{reiter2025natural}. This identifies the specific errors in an output rather than producing a single overall score \citep{van-miltenburg-etal-2021-underreporting}, which is central to evaluating factual accuracy in this thesis. For example, MQM (Multidimensional Quality Metrics) is a widely used error-annotation framework in machine translation \citep{burchardt-2013-multidimensional}; \citet{Freitag_2021} built on this framework in a large-scale study with professional annotators labelling errors by type and severity. For data-to-text, \citet{thomson-reiter-2020-gold} proposed an error-annotation methodology with a set of error categories, which they demonstrated on basketball game summaries. Such annotation schemes are often domain-dependent, with categories tailored to the application, such as a category for medical acronyms that are not universally recognised when summarising doctor-patient consultations \citep{moramarco-etal-2022-human, reiter2025natural}.

This thesis builds on the methodology of \citet{thomson-reiter-2020-gold} to develop the annotation protocol in \Cref{chap:methodology} (\Cref{sec:human_anno_protocol}). In QCET, the criterion closest in name to factual accuracy is factual truth, but it is judged against an external frame of reference \citep{belz-etal-2025-standard}. As this thesis judges output content only against the input, factual accuracy here falls under the QCET branch for correctness of output content relative to the input. It checks only what the output states and does not assess omissions of input content. The original protocol also allows facts to be checked against sources beyond the input, which is closer to factual truth. \Cref{subsec:protocol_differences} describes how this thesis differs from the original protocol.

\subsection*{Task Performance}
In task-based evaluation (extrinsic), annotators use the system's output to carry out a downstream task, and the system is judged by how well they do, for example, whether clinicians make better decisions from generated summaries of patient data \citep{reiter2025natural}. Such evaluations are costly and are used less often than rating or error annotation.

\subsection*{Reproducibility}
Human evaluations are often difficult to reproduce, as papers do not always report enough information about the evaluation setup. \citet{belz-etal-2023-missing} reviewed NLP human evaluation papers and found that none of the papers provided sufficient information for reproducibility on their own. In 13\% of the cases, when contacted, the authors supplied the minimal information needed to attempt a reproduction study. The ReproGen and ReproNLP shared tasks\footnote{ReproGen, the Shared Task on Reproducibility of Human Evaluations in NLG: \url{https://reprogen.github.io/2021/} and \url{https://repronlp.github.io/}} conduct reproducibility studies that repeat the same evaluations under a common protocol \citep{belz_shared_2026}. These studies use the Human Evaluation Data Sheet (HEDS)\footnote{Researchers answer a standard set of mostly multiple-choice questions about their evaluation, so that reports are comparable across experiments: \url{https://nlp-heds.github.io/}}, a standardised template for recording the details of a human evaluation, now in its third version \citep{belz-thomson-2025-heds}. 
The shared tasks measure which factors affect reproducibility, such as crowd workers versus other participants or absolute versus relative evaluations. From this information, as well as the observed methodological problems, researchers can make judgements on which properties to use for future evaluations, supported by standard tools such as HEDS and QCET \citep{belz-thomson-2025-heds,belz-etal-2025-standard,thomson-etal-2026-process}.

\subsection{LLM-as-a-Judge}
\label{subsec:llm_judge_evaluation}

LLM-as-a-judge emerged to combine the strengths of two evaluation approaches \citep{GU2026101253}. Human evaluation is fine-grained and can identify specific errors using domain knowledge, but it is costly and hard to scale. Automatic metrics are cheap and scalable but many rely on similarity to references and can miss factual errors. An LLM judge takes the output to be assessed along with a prompt specifying the evaluation criteria, and returns a judgement as a \textit{score, a yes/no decision, a pairwise comparison, or a multiple-choice selection} \citep{GU2026101253}. The criteria are given as a natural-language prompt, which allows LLM judges to generalise across tasks and produce interpretable judgements, handling more complex evaluation tasks than automatic metrics \citep{li2024llms}. 

% This thesis uses an error annotation protocol (\Cref{sec:ch6_llm_judge} of \Cref{chap:input_nba}), where the judge marks and categorises individual errors in the output \citep{kasner2024beyond}, and also includes a free-text explanation for each error. This approach is a qualitative use of LLM judges that reports issue types instead of a single score \citep{chirkova-etal-2026-llm}. 

This thesis gives the LLM judge the same error annotation protocol as the human annotators (\Cref{sec:ch6_llm_judge} of \Cref{chap:input_nba}). The judge marks and categorises individual errors in the output \citep{kasner2024beyond} and also gives a free-text explanation for each error. This approach is a qualitative use of LLM judges that reports issue types instead of a single score \citep{chirkova-etal-2026-llm}.

\subsection*{Choice of Judge Model} Closed-source models such as \textsc{Gpt-4}, \textsc{Gpt-4o}, Claude, and Gemini are the most common choice of judge, and can agree with human evaluation when an appropriate prompt is used \citep{3666122.3668142, GU2026101253}. However, a poorly designed prompt can change the judgements and lower agreement with human evaluation \citep{GU2026101253}. Open-source models fine-tuned for evaluation, such as Prometheus 2 \citep{kim-etal-2024-prometheus}, offer a more reproducible alternative to closed-source judges, but an empirical study of four fine-tuned judges (JudgeLM, PandaLM, Auto-J, and the earlier Prometheus) found they do not generalise well beyond their training data \citep{huang-etal-2025-empirical}.

\subsection*{Model Bias} 

LLM judges are prone to several biases \citep{ye2025justice}. They can favour their own outputs or those of models from the same family, known as self-preference bias \citep{panickssery2024llm}. They are also sensitive to the order in which candidates are presented (position bias) and tend to prefer longer responses (verbosity bias) \citep{ye2025justice}. It is important to select a judge from a different model family and to control for these effects in the prompt to reduce these biases. 

\subsection*{Meta-evaluation} Human evaluation is the gold-standard approach, so meta-evaluation validates an LLM judge by how closely it agrees with human annotations \citep{li2024llms}. It treats the judge as an additional annotator, applying agreement measures such as accuracy, Cohen's $\kappa$, and rank correlations like Spearman's $\rho$ and Kendall's $\tau$ for ordinal judgements. When the judge marks error spans, its spans are compared with the human-annotated spans using precision, recall and F1, as in \Cref{sec:ch6_llm_judge}.

% This section has reviewed NLG evaluation approaches for data-to-text at a high level; \Cref{chap:methodology} develops the methodology adopted in this thesis.

\begin{corr}
\section{Conclusion}
\label{sec:ch2_conclusion}
\label{corr:2}

This chapter reviewed how data-to-text systems developed from rule-based to statistical and neural approaches, what inputs they receive, and how their output is evaluated.

\subsection*{Generation} \Cref{sec:d2t_scope} reviewed rule-based, statistical, and neural approaches. Rule-based systems such as SumTime \citep{sripada2002sumtime}, RoadSafe \citep{turner2008building}, and BabyTalk \citep{portet_automatic_2009-1} divide generation into pipeline stages. Their signal analysis and data interpretation stages remove noise from the input and interpret it before the system generates any text. These systems offer strong control and transparency, but they are costly to build and maintain. 

Statistical and hybrid approaches, such as pCRU \citep{belz-2007-probabilistic} and the generation system of \citet{angeli_simple_2010}, learned some generation decisions from corpora, but they still required feature engineering and alignments between inputs and output texts for each new domain. 

Neural models, from RNN encoder-decoders \citep{bahdanau2014neural} to Transformers \citep{Vaswani-NIPS2017_3f5ee243}, pretrained language models \citep{raffel2020exploring}, and LLMs \citep{brown2020language}, are end-to-end models that map the input directly to output text. They generate fluent text, but they have no separate stage that validates the input. As a result, problems in the input can lead to factual errors in the output. Earlier work reduced these errors by changing the model or the training data; for example, \citet{puduppully-et-al-2019-planning} added an explicit content planning stage to a neural model, and \citet{kasner2022neural} trained on clean synthetic data instead of noisy human-written references. However, none of these approaches eliminated factual errors. \citet{kasner2024beyond} found that more than 80\% of LLM outputs contained at least one semantic error.

\subsection*{Input} \Cref{subsec:input_motivation} described three properties of the input that affect how accurately a neural system generates text from it: quality, complexity, and structure. For input quality, cleaning the input-reference pairs in the training data of \textit{E2E} \citep{dusek-etal-2019-semantic} and \textit{RotoWire} \citep{wang-2019-revisiting} improved the factual accuracy of the generated output. Input complexity comes from long, schema-rich inputs, time-series data, output length, and numerical reasoning. For input structure, \citet{kawarada-etal-2024-prompting} found that the input format affected output quality, whereas \citet{howcroft-etal-2024-exploring-impact} found little difference between attribute-value pairs and RDF triples. The input types reviewed in \Cref{subsec:input_types} range from simple feature-value pairs in \textit{E2E} and \textit{WikiBio} to RDF triples, tables, and semi-structured data logs. This thesis focuses on two of them: \textit{ToTTo} tables, which vary in their schema, and NBA play-by-play logs, which contain more than 450 records per game. The earlier studies on input quality used datasets with a fixed schema, and the two studies on input structure did not examine long inputs.

\subsection*{Evaluation} \Cref{sec:evaluation} reviewed three approaches to evaluating data-to-text output: automatic metrics, human evaluation, and LLM-as-a-judge. Automatic metrics are inexpensive and easy to reproduce, but they return a single score for each output. Many of them, such as BLEU \citep{papineni-etal-2002-bleu}, measure similarity to a reference text, so an output can score well and still misrepresent the input. Human evaluation includes rating, ranking, error annotation, and task performance \citep{reiter2025natural}. Of these, error annotation addresses this limitation most directly: annotators mark each error span in the output and assign it to a category. This approach is central to evaluating factual accuracy in this thesis. Its error categories are often tailored to one domain; for example, \citet{thomson-reiter-2020-gold} developed their protocol for basketball box-score summaries. Human annotation is also expensive and time-consuming \citep{van-der-lee-etal-2019-best}. LLM judges aim to reduce this cost while keeping the detail of human evaluation \citep{GU2026101253}. However, their judgements depend on the prompt, and they are prone to biases such as self-preference \citep{panickssery2024llm}. An LLM judge must therefore be validated against human annotation, for example by comparing the error spans it marks with the spans that human annotators mark \citep{li2024llms}.

\subsection*{Position of this thesis} \Cref{chap:methodology} adapts the protocol of \citet{thomson-reiter-2020-gold} to evaluate the output text only against the input, and \Cref{chap:casestudy} applies it to the \textit{ToTTo} \emph{Politics} domain (RQ1). \Cref{chap:input_problems} examines how input quality affects factual errors in these tables, which vary in their schema (RQ2). \Cref{chap:input_nba} examines how input structure affects factual errors in long NBA play-by-play logs (RQ3), and compares LLM judges with human annotators on error spans and categories (RQ4). Unlike the earlier work reviewed in this chapter, this thesis keeps the model fixed and examines how the quality and structure of the input affect factual errors.
\end{corr}
\chapter{Evaluation Methodology\label{chap:methodology}}

Evaluation in Natural Language Generation (NLG) assesses the quality of generated outputs by determining whether they are acceptable for a given use case \citep{reiter2025natural}, and by identifying where a system fails so that it can be improved. As neural NLG systems have become increasingly fluent, the errors in their outputs have become subtler and more difficult to detect using reference-based automatic metrics \citep{sundararajan-etal-2022-error, ito2025referencefreeevaluationmetricstext}. {\color{corrblue}\label{corr:3}This motivates the first research question (RQ1), which asks how an error annotation protocol can be adapted for human evaluation to reliably identify and categorise factual errors that automatic metrics could miss in data-to-text outputs.}

In this thesis, factual accuracy refers to whether the facts stated in the output are grounded in the provided input data; the terms \emph{factual accuracy} and \emph{faithfulness to the input} are used interchangeably.

This chapter sets out the evaluation methodology adopted in this thesis. \Cref{sec:hallucination} defines hallucination and distinguishes between intrinsic and extrinsic hallucinations, which provides the basis for understanding a few common errors in neural model outputs. \Cref{sec:limitations_metrics} examines the limitations of existing evaluation practices that motivate human error annotation. \Cref{sec:human_anno_protocol} introduces the manual error-annotation protocol and the guidelines that allow the protocol to be adapted across different domains. \Cref{sec:methodology_llm_judge} shows how the same error-annotation methodology can be extended to LLM-as-judge evaluation, which complements human evaluation.

% \citet{ardoin-etal-2025-confabulation} use the related term \emph{confabulation} for cases where a chat model, given open-ended prompts, fabricates plausible facts about entities it does not know. This thesis uses the term hallucination throughout, in the context of the data-to-text tasks it studies.

\section{Hallucination and Factual Errors} 
\label{sec:hallucination}

Neural models are prone to generating content that is unfaithful to the given input, commonly referred to as \emph{hallucination}\footnote{\citet{smith2023hallucination} argue that the term \emph{hallucination} is anthropomorphic, as it implies a sensory perception and a subjective experience that LLMs do not have, and propose \emph{confabulation} as a more accurate term. Confabulation describes the mistaken reconstruction of information from prior knowledge and context, which reflects the probabilistic nature of the transformer architecture (see \Cref{subsec:neural_lm}) and produces plausible but non-factual detail in the LLM-generated text. Both terms are borrowed from human neurocognition. This thesis uses the term \emph{hallucination}, following its established use in the NLG literature.}; it is the most significant problem the evaluation methodology in this thesis must detect. 

Following the definition of \citet{maynez-etal-2020-faithfulness} for abstractive summarisation, this thesis defines hallucination for data-to-text. Given input data $D$ (a table or event log) and a generated output text $T$, the output $T$ is hallucinated if it contains at least one span $w_i \ldots w_{i+j}$ of words or numeric values that $D$ does not support. The output may still contain paraphrases or content inferable from $D$; these do not count as hallucinations.

\begin{figure}[t]
\centering
\small
\begin{minipage}{0.98\linewidth}
% \toprule
\lineacross
\vspace{2pt}
\noindent\textbf{Input document:} The Richmond Park and North Kingston MP said \textbf{he was ``honoured'' after winning} 70\% of the 9,227 votes cast using an online primary system. 
[\ldots]
% He beat London Assembly Member Andrew Boff, MEP Syed Kamall and London's deputy mayor for crime and policing Stephen Greenhalgh. 

\textbf{Mr Goldsmith}'s main rival is likely to be \textbf{Labour's Sadiq Khan}. [\ldots] 

\textbf{Mr Goldsmith}, who was \textbf{the favourite for the Tory nomination}, balloted his constituents earlier this year to seek permission to stand. 

At the very point of \textbf{his entry into the race for London mayor, Zac Goldsmith}'s decision revealed two big characteristics. [\ldots] 

\textbf{Mr Goldsmith} -- who first entered Parliament in 2010 -- told the BBC's Daily Politics that he hoped his environmental record would appeal to Green and Lib Dem voters and he also hoped to ``reach out'' to \textbf{UKIP} supporters frustrated with politics as usual and the UK's relationship with the EU. 

\textbf{Zac Goldsmith} Born in 1975, educated at Eton and the Cambridge Centre for Sixth-form Studies. [\ldots] 

\textbf{Mr Goldsmith}, who has confirmed he would stand down from Parliament if he became mayor, triggering a by-election, said he wanted to build on \textbf{current mayor Boris Johnson}'s achievements. [\ldots] 

Both \textbf{Mr Khan and Mr Goldsmith} oppose a new runway at Heathrow airport. [\ldots]

\textbf{Current mayor Boris Johnson} will step down next year after two terms in office. He is also currently the MP for Uxbridge and South Ruislip. Some \textbf{Conservatives} have called for an inquiry into \textbf{the mayoral election process} after only 9,227 people voted -- compared with a 87,884 turnout got the Labour contest. [\ldots]
\lineacross
\vspace{3pt}

\setlength{\tabcolsep}{0pt}
\renewcommand{\arraystretch}{1.15}

\begin{tabularx}{\linewidth}{
    >{\raggedright\arraybackslash\bfseries}p{0.16\linewidth}
    @{\hspace{0.025\linewidth}}
    >{\raggedright\arraybackslash}X
}

Gold reference: &
\faith{Zac Goldsmith} will \faith{contest} the
\hall{2016} \faith{London mayoral election} for the
\faith{Conservatives}, it has been announced.
\\[3pt]

Output 1: &
\hall{UKIP leader Nigel Goldsmith} has been
\hall{elected} as the \hall{new mayor of London}
to elect a \hall{new Conservative MP}.
\\[3pt]

Output 2: &
\hall{Former London mayoral candidate}
\faith{Zac Goldsmith has been chosen to stand in the London mayoral election.}
\\[3pt]

Output 3: &
\hall{Former London mayor} \faith{Sadiq Khan has been chosen as the candidate to be the next mayor of London.}
\\[3pt]

Output 4: &
\hall{Conservative MP Zac Goldwin}'s bid to become \hall{Labour's candidate} in the \hall{2016} \faith{London mayoral election.}
\\[3pt]

Output 5: &
\faith{Zac Goldsmith has been chosen to contest the London mayoral election.}
\\

\end{tabularx}

\vspace{3pt}
\lineacross
\end{minipage}
\caption[Hallucination in abstractive summarisation on XSum]{\textbf{Hallucination in abstractive summarisation on the XSum dataset \citep{narayan-etal-2018-dont}}, adapted from \citet{maynez-etal-2020-faithfulness}, with the gold reference and outputs~1--5 from different neural summarisation systems. \textbf{Bold} text marks relevant input facts; \faith{blue} marks supported content from the input, while \hall{red} marks hallucinated content.}
\label{fig:hallucination_types}
\end{figure}
 % The colours use a colour-blind-friendly palette.
% It assesses hallucination by checking the output against the input and marking unsupported or ungrounded content.

\citet{maynez-etal-2020-faithfulness} categorise two types of hallucinations based on the information source, which is the input document in their work\footnote{In this thesis, the source is the input data, so hallucination is judged against the input, not real-world facts.}. Both types are shown in \Cref{fig:hallucination_types}:
\begin{itemize}
    \item An \emph{intrinsic} hallucination misrepresents an entity or other factual information present in the input \citep{maynez-etal-2020-faithfulness}. \Cref{fig:hallucination_types} shows several hallucinated phrases in red. Output~2 calls Zac Goldsmith a \hall{`Former London mayoral candidate'} and output~3 calls Sadiq Khan a \hall{`Former London mayor'}. Both leaders' names are present in the input, but it does not mention these roles. Output~4 also describes Goldsmith as \hall{`Labour's candidate'}, although the input identifies him as the Conservative candidate.

    \item An \emph{extrinsic} hallucination introduces an entity or information not found in the input \citep{maynez-etal-2020-faithfulness}. In \Cref{fig:hallucination_types}, output~1 introduces the name \hall{`Nigel'} and output~4 introduces \hall{`Goldwin'}, neither of which appears in the input. Extrinsic hallucinated content may still be factually correct as world knowledge: both output~4 and the gold reference add the year \hall{`2016'}, which is correct in this case even though the input does not state it. However, extrinsic hallucinated content is not always correct; \citet{maynez-etal-2020-faithfulness} report that over 90\% of extrinsic hallucinations are erroneous, such as the invented name `Conservative MP Zac Goldwin'.
\end{itemize}

\citet{maynez-etal-2020-faithfulness} find that hallucinations appear in over 70\% of single-sentence summaries, with the majority being extrinsic. Although this study concerns abstractive summarisation of text, it overlaps with complex data-to-text tasks studied in this thesis. Similar errors appear in the \textit{ToTTo} outputs in \Cref{chap:casestudy,chap:input_problems} and in the NBA summaries in \Cref{chap:input_nba}.

These hallucination types provide a useful starting point for evaluating factual accuracy in neural outputs. To detect hallucinations, human annotators manually validate each span of the output against the input and can identify detailed error patterns that automatic metrics miss.

% This thesis studies both types of hallucination through a different, fine-grained approach that marks the specific spans in the generated text that are unfaithful to the input and classifies them by error type (see \Cref{sec:human_anno_protocol}).

    % output~2 states that `\hall{Former London mayoral candidate} Zac Goldsmith has been chosen to stand in the London mayoral election.' The input mentions Goldsmith's entry into the race for London mayor but does not state that he had been a candidate before.
    
% The extrinsic hallucination reveals a fundamental limitation of reference-based evaluation. When the models are fine-tuned on a dataset where the reference contains information not found in the source, they may learn to add unsupported content, due to the divergence between source and reference. In the reference-free setting, the large language models such as GPT \citep{radford2019language} may still integrate such world knowledge from their training data. In some scenarios, it can be factually correct even when it is absent from the source \citep{maynez-etal-2020-faithfulness}.

\section{Limitations of Existing Evaluation Practices}
\label{sec:limitations_metrics}

\Cref{subsec:metric_evaluation} reviewed the automatic metrics commonly used in NLG evaluation; this section examines their limitations for measuring factual accuracy. In a systematic survey of NLG evaluation practices, \citet{schmidtova-etal-2024-automatic-metrics} report that 98 out of 102 NLG papers in their analysed sample used automatic metrics, while only 53 papers reported both automatic and human evaluation. Their analysis also shows that reference-based automatic metrics remain the dominant type, despite the limitations discussed below.

\subsection{Reference-based Evaluation Metrics}
Automatic metrics assign a single aggregate score to a generated output, the \emph{candidate}. In reference-based metrics, this score is measured as the similarity between the output and one or more human-written or human-verified references; the similarity can be at the word level (lexical overlap metrics such as BLEU \citep{papineni-etal-2002-bleu}, ROUGE \citep{lin-2004-rouge}, and METEOR \citep{banerjee-lavie-2005-meteor}), at the meaning level (BERTScore \citep{DBLP:journals/corr/abs-1904-09675}), or a learned prediction of human judgement (BLEURT \citep{sellam-etal-2020-bleurt}). Other metrics such as PARENT \citep{dhingra-etal-2019-handling} and Relation Generation (RG) \citep{wiseman-etal-2017-challenges,wiseman2017challengesdatatodocumentgenerationarxiv}\footnote{The arXiv version of \citet{wiseman2017challengesdatatodocumentgenerationarxiv} is cited in addition to the published version because its appendix gives more details on RG.} compute this score against both the input and the reference for data-to-text tasks (see \Cref{subsec:metric_evaluation}).

Reference-based evaluation treats the reference as accurate and gold-standard. However, the output space for NLG tasks is large and open, and it cannot be captured by a limited number of references \citep{gehrmann_repairing_2023}. \citet{sheng2024reference} show that reference-based metrics can assign substantially different scores when references express the same meaning in different sentence structures, which makes evaluation sensitive to the choice of reference. References can also contain errors; for example, \citet{thomson2023evaluating} found a mean of 1.58 factual errors per human-authored basketball summary, showing that human-written references are not completely error-free.

\subsection{Reference-free Evaluation Metrics} Reference-free metrics eliminate the need for human-written references and assess the candidate directly against the input \citep{ito2025referencefreeevaluationmetricstext}. As discussed in \Cref{subsec:metric_evaluation}, the natural language inference (NLI) approach of \citet{dusek-kasner-2020-evaluating} checks whether the input supports the candidate output rather than comparing it to a reference. Based on which NLI checks pass, the metric labels a candidate as OK, a hallucination, an omission, or both, and returns a confidence score (defined as the minimum of the entailment probabilities). \citet{dusek-kasner-2020-evaluating} acknowledge that this NLI approach was validated on the \textit{E2E} and \textit{WebNLG} datasets and that further work is needed for longer and more complex data-to-text tasks. Moreover, \citet{sheng2024reference} find that reference-free metrics correlate more closely with human judgements than reference-based metrics, but their performance varies across tasks, and their agreement weakens as the candidate quality increases. LLM-as-a-Judge is another type of reference-free evaluation, in which a large language model is prompted with evaluation criteria and evaluates the candidate output against the input \citep{liu2023g}.

\subsection{Benchmarks and Shared Tasks}
Benchmarks support comparisons between systems on a common task through a public leaderboard, but they can also lead the field to over-rely on metrics that do not measure the intended property \citep{gehrmann_repairing_2023}. Data-to-text benchmarks such as \textit{ToTTo} \citep{parikh-etal-2020-totto} and \textit{WebNLG} \citep{gardent-etal-2017-webnlg} rank systems by automatic metric scores that do not directly reflect factual accuracy. Shared tasks, in which multiple systems are evaluated on a common benchmark, have exposed this gap; for example, in the accuracy evaluation shared task of \citet{thomson-reiter-2021-generation} on basketball summaries, the automatic evaluation methods struggled to detect semantically or pragmatically complex errors, such as those involving computation or inference.

Across these metric families, automatic metrics do not identify individual errors, i.e., the specific spans that are unfaithful to the input. Two candidates with the same score may contain very different errors, and a high score does not show that a candidate is factually accurate.

\section{Human Error Annotation Protocol}
\label{sec:human_anno_protocol}

While the majority of evaluation methods focus on leaderboard performance and identifying the best model, it is important to detect the errors a model makes and report them \citep{gehrmann_repairing_2023}. To this end, this thesis evaluates factual accuracy through a manual error-annotation protocol, i.e., identifying factual errors at the span level and categorising them by type. This removes the dependence on reference texts, which are costly to produce and not always reliable, so the protocol suits reference-free settings. It also allows experiments with more complex data-to-text summaries, such as the NBA play-by-play data, which is more complex than the box-score data (\Cref{subsec:input_types}). 

It is worth noting that human evaluation itself has often suffered from inconsistent definitions and reporting \citep{howcroft-etal-2020-twenty}, and that errors in NLG output are often underreported \citep{van-miltenburg-etal-2021-underreporting}. Translation quality assessment faced a similar problem of inconsistent definitions and addressed it with Multidimensional Quality Metrics (MQM)\footnote{\citet{burchardt-2013-multidimensional} introduced MQM as a catalogue of over 100 error types, from which evaluators choose the error types relevant to their task.}. Using MQM, \citet{Freitag_2021} found that professional translators ranked systems substantially differently from WMT crowd workers and showed a clear preference for human translations over machine output. The protocol used here follows a similar fine-grained approach for NLG, adapting the scheme of \citet{thomson-reiter-2020-gold} by explicitly defining each error category and documenting the complete annotation procedure. This thesis complements the manual error-annotation protocol with automatic metrics (\Cref{chap:casestudy}) and an LLM-as-judge evaluation (\Cref{sec:ch6_llm_judge} of \Cref{chap:input_nba}).

The protocol builds on the gold-standard methodology of \citet{thomson-reiter-2020-gold}, developed for basketball game summaries and extended for complex data-to-text generation in \citet{thomson2023evaluating}, a study to which the author contributed. This thesis adapts the protocol further to the \textit{ToTTo} \emph{Politics} domain and to NBA play-by-play summaries. An annotator with relevant domain knowledge reads the input and the generated output, marks each erroneous span of text, assigns it to an error category, and, where needed, adds a free-text remark with the suggested correct span. 

\subsection{Error Categories} 
\label{subsec:error_categories}

The protocol adapts the scheme of \citet{thomson2023evaluating} around a stable core of \textsc{name}, \textsc{number}, \textsc{word}, \textsc{not-checkable} and \textsc{other} categories, which are refined for each study; for example, \textsc{word} is split into \textsc{word-objective} and \textsc{word-subjective} for NBA play-by-play game summaries (\Cref{chap:input_nba}). Other categories are added, removed, or refined as needed, and \Cref{tab:ch3_error-categories} shows which apply in each study.

\begin{table}[t]
  \centering
  \captionsetup{justification=raggedright, singlelinecheck=false}
  % \newcolumntype{P}[1]{>{\centering\arraybackslash}p{#1}}
  \begin{tabular}{@{}l p{2.5cm} p{3cm} p{3.5cm}@{}}
    \toprule
    \textbf{Category} & Error Analysis (ToTTo Politics in \Cref{chap:casestudy}) & Input Quality Study (ToTTo Politics in \Cref{chap:input_problems}) & Input Structure Study (NBA play-by-play in \Cref{chap:input_nba})  \\
    \midrule
    \textsc{number} & \checkmark & \checkmark & \checkmark \\
    \textsc{name} & \checkmark & \checkmark & \checkmark \\
    \textsc{word} & \checkmark & \checkmark & --   \\
    \quad \textsc{word-objective}  & --   & --   & \checkmark \\
    \quad \textsc{word-subjective} & --   & --   & \checkmark \\
    \textsc{context} & \checkmark   & \checkmark & \checkmark   \\
    \textsc{other} & \checkmark & \checkmark & \checkmark \\
    \textsc{not-checkable} & \checkmark & -- & \checkmark \\
    \textsc{addition} & -- & \checkmark & -- \\
    \textsc{date-dimension} & \checkmark & \checkmark & -- \\
     
    \textsc{non-english} & \checkmark & \checkmark & -- \\

    \bottomrule
  \end{tabular}
  \caption[Error categories used in each study]{%
    \textbf{Error categories and how each is applied across the three studies.}
    A tick (\checkmark) marks a category used in that study, and a dash (--) marks a category not used. In the input quality study, \textsc{addition} replaces \textsc{not-checkable}. In the NBA play-by-play study, the \textsc{word} category is split into \textsc{word-objective} and \textsc{word-subjective}.}
  \label{tab:ch3_error-categories}
\end{table}

The following list defines each category, with examples from the \textit{ToTTo} \emph{Politics} domain texts and the NBA game summaries.

\begin{itemize} [noitemsep, topsep=2pt]
    \item \markerrnumber{NUMBER}: A number error is an incorrect numerical value, including statistics, scores, percentages, ordinals, and numbers written as words. 
    
    \begin{itemize}
        \item \emph{ToTTo Politics:} an incorrect number of seats, votes, or percentage of votes. For example, ``Wade-Brown won the 2010 Wellington City mayoral election by a margin of \hall{1,354} votes'', the margin ``\hall{1,354}'' is a \textsc{number} error. \Cref{chap:casestudy} discusses further examples with their input tables and annotated output spans. 
        \item \emph{NBA game summaries:} an incorrect score or statistic. In play-by-play summaries, a ``\hall{14--0} run'' for an actual 12--2 run counts as two \textsc{number} errors. In box-score summaries (\Cref{fig:methodology_example_annotations}), the first-half scores ``\hall{59}'' and ``\hall{42}'' are \textsc{number} errors.
    \end{itemize} 

    \item \markerrname{NAME}: A name error is an incorrect proper noun.

    \begin{itemize}
        \item \emph{ToTTo Politics:} an incorrect party, leader, place (electorate), or ambassador. For example, in ``\hall{Urban Ahlin} is the Deputy Speaker of the Riksdag'', the name ``\hall{Urban Ahlin}'' is a \textsc{name} error, as the input gives Tobias Billström (\Cref{chap:casestudy}).
        \item \emph{NBA game summaries:} an incorrect player, team, city, stadium, or day of the week, for example ``\hall{Jalen} Champagnie'' for Julian Champagnie. Days of the week are always \textsc{name} errors, not \textsc{word} errors. 
        % In \Cref{fig:methodology_example_annotations}, ``\hall{Talking Stick Resort Arena}'' is a \textsc{name} error.
    \end{itemize}

    \item \markerrword{WORD}: A word error is an incorrect content word, such as a verb, preposition, adjective, or adverb, that is neither a name nor a number. The original protocol of \citet{thomson2023evaluating} uses a single \textsc{word} category, which this thesis keeps for the \textit{ToTTo} \emph{Politics} domain. 
    \begin{itemize}
    \item \emph{ToTTo Politics:} common errors in this data include incorrect verbs (``won'', ``defeated'', ``lost'', ``succeeded''), adjectives (``\hall{current} governor''), and prepositions (``since'', ``in'').
    \item \emph{NBA game summaries:} in NBA play-by-play summaries, where wording errors are more varied, \textsc{word} is split into \textsc{word-objective} and \textsc{word-subjective}, as described below:
    \begin{itemize}
        \item \markerrwordobj{WORD-OBJECTIVE}: an incorrect word that the input contradicts, for example ``The Grizzlies \hall{out-scored the Suns} in the first half'', when the input clearly shows the Suns scored more in that period, or ``\hall{free throw}'' when the play-by-play data records that the player scored a layup.
         \item \markerrwordsub{WORD-SUBJECTIVE}: an evaluative or opinion-based word that cannot be verified against the input, such as ``\hall{pivotal moment}'' or ``\hall{highlight of the game}''. This category is different from \textsc{not-checkable}: a \textsc{word-subjective} error is a subjective phrase, whereas a \textsc{not-checkable} span is a factual claim that would require information beyond the input to verify.
    \end{itemize}
    \end{itemize}

    \item \markerrcontext{CONTEXT}: A context error occurs when facts or entities from the input are combined or presented in a way that leads to an incorrect interpretation. It is not a straightforward \textsc{number}, \textsc{name}, or \textsc{word} error. \Cref{chap:casestudy} followed the original definition of \citet{thomson2023evaluating}, which overlapped with the \textsc{name} and \textsc{word} categories. To reduce this overlap, \Cref{chap:input_problems} applies a narrower rule and marks a span as \textsc{context} only when the error combines correct entities into an incorrect relation and \emph{no other category describes it}. \Cref{chap:input_nba} restricts \textsc{context} to a single player-specific scenario: the summary presents a player as part of a team or game he did not play for. Other errors that the original protocol would mark as \textsc{context} are given one of the remaining categories (\Cref{subsec:protocol_differences}).
    % \Cref{chap:input_nba} applies a player-specific definition: a span is marked as \textsc{context} when the summary presents a player as part of a team or game he did not play for (\Cref{subsec:protocol_differences}).
    
    \begin{itemize}
    \item \emph{ToTTo Politics:} for example, the output ``In the 2006 election \hall{for mayor of Florence Pendleton}, Michael D. Brown received 62,415 votes while Philip Pannell received 21,552 votes and \hall{write-in candidates} received 1,363 votes'' contains two \textsc{context} errors. ``\hall{for mayor of Florence Pendleton}'' treats Florence Pendleton, a person named in the input, as the jurisdiction of the election. ``\hall{write-in candidates}'' implies more than one write-in candidate, which the input does not support.
    \item \emph{NBA game summaries:} for example, ``The Suns had six players reach double figures. \hall{Mike Conley} led the way with 24 points'', where Conley scored 24 points but did not play for the Suns.
    \end{itemize}
   
    \item \markerrnotcheckable{NOT-CHECKABLE}: An assertion that cannot be verified against the input. 
    \begin{itemize}
    \item \emph{ToTTo Politics:} content not present in the input table, its metadata, highlighted cells, or headers. In the input-quality study (\Cref{chap:input_problems}), this category is replaced by \textsc{addition}.
    \item \emph{NBA game summaries:} the input is the current game's per-period, box-score, and play-by-play data; for example, ``\hall{They came into this game as 10-point favourites}'' requires information beyond it. 
    
    \end{itemize}
    \begin{figure}[t]
    \lineacross{}
    The Memphis Grizzlies defeated the Phoenix Suns (102-91) at the \markerrname{Talking Stick Resort Arena} in Phoenix. The Grizzlies had a \markerrwordobj{strong} first half where they \markerrwordobj{out-scored} the Suns \markerrnumber{59}-\markerrnumber{42}. Marc Gasol scored 18 points, \markerrwordobj{leading} the Grizzlies.  \markerrcontext{Isaiah Thomas added} 15 points, he is \markerrnotcheckable{averaging 19 points on the season so far}.
    % \markerrother{It was the third seed of the fourth playoff round}.
    
    \vspace{3mm}
    \textbf{List of errors:}
    \vspace{1mm}
    \begin{itemize}
        % \item \markerrname{Monday}: incorrect named entity, should be Wednesday.
        \item \markerrname{Talking Stick Resort Arena}: incorrect named entity, should be US Airways Center.
        \item \markerrwordobj{strong}: objective word error, the Grizzlies were behind (46--52) at half-time, so the first half was not strong for them.
        \item \markerrwordobj{out-scored}: objective word error, the Suns had a higher score in first half.
        \item \markerrnumber{59}: incorrect number, should be 46.
        \item \markerrnumber{42}: incorrect number, should be 52 .
        \item \markerrwordobj{leading}: objective word error. Marc Gasol did not lead the Grizzlies, Mike Conley did with 24 points.
        \item \markerrcontext{Isaiah Thomas added}: context error.  Thomas played for the Suns, but context implies he played for the Grizzlies and added to their score.
        % \item \markerrnotcheckable{averaging 10 points on the season so far}: not checkable.  This is hard to check, since data sources report performance per season and per game, not performance up to a particular point in a season.
        \item \markerrnotcheckable{averaging 19 points on the season so far}: not checkable.  This is hard and time consuming to check as the information is not present in this exact form in data sources.
        % \item  \markerrother{It was the third seed of the fourth playoff round}:  A nonsensical sentence where we cannot tell what to check or how.
    \end{itemize}
    \caption[Example text with error annotations]{\textbf{Example text with error annotations, adapted from \citet{thomson2023evaluating}}, where the \textsc{word} category is relabelled as \textsc{word-objective}. For readability, error spans are marked in colour, and superscripts N, U, WO, C, and X denote \textsc{name}, \textsc{number}, \textsc{word-objective}, \textsc{context}, and \textsc{not-checkable}, respectively. Corrections and explanations are not required, but are included here for clarity. Box score data for this game is available at \url{https://www.basketball-reference.com/boxscores/201411050PHO.html}.}
    \lineacross{}
    \label{fig:methodology_example_annotations}
\end{figure}
    
    \item \markerraddition{ADDITION}: Content added in the output that diverges from the input's topic or is unsupported by the input. This category is used only in the input-quality study (\Cref{chap:input_problems}) for the \textit{ToTTo} \emph{Politics} domain. For example, in ``The 2007 Algerian legislative election was held on \hall{17 May 2007}. 24 political parties won a total of 389 seats in the National Assembly'', the date ``\hall{17 May 2007}'' is an \textsc{addition} error, as it is not provided in the input.
  
    \item \markerrdate{DATE-DIMENSION}: An incorrect date, month, or year. This category is specific to the \textit{ToTTo} \emph{Politics} domain.
 
    \item \markerrnoneng{NON-ENGLISH}: Unicode characters in non-English names that are replaced with special characters or omitted. This category is specific to the \textit{ToTTo} \emph{Politics} domain and applies only to the models that produce this error, such as the T5 models.

    \item \markerrother{OTHER}: Any mistake not covered by the categories above, in both the \textit{ToTTo} \emph{Politics} and NBA domains. This includes grammatical errors (a missing article `a', `an', or `the', or an incorrect linking verb), punctuation errors (a missing apostrophe in a name), and garbage span (gibberish or uninterpretable text).
\end{itemize}

% Following \citet{van-miltenburg-etal-2021-underreporting}, most error categories describe properties of the output text rather than process-level descriptions such as hallucination or omission, which assume how the error was produced. \textsc{addition} is the only process-level category in the protocol. 
\Cref{fig:methodology_example_annotations} shows a worked example with several of these error types annotated.

\paragraph{Distinguishing overlapping categories.}
Some error categories may seem to overlap. \Cref{tab:ch3_category_boundaries} sets out the boundaries the protocol applies. 

\begin{table}[htb]
    \centering
    \captionsetup{justification=centering, singlelinecheck=false}
    \begin{tabular}{@{}>{\raggedright\arraybackslash}p{2.5cm} >{\raggedright\arraybackslash}p{11.8cm}@{}}
    \toprule
    \textbf{Overlapping categories} & \textbf{How to distinguish them} \\
    \midrule
    \textsc{word-obj} vs.\ \textsc{word-subj}
      & An objective word error is clear from the input (``the Grizzlies outscored the Suns'' when the scores show the Grizzlies scored fewer points), whereas a subjective word error is an opinion the input cannot confirm (``provided a spark''). Annotators did not always agree on subjective phrases. \\
    \addlinespace
    \textsc{word-subj} vs.\ \textsc{not-check}
     & A subjective word error has no factual answer, whereas a not-checkable span is a factual claim whose answer requires information beyond the input (``averaging 19 points on the season so far''). \\
     \addlinespace
     \textsc{context} vs.\ \textsc{not-check}
      & A context error presents facts or entities from the input in a relation that the input does not support (``Mike Conley led the way with 24 points'' in a paragraph about the Suns, when Conley actually scored 24 points but played for the Grizzlies), whereas a not-checkable span needs information beyond the input. \\
    \addlinespace
      \textsc{word} vs.\ \textsc{context}
      & A word error is a single incorrect word, such as a verb, preposition, adjective, or adverb. A context error has correct words and entities but combines them into a false relation. In the boundary case, where a span could be read either way, the error is marked \textsc{word} when a single incorrect word causes it, and \textsc{context} when every word is correct but the relation between them is false. \\
    \addlinespace
      \textsc{context} vs.\ \textsc{addition}
        & A context error uses facts that are present in the input but combines them into a false relation, whereas an addition error introduces content that is not in the input at all, such as a date or a name the model has added.  \\
    \addlinespace    
      \textsc{not-check} vs.\ \textsc{addition}
      & \textsc{not-checkable} suits the NBA data, where outputs often make claims about season data beyond the game. \textsc{addition} suits the ToTTo \emph{Politics} data, where outputs tend to add plausible but unsupported details such as dates or names, similar to the extrinsic hallucination in \Cref{fig:hallucination_types}. \Cref{chap:casestudy} uses \textsc{not-checkable}, and \Cref{chap:input_problems} replaces it with \textsc{addition}. \\   
    \bottomrule
  \end{tabular}
  \caption[Distinguishing overlapping error categories]{\textbf{Distinguishing overlapping error categories in boundary cases.}}
  \label{tab:ch3_category_boundaries}
\end{table}

\subsection{Span marking and counting errors}
\label{subsec:span_marking}

For all error categories, the annotator marks the span of text that contains the error. A span may be a single token, such as a number, or several tokens, such as a full name or a phrase. Each marked span counts as one error.

\subsection*{Complex Mistakes} Unlike overlapping categories, where two error categories may appear similar in a boundary case, complex mistakes arise when a single underlying factual error can be annotated in more than one way. In such cases, the annotation that produces the fewest total errors is preferred. For example, given the sentence ``Isaiah Thomas had 11 points and 3 rebounds'', where the statistics actually belong to Gerald Green, two annotations are possible:
\begin{quote}
``\hall{Isaiah Thomas} had 11 points and 3 rebounds'' \quad (one \textsc{name} error)\\
``Isaiah Thomas had \hall{11} points and \hall{3} rebounds'' \quad (two \textsc{number} errors)
\end{quote}
The first annotation is preferred, as it records the mistake with fewer total errors. When two annotations involve the same number of errors in NBA game summaries, the categories are prioritised in the order \textsc{number}, \textsc{name}, \textsc{word-objective}, \textsc{context}, \textsc{word-subjective}, \textsc{not-checkable}, and \textsc{other}\footnote{The ToTTo-specific categories (\textsc{date-dimension}, \textsc{addition}, and \textsc{non-english}) are applied only in their respective studies and are not included in this priority order.}. {\color{corrblue}\label{corr:13}The rationale behind this priority order is that categories that can be checked directly against the input are preferred over categories that need more judgement from the annotator, which helps annotators label these cases consistently. \textsc{number} errors are ranked first: when a sentence could be annotated either way, the player or team is treated as the subject of the sentence, and the number (e.g., points, rebounds, or free throws) is marked as the error. \textsc{name} errors follow, as names of players, teams, and venues can also be checked directly against the input. \textsc{word-objective} errors come third, as they can also be checked against the data. \textsc{context} and \textsc{word-subjective} errors need more judgement, so they come fourth and fifth (see \Cref{subsec:category_differences}). \textsc{not-checkable} is ranked sixth, as these claims cannot be verified against the input, and \textsc{other} is ranked last, as it is used only when no other category applies.}

A further rule distinguishes \textsc{number} from \textsc{word} errors: ``a'' or ``an'' is treated as a \textsc{number} error when it refers to a countable quantity such as a point, block, or steal (for example, ``\hall{a} block'').

\subsection{Differences with the original protocol}
\label{subsec:protocol_differences}

The protocol in this thesis differs from that of \citet{thomson2023evaluating} in two ways: the evidence used to check each claim (faithfulness to the input) and the error categories, which include new categories and refined definitions of existing ones (category differences).

\subsection*{Faithfulness}

A key difference from the original annotation protocol is the scope of evidence the annotators used to validate generated summaries. \citet{thomson2023evaluating} provide annotators with links to the input data such as the main box-score data and game metadata, as well as additional resources from basketball-reference\footnote{\url{https://www.basketball-reference.com/}}, including team schedules and an online calendar. This is useful in the basketball domain, where datasets such as RotoWire \citep{wiseman-etal-2017-challenges} and SportSett \citep{thomson-etal-2020-sportsett} pair game data with human-written summaries that may contain information beyond the current game, such as a team's recent form over the season or its record in recent games. Models trained on these input-output pairs may generate similar claims even when they are not directly supported by the box-score input data. For example, \citet{thomson2020studying} report the following model output:

\begin{quote}
\textit{The Wizards have now \hall{\uline{lost four straight}}, which is their \hall{\uline{longest losing streak of the season}}}. 
\end{quote}

These insights are valuable but cannot be verified from the box-score input alone, so \citet{thomson2023evaluating} allow annotators to check a limited set of evidence, including per-period scoring, play-by-play data, the upcoming schedule, and the team's previous four games; any claim requiring information beyond this scope is marked \textsc{not-checkable}.

This thesis adopts a narrower criterion and instead assesses \emph{faithfulness to the input}, whether each claim in the output is supported by the input data provided to the model. This is appropriate for the tasks studied here, such as the highlighted cells of a \textit{ToTTo} table or the events in NBA play-by-play data. 

% The game summaries evaluated in this thesis are generated from complex play-by-play event data or box-score data without pairing the input with human-written summaries. 

This distinction is particularly important for the NBA play-by-play data. Unlike previous work \citep{puduppully-et-al-2019-planning, Rebuffel2020Hierarchical}, the models in \Cref{chap:input_nba} are not fine-tuned on the game data paired with human-written summaries; instead, they are prompt-engineered LLMs. These models may still produce claims based on parametric knowledge or patterns learned during pre-training, including information about previous games or season records. As this thesis assesses faithfulness to the input, annotators do not verify such claims against additional basketball resources. For example, a generated summary may say:

\begin{quote}
\textit{The team \hall{\uline{has lost by single digits in all four games}} and is \hall{\uline{now 0--3 against Atlanta this season}}.} 
\end{quote}

This claim draws on season-level information that is absent from the given input data. Under the protocol used in this thesis, the annotators mark it as \textsc{not-checkable} rather than verifying it against real-world information.

\subsubsection{\textbf{Category differences}}
\label{subsec:category_differences}

The annotation protocol adapts the category set across studies. For the \textit{ToTTo }\emph{Politics} domain (\Cref{chap:casestudy,chap:input_problems}), the protocol introduces the \textsc{date-dimension} category to capture frequent date, month, and year errors, and \textsc{non-english} to capture Unicode errors in the names of leaders, places, and parties. In the input-quality study \citep{sundararajan-etal-2024-improving}, the protocol replaces \textsc{not-checkable} with \textsc{addition}. For NBA play-by-play summaries (\Cref{chap:input_nba}), it splits the \textsc{word} category into \textsc{word-objective} and \textsc{word-subjective}.

The definition of \textsc{context} also differs from \citet{thomson2023evaluating} and is adapted to each dataset. In the original protocol, a \textsc{context} error is a statement that is literally true but likely to mislead the reader. In the NBA studies, when a single word makes a statement misleading, that word is marked as \textsc{word-objective}. For example:

\begin{quote}
\textit{The game was marked by several key moments, \markerrwordobj{including} a strong performance by LeBron James, who scored 32 points and dished out 10 assists.}
\end{quote}

\noindent The sentence is misleading because ``key moments'' refers to specific events in the game, whereas James's performance spans the whole game; the word ``including'' wrongly presents it as one of those moments. The original protocol would mark this statement as \textsc{context}, as it is literally true but misleading, whereas the NBA studies mark ``including'' as \textsc{word-objective} (\Cref{subsec: annotation}), because such subtle errors were difficult for annotators to mark consistently as \textsc{context}. This change follows the boundary cases in earlier studies: in \Cref{chap:casestudy}, the discussion between annotators showed that the \textsc{context} definition was easy to misinterpret and overlapped with \textsc{name} and \textsc{word} (\Cref{sec:ch4_anno_agreement}), and in \Cref{chap:input_problems}, annotators agreed on the error span but often disagreed on whether an error was a \textsc{context} error (\Cref{tab:ch5_fleiss_kappa}).

\subsection{Annotation Procedure}
\label{subsec:annotation_procedure}

Annotators with domain knowledge relevant to each task carried out the annotation. Each annotator receives the input and the generated output text, and marks each erroneous span of text. Annotators do not see the reference text, so they assess faithfulness to the input rather than similarity to a particular reference. For the NBA play-by-play summaries, annotators verify claims against the play-by-play and box-score data of the current game, using basketball-reference\footnote{\url{https://www.basketball-reference.com/}}. For the \textit{ToTTo} \emph{Politics} outputs, annotators check claims against the highlighted table cells and their headers; and the original table provides further context.

\paragraph{Reliability and Agreement.} 
The author of this thesis acts as the primary annotator, whose annotations form the basis of the reported error counts. To measure inter-annotator agreement, more than one annotator independently annotates a subset of the data. This thesis reports Cohen's $\kappa$ \citep{doi:10.1177/001316446002000104} for pairwise agreement and Fleiss' $\kappa$ \citep{doi:10.1177/001316447303300309} where more than two annotators are involved, together with precision, recall, and F1 against the primary annotator. 

% The resulting error counts form the basis for the statistical analysis in \Cref{chap:input_nba}, including a two-way repeated-measures \textsc{anova} of the effect of input structure on error rates.

\paragraph{Ethics.} Volunteer annotators from the University of Aberdeen completed the \textit{ToTTo} \emph{Politics} annotations on a subset of outputs without compensation (\Cref{chap:casestudy,chap:input_problems}). They marked errors directly on the generated text in a Microsoft Word document and submitted it through a Microsoft Form hosted on the university infrastructure. The University of Aberdeen Physical Sciences and Engineering Ethics Board approved the NBA annotation study. The annotator who completed the allocated task for the NBA play-by-play summaries received a GBP 30 Amazon gift card as fixed compensation (\Cref{chap:input_nba}). As stated in the ethics application, the NBA annotators were outside the University of Aberdeen, so they received the documents in a zip file and returned them by email. \Cref{app:ethics} gives the participant information sheets, consent forms, and example annotations for both studies.

% The University of Aberdeen ethics review board approved the annotation studies. Each annotator recruited for the NBA play-by-play summaries received a GBP 30 Amazon gift card as fixed compensation after completing the allocated task (\Cref{chap:input_nba}). Volunteer annotators completed the \textit{ToTTo} \emph{Politics} annotations on a subset of outputs without compensation (\Cref{chap:casestudy} and \Cref{chap:input_problems}). Annotators marked errors directly on the generated text in a Microsoft Word document, and submitted their completed annotations through a Microsoft Form hosted on the university infrastructure.

\section{LLM-as-a-Judge}
\label{sec:methodology_llm_judge}

The manual protocol in \Cref{sec:human_anno_protocol} produces detailed error annotations, but human annotation is costly to scale and time-consuming. Large language models increasingly serve as reference-free evaluators for NLG, applying natural-language evaluation criteria and reasoning to produce quality judgements \citep{liu2023g}. As a complement to the human evaluation, this thesis also gives the same protocol and guidelines to large language models acting as judges, and tests whether the models find the same error spans and categories as the human annotators. The judges are from different model families than the models that generated the summaries, which reduces self-preference bias (\Cref{subsec:llm_judge_evaluation}).

\subsection*{Meta-evaluation} To assess the reliability of the LLM judge, this thesis compares its annotations with the human annotations produced using the protocol defined in \Cref{subsec:error_categories}. This meta-evaluation tests whether the model can reproduce the error categories and spans that human annotators identify. The comparison uses precision, recall, and F1 for both error spans and error categories, with exact and partial span matches. \Cref{sec:ch6_llm_judge} develops this LLM-as-a-judge evaluation on the NBA play-by-play summaries from \Cref{chap:input_nba}, and introduces box-score summaries with new human annotation to compare the judge's reliability on the more complex play-by-play summaries and the comparatively less complex box-score summaries.

\section{Summary}
\label{sec:methodology_summary}
This chapter defined factual accuracy as whether the facts in an output are grounded in the input, drawing on the distinction between intrinsic and extrinsic hallucination \citep{maynez-etal-2020-faithfulness} to understand the common errors produced by neural models. Reference-based automatic metrics cannot measure this reliably, as a reference may be incorrect and there is more than one way to describe the same data. To address this, the chapter developed a manual error-annotation protocol, adapting the scheme of \citet{thomson2023evaluating} across the \textit{ToTTo} \emph{Politics} and NBA (sports) domains. The protocol marks each factual error at the span level and assigns it to a category, so evaluation reports which facts are wrong rather than a single similarity score. It also extends to an LLM judge, which complements human annotation with automatic evaluation.

This methodology underpins the studies in the following chapters. \Cref{chap:casestudy} applies the protocol to the \textit{ToTTo} \emph{Politics} error analysis, and \Cref{chap:input_problems} uses it to address input problems, comparing error rates before and after fixing the input. \Cref{chap:input_nba} applies the protocol to the NBA play-by-play summaries, and \Cref{sec:ch6_llm_judge} develops the LLM-as-a-judge evaluation and compares its reliability with human annotation.

\chapter{Analysing Factual Errors Missed by Automatic Metrics}
\label{chap:casestudy}

\Cref{chap:methodology} presented examples of hallucinations in neural model output texts, as discussed in previous literature. It showed that automatic metrics are insufficient for detecting these factual errors and developed a manual error-annotation protocol that marks them at the span level. This chapter applies the protocol to the \emph{Politics} domain of ToTTo\footnote{ToTTo is written without italics in this chapter and \Cref{chap:input_problems}, where it is the only dataset discussed and \emph{Politics} marks the domain. The other chapters write \textit{ToTTo} in italics.} \citep{parikh-etal-2020-totto}, a table-to-text dataset, and reports a manual error analysis of outputs from four models.

This chapter reports a study conducted in 2022 and published at the second Generation, Evaluation and Metrics (GEM) workshop \citep{sundararajan-etal-2022-error}, so its models and reported benchmark metrics reflect the state of the field in 2022. The T5 models studied in this chapter are generally less capable than current LLMs. In 2026, data-to-text generation widely uses LLMs that are prompted with natural language instructions rather than fine-tuned for the downstream task. LLMs are also increasingly used as judges for automatic evaluation instead of reference-based metrics. Nevertheless, current LLMs still make similar factual errors on complex input such as NBA play-by-play logs, and most of the error categories identified in this chapter also apply to the LLM outputs analysed in \Cref{chap:input_nba}. 

This chapter contributes to RQ1 (\Cref{chap:introduction}) by applying the adapted error-annotation methodology and measuring its reliability through inter-annotator agreement. The error analysis of the annotated outputs addresses the following three questions:

\begin{enumerate}
    \item How many of the annotated outputs contain factual errors, and how many outputs remain error-free?
    \item Which error categories occur most often in the annotated outputs?
    \item Which error patterns are shared by all four models, and which vary between them?
\end{enumerate}

\Cref{chap:background} introduced the ToTTo dataset, while \Cref{sec:totto_ch4} provides more detail, explains why this chapter focuses on the \emph{Politics} subset, and reviews related work on ToTTo. \Cref{sec:models_gem_paper} describes the four models analysed in this study. \Cref{sec:metric_eval} reports the automatic metric evaluation for the full validation set and the \emph{Politics} subset outputs. \Cref{sec:erroranalysis} presents the manual error analysis and examines each error category in depth, and \Cref{sec:ch4_anno_agreement} reports inter-annotator agreement. \Cref{sec:ch4_discussion} discusses the main findings, answers the three questions and concludes the chapter.

\begin{figure}[!ht]

    \setlength{\arrayrulewidth}{0.5pt}
    %{\renewcommand{\arraystretch}{2}}
    \setlength\extrarowheight{1pt}
    \lineacross{}
    % \small
    \begin{adjustbox}{width=1\textwidth}
    %\lineacross{}
    \definecolor{yellow}{rgb}{1,1,0.5}
    \begin{tabular}{p{0.35\linewidth}| p{0.29\linewidth}| p{0.28\linewidth}}
        \multicolumn{3}{l}{\textbf{Input table with metadata (highlighted cells in yellow):}} \\
         \multicolumn{3}{l}{} \\
        % \newline

        \multicolumn{3}{l}{\textbf{Page Title:} List of ambassadors of the United States to Germany} \\
        \multicolumn{3}{l}{\textbf{Section Title:} Heads of the U.S. Embassy at Bonn (1955–1999)} \\
        \hline
        \textbf{Name and Title} & \textbf{Presentation of Credentials} & \textbf{Termination of Mission} \\
        \hline
        James B. Conant, Ambassador & May 14, 1955 & February 19, 1957 \\
        \hline
        \cellcolor{yellow}David K. E. Bruce, Ambassador & \cellcolor{yellow}April 17, 1957 & \cellcolor{yellow}October 29, 1959 \\
        \hline
        Walter C. Dowling, Ambassador & December 3, 1959  & April 21, 1963 \\
        \hline
        George C. McGhee, Ambassador & May 18, 1963 & May 21, 1968 \\
        \hline

    \end{tabular}
    \end{adjustbox}

    \begin{adjustbox}{width=1\textwidth}
    
    \begin{tabular}{p{0.99\linewidth}}
    \vspace{1px}

    \textbf{Highlighted input in JSON form (shown for readability):}\\
        \texttt{\{}\\
        \texttt{~~"page\_title": "List of ambassadors of the United States to Germany",}\\
        \texttt{~~"section\_title": "Heads of the U.S. Embassy at Bonn (1955--1999)",}\\
        \texttt{~~"Name and Title": "David K. E. Bruce, Ambassador",}\\
        \texttt{~~"Presentation of Credentials": "April 17, 1957",}\\
        \texttt{~~"Termination of Mission": "October 29, 1959"}\\
        \texttt{\}} \\ [4pt]
        \textbf{Linearised input (what the model receives):} \\ [2pt]

        <page\_title> List of ambassadors of the United States to Germany </page\_title> <section\_title> Heads of the U.S. Embassy at Bonn (1955–1999) </section\_title> <table> <cell> David K. E. Bruce, Ambassador <col\_header> Name and Title </col\_header> </cell> <cell> April 17, 1957 <col\_header> Presentation of Credentials </col\_header> </cell> <cell> October 29, 1959 <col\_header> Termination of Mission </col\_header> </cell> </table>\\ [4pt]
        
        \textbf{Reference text:} \\ [2pt]
        
                  David K. E. Bruce served as the United States Ambassador to Germany from April 17, 1957 to October 29, 1959.  \\
    \end{tabular}
    \end{adjustbox}
    \lineacross{}
    % \vspace{0.1px}
    \caption[A ToTTo input-output pair]{\textbf{A ToTTo input-output pair.} The input table (top) includes metadata and the highlighted cells (in yellow). The highlighted input is shown as JSON for readability; the model receives it as linearised text (see \Cref{sec:models_gem_paper}). The reference text is faithful to the highlighted input.}
    \label{tab:ch4_totto_input_output}
    
\end{figure}

\section{ToTTo Dataset}
\label{sec:totto_ch4}

ToTTo \citep{parikh-etal-2020-totto} is an open-domain English table-to-text generation dataset, introduced as a research benchmark to support the development of models and evaluation metrics. A subset of cells from a Wikipedia table forms the input, paired with a relevant sentence from the same Wikipedia page as the output. Crowdsourced annotators marked these relevant cells from the table (highlighted in yellow), along with their corresponding row and column headers, and the table metadata; \citet{parikh-etal-2020-totto} state that highlighting the relevant cells eliminates the need for the content-selection subtask required in rule-based NLG systems. The crowdsourced annotators also manually edited the paired sentence text, removing irrelevant content from the original Wikipedia sentence to ensure that the training output text remains faithful to the highlighted cells. This involved a sequence of edits, from the original text through deletion and decontextualisation to the final text \citep{parikh-etal-2020-totto}.

As shown in \Cref{tab:ch4_totto_input_output}, each input consists of the table metadata (page title, section title, and section text when available) and the highlighted cells. Each highlighted cell is paired with its column header. If the table has row headers, the highlighted cell's row header is also included. The output is text describing the highlighted cells, such as the reference text in \Cref{tab:ch4_totto_input_output}. The task is to fine-tune neural models to generate this output text faithfully (see \Cref{sec:models_gem_paper}).

ToTTo contains 83,141 unique Wikipedia tables, divided into three splits: i. a \textbf{training set} of 120,761 samples, ii. a \textbf{validation set} of 7,700 samples, and iii. a \textbf{test set} of 7,700 samples. The validation and test splits are each categorised into \emph{overlap and non-overlap subsets}. The overlap subset contains header values already seen in training, while the non-overlap subset contains header values not seen in training, increasing the generalisation challenge \citep{parikh-etal-2020-totto}. The validation set has 3,784 overlap and 3,916 non-overlap samples. The test reference outputs are not publicly available, so this study uses the validation set.

\paragraph{Complexity of ToTTo.} \citet{parikh-etal-2020-totto} summarised different linguistic phenomena across 100 randomly chosen output sentences and found that 21\% require reasoning, 13\% require comparison across rows, columns, or cells, and 12\% require background information beyond the table.\footnote{The same analysis reports that 82\% of outputs require reference to the page title, 19\% to the section title, and 3\% to the section text (table description) \citep{parikh-etal-2020-totto}. As these three types relate to metadata use, they are excluded from the reasoning complexity scope.} For these reasons, ToTTo was a challenging dataset in 2021--2022 and a good starting point for understanding factual errors in neural model outputs.

\paragraph{Politics domain.} ToTTo covers a diverse distribution of topics, with Sports (37.3\%) and Countries (16.0\%) representing the largest topics, Performing Arts (5.7\%), Politics (4.0\%), Entertainment (3.8\%), Literature (3.8\%), among others. The relatively small proportion of the Politics domain makes manual annotation of each output feasible. This domain is particularly well-suited for factual-error analysis because election data relies on precise names, vote counts, and dates; a single incorrect token can alter the meaning and can be directly verified against the input table.

\subsection{Related work on ToTTo} 
\label{subsec:ch4_totto_related_work}
\citet{parikh-etal-2020-totto} evaluated baseline models\footnote{The baselines included a BERT-to-BERT transformer model, with the encoder and decoder both initialised from
BERT \citep{rothe-etal-2020-leveraging}; a Seq2Seq LSTM model with attention and a copy mechanism (Pointer-Generator) \citep{see-etal-2017-get}; and a Seq2Seq LSTM model with explicit content selection and planning \citep{puduppully-et-al-2019-planning}.} using automatic metrics such as BLEU and
PARENT, and with a sentence-level human evaluation of
faithfulness\footnote{In addition to faithfulness, the ToTTo paper also assessed fluency and coverage. The point on coverage (omission) is discussed in \Cref{sec:ch4_discussion}.}. The baselines were less faithful than the reference, and \citet{parikh-etal-2020-totto} provided some examples of errors in the output sentences, including hallucinated phrases, difficulty with rare topics, and mistakes in numerical reasoning over table structures. These error examples motivated the human error-annotation protocol adapted in this study, based on \citet{thomson2023evaluating}.

At the time of this study, models fine-tuned on ToTTo \citep{kale-rastogi-2020-text, su2021plan, wang-etal-2022-robust} were evaluated predominantly with automatic metrics such as BLEU, PARENT, and BLEURT, which the ToTTo leaderboard\footnote{\url{https://github.com/google-research-datasets/totto\#leaderboard}} also used to rank them. This leaderboard reflects the metric-based evaluation practice of that period; in 2026, LLM-as-a-Judge methods often replace these metrics in automatic evaluation. Some studies reported human evaluation of these models, which covered faithfulness and fluency on limited samples with binary \citep{parikh-etal-2020-totto} or Likert-scale ratings at the sentence level \citep{su2021plan} but did not assess fine-grained errors by category within the ToTTo dataset. This chapter addresses this gap for the \emph{Politics} domain by annotating every output and assigning each error to a category at the span level.

\section{Models}
\label{sec:models_gem_paper}

This study uses the Text-to-Text Transfer Transformer (T5) model \citep{raffel2020exploring}, an encoder-decoder transformer that treats every task as text-to-text generation: the encoder receives the input text and the decoder generates output text. T5 is pre-trained on the Colossal Clean Crawled Corpus (C4), and this study fine-tunes it on the ToTTo dataset. This chapter analyses the outputs of four models: M1, a T5-base model fine-tuned by the author, and the outputs of three leading T5 models released by the GEM Benchmark (GM2, GM3, and GM4). These three benchmark model outputs are publicly available\footnote{The outputs are available from the GEM benchmark resources (Outputs and Scores): \url{https://gem-benchmark.com/resources}} and were used as released, with no modification during error annotation.

\begin{corr}
\paragraph{Model inclusion criteria.}\label{corr:12a} T5 was selected as the state-of-the-art model on ToTTo at the time of this study \citep{kale-rastogi-2020-text}. It is also open-source, so the model (M1) can be retrained and improved based on the findings of the error analysis. The GEM model outputs (GM2--GM4) were included to compare three sizes of the same model family.
\end{corr}

At the time of this study, fine-tuning all layers of pretrained models such as T5 and BART was the standard approach on ToTTo \citep{raffel2020exploring, lewis-etal-2020-bart}. \citet{li-liang-2021-prefix} proposed \emph{prefix tuning}, a lightweight alternative to fine-tuning, which keeps all model weights unchanged (frozen) and learns a small set of task-specific vectors (a prefix) at every layer of the model; the model treats these vectors as virtual tokens that do not correspond to real words. \emph{Prompt tuning} simplified this approach by adding the learned vectors only at the input \citep{lester-etal-2021-power}.\footnote{Prompting gives the model a written natural language instruction (a hard prompt). Prefix and prompt tuning instead learn the prompt during training (a soft prompt), which cannot be read as text. In all three approaches, the model's own weights stay unchanged; prefix and prompt tuning learn only the added prefix or prompt vectors. \Cref{chap:input_problems} discusses prompt tuning, and \Cref{chap:input_problems,chap:input_nba} use hard prompts with LLMs.} \citet{lester-etal-2021-power} found that prompt tuning ``closes the gap'' with full fine-tuning when T5 models exceed billions of parameters. 

The T5 models in this chapter have at most 770 million parameters (far smaller than current LLMs), a size at which \citet{lester-etal-2021-power} found prompt tuning still performed below full fine-tuning on the SuperGLUE language understanding benchmark, which does not include ToTTo. For these reasons, this study fine-tunes all layers of T5 for M1, consistent with other work on ToTTo at the time \citep{kale-rastogi-2020-text, wang-etal-2022-robust}.

\paragraph{Fine-tuned model (M1).} The author fine-tuned M1 from a T5-base model with 220 million parameters, following the approach of \citet{kale-rastogi-2020-text}. The encoder maximum length is 512 tokens, to align with the limit of the pre-trained models. M1 was fine-tuned with a constant learning rate of 0.0001, a decoder maximum length of 128 tokens, and a batch size of 2, and generates outputs with a beam size of 10. It was trained on a commodity server with a GeForce RTX 2080 Ti (11GB memory) in single-precision floating-point format (FP32). It took approximately seven days to fine-tune this model for 180,800 training steps.

\paragraph{GEM Benchmark model outputs.} The error analysis also uses the released outputs from three GEM Benchmark \citep{gehrmann-etal-2021-gem} models, based on t5-small (GM2), t5-base (GM3) and t5-large (GM4). These models differ in size: \textbf{GM2:t5-small} has 60 million parameters, \textbf{GM3:t5-base} has 220 million parameters, and \textbf{GM4:t5-large} has 770 million parameters\footnote{\citet{raffel2020exploring} named the T5 sizes, t5-small, t5-base, and t5-large, and their largest T5 variant has 11 billion parameters. These names describe size relative to other T5 variants, not to current LLMs.}. The fine-tuning and configuration details of these three models are unknown. The configuration of M1 is fully known, so the error analysis can guide targeted improvements to M1.

\paragraph{Linearised text representation of the input.} As part of the pre-processing, the metadata and the highlighted cells with their headers are converted into a linearised text representation, as shown in \Cref{tab:ch4_totto_input_output}. The figure also shows the highlighted input in JSON form for readability only; the model receives the linearised text. The reference text (output) is already in text format. The pre-trained transformer models used in this study are trained on input-output pairs in text-to-text format, so the linearised input and its reference text are used for all 120,761 samples in the training set. The validation inputs are linearised in the same way to generate the output text.

\begin{table*}[t!]
\small
    \centering
    \setlength{\arrayrulewidth}{0.5pt}
    %{\renewcommand{\arraystretch}{2}}
    \setlength\extrarowheight{3pt}
    \begin{subtable}{\textwidth}
    \captionsetup{justification=centering}
    \lineacross{}
    \begin{adjustbox}{width=1\textwidth}
        \begin{tabular}{l|P{0.7cm}P{1.1cm}P{1.3cm}|P{0.7cm}P{1.1cm}P{1.3cm}|P{0.7cm}P{1.1cm}P{1.3cm}}  
         &\multicolumn{3}{c|}{\textbf{Overall}} &\multicolumn{3}{c|}{\textbf{Overlap}}&\multicolumn{3}{c}{\textbf{Non-Overlap}}\\
         \textbf{Model} & \textbf{BLEU} & \textbf{PARENT} & \textbf{BLEURT} & \textbf{BLEU} & \textbf{PARENT} & \textbf{BLEURT} & \textbf{BLEU} & \textbf{PARENT} & \textbf{BLEURT}\\ [0.5ex] 
         \hline
         M1 & 45.9 & \textbf{56.49} & 0.1539 & 53.2 & \textbf{61.04} & 0.2705 & 38.4 & 52.10 & 0.0412\\
         GM2 & 43.7 & 54.46 & 0.1203 & 51.0 & 58.43 & 0.2376 & 36.6 & 50.63 & 0.0070 \\
         GM3 & \textbf{46.2} & 56.20 & \textbf{0.1651} & \textbf{54.0} & 60.33 & \textbf{0.2773} & \textbf{38.7} & \textbf{52.20} & \textbf{0.0566} \\
         GM4 & 44.7 & 55.28 & 0.1434 & 52.5 & 59.73 & 0.2591 & 37.2 & 50.97 & 0.0316 \\
        \end{tabular}
    \end{adjustbox}       
    \lineacross{}
    % \vspace{0.1px}
    \caption{\textbf{Full ToTTo validation set (7,700 samples).}}
    \label{tab:standard_metric_overall}
    \end{subtable}

\vspace{2mm}

\begin{subtable}{\textwidth}
\centering
\captionsetup{justification=centering}
    \lineacross{}
    \begin{adjustbox}{width=1\textwidth}
        \begin{tabular}{l|P{0.7cm}P{1.1cm}P{1.3cm}|P{0.7cm}P{1.1cm}P{1.3cm}|P{0.7cm}P{1.1cm}P{1.3cm}}
         &\multicolumn{3}{c|}{\textbf{Overall}} &\multicolumn{3}{c|}{\textbf{Overlap}}&\multicolumn{3}{c}{\textbf{Non-Overlap}}\\
         \textbf{Model} & \textbf{BLEU} & \textbf{PARENT} & \textbf{BLEURT} & \textbf{BLEU} & \textbf{PARENT} & \textbf{BLEURT} & \textbf{BLEU} & \textbf{PARENT} & \textbf{BLEURT}\\ [0.5ex]
         \hline
         M1 & 49.5 & \textbf{59.67} & 0.1370 & 55.0 & \textbf{63.12} & 0.2130 & 41.7 & \textbf{55.08} & 0.0362\\
        
         GM2 & 48.0 & 57.80 & 0.1530 & 53.0 & 60.77 & 0.2372 & 41.0 & 53.17 & 0.0413 \\
         GM3 & \textbf{49.9} & 57.80 & 0.1518 & \textbf{55.9} & 61.16 & 0.2334 & 41.3 & 53.33 & 0.0435 \\
         GM4 & 49.6 & 57.39 & \textbf{0.1635} & 54.6 & 60.94 & \textbf{0.2416} & \textbf{42.7} & 52.67 & \textbf{0.0598} \\
        \end{tabular}
    \end{adjustbox}       
    \lineacross{}
    % \vspace{0.1px}
    \caption{\textbf{Politics domain (754 samples).}}
    \label{tab:standard_metric_politics}
    \end{subtable}
    \caption[Standard automatic metric scores]{\textbf{Standard metric scores (BLEU, PARENT, BLEURT) for the four models}, on (a) the full validation set and (b) the Politics domain, split into overall, overlap, and non-overlap samples. M1 is the T5-base model fine-tuned by the author; GM2, GM3, and GM4 are the GEM T5-small, T5-base, and T5-large outputs. Best score in each column is in bold; higher is better.}
    \label{tab:standard_metrics}
    
\end{table*}

\begin{table*}[t!]
\small
    \centering
    \setlength{\arrayrulewidth}{0.5pt}
    \setlength\extrarowheight{3pt}
    \begin{subtable}{\textwidth}
    \centering
    \captionsetup{justification=centering}
    \lineacross{}
    \begin{adjustbox}{width=1\textwidth}
        \begin{tabular}{l|P{1cm}P{1.3cm}P{1.3cm}|P{1cm}P{1.3cm}P{1.3cm}|P{1cm}P{1.3cm}P{1.3cm}}
         &\multicolumn{3}{c|}{\textbf{Overall}} &\multicolumn{3}{c|}{\textbf{Overlap}}&\multicolumn{3}{c}{\textbf{Non-Overlap}}\\
         \textbf{Model} & \textbf{BERT-Score} & \textbf{METEOR} & \textbf{ROUGE2} & \textbf{BERT-Score} & \textbf{METEOR} & \textbf{ROUGE2} & \textbf{BERT-Score} & \textbf{METEOR} & \textbf{ROUGE2}\\ [0.5ex] 
         \hline        
         M1 & 0.9330 & 0.6145 & 0.4713 & \textbf{0.9418} & 0.6697 & 0.5398 & 0.9246 & 0.5611 & 0.405 \\
         GM2 & 0.9295 & 0.5972 & 0.4562 & 0.938 & 0.6488 & 0.5187 & 0.9212 & 0.5474 & 0.3956 \\
         GM3 & \textbf{0.9332} & \textbf{0.6189} & \textbf{0.4767} & 0.9415 & \textbf{0.6707} & \textbf{0.5433} & \textbf{0.9252} & \textbf{0.5688} & \textbf{0.4123} \\
         GM4 & 0.9318 & 0.6151 & 0.4674 & 0.9404 & 0.6689 & 0.5359 & 0.9234 & 0.5631 & 0.4012    
         \\
        \end{tabular}
    \end{adjustbox}
    \lineacross{}
    \caption{\textbf{Full validation set (7,700 samples).}}
    \label{tab:add_metric_overall}
    \end{subtable}

    % \label{tab:add_metric_overall}
    
    \vspace*{2mm}
    \begin{subtable}{\textwidth}
    \centering
    \captionsetup{justification=centering}
    \lineacross{}
    \begin{adjustbox}{width=1\textwidth}
        \begin{tabular}{l|P{1cm}P{1.3cm}P{1.3cm}|P{1cm}P{1.3cm}P{1.3cm}|P{1cm}P{1.3cm}P{1.3cm}}
         
         &\multicolumn{3}{c|}{\textbf{Overall}} &\multicolumn{3}{c|}{\textbf{Overlap}}&\multicolumn{3}{c}{\textbf{Non-Overlap}}\\
         \textbf{Model} & \textbf{BERT-Score} & \textbf{METEOR} & \textbf{ROUGE2} & \textbf{BERT-Score} & \textbf{METEOR} & \textbf{ROUGE2} & \textbf{BERT-Score} & \textbf{METEOR} & \textbf{ROUGE2}\\ [0.5ex] 
         \hline
        
         M1 & 0.9364 & 0.6295 & 0.4841 & 0.9434 & 0.6672 & 0.5269 & 0.9280 & 0.5793 & 0.4272 \\
         GM2 & 0.9361 & 0.6162 & 0.4669 & 0.9428 & 0.648 & 0.5055 & 0.9272 & 0.5739 & 0.4168 \\
         GM3 & \textbf{0.9372} & \textbf{0.6304} & \textbf{0.4858} & \textbf{0.9445} & \textbf{0.6704} & \textbf{0.5298} & 0.9275 & 0.5774 & \textbf{0.4276} \\
         
         GM4 & 0.9369 & 0.6293 & 0.4758 & 0.9435 & 0.6650 & 0.5135 & \textbf{0.9283} & \textbf{0.5820} & 0.4267
         \\
         
        \end{tabular}
    %}
    \end{adjustbox}
    
    \lineacross{}
    \caption{\textbf{Politics domain (754 samples).}}
\label{tab:add_metric_politics}
\end{subtable}
\caption[Additional automatic metric scores]{\textbf{Additional metric scores (BERTScore, METEOR, ROUGE-2) for the four models}, on (a) the full ToTTo validation set and (b) the \emph{Politics} domain, split into overall, overlap, and non-overlap samples. BERTScore is from \citet{DBLP:journals/corr/abs-1904-09675}; METEOR and ROUGE-2 are from the Hugging Face datasets library. Best score in each column is in bold; higher is better.}

    \label{tab:add_metrics}
\end{table*}

\section{Metric Based Evaluation} 
\label{sec:metric_eval}

The best practice for evaluation is to combine metrics from at least two different categories \citep{gehrmanncase}. This study scores the four model outputs with several metric types. \emph{\textbf{Lexical}} metrics such as BLEU \citep{papineni-etal-2002-bleu}, ROUGE-2 \citep{ganesan2015rouge}, and METEOR \citep{banerjee-lavie-2005-meteor} measure surface-level similarity through n-gram overlap with the reference; \emph{\textbf{semantic}} metrics compare output and reference by meaning: BERTScore \citep{DBLP:journals/corr/abs-1904-09675} uses contextual embeddings, and the learned metric BLEURT \citep{sellam-etal-2020-bleurt} is trained on human ratings to predict human judgements. The \emph{\textbf{input-based}} metric, PARENT \citep{https://doi.org/10.48550/arxiv.1906.01081}, designed for table-to-text, scores the output against both the reference and the input table.

\Cref{tab:standard_metrics} reports the three standard ToTTo leaderboard metrics, BLEU, PARENT, and BLEURT for the full validation set (7,700 samples) and the Politics domain (754 samples). This study also computes three additional metrics, BERTScore, METEOR, and ROUGE-2 (\Cref{tab:add_metrics}). On the full validation set, GM3 scores highest on BLEU, BLEURT, BERTScore, METEOR, and ROUGE-2, while M1 scores highest on PARENT. On the Politics domain overall, GM3 leads on BLEU, BERTScore, METEOR, and ROUGE-2, GM4 on BLEURT, and M1 on PARENT. Across the Politics subsets, GM3 leads on most metrics for the overlap samples and GM4 for the challenging non-overlap samples, while M1 leads on PARENT in both.

Metric-based evaluation reveals very little about the factual accuracy of these outputs. On the Politics domain, the four models score within a narrow range on every metric, and none of these metrics measure faithfulness to the input directly. The lexical and semantic metrics compare the output with the reference text, so an output that repeats part of the reference wording scores well even if it misstates a fact from the table. PARENT matches the output against the input table and the reference, but produces a single overall score based on n-gram overlap. As a result, the scores cannot show which facts are wrong or what kind of error occurs. The next section reports a manual error analysis of the Politics outputs across eight error categories, which uncovers the error patterns these scores do not capture.

% To identify which facts are wrong, and of what type, the next section reports a manual error analysis of the Politics outputs across eight error categories, which uncovers the errors these scores do not capture. 

% The scores for the Politics domain differ by subset: GM3 leads on the overlap samples, while GM4 leads on the challenging non-overlap samples. On the Politics domain overall, GM3 leads on BLEU, BERTScore, METEOR, and ROUGE-2, GM4 on BLEURT, and M1 on PARENT.

% \Cref{tab:standard_metric_politics} and \Cref{tab:add_metric_politics} shows the metric scores for the Politics domain (754 out of the 7,700 samples) in the validation set. The best scores slightly differ for this domain, where GM3: t5-base (benchmark model) scored well only for the overlap samples of BLEU, ROUGE2, BERTScore and METEOR. Whereas GM4: t5-large (benchmark model) has a better score for the non-overlap (challenging samples) for BLEU, BLEURT, BERTScore and METEOR. Our model M1: BLEU scored well for PARENT (both in overall and non-overlap samples).

% These scores do not provide complete guidance on the actual performance of the neural models and cannot measure factual accuracy. To verify the performance of the system, we carried out a manual error analysis by focusing on eight categories of errors for the \emph{Politics} domain (because this topic covers only 4\% of the ToTTo data which is easier to error annotate) as detailed in \cref{sec: human_eval}. 

\section{Results}
\label{sec:erroranalysis}

Following the annotation guidelines defined in \cref{sec:human_anno_protocol}, \Cref{tab:ch4_error_analysis} presents the results of the manual error analysis for all four models on a subset of 754 samples from the Politics domain of the ToTTo validation set.

\begin{table*}[ht]
    \small
    \centering
    \setlength{\arrayrulewidth}{0.5pt}
    \setlength\extrarowheight{4pt}
    %{\renewcommand{\arraystretch}{1.5}}
    %\lineacross{}
    \begin{subtable}{\textwidth}
    \centering

    \begin{adjustbox}{max width=\textwidth}
        
        \begin{tabular}{p{3.7cm} | c | c | c | c |c | c| c | c } 
        \hline
        \multirow{2}{*}{\textbf{Category}} &
        \multicolumn{2}{c|}{\textbf{M1}} &
        \multicolumn{2}{c|}{\textbf{GM2}} &
        \multicolumn{2}{c|}{\textbf{GM3}} &
        \multicolumn{2}{c}{\textbf{GM4}} \\ \cline{2-9}

         &
         \textbf{Count} & \textbf{\%} & 
         \textbf{Count} & \textbf{\%} &
         \textbf{Count} & \textbf{\%} &
         \textbf{Count} & \textbf{\%} \\ [0.5ex] 
         \hline
        \textbf{NO ERROR} & 346 & 46 & 355 & 47 & 371 & 49 & 387 & 51 \\
         \textbf{OMISSIONS} & 244 & 32 & 218 & 29 & 240 & 32 & 232 & 31 \\
         \textbf{META-DATA ISSUES* } & 46 & 6 & 43 & 6 & 40 & 5 & 37 & 5 \\
         \textbf{ERRORS ANNOTATED}  & 118 & 16 & 138 & 18 & 103 & 14 & 98 & 13 \\ [1ex]
         \hline
         \textbf{TOTAL SAMPLES} & 
         \multicolumn{2}{c|}{\textbf{754}} &
         \multicolumn{2}{c|}{\textbf{754}} &
         \multicolumn{2}{c|}{\textbf{754}} &
         \multicolumn{2}{c}{\textbf{754}} \\ [1ex]
         \hline
        \end{tabular}
    \end{adjustbox}
    %\lineacross{}
    \vspace{4px}
    \caption{\textbf{Sample-level counts}. Meta-data issues* arise either (i) when a required cell is not passed as input, or (ii) when irrelevant (non-highlighted) cells are passed as input for some complex table structures.}

    \label{tab:ch4_sentence_politics}
    \end{subtable}

    %\lineacross{}
    \vspace{5mm}

    \begin{subtable}{\textwidth}
    \centering
    
    \begin{adjustbox}{max width=\textwidth}

        \begin{tabular}{p{3.4cm} | c | c | c | c }
        \hline
          \textbf{Category} & \textbf{M1} & \textbf{GM2} & \textbf{GM3} & \textbf{GM4} \\ [0.5ex] 
         \hline
        \textbf{WORD} & 63 & 74 & 49 & 47 \\
         \textbf{NAME} & 14 & 23 & 24 & 10 \\
         \textbf{DATE-DIMENSION} & 12 & 15 & 9 & 0 \\
         \textbf{NUMBER} & 10 & 7 & 12 & 10 \\
         \textbf{OTHER} & 10 & 11 & 6 & 6 \\
         \textbf{CONTEXT} & 8 & 10 & 3 & 5 \\
         \textbf{NOT-CHECKABLE} & 2 & 3 & 2 & 3 \\
         \textbf{NON-ENGLISH} & 20 & 19 & 19 & 22 \\ [1ex]
         \hline
         \textbf{TOTAL ERRORS} & \textbf{139} & \textbf{162} & \textbf{124} & \textbf{103}\\ [1ex] 
         \hline
        \end{tabular}
    \end{adjustbox}    
    \caption{\textbf{Individual error counts by category}, from the \emph{Errors Annotated} row of \Cref{tab:ch4_sentence_politics}. A single sample can contain more than one error, so the total error count here exceeds the number of error-annotated samples in \Cref{tab:ch4_sentence_politics}.}
    %\lineacross{}
    % \vspace{4px}
    % \caption{Individual Error Annotation Count based on the \emph{Errors Annotated} category taken from \cref{tab:sentence_politics}.
    % This table has the count of individual errors annotated from the samples. Hence, the total error count is higher in this table than \cref{tab:sentence_politics} (since each sample/sentence can contain multiple errors).}
    
    \label{tab:ch4_errors_annotated}
    \end{subtable}
    \caption[Manual error analysis of four model outputs on ToTTo Politics]{\textbf{Manual error analysis of four model outputs on the \emph{Politics} domain of ToTTo (754 samples each).} M1 is the fine-tuned t5-base model; GM2, GM3, and GM4 are the GEM benchmark t5-small, t5-base, and t5-large outputs.}
    \label{tab:ch4_error_analysis}
\end{table*}
\Cref{tab:ch4_sentence_politics} shows the sample-level counts:
\begin{itemize}
    \item \textbf{NO ERROR}: Between 46\% and 51\% of the outputs contain no factual errors across the four models.
    \item \textbf{OMISSIONS}: Omissions occur in 29\% to 32\% of the outputs. Initial observations suggest that, in simpler tables, these outputs most often omit information from the section title and sometimes from the page title. In longer tables with several entities, they also omit some of the highlighted cell values. This analysis does not further examine these outputs in \Cref{tab:ch4_errors_annotated}, as this thesis excludes omissions from the error annotation due to the difficulty of applying reliable annotation criteria to omissions. When an output contains both an omission and a factual error, the analysis prioritises the factual error and counts the output only under the \emph{Errors Annotated} category.
    \item \textbf{META-DATA ISSUES}: The initial analysis identified input-related metadata issues in 5\% to 6\% of the samples. In some cases, the highlighted cells did not match the reference; in others the input included irrelevant cells. The analysis excludes these samples from the individual error annotations in \Cref{tab:ch4_errors_annotated}. \Cref{chap:input_problems} examines these cases in more detail and refines their classification as part of the input-quality analysis.
    \item \textbf{ERRORS ANNOTATED}: Between 13\% and 18\% of the outputs contain factual errors that fall within the eight error categories shown in \Cref{tab:ch4_errors_annotated}. These errors form the main focus of the analysis in this study.
\end{itemize}

\Cref{tab:ch4_errors_annotated} identifies eight error categories across the four models, which the following subsections examine in detail with examples. For readability, each annotated error span is marked with the superscript corresponding to its error category, for example, W for WORD, N for NAME, U for NUMBER, and so on. Correct tokens in the reference text or in an error-free generated output are marked with the superscript R (e.g., \markerrcorrect{right-token}) and shown in green.
% (example, {green}{\textbf{right-token}}}) in the example annotations (i.e., in \cref{sec:results} and \Cref{append: eg_annotate}).}. 

\subsection{WORD errors}
WORD errors remain the dominant error category for all four models, with 74 errors in GM2 and 63 in M1, compared with 49 in GM3 and 47 in GM4. These errors can be classified into three sub-groups, which are presented below:

\begin{itemize}
    \item \textbf{Verb errors}, such as `\textit{defeated}' for `\textit{succeeded}', `\textit{won}' for `\textit{lost}', `\textit{elected}' for `\textit{contested}', and `\textit{appointed}' for `\textit{nominated}',among others. 
    \item \textbf{Preposition errors}, involving words such as `\textit{from}', `\textit{with}', `\textit{by}', `\textit{to}', `\textit{until}' among others.
    \item \textbf{Politics-specific word errors}, such as interpreting \textit{swing}, which represents the change in vote percentage from a previous election, as the candidate's actual vote percentage.
\end{itemize}

\begin{figure*}[htb]
    \centering
    % \small
    \lineacross{}
    % \vspace{-4px}
    \captionsetup[subtable]{font=normalsize}

    \begin{subtable}[t]{0.56\textwidth}
        % \vspace{1pt}
        \vspace*{-6pt}
        \raggedright
        % \textbf{(a) Input table with highlighted cells and metadata}
        % \label{tab:word_one_a}
        \vspace{3pt}

        \textbf{Page Title:} List of heads of state of Trinidad and Tobago\\
        \textbf{Section Title:} President of Trinidad and Tobago

        \vspace{3pt}
        \definecolor{yellow}{rgb}{1,1,0.5}

        \begin{tabularx}{\linewidth}{
            @{}c |
            >{\raggedright\arraybackslash}p{2.6cm} |
            >{\raggedright\arraybackslash}p{1.15cm} |
            >{\raggedright\arraybackslash}p{1.15cm} |
            >{\raggedright\arraybackslash}p{1.1cm}
            @{}
        }
        \hline
        \textbf{No} &
        \textbf{President (Birth--Death)} &
        \textbf{Took Office} &
        \textbf{Left Office} &
        \textbf{Elected} \\
        \hline
            2 & \cellcolor{yellow} Noor Hassanali (1918 -- 2006) & 20 March 1987 & 17 March 1997 & \cellcolor{yellow}1987, 1992\\
            \hline
        \end{tabularx}
    \end{subtable}
    \hfill
    \begin{subtable}[t]{0.40\textwidth}
        \vspace{0pt}
        \raggedright
        % \textbf{(b) Generated output and reference}
        % \label{tab:word_one_b}
        % \vspace{3pt}

            % \newline
            \textbf{Generated output and reference}
            \vspace{6pt}

            \textbf{M1, GM2, GM3, and GM4:} 
            Noor Hassanali (1918 -- 2006) was the President of Trinidad and Tobago \markerrword{from} 1987 \markerrword{to} 1992. \\
            \vspace{2pt}
            % \textbf{Possible correction:} \markerrword{from} -- in ; \markerrword{to} -- and in \\
            %\textbf{M1: BERTScore prediction:}
            %In 1984, Robert Tickner (Labor) was the \markerrcorrect{Member of the Australian House of Representatives} for Hughes, NSW, succeeding Les Johnson.\\
            \vspace{2pt}
            \textbf{Reference:}
            Noor Hassanali was \markerrcorrect{re-elected} as the president in 1992.\\ 
        \end{subtable}

    \vspace{3pt}
    \lineacross{}
    % \captionsetup[subtable]{font=normalsize}
    \captionsetup{justification=centering}
    \caption[WORD error: example one]{\textbf{Example of the same WORD error observed across all four models.}}
    \label{tab:ch4_word_error_one}
\end{figure*}

In \Cref{tab:ch4_word_error_one}, the WORD errors \textit{`from'} and \textit{`to'} arise because the table places both years (1987 and 1992) in a single field. These values indicate that the same person was elected in 1987 and re-elected in 1992, rather than marking the start and end of a time period. However, the header `\textit{Elected}' does not explicitly distinguish the two values as separate election terms. This lack of an explicit structural cue may make the intended relation between the years less clear to the model. The cell is also non-atomic, i.e., a single field contains more than one value. This analysis relates such cases to First Normal Form (1NF), which requires each field to contain a single atomic value. Non-atomic values in highlighted cells were a recurring pattern in this analysis, as discussed further in \Cref{sec:ch4_discussion}. In addition, the input does not explicitly provide the semantic relation to generate `\textit{re-elected}', which appears in the reference.

\begin{figure*}[t]
    \centering
    \lineacross{}
    \captionsetup[subtable]{font=normalsize}

    \begin{subtable}[t]{0.56\textwidth}
        \raggedright
        % \textbf{Input table with highlighted cells and metadata}
        % \label{tab:word_two_a}

        \textbf{Page Title:} List of Japanese prime ministers by longevity\\
        \textbf{Section Title:} Longevity of Japanese prime ministers

        \vspace{4pt}
        \definecolor{yellow}{rgb}{1,1,0.5}

        \begin{tabularx}{\linewidth}{
            @{}c |
            >{\raggedright\arraybackslash}p{1.5cm} |
            >{\raggedright\arraybackslash}p{1.7cm} |
            >{\raggedright\arraybackslash}p{1.5cm} |
            >{\raggedright\arraybackslash}p{1.35cm}
            @{}
        }
        \hline
        \textbf{No} & 
        \textbf{Prime Minister} & 
        \textbf{Total time in Office} & 
        \textbf{Date of Death} & 
        \textbf{Lifespan}\\
        \hline
        3 & \cellcolor{yellow} Sanetomi Sanjō & 
        60 days 
        & 28 Feb 1891 
        & \cellcolor{yellow} 53 years, 352 days\\
        \hline
        \end{tabularx}
    \end{subtable}
    \hfill
    \begin{subtable}[t]{0.40\textwidth}
        \raggedright
        \textbf{Generated output and reference}
        % \label{tab:word_t wo_b}
        \vspace{3pt}

            \textbf{M1:} 
            \markerrnoneng{Sanj Sanetomi} was the \markerrword{longest-lived} prime minister in Japan at 53 years, 352 days.\\
            \vspace{3pt}
            \textbf{Reference:}
            The \markerrcorrect{shortest-lived} Prime Minister was {\color{green}\textbf{Sanetomi Sanjō}}, who died at the age of 53 years and 352 days. \\ 
        
        % \end{tabularx}

        %\label{tab:word_two_b}
     \end{subtable}
    % \vspace{5pt}
    \lineacross{}
    % \captionsetup{justification=centering}
    \caption[WORD error: example two]{\textbf{Input table with highlighted cells, generated output, and reference.} It shows the same WORD error observed across all four models.}

    \label{tab:ch4_word_error_two}
\end{figure*}

In \Cref{tab:ch4_word_error_two}, all four models also produced the WORD error, `\textit{longest-lived}'. The distinction between \textit{longest-lived} and the correct term \textit{shortest-lived} requires reasoning beyond the highlighted cells. The highlighted input includes only the prime minister and lifespan, while other useful information in the table, such as the total time in office (60 days) is not highlighted. This makes \textit{shortest-lived} difficult to generate. The input metadata provides the term `longevity' in the section title, which may have led all four models to generalise it to `\textit{longest-lived}'. The output also contains the NON-ENGLISH error \textit{Sanj Sanetomi}, which occurs consistently across all four T5-based models. This error does not occur in the BART outputs in \Cref{chap:input_problems}, suggesting that it may be related to differences in tokenisation or model vocabulary.

\begin{figure*}[t]
    \centering
    \lineacross{}

    \raggedright{
        \textbf{Page Title:} Dan Maffei\\
        \textbf{Section Title:} Electoral history
    \par}

    % \vspace{2pt}
    \definecolor{yellow}{rgb}{1,1,0.5}

    \begin{flushleft}
    \begin{tabular}{
        @{}
        p{1.7cm}|
        p{3.3cm}|
        p{1.3cm}|
        p{0.7cm}|
        p{0.9cm}
        @{}
    }
        \hline
        \textbf{Party} &
        \textbf{Candidate} &
        \textbf{Votes} &
        \textbf{\%} &
        \textbf{\textpm} \\
        \hline
        
        \cellcolor{yellow}Republican & \cellcolor{yellow}Ann Marie Buerkle &  \cellcolor{yellow}104,374 & 50.2 & +8.0\\
        \hline
        Democratic & \cellcolor{yellow}Dan Maffei & \cellcolor{yellow}103,807 & 49.8 & -4.7\\
        \hline
       \multicolumn{2}{l|}{\textbf{Majority}} & \cellcolor{yellow} 567 & 0.4 & -10.4\\
       \hline
       \multicolumn{2}{l|}{\textbf{Turnout}} & \cellcolor{yellow} 208,181 & 100 & +23.4 \\
       \hline
 \end{tabular}
    \end{flushleft}
        % \vspace{3pt}
        \begin{minipage}{0.96\textwidth}
        % \raggedright
        \vspace{1pt}
        \textbf{Generated outputs and reference}

        \vspace{3pt}
        % \textbf{M1:}
            % Maffei \markerrword{defeated} Republican Ann Marie Buerkle by a margin of 567 votes \markerrword{or} 208,181 votes.
            
            % \vspace{1pt}
            \textbf{GM3:}
            Maffei \markerrword{defeated} Republican Ann Marie Buerkle by a margin of 567 votes, a \markerrword{difference} of 208,181 votes.
            
            \vspace{1pt}
            \textbf{GM4:}
            Maffei \markerrcorrect{lost to} Republican Ann Marie Buerkle by a 567-vote margin with 103,807 votes \markerrcorrect{out of} 208,181 votes \markerrcorrect{cast}.
            
            \vspace{1pt}
            
            \textbf{Reference:}
            {\color{green}\textbf{Republican Ann Marie Buerkle defeated Maffei}} with a 567-vote majority {\color{green} \textbf{of over 200,000 ballots cast}}.
            
          \end{minipage}

    \vspace{3pt}
    \lineacross{}

    % \captionsetup{justification=centering}
    \caption[WORD error: example three]{\textbf{Example of WORD errors observed in three of the four models.} GM4 does not make this error.}
    \label{tab:ch4_word_error_three}
\end{figure*}

In \Cref{tab:ch4_word_error_three}, all models except GM4 failed to generate the correct winner and loser relation from vote counts. GM3 incorrectly states that Maffei \textit{defeated} Buerkle and also uses \textit{difference} to describe the turnout value of 208,181. The highlighted input provides the vote counts for both candidates and the majority, but does not explicitly state which candidate won. This requires the models to perform arithmetic operations on the vote counts, a type of numerical reasoning that neural generation models can struggle with, as discussed in \Cref{subsec:input_motivation}. GM4 succeeds in this example: it generates \textit{lost to} and correctly relates the numerical values to the election outcome. One possible reason is that the GEM t5-large model may benefit from its larger number of parameters and the knowledge learned during pre-training for this reasoning, although this study cannot confirm this possibility.

\subsection{NAME errors} 
As presented in \Cref{tab:ch4_errors_annotated}, NAME errors are slightly more frequent in the Benchmark models (GM2 and GM3) than in M1.
\begin{figure*}[t]
    \centering
    \lineacross{}

    \begin{minipage}[t]{0.54\textwidth}
        \vspace{0pt}
        \raggedright
        % \textbf{Input table with highlighted cells and metadata}

        \textbf{Page Title:} Members of the Australian House of Representatives\\
        \textbf{Section Title:} None

        \vspace{6pt}
        \definecolor{yellow}{rgb}{1,1,0.5}

        \begin{tabularx}{\linewidth}{
            @{}
            >{\raggedright\arraybackslash}p{1.4cm}|
            >{\raggedright\arraybackslash}p{0.9cm}|
            >{\raggedright\arraybackslash}p{1.5cm}|
            >{\raggedright\arraybackslash}p{0.75cm}|
            >{\raggedright\arraybackslash}X
            @{}
        }
            \hline
            \textbf{Member} & \textbf{Party} & \textbf{Electorate} & \textbf{State} & \textbf{Term in Office}\\
            \hline
            \cellcolor{yellow}Hon Les Johnson & \cellcolor{yellow} Labor & \cellcolor{yellow} Hughes & \cellcolor{yellow}NSW & \cellcolor{yellow}1955--1966, 1969--1984\\
            \hline
            \cellcolor{yellow} Robert Tickner & \cellcolor{yellow} Labor & \cellcolor{yellow} Hughes & \cellcolor{yellow}NSW & \cellcolor{yellow}1984--1996\\
            \hline
        \end{tabularx}
        \end{minipage}
    \hfill
    \begin{minipage}[t]{0.42\textwidth}
        % \vspace{0pt}
        \raggedright
        % \textbf{Generated output and reference}
        \vspace{2pt}
        \textbf{GM3:}
            Hughes Labor \markerrname{MHA} Les Johnson served until 1984 and Robert Tickner served from 1984 to 1996.\\
            %\vspace*{1mm} \\
            \vspace{1pt}
            %\textbf{M1: BERTScore prediction:}
            %In 1984, Robert Tickner (Labor) was the \markerrcorrect{Member of the Australian House of Representatives} for Hughes, NSW, succeeding Les Johnson.\\
            %\vspace*{1mm}
            %\vspace*{1mm}\\
            \textbf{Reference:}
            The Labor member for Hughes (NSW), Les Johnson in 1984 was replaced by Labor candidate Robert Tickner as \markerrcorrect{Member of the Australian House of Representatives}.\\ 
        \end{minipage}

    \vspace{3pt}
    \lineacross{}

    \captionsetup{justification=centering}
    \caption[NAME error: example one]{\textbf{Example of a NAME error observed in three of the four models.}}
    \label{tab:ch4_name_error_one}
\end{figure*}

 In \Cref{tab:ch4_name_error_one}, three of the four models produce the same NAME error, \textit{MHA}. The input mentions Les Johnson and Robert Tickner as members of the Australian House of Representatives, but M1, GM2, and GM3 generate \textit{MHA}, which refers to \textit{Member of the House of Assembly}. Although the correct title is available in the metadata, these three models replace it with an incorrect political entity, which is classified as a NAME error.

\begin{figure*}[t]
    \centering
    \lineacross{}
    \captionsetup[subtable]{font=normalsize}

    \begin{subtable}[t]{0.53\textwidth}
        % \vspace{0pt}
        \raggedright
        % \caption{\textbf{Input table with highlighted cells and metadata}}
        \label{tab:name_two_a}

        \textbf{Page Title:} Canterbury, New Zealand\\
        \textbf{Section Title:} None

        \vspace{3pt}
        \definecolor{yellow}{rgb}{1,1,0.5}

        \begin{tabularx}{\linewidth}{
            @{}
            >{\raggedright\arraybackslash}p{1.55cm}|
            >{\raggedright\arraybackslash}p{1.7cm}|
            >{\raggedright\arraybackslash}p{2.0cm}|
            >{\raggedright\arraybackslash}X
            @{}
        }
        \hline
        \multicolumn{4}{@{}l}{\textbf{Members of Parliament for Canterbury}} \\
        \hline

        \textbf{Electorate} &
        \textbf{Established} &
        \textbf{MP} &
        \textbf{Party} \\
        \hline
        
            \cellcolor{yellow}Rangitata & 2008 & Andrew Falloon & \cellcolor{yellow}National\\
            \hline
            \cellcolor{yellow}Selwyn & 2008 & \cellcolor{yellow}Amy Adams & \cellcolor{yellow}National\\
            \hline
            \cellcolor{yellow}Waitaki & 2008 & \cellcolor{yellow}Jacqui Dean & National\\
            \hline
        \end{tabularx}
 \end{subtable}
    \hfill
    \begin{subtable}[t]{0.45\textwidth}
        \vspace{0pt}
        \raggedright
        % \textbf{Generated outputs and reference}
        % \label{tab:name_two_b}
        \vspace{3pt}
            \textbf{M1:}
            The National MPs for Canterbury are Amy Adams for Selwyn and Jacqui Dean for Waitaki and \markerrname{Rangitata}.
    
            % \vspace{2pt}

            % \textbf{GM2:}
            % The National Party has represented Rangitata, Selwyn, \markerrname{Amy Adams}, Waitaki and \markerrname{Jacqui Dean}.
            
            \vspace{2pt}
            \textbf{GM4:}
            National's \markerrcorrect{Amy Adams of Selwyn} and \markerrcorrect{Jacqui Dean of Waitaki} were the MPs for Canterbury.
            \vspace{2pt}
            
            \textbf{Reference:}
            Rangitata and Selwyn are held by National MP's where \markerrcorrect{Selwyn is represented by Amy Adams} while \markerrcorrect{Waitaki is represented by Jacqui Dean}.\\ 

             \end{subtable}

    \vspace{3pt}
    \lineacross{}

    \captionsetup{justification=centering}
    \caption[NAME error: example two]{\textbf{Example of NAME errors observed in three of the four models.}}
    \label{tab:ch4_name_error_two}
\end{figure*}
\Cref{tab:ch4_name_error_two} shows another NAME error pattern when the highlighted input contains multiple MP and electorate names. The highlighted cells associate Amy Adams with Selwyn and Jacqui Dean with Waitaki. M1 preserves these two associations but also includes incorrect electorate \textit{Rangitata} in the output. One possible reason is that Andrew Fallon, the MP for Rangitata, is not highlighted and is not passed as part of the input. Other two models (GM2, and GM3) also produce similar NAME errors. However, GM4 (t5-large) preserves the correct MP--electorate associations in its output. 

% This example shows that NAME errors can arise when the model has the named entities in inputs containing multiple names.

\subsection{NUMBER errors}

% where \textit{`number (or \%) of seats'} versus \textit{`number (or \%) of votes'} got swapped in the prediction as shown in \Cref{tab:ch4_num_error_one}. For other cases, the \Cref{tab:ch4_num_error_two} and \Cref{tab:ch4_num_error_three} show NUMBER hallucinations, where the two GeM benchmark models tried to hallucinate and compute the incorrect margin of votes even when the input table data did not explicitly pass this value. 

\begin{figure*}[h!]
    \centering
    \lineacross{}

    \begin{minipage}[t]{0.56\textwidth}
        \vspace{0pt}
        \raggedright
        % \textbf{Input table with highlighted cells and metadata}

        \textbf{Page Title:} 1901 Bulgarian parliamentary election\\
        \textbf{Section Title:} Results

        \vspace{3pt}
        \definecolor{yellow}{rgb}{1,1,0.5}

        \begin{tabularx}{\linewidth}{
            @{}
            >{\raggedright\arraybackslash}X|
            >{\raggedright\arraybackslash}p{1.05cm}|
            >{\raggedright\arraybackslash}p{0.65cm}|
            >{\raggedright\arraybackslash}p{0.75cm}|
            >{\raggedright\arraybackslash}p{0.65cm}
            @{}
        }
        \hline
        \textbf{Party} &
        \textbf{Votes} &
        \textbf{\%} &
        \textbf{Seats} &
        \textbf{\textpm} \\
        \hline
            People's Party & 66,910 & 22.8 & 29 & +27\\
            \hline
            People's Liberal Party & 65,680 & 22.4 & 24 & +5\\
            \hline
            \cellcolor{yellow}Progressive Liberal Party & \cellcolor{yellow}58,860 & \cellcolor{yellow}20.1 & \cellcolor{yellow}40 & +32\\
            \hline
            Total & 344,787 & 100 & \cellcolor{yellow}164 & -5\\
            \hline
         \end{tabularx}
    \end{minipage}
    \hfill
    \begin{minipage}[t]{0.40\textwidth}
        % \vspace{0pt}
        \raggedright
        % \textbf{Generated output and reference}
        % \vspace{1pt}

            \textbf{GM3:}
            The result was a victory for the Progressive Liberal Party, which won \markerrnumber{58,860} of the 164 seats.\\
            \vspace{3pt}
            %\textbf{M3: ROUGE prediction:}
            %The result was a victory for the Progressive Liberal Party, which won \markerrcorrect{40} of the 164 seats.\\
            %\vspace*{1mm}
            \textbf{Reference:}
            Despite receiving the third highest number of votes, the Progressive Liberal Party emerged as the largest party in the 1901 Bulgarian parliamentary election with \markerrcorrect{40} of the 164 seats.\\
        \end{minipage}

    \vspace{3pt}
    \lineacross{}

    \captionsetup{justification=centering}
    \caption[NUMBER error: example one]{\textbf{Example of a NUMBER error observed across all four models.}}
    \label{tab:ch4_num_error_one}
\end{figure*}
\textbf{NUMBER} is also a common error made by all models. In \Cref{tab:ch4_num_error_one}, the models incorrectly relate the number of votes to the number of seats. For example, GM3 states that the Progressive Liberal Party won \textit{58,860 of the 164 seats}; however, 58,860 is the party's vote count, while 40 is its number of seats. One possible reason is that the highlighted input provides the party's 58,860 votes and the total of 164 seats, but does not provide the total number of votes. Without the total-vote details, the model may have incorrectly combined 58,860 with 164 and generated \textit{58,860 of the 164 seats} without performing the required numerical reasoning.

\begin{figure*}[t]
    \centering
    \lineacross{}

    \raggedright{
        \textbf{Page Title:} 2010 Wellington City mayoral election\\
        \textbf{Section Title:} Result
   \par}

    \vspace{2pt}
    \definecolor{yellow}{rgb}{1,1,0.5}

    \begin{tabularx}{0.96\textwidth}{
        @{}
        >{\raggedright\arraybackslash}p{5cm}|
        >{\centering\arraybackslash}p{1.4cm}|
        >{\centering\arraybackslash}p{1.4cm}|
        >{\centering\arraybackslash}p{1.4cm}|
        >{\raggedright\arraybackslash}p{1.4cm}|
        >{\raggedright\arraybackslash}p{1.4cm}
        @{}
    }
        \hline
        \multicolumn{6}{@{}l}{
            \textbf{2010 Wellington City mayoral election}
        } \\
        \hline

 \textbf{Candidate} & \textbf{Count-1} & \textbf{Count-2} & \textbf{Count-3} & \textbf{Count-4} & \textbf{Count-5}\\
        \hline
        \cellcolor{yellow}Celia Wade-Brown & 18,560 & 18,675 & 19,002 & 21,422 & \cellcolor{yellow}24,881 \\
        \hline
        Kerry Prendergast (incumbent) & 21,809 & 21,863 & 22,021 & 22,899 & \cellcolor{yellow}24,705\\
        \hline
        % Jack Yan & 5,817 & 5,924 & 6,144 & 7,426 & 0 (No count)\\
        % \hline
        
        % Jack Yan & 5,817 & 5,924 & 6,144 & 7,426 & 0 (No count)\\
        % \hline

        \end{tabularx}
       
     %  \label{tab:word_three_a}
 \vspace{2pt}

    \begin{minipage}{0.96\textwidth}
        \raggedright
        \textbf{Generated outputs and reference}

        \textbf{GM3:}
            Wade-Brown won the 2010 Wellington City mayoral election by a margin of \markerrnumber{1,354} votes. 
            \vspace{3pt}

            % \textbf{GM4:}
            % Wade-Brown was elected mayor with \markerrnumber{24,705} votes \markerrother{over a third of a second}. 
            % \vspace{3pt}

            % \textbf{M1:}
            % Wade-Brown received 24,881 votes \markerrword{out of} 24,705 in the 2010 Wellington City mayoral election.
            % \vspace{3pt}
            
            \textbf{Reference:}
            Celia Wade-Brown won the 2010 Wellington City mayoral election in the final round of the vote count by \markerrcorrect{24,881 to 24,705}.

     \end{minipage}
      \vspace{3pt}
    \lineacross{}

    \captionsetup{justification=centering}
    \caption[NUMBER error: example two]{\textbf{Example of NUMBER error observed in GM3.}}
    \label{tab:ch4_num_error_two}
\end{figure*}

In \Cref{tab:ch4_num_error_two}, the models make NUMBER errors when they need to compare vote counts across multiple rounds. GM3 generates an unsupported margin of \textit{1,354} votes, while the other three models also produced similar NUMBER and/or WORD errors. The highlighted input provides only the Count-5 values for the two candidates and one candidate name. Without including the preceding count values from other columns and the other candidate name, the models do not have sufficient context to interpret these numbers correctly. These additional column values could provide clearer cues for reasoning over the Count-5 result.

\begin{figure*}[h!]
    \centering
    \lineacross{}

    % \textbf{Input table with highlighted cells and metadata}

    \raggedright{
    \textbf{Page Title:} 2016 United States presidential election in Michigan\\
    \textbf{Section Title:} Results
   \par}

    \vspace{2pt}
    \definecolor{yellow}{rgb}{1,1,0.5}

    \begin{tabularx}{0.96\textwidth}{
        @{}
        >{\raggedright\arraybackslash}p{2.0cm}|
        >{\raggedright\arraybackslash}p{3.1cm}|
        >{\raggedright\arraybackslash}p{1.8cm}|
        >{\raggedright\arraybackslash}p{1.6cm}|
        >{\raggedright\arraybackslash}p{1.1cm}|
        >{\raggedright\arraybackslash}X
        @{}
    }
        \hline
        \multicolumn{6}{@{}l}{
            \textbf{2016 United States presidential election in Michigan}
        }\\
        \hline
        \textbf{Party} & \textbf{Candidate} & \textbf{Running mate} & \textbf{Votes} & \textbf{\%} & \textbf{Electoral votes}\\
        \hline
        Republican & \cellcolor{yellow}Donald Trump & Mike Pence & 2,279,543 & \cellcolor{yellow}47.50\% & 16 \\
        \hline
        Democratic & \cellcolor{yellow}Hillary Clinton & Tim Kaine & 2,268,839 & \cellcolor{yellow}47.27\% & 0 \\
        \hline
        \end{tabularx}
    % \end{minipage}
    \vspace{2pt}

    \begin{minipage}{0.96\textwidth}
        \raggedright
        \textbf{Generated outputs and reference}

        \vspace{3pt}
            
            \textbf{GM3:}
            Donald Trump won the 2016 United States presidential election in Michigan with 47.50\% of the vote to Hillary Clinton's 47.27\%, a margin of \markerrnumber{2.94\%}. 

            \vspace{3pt}
            
             \textbf{GM4:}
            Trump won the state of Michigan with 47.50\% of the vote to Clinton's 47.27\%, a margin of \markerrnumber{17.13\%}. 
                    
            \vspace{3pt}
             \textbf{M1:}
            In the 2016 United States presidential election in Michigan, Trump took 47.50 percent of the vote over Hillary Clinton's \markerrcorrect{47.27\%}. \\
            \vspace{3pt}
            \textbf{Reference:}
            The 2016 United States presidential election in Michigan was won by Donald Trump with 47.50\% of the total votes over Hillary Clinton's \markerrcorrect{47.27\%}.\\ 

        \end{minipage}

    \vspace{3pt}
    \lineacross{}

    \captionsetup{justification=centering}
    \caption[NUMBER error: example three]{\textbf{Example of NUMBER errors observed in two GEM models.}}
    \label{tab:ch4_num_error_three}
\end{figure*}

    % \caption{NUMBER error made by two benchmark models}

In \Cref{tab:ch4_num_error_three}, GM3 and GM4 generate incorrect percentage margins of 2.94\% and 17.13\% respectively. The input provides Donald Trump with 47.50\% of the vote and Hillary Clinton with 47.27\%, but does not provide a margin value. The correct difference between the two vote percentages is only 0.23\%. This type of unsupported margin calculation occurs repeatedly in the GEM Benchmark models, where the models attempt to derive a numerical relation that the input does not state explicitly. M1 avoids this NUMBER error and uses the two percentages directly in its output.

\begin{figure*}[h!]
    \centering
    \lineacross{}

    \raggedright{
        \textbf{Page Title:} 67th United States Congress\\
        \textbf{Section Title:} Senate
    \par}

    \vspace{2pt}
    \definecolor{yellow}{rgb}{1,1,0.5}

    \begin{tabularx}{0.96\textwidth}{
        @{}
        >{\raggedright\arraybackslash}p{2.0cm}|
        >{\raggedright\arraybackslash}X|
        >{\raggedright\arraybackslash}p{2.0cm}|
        >{\raggedright\arraybackslash}p{3.5cm}
        @{}
    }
            \hline
            \textbf{Senator} & \textbf{Reason for Vacancy} & \textbf{Successor} & \textbf{Date of Successor's Installation}\\
            \hline
            \cellcolor{yellow}Philander C. Knox (R) & \cellcolor{yellow}Died October 12, 1921. Successor was appointed. & \cellcolor{yellow}William E. Crow (R) & \cellcolor{yellow}October 24, 1921\\
            \hline
            \cellcolor{yellow}William E. Crow (R) & \cellcolor{yellow}Died August 2, 1922. Successor was appointed and subsequently elected. & \cellcolor{yellow}David A. Reed (R) & \cellcolor{yellow}August 8, 1922\\
            \hline
    \end{tabularx}

    \vspace{2pt}

    \begin{minipage}{0.96\textwidth}
        \raggedright
        \textbf{Generated output}

        \vspace{3pt}

            \textbf{M1:} 
            Philander C. Knox (R) served as senator until October 12, 1921 which was later served by William E. Crow, Jr. from October 24, \markerrdate{1922} to August 2, \markerrdate{1923} and later succeeded by David A. Reed, R, from August 8, \markerrdate{1932}. 
            %\textbf{GM6: t5-base prediction:} 
            %Philander C. Knox (R) served as Senate until October 12, 1921 which was later served by William E. Crow (R) from \markerrcorrect{October 24, 1921} until \markerrcorrect{August 2, 1922} and later by David A. Reed (R) from \markerrcorrect{August 8, 1922}.
            % \vspace*{0.05mm}

             \vspace{3pt}
             
            % \textbf{Reference:} 
            % Philander C. Knox (R) served until October 12, 1921 and William E. Crow (R) served from \markerrcorrect{October 24, 1921} until August 2, \markerrcorrect{1922}, after whom David A. Reed (R) served from August 8, \markerrcorrect{1922}.
            
\end{minipage}

    \vspace{4pt}
    \lineacross{}

    % \captionsetup{justification=centering}
    \caption[DATE-DIMENSION error example]{\textbf{Example of DATE-DIMENSION errors observed in M1.} Reference output is not shown here for readability.}
    \label{tab:ch4_date_error_one}
\end{figure*}

\subsection{DATE-DIMENSION errors}
This error type is more common in M1 and GM2. In \Cref{tab:ch4_date_error_one}, M1 generates incorrect years for all three dates, even though the highlighted input gives the correct dates, October 24, 1921, August 2, 1922, and August 8, 1922. M1 changes the years to 1922, 1923, and 1932. None of the three GEM Benchmark models produce DATE-DIMENSION errors in this example.

\subsection{OTHER, CONTEXT, NOT-CHECKABLE, and NON-ENGLISH errors}

The remaining error categories occur less frequently across the four models. \Cref{tab:ch4_other_error_one} shows an OTHER error together with a WORD error. M1 generates the uninterpretable span \textit{GSSSDULSVDHSS}, which does not correspond to any entity or relation in the input and is classified as OTHER. GM3 and GM4 instead generate the WORD error \textit{won}, whereas the reference describes the party as participating in a coalition.

\begin{figure*}[t]
    \centering
    \lineacross{}

    \raggedright{
        \textbf{Page Title:} Liberal Democratic Party (Serbia)\\
        \textbf{Section Title:} Parliamentary elections
    \par}

    \vspace{2pt}
    \definecolor{yellow}{rgb}{1,1,0.5}

    \begin{tabularx}{0.96\textwidth}{
        @{}
        >{\raggedright\arraybackslash}p{0.7cm}|
        >{\raggedright\arraybackslash}p{2.2cm}|
        >{\raggedright\arraybackslash}p{3.0cm}|
        >{\raggedright\arraybackslash}p{1.6cm}|
        >{\raggedright\arraybackslash}p{2.0cm}|
        >{\raggedright\arraybackslash}X
        @{}
    }
        \hline
        \textbf{Year} & \textbf{Popular vote} & \textbf{\% of popular vote} & \textbf{\# of seats} & \textbf{Seat change} & \textbf{Coalitions}\\
        \hline
        \cellcolor{yellow}2007 & 214,262 & 5.31\% & 6 / 250 & 6 & \cellcolor{yellow}With GSS-SDU-LSV-DHSS \\
        \hline

  \end{tabularx}

    \vspace{2pt}

    \begin{minipage}{0.96\textwidth}
        \raggedright
        \textbf{Generated outputs and reference}

        \vspace{3pt}

            \textbf{M1:}
           In the 2007 parliamentary election, the Liberal Democratic Party (Serbia) with \markerrother{GSSSDULSVDHSS} won 5.31\% of the vote.\\
            \vspace{3pt}
            \textbf{GM3 and GM4:} \\
            In the 2007 parliamentary elections, the Liberal Democratic Party \markerrword{won} 5.31\% of the vote. \\
            \vspace{3pt}
            
            \textbf{Reference:}
            The LDP's first electoral performance was during the 2007 Serbian parliamentary election, where the \markerrcorrect{LDP ran in a coalition together with the Civic Alliance of Serbia, the Social Democratic Union and the League of Social Democrats of Vojvodina} which \markerrcorrect{collectively received} 5.31\% of the popular vote. \\ 
            \end{minipage}

    \vspace{4pt}
    \lineacross{}

    \captionsetup{justification=centering}
    \caption[OTHER error example]{\textbf{Example of OTHER and WORD errors observed across the models.}}
    \label{tab:ch4_other_error_one}
\end{figure*}

 \begin{figure*}[t]
 \centering
    \lineacross{}

    \raggedright{
        \textbf{Page Title:} List of Governors of Guam\\
        \textbf{Section Title:} Elected governors (1971--present)
    \par}

    \vspace{2pt}
    \definecolor{yellow}{rgb}{1,1,0.5}

    \begin{tabularx}{0.98\textwidth}{
        @{}
        >{\raggedright\arraybackslash}p{2.1cm}|
        >{\raggedright\arraybackslash}p{2.8cm}|
        >{\raggedright\arraybackslash}p{1.6cm}|
        >{\raggedright\arraybackslash}p{1.1cm}|
        >{\raggedright\arraybackslash}p{3.0cm}|
        >{\raggedright\arraybackslash}X
        @{}
    }
        % \hline
        % \multicolumn{6}{@{}l}{\textbf{Democratic (4) Republican (5)}} \\
        \hline
            \textbf{Governor} & \textbf{Served} & \textbf{Party} & \textbf{Elected} & \textbf{Previous Office}  &  \textbf{Lieutenant Governor}\\
            \hline
            \cellcolor{yellow}Joseph F. Ada (1943–) & \cellcolor{yellow}January 3, 1987 – January 2, 1995 & Republican & \cellcolor{yellow}1986, 1990 & Lieutenant Governor of Guam & \cellcolor{yellow}Frank F. Blas \\
            \hline
 \end{tabularx}

    \vspace{2pt}

    \begin{minipage}{0.98\textwidth}
        \raggedright
        \textbf{Generated outputs and reference}

        \vspace{3pt}
        
        %\textbf{M1: BLEU prediction:}
        %Joseph F. Ada (born 1943) served as Governor of Guam from 1987 to 1995 \markerrcontext{and from 1986 to 1990 and later} as Lieutenant Governor by Blas.\\
        %\vspace*{0.05mm}
        
        \textbf{GM3 and GM4:}
        Joseph F. Ada served as Governor of Guam from 1987 to 1995 and \markerrcontext{as Lieutenant Governor from 1986 to 1990 under Governor Frank F. Blas}.
        \vspace{3pt}

        \textbf{Reference:}
        \markerrcorrect{Blas served as the Lieutenant Governor of Guam} from 1987 until 1995 for two consecutive terms \markerrcorrect{under Governor Joseph Franklin Ada}.
    \end{minipage}
    \vspace{4pt}
    \lineacross{}

    % \captionsetup{justification=centering}
    \caption[CONTEXT error example]{\textbf{Example of a CONTEXT error observed across all four models.}  Joseph F. Ada was elected for two consecutive terms, in 1986 and 1990, , with Frank F. Blas serving as Lieutenant Governor. All four models reverse or misrepresent these roles in the generated output.}
\label{tab:ch4_context_error_one}
\end{figure*}

    % \caption{CONTEXT error made by all models}
    % \textbf{Complex sample:} Joseph F. Ada got elected for two consecutive terms, in 1986 and 1990. Frank F. Blas was Lieutenant Governor during the same period. All the models struggled to predict the factual output. As the Input Table for this complex sample has multiple names, multiple date-dimension fields and does not comply with the First Normal Form (1NF), the predicted outputs are misleading.

In \Cref{tab:ch4_context_error_one}, all four models produce a CONTEXT error by combining correct entities and facts from the input in the wrong relation. The input identifies Joseph F. Ada as Governor of Guam and Frank F. Blas as Lieutenant Governor. However, the generated output reverses these roles and states that Ada served as Lieutenant Governor under Blas. During annotation, this example also showed overlap with NAME and WORD errors, as one annotator marked the incorrect names and role terms separately. However, the final annotation treats it as a CONTEXT error because the individual entities and terms are present in the input; the factual error arises from the way the models combine and relate them. This example, together with similar cases, highlights the overlap between CONTEXT and the other error categories, which motivated further refinement in \Cref{chap:input_problems}.

As discussed in the WORD error analysis, non-atomic fields also occur in \Cref{tab:ch4_context_error_one}. The table contains multiple names and date values within individual fields, which may make the relations between the entities and dates more difficult for the model to interpret.

\begin{figure*}[h!]
    \centering
    \lineacross{}

    \raggedright{
        \textbf{Page Title:} 1998 United States Senate elections\\
        \textbf{Section Title:} Elections leading to the next Congress
    \par}

    \vspace{2pt}
    \definecolor{yellow}{rgb}{1,1,0.5}

    \begin{tabularx}{0.96\textwidth}{
        @{}
        >{\raggedright\arraybackslash}p{1.3cm}|
        >{\raggedright\arraybackslash}p{1.8cm}|
        >{\raggedright\arraybackslash}p{1.7cm}|
        >{\raggedright\arraybackslash}p{2.2cm}|
        >{\raggedright\arraybackslash}X
        @{}
    }
        \hline
        \multicolumn{5}{@{}l}{\textbf{Democratic (4) Republican (5)}} \\
        \hline

        \textbf{State} & \multicolumn{2}{l}{\textbf{Incumbent}}& & \\
        \hline
         & \textbf{Senator} & \textbf{Party} & \textbf{Results}  &  \textbf{Candidates}\\
        \hline
        \cellcolor{yellow}Georgia & \cellcolor{yellow}Paul Coverdel & \cellcolor{yellow}Republican & \cellcolor{yellow}Incumbent re-elected. &  Paul Coverdell (Republican) 52.3\% 
        \newline
        Michael Coles (Democratic) 45.3\% 
        \newline
        Bertil Armin Loftman (Libertarian) 2.5\% \\
        \hline

\end{tabularx}

    \vspace{2pt}

    \begin{minipage}{0.96\textwidth}
        \raggedright
        \textbf{Generated outputs and reference}

        \vspace{3pt}
            \textbf{M1 and GM3:}
            Incumbent Republican Paul Coverdell won re-election to a \markerrnotcheckable{second term} in Georgia.
            \vspace{3pt}
            
            % \textbf{GM3:} 
            % Incumbent Republican Paul Coverdell won re-election to a \markerrnotcheckable{second term} over Democrat Michael Coles.
            % \vspace{3pt}
            
            \textbf{Reference:}
            In Georgia, Incumbent Republican Senator Paul Coverdell \markerrcorrect{defeated Michael Coles in the 1998 United States Senate elections}. 
    \end{minipage}

    \vspace{4pt}
    \lineacross{}

    \captionsetup{justification=centering}
    \caption[NOT-CHECKABLE error example]{\textbf{Example of NOT-CHECKABLE errors observed in M1 and GM3.}}
    \label{tab:ch4_not_check_error}
\end{figure*}

In \Cref{tab:ch4_not_check_error}, M1 and GM3 generate the phrase \textit{second term}. The input states that Paul Coverdell was re-elected but does not specify how many terms he had served. The claim \textit{second term} cannot be verified from the provided input and is classified as NOT-CHECKABLE. 

NON-ENGLISH errors mainly occur when the T5-based models alter or omit characters in non-English names. As discussed in the WORD-error examples (\Cref{tab:ch4_word_error_two}), \textit{Sanetomi Sanjō} becomes \textit{Sanj Sanetomi} across all four models. T5 models use a SentencePiece vocabulary of 32,000 wordpieces, trained mainly on English C4 text with smaller portions of German, French, and Romanian, so the model can only process this fixed set of languages \citep{raffel2020exploring}. Characters outside these languages, such as the \emph{ō} in \emph{Sanjō}, are likely to be poorly represented, which may explain why all four T5 models alter such names.

\section{Agreement between annotators} 
\label{sec:ch4_anno_agreement}

\begin{table*}[htbp]
    % \small
    \centering
    \setlength{\arrayrulewidth}{0.5pt}
    \setlength\extrarowheight{3pt}
    %{\renewcommand{\arraystretch}{1.5}}
    \lineacross{}

    \begin{adjustbox}{width=\textwidth}
    \begin{tabular}{l| c |c |c |c |c}
        %\begin{tabular}{l p{0.8cm} p{1.7cm} p{1.7cm} p{0.8cm} p{0.8cm} p{0.8cm}} 

             \textbf{Category} & \textbf{Both agree: error} & \textbf{Both agree: no error}& \textbf{A1-error} & \textbf{A2-error} & \textbf{Cohen's $\kappa$} \\ [0.5ex] 
             \hline
            \textbf{WORD} & 25 & 245 & 7 & 6 & 0.77 \\
             \textbf{NAME} & 7 & 245 & 0 & 4 & 0.77 \\
             \textbf{DATE-DIMEN} & 4 & 245 & 0 & 0 & 1 \\
             \textbf{NUMBER} & 8 & 245 & 0 & 0 & 1 \\
             \textbf{OTHER} & 2 & 245 & 0 & 0 & 1 \\
             \textbf{CONTEXT} & 3 & 245 & 0 & 1 & 0.80 \\
             \textbf{NOT-CHECK} & 2 & 245 & 0 & 4 & 0.49 \\
             \textbf{NON-ENG} & 7 & 245 & 0 & 0 & 1 \\ [1ex]
             \hline
             \textbf{TOTAL} & \textbf{58} & \textbf{245} &\textbf{ 7} & \textbf{15} &\textbf{0.79} \\ [1ex]
    
        \end{tabular}
        \end{adjustbox} 
       
        \lineacross{}
        % \vspace{0.1px}
        % \captionsetup{justification=centering}
    \caption[Inter-annotator agreement (Cohen's $\kappa$) across error categories]{\textbf{Agreement between the two annotators across error categories, measured using Cohen's $\kappa$.} \emph{Both agree: error} counts errors marked by both annotators, and \emph{A1-error} and \emph{A2-error} count errors marked by only the first or only the second annotator. These columns count errors, and one output can contain more than one error. \emph{Both agree: no error} is the number of outputs in which neither annotator marked any error (245), which is the same for every row.}
    \label{tab:ch4_cohen}
\end{table*}

The first annotator, the author of this thesis, annotated the outputs of the four models for all 754 samples, a total of 3,016 generated outputs.  To assess the reliability of the annotation, a second annotator independently annotated a random sample of 80 inputs for the four models (about 10\%), a total of 320 outputs. The second annotator has expertise in error annotation for data-to-text evaluation and developed the protocol that this study adapts \citep{thomson-reiter-2020-gold}.

The second annotator received a Word document containing screenshots of the input tables and their highlighted cells, together with the corresponding outputs from M1 to GM4 (\Cref{app:totto_annotation}). The document excluded the reference text from the ToTTo dataset so that the annotator evaluated faithfulness directly against the underlying table rather than being guided by the reference text. The annotator marked each error with the corresponding category and provided remarks or corrections wherever possible. The second annotator completed the annotation of the 320 generated outputs in approximately 5 hours and participated voluntarily. The annotator received clear annotation guidelines and information about the purpose of the task and how the annotations would be used in this research.

The reported agreement reflects the independent annotations before any discussion, so \Cref{tab:ch4_cohen} includes all disagreements. After the annotation, the two annotators discussed these disagreements. The discussion highlighted that annotators in general could misinterpret the original CONTEXT definition, `phrases that are misleading from the given input' and that it might overlap with the NAME and WORD categories. This informed a narrower CONTEXT definition in \Cref{chap:input_problems}.

% , applied only when an error combines correct entities in a wrong relation and does not fall under the NAME, WORD, or NUMBER categories.

\Cref{tab:ch4_cohen} presents the agreement between the first annotator (A1) and the second annotator (A2) for each error category. DATE-DIMENSION, NUMBER, OTHER, and NON-ENGLISH show complete agreement ($\kappa=1.00$). WORD, the most dominant error category, and NAME both show high agreement, with a $\kappa$ of 0.77, while CONTEXT has a $\kappa$ of 0.80. NOT-CHECKABLE has the lowest agreement ($\kappa=0.49$); this category contains relatively few errors, so a small number of disagreements can have a large effect on the resulting $\kappa$ value. The overall Cohen's $\kappa$ is 0.79, indicating substantial agreement between the two annotators. These agreement results support the reliability of the annotation protocol for the error analysis presented in this chapter.

\section{Discussion and Conclusion}
\label{sec:ch4_discussion}

The manual error analysis answers the three questions raised at the start of the chapter: 

\begin{enumerate}
    \item Human evaluation shows that between 13\% and 18\% of the annotated outputs contain factual errors, and 46\% to 51\% are error-free. Another 29\% to 32\% contain omissions, which are beyond the scope of this thesis. The sentence-level human evaluations of faithfulness in earlier ToTTo work rate each output as a whole, on a binary or Likert scale (\Cref{subsec:ch4_totto_related_work}), and cannot show which facts are wrong. The span-level annotation in this chapter instead marks each factual error separately, which makes it possible to count errors by category and identify the error patterns common across models.

    \item WORD is the most common error category across all four models, accounting for about 40\% to 46\% of each model's errors, mostly incorrect verbs and prepositions. NAME, NUMBER, and NON-ENGLISH are the next most frequent categories. DATE-DIMENSION, OTHER, CONTEXT and NOT-CHECKABLE errors occur less frequently.

    \item WORD errors lead in every model (47 to 74 errors). NUMBER errors (7 to 12) and NON-ENGLISH errors (19 to 22) remain consistent across models, and the NON-ENGLISH errors likely arise because all four models share the T5 SentencePiece vocabulary (\Cref{sec:erroranalysis}). NAME errors (10 to 24) and DATE-DIMENSION errors (0 to 15) vary more between models.
    
\end{enumerate}

\begin{corr}
\label{corr:14}The differences between models in \Cref{tab:ch4_error_analysis} were not tested for statistical significance and should be interpreted as descriptive statistics of the 754 annotated outputs per model in the full Politics validation set. The human evaluation aims to find factual errors and the patterns that recur across models, and does not aim to identify which model is better than the others. \end{corr}

These error patterns are not captured by the automatic metrics in \Cref{sec:metric_eval} (\Cref{tab:standard_metrics,tab:add_metrics}), which score all four models within a narrow range and cannot reliably identify the underlying problems in the generated text. The human error-annotation protocol gives a more detailed assessment of factual accuracy, as it identifies factual errors in 13\% to 18\% of the outputs, assigns each error to a category, and shows exactly where the neural models struggle.

The qualitative analysis provides further insight into how these errors occur. Several WORD errors require the model to infer relations that the highlighted input does not state explicitly, such as determining whether a candidate won or lost from the vote counts. NUMBER errors also involve numerical reasoning, including distinguishing votes from seats, comparing percentages, and generating unsupported margins. Some examples contain multiple values within a single field, while others omit neighbouring cells that could provide additional context for interpreting the highlighted cell values. CONTEXT errors further show that the models can combine correct entities, roles, or dates in an incorrect factual relation. The inter-annotator discussion (\Cref{sec:ch4_anno_agreement}) also showed that the CONTEXT definition might overlap with other categories, which made the category boundaries less clear in some cases.

Some recurring error patterns suggest possible relationships between input quality and the factual errors observed in the generated outputs, but this chapter does not examine these relationships in sufficient detail to determine whether the input characteristics directly cause the errors. \Cref{chap:input_problems} examines the \emph{input-quality problems} in more detail and evaluates whether transforming the input reduces factual errors. It also extends the analysis to additional models to examine whether the identified issues generalise.

\chapter{Addressing Input Problems in the ToTTo Dataset\label{chap:input_problems}} 

\Cref{chap:casestudy} showed that automatic evaluation metrics rank outputs by a single score and do not capture the individual errors that manual error analysis reveals. The analysis identified recurring cases where specific inputs led to factual errors in the generated output; for example, some highlighted cells contain non-atomic values and some inputs omit the neighbouring cells that the model needs as context to generate faithful output. These cases suggest that factual errors may arise from problems in the input data.

\citet{dusek-etal-2019-semantic} corrected input-reference misalignment (slot-value pairs) in the \textit{E2E} training data (see \Cref{fig:e2e_example} in \Cref{chap:background}) and showed that models trained on the cleaned data produced more faithful output. The \textit{E2E} slots are consistent across the dataset, with eight slot types in total, such as name, food type, price range, and others, so the automated correction is straightforward. For the ToTTo \emph{Politics} dataset studied in \Cref{chap:casestudy}, the 754 validation set inputs contain 892 distinct column headers, which reflect the heterogeneous structure of Wikipedia tables, so analysing the column headers in the training set (approximately 4,800 to 5,000 \emph{Politics} inputs) is difficult. For this reason, this chapter leaves the training set unchanged and instead manually transforms\footnote{{\color{corrblue}\label{corr:9}The published version of this study \citep{sundararajan-etal-2024-improving} describes these changes as \emph{corrections}. This thesis calls them \emph{transformations} instead, because the original inputs are not wrong but are in a non-standard format.}} the validation-set inputs before generation. 

This chapter addresses RQ2: to what extent input-quality interventions that convert a non-standard input into a standard tabular form reduce factual errors. This study breaks it down into three sub-questions:

\begin{enumerate}[label=\textbf{RQ2.\arabic*}, leftmargin=4em]
\item Which characteristics of the input account for the factual errors in the ToTTo \emph{Politics} outputs?
\item To what extent does transforming the input reduce factual errors in the fine-tuned T5 models?
\item Does the effect of input transformation generalise to other models such as \textsc{Llama 2}, and how does it vary with model type and size?
\end{enumerate}

\Cref{sec:pilot_study} presents the pilot study, which annotates the errors from two fine-tuned T5 models and examines the input characteristics behind each error. \Cref{sec:ch5_input_problems} groups these inputs into different types of input problems. \Cref{sec:main_study} details the manual transformation procedure for each type. \Cref{sec:ch5_results} reports the factual errors before and after transformation, first on the two fine-tuned T5 models and then on the two prompted \textsc{Llama 2} models; it also summarises results for each input problem and reports the inter-annotator agreement. \Cref{sec:ch5_discussion} discusses the error reductions across all models, and \Cref{sec:ch5_conclusion} concludes the chapter. This work was conducted in 2023 and published at the NAACL 2024 main conference \citep{sundararajan-etal-2024-improving}.

\section{Pilot Study}
\label{sec:pilot_study}

This pilot study examines the two models' outputs in more detail and develops a hypothesis based on recurring input problems. \Cref{tab:ch5_ch4_comparison} summarises how this pilot study relates to the error analysis in \Cref{chap:casestudy}, showing what is the same and what differs. 

\begin{table}[H]
\centering
\small
\captionsetup{justification=raggedright, singlelinecheck=false, font=normalsize}
\begin{tabular}{@{}p{2.8cm} p{5.4cm} p{5.6cm}@{}}
\toprule
\textbf{Criterion} & \textbf{\Cref{chap:casestudy} (Error Analysis)} & \textbf{This chapter (Pilot Study)} \\
\midrule
\multicolumn{3}{@{}l}{\textit{Similarities}} \\
\midrule
Dataset & ToTTo \emph{Politics} validation set (754 samples) & ToTTo \emph{Politics} validation set (754 samples) \\
\addlinespace
Evaluation & Manual annotation by the author (following \Cref{chap:methodology}) & Manual annotation by the author (following \Cref{chap:methodology}) \\
\midrule
\multicolumn{3}{@{}l}{\textit{Differences}} \\
\midrule
Fine-tuned models & M1 (T5-base) and three GEM outputs (GM2--GM4) & T5-base and T5-large \\
\addlinespace
Checkpoints & M1 (T5-base) is fine-tuned, so its checkpoint is available; the three GEM outputs are released without checkpoints and cannot be rerun & Both T5-base and T5-large are fine-tuned by the author, so their checkpoints are available \\
\addlinespace
Training input & Includes the section text as part of the input & Excludes the section text from the input \\
\addlinespace
META-DATA & Initial classification set aside 46 samples as META-DATA issues, where the highlighted cells did not match the reference & No separate META-DATA issues category; these samples are examined as part of input problems (\Cref{sec:ch5_input_problems}) \\

\addlinespace
Added content & Classified as NOT-CHECKABLE when it cannot be verified & Replaced with ADDITION, for unsupported content the input does not provide \\
\addlinespace
CONTEXT error & Broader definition; annotation guidelines unclear for this category & Narrower; marked only when no NAME, WORD, or NUMBER error applies \\
\addlinespace
Purpose & Compare error profiles across models & Identify recurring input problems \\
\bottomrule
\end{tabular}
\caption[Comparison of the error analysis and the pilot study]{\textbf{Comparison between the error analysis in \Cref{chap:casestudy} and the pilot study in this chapter.} The table lists what the two analyses share (dataset and evaluation) and how they differ (models, training input, category definitions, and purpose).}
\label{tab:ch5_ch4_comparison}
\end{table}

\subsection{Models}

\Cref{chap:casestudy} analyses M1, an independently fine-tuned T5-base model, along with three released GEM benchmark outputs (GM2, GM3, and GM4). Although \Cref{chap:casestudy} uses the GEM outputs to compare error profiles across models, the released outputs do not include their respective model checkpoints\footnote{A checkpoint is a saved version of a model's learned weights. A model needs the weights fine-tuned for the ToTTo task to generate output on new input, and loads them from the checkpoint saved during training.}, so this chapter cannot rerun those models for further analysis. The M1 checkpoint from \Cref{chap:casestudy} is available, but this pilot study fine-tunes a new T5-base model to apply minor changes to the training configuration; it also fine-tunes T5-large. Both models use the ToTTo training data, with standard cross-entropy loss, following the baseline approach of \citet{kale-rastogi-2020-text}. Each model receives the linearised representation of the highlighted table cells as input, as described in \Cref{tab:ch4_totto_input_output}.

The experiment trains T5-base on all 120{,}761 samples on the University of Aberdeen HPC cluster, Maxwell\footnote{\url{https://www.abdn.ac.uk/research/digital/platforms/high-performance-computing-hpc/hpc-research/}}, with a GeForce RTX 2080 GPU. It trains T5-large on a subset of 50{,}000 samples on a cloud A100 instance\footnote{\url{https://console.runpod.io/}} to keep the compute costs within budget. This study uses a constant learning rate of 0.0001, with the encoder length set to 512 tokens and the decoder length set to 128 tokens. \Cref{tab:ch5_model_spec} lists the fine-tuning configuration for both models.
\begin{table}[htbp]
\centering
% \small
\begin{tabular}{l|c|c}
\hline
\textbf{Configuration} & \textbf{T5-base} & \textbf{T5-large} \\
\hline
Training samples & 120{,}761    & 50{,}000 \\
Batch size       & 2            & 4 \\
Beam size        & 10           & 5 \\
Training steps   & 180{,}000    & 9{,}000 \\
GPU              & RTX 2080     & A100 \\
Training time    & $\sim$7 days & $<$48 hours \\
\hline
\end{tabular}
% \captionsetup{justification=centering}
\caption[Fine-tuning configuration for T5-base and T5-large on ToTTo]{\textbf{Fine-tuning configuration} for T5-base (220 million parameters) and T5-large (770 million parameters) \citep{raffel2020exploring} on the ToTTo dataset.}
\label{tab:ch5_model_spec}
\end{table}

\subsection{Error Annotation}
\label{subsec:pilot_error_annotation}

The pilot study evaluates both models on the 754 \emph{Politics} samples in the ToTTo validation set. The author manually annotates all 1{,}508 outputs, following the protocol defined in \Cref{chap:methodology}. The annotation classifies each output as having \textit{no error}, \textit{omissions}, or \textit{one or more errors} (see \Cref{tab:ch5_sentence_politics}). 

\begin{corr}
\label{corr:4}\textit{Omissions} occur when the output leaves out one or more input details without introducing false content, that is, it contains no errors. Omissions fall outside this thesis's focus on factual accuracy, and this study reports them only to show the models' overall behaviour. 
\end{corr}
For an output with \textit{errors}, the author marks each error span, whether individual or grouped tokens as defined in \Cref{subsec:span_marking}, and assigns it to a category (see \Cref{tab:ch5_errors}). An output may contain more than one error, so the per-category counts record more errors than the number of outputs classified as having errors. {\color{corrblue}An output that both omits some input information and states something false counts as an error, not an omission.}

\Cref{chap:casestudy} grouped 46 of the 754 samples as META-DATA issues (see \Cref{tab:ch4_sentence_politics}), where the highlighted cells did not match the reference or when the input included irrelevant cells, and set these aside from its error counts. This chapter examines these samples as part of input problems and does not use a separate META-DATA category (\Cref{tab:ch5_sentence_politics}). 

This pilot study makes two changes to the taxonomy applied in \Cref{chap:casestudy}. First, it uses ADDITION in place of NOT-CHECKABLE. NOT-CHECKABLE is more relevant for the NBA game summaries in \Cref{chap:input_nba}, where outputs make season-level claims beyond the input (game-level data); ADDITION is more appropriate for ToTTo \emph{Politics}, where outputs add plausible but unsupported content that the input does not provide. Second, it applies a narrower CONTEXT rule and marks a span as CONTEXT only when the error combines correct entities into an incorrect relation and no other category describes it.

\subsection{Results}
\label{subsec:pilot_results}

\Cref{tab:ch5_sentence_politics} reports the sample-level count from the manual error annotation. T5-base produces \textit{error-free} output on 47\% of the samples and T5-large on 60\%. T5-base omits input details in 36\% of samples, and T5-large in 29\%. 
\begin{table*}[htbp]
    \small
    \lineacross
    \centering
    \setlength{\arrayrulewidth}{0.5pt}
    \setlength\extrarowheight{4pt}

    \begin{subtable}{\textwidth}
    \centering

    \begin{adjustbox}{max width=\textwidth}
        \begin{tabular}{p{3.7cm} | c | c | c | c}
        \hline
        \multirow{2}{*}{\textbf{Category}} &
        \multicolumn{2}{c|}{\textbf{T5-base (T5-b)}} &
        \multicolumn{2}{c}{\textbf{T5-large (T5-l)}} \\ 
        \cline{2-5}

         &
         \textbf{Count} & \textbf{\%} & 
         \textbf{Count} & \textbf{\%} \\ [0.5ex] 
         \hline
        \textbf{No Error} & 358 & 47 & 450 & 60 \\
         \textbf{Omissions} & 272 & 36 & 218 & 29 \\
    
         \textbf{Errors}  & 124 & 17 & 86 & 11 \\ [1ex]
         \hline
         \textbf{Total Samples} & 
         \multicolumn{2}{c|}{\textbf{754}} &
         \multicolumn{2}{c}{\textbf{754}} \\ [1ex]
         \hline
        \end{tabular}
    \end{adjustbox}
    %\lineacross{}
    \vspace{4px}
    % \caption{\textbf{Pilot Study analysis: T5-b and T5-l Models in ToTTo Politics Domain.} `Errors' category is the main focus of our work; `omissions' are excluded.} 
     \caption{\textbf{Sample-level counts}. Outputs are classified as having no error, an omission, or at least one factual error. Samples classified as omissions are excluded from the individual error annotation.}
    \label{tab:ch5_sentence_politics}
    \end{subtable}
      \vspace{5mm}

    \begin{subtable}{\textwidth}
    \centering

    \begin{adjustbox}{max width=\textwidth}
        \begin{tabular}{p{3.7cm} | c | c}
        \hline
        \textbf{Category} &
        \textbf{T5-base (T5-b)} &
        \textbf{T5-large (T5-l)} \\ [0.5ex]
        \hline

            \textbf{WORD} & 62 & 31 \\
            \textbf{NAME} & 13 & 12 \\
            \textbf{DATE-DIMENSION} & 7 & 6 \\
            \textbf{NUMBER} & 12 & 5 \\
            \textbf{OTHER} & 5 & 2 \\
            \textbf{CONTEXT} & 13 & 16 \\
            \textbf{ADDITION} & 2 & 2 \\
            \textbf{NON-ENGLISH} & 20 & 21 \\ [1ex]
            \hline
            \textbf{TOTAL ERRORS} & \textbf{134} & \textbf{95} \\ [1ex] 
            \hline
        \end{tabular}
         \end{adjustbox}

    \caption{\textbf{Individual error counts by category}, from the \emph{Errors} row of \Cref{tab:ch5_sentence_politics}. A single sample can contain more than one error, so the total number of individual errors exceeds the number of samples containing errors in \Cref{tab:ch5_sentence_politics}.}
    \label{tab:ch5_errors}
    \end{subtable}

    \lineacross
    \caption[Pilot study results]{\textbf{Manual error analysis of the T5-base and T5-large outputs on the \emph{Politics} domain of ToTTo (754 samples each).} The analysis first classifies outputs at the sample level and then annotates individual errors in outputs containing factual errors.}
    \label{tab:ch5_error_analysis}

\end{table*}

T5-base produces \textit{errors} for 124 of the 754 inputs (17\%), and T5-large produces errors for 86 inputs (11\%). {\color{corrblue}\label{corr:5}Both models are evaluated on the same 754 inputs, and 41 of these inputs produce errors in both models. In total, 169 distinct inputs (124 + 86 $-$ 41) produce an error in at least one model.} The pilot study examines these error outputs with their corresponding input tables to identify recurring input problems.

\Cref{tab:ch5_errors} reports the individual error counts by category. WORD is the most frequent category in both models. NON-ENGLISH is the next most frequent, with 20 errors in T5-base and 21 in T5-large. NON-ENGLISH is not a factual error but an encoding failure, where Unicode characters in non-English names are dropped\footnote{While exploring the source of these errors, this study also fine-tuned BART and a T5-base model with LATTICE \citep{wang-etal-2022-robust} on the ToTTo dataset. LATTICE is an architectural change to the attention mechanism, proposed for the table-to-text task (see \Cref{app_sec:lattice}). The manual error annotation showed that BART did not produce NON-ENGLISH errors, whereas the T5 models did, which suggests that this error is specific to the T5 models, likely from how they tokenise non-English characters, rather than an input problem. Because this study focuses on addressing input problems instead of comparing multiple models, BART and the T5-base with LATTICE are not included in the pilot study results or the main study. The main study reports T5-base and T5-large from the pilot and the \textsc{Llama 2} models, consistent with this work published in \citet{sundararajan-etal-2024-improving}.}. \Cref{sec:ch5_input_problems} explains each error category with examples and traces it to the underlying input.

The input tables behind the error outputs share a common characteristic that departs from a standard tabular form. This observation motivates the chapter's hypothesis.

\paragraph{Hypothesis.}
\label{subsec:ch5_hypothesis}
Based on the insights from this analysis, this chapter hypothesises that a table-to-text model produces factual errors when the tabular input is not in a standard form. The main study tests this hypothesis by transforming the input into a standard form and re-annotating the outputs generated from the transformed input with the same protocol, to measure whether this transformation reduces the factual errors.

\section{Input Problems}
\label{sec:ch5_input_problems}

\begin{figure}[htbp]

\centering
\includegraphics[width=0.75\textwidth]{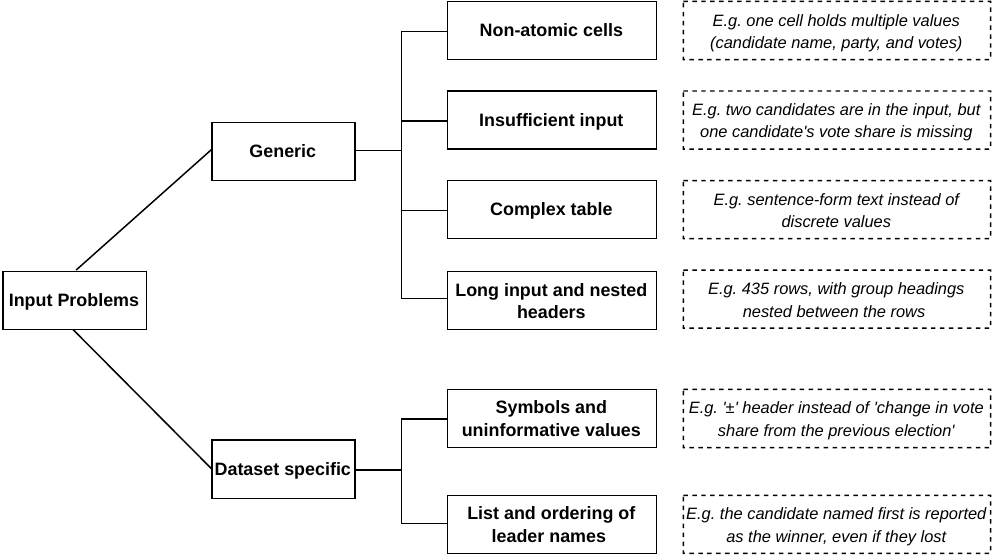}
\lineacross
\caption[Input problems in the ToTTo \emph{Politics} data.]{{\color{corrblue}\textbf{Input problems in the ToTTo \emph{Politics} data}, grouped into generic and dataset-specific problems. The dashed boxes give a brief example of each input problem.}}
\label{fig:ch5_input_problems}
\label{corr:6}
\end{figure}

The error annotation in the pilot study examined the corresponding input table behind each error. These inputs share a set of recurring problems, which this chapter categorises into two types: generic problems that can occur across tabular datasets, and problems specific to the ToTTo \emph{Politics} data. \Cref{fig:ch5_input_problems} shows the two types and the problems within each type. 

From the pilot analysis of the two T5 models, non-atomic cells are the most common input problem (27\%), followed by insufficient input (25\%),
longer inputs and nested headers (18\%), politics-specific symbols and uninformative cell values (17\%), list and ordering of leader names (16\%), and complex tables (4\%). An input can exhibit more than one problem, so these percentages do not sum to 100\%.

\subsection{Generic Input Problems}
\label{subsec:ch5_generic_problems}
% \begin{itemize}
\paragraph{Non-atomic cells.} A table cell combines several values, such as a leader's name, party, and vote share, instead of one atomic value per cell. \Cref{fig:ch5_1nf_problem} shows an example: the original input holds several candidates in one \emph{Candidates} cell, and the transformed input separates them into individual rows and columns.

\paragraph{Insufficient input.} In some cases, the necessary cells are not highlighted in the tabular input, which leads to incorrect output. This is the most straightforward problem to correct, as the missing values are already present in the table.
\paragraph{Complex table.} Some table cells contain sentence-form descriptions, such as `Incumbent lost renomination. New senator elected. Democratic gain.', rather than discrete values. This text has no clean tabular form, and the model produces errors when it treats the description as a data value. Such tables often combine this problem with others, such as non-atomic cells, insufficient input, and others.

\paragraph{Long input.} Long tables have many rows that produce a very long linearised input, and their nested headers do not show which header applies to the highlighted cell value. Models produce more errors on these inputs. 

\subsection{Politics Domain-Specific Input Problems}
\label{subsec:ch5_politics_problems}

\paragraph{Symbols and uninformative values.} Some column headers use the symbol $\pm$ in place of a clear label such as \emph{swing percentage} or \emph{change in seats compared to the previous election}. Uninformative details such as abbreviations may also appear in cell values without a clear meaning. In both cases, these do not provide any guidance to the model for generating the correct output.

\paragraph{List and ordering of leader names.} When the input contains a list of several leader names, the model favours the leader whose name appears first, whether in the page title (ToTTo's metadata) or the first highlighted cell, even when that leader lost the election. This problem is compounded when a leader's row has missing values, such as an opponent's name or vote count, or when the cell values are non-atomic.

The main study applies transformations (see \Cref{sec:ch5_correction_procedure}) to each input problem identified in the pilot study. Before describing these transformations, the next section outlines the transition in neural table-to-text models that motivates the choice of models for the main study.

\section{Main Study}
\label{sec:main_study}

\subsection{Models}
\label{sec:ch5_model_selection}
\subsubsection{\textbf{From Fine-tuning to Prompting}} 
The pilot study used fine-tuned T5 models in late 2022, before neural text generation shifted towards much larger pretrained language models, such as BLOOM \citep{JMLR:v25:23-0581} and \textsc{Llama} \citep{touvron2023llama}, which perform new tasks through natural-language prompting and support longer context lengths\footnote{Context length is the maximum number of tokens a model can process at once to generate text. The T5 encoder used 512 tokens, and the 2022--2023 models such as BLOOM and \textsc{Llama} around 2,048 tokens, which \textsc{Llama 2} later doubled to 4,096.}. {\color{corrblue}\label{corr:7}The model weights of large language models (LLMs) such as \textsc{Llama} were openly released at the time of the main study, which extends the analysis to prompted LLMs} to examine whether the identified input problems also affect these new models.

\begin{corr}
\subsubsection{\textbf{Model Inclusion Criteria}} 
\label{corr:12b}
The main study retains the two fine-tuned T5 models from the pilot study and evaluates their output on the transformed input, using the same manual error-annotation protocol. Both models were fine-tuned by updating all model layers, a standard way to adapt a model to a downstream task. The study also evaluates \textsc{Llama 2-7B} and \textsc{Llama 2-13B} with zero-shot prompting\footnote{{\color{corrblue}\label{corr:8}A preliminary experiment fine-tuned a 7B \textsc{Llama} model on ToTTo with Low-Rank Adaptation (LoRA) \citep{hu2021lora}, a parameter-efficient fine-tuning method, but it did not show a clear improvement over prompting.}}. \textsc{Llama 2} was selected as a state-of-the-art LLM with openly released model weights at the time of this study, and its context length of 4,096 tokens is sufficient for the ToTTo inputs. The 7B and 13B sizes fit the available compute (see the \textsc{Llama 2} setup below). Prompting remains the dominant way to use large language models in 2026. It applies even to the more complex data-to-text tasks now supported by larger context windows, such as the play-by-play summaries examined in \Cref{chap:input_nba}.
\end{corr}

\subsubsection{\textbf{\textsc{Llama 2} setup}} The \textsc{Llama 2} models use the official weights released by Meta and are quantised to 4-bit integers\footnote{The official weights are available at \url{https://ai.meta.com/resources/models-and-libraries/llama-downloads/}, and the models are quantised following the instructions at \url{https://github.com/ggerganov/llama.cpp}.}. A preliminary comparison of the full-precision weights on a GPU and the 4-bit quantised models on a CPU found no difference in the annotated errors on the ToTTo \emph{Politics} data. This study therefore uses the 4-bit quantised models, which reduce computational cost and run inference locally on a macOS CPU. The temperature is set to 0.0, which produced fewer errors.

\begin{figure}[h]
\centering

\begin{promptbox}{Generic prompt (original inputs, and transformed inputs without election fields)}
The task is to summarise the information from the given input table data into a single coherent sentence. Use only the information mentioned in the input table data.

\textbf{Input table data:}\\
Page title: List of Japanese prime ministers by longevity\\
Section title: Longevity of Japanese prime ministers\\
Prime Minister: Sanetomi Sanjō; Date of death: 28 Feb 1891; Lifespan: 53 years, 352 days
\end{promptbox}

\begin{promptbox}{Field-guided prompt (transformed inputs with candidate, party and vote share fields)}
Given the input table data, the task is to: (i) identify the party name, candidate name, and the number of votes received by each candidate; (ii) determine the winner based on the highest number of votes, then combine the information from (i) and (ii) into a single coherent sentence. Use only the information mentioned in the input table data.

\textbf{Input table data:}\\
Page title: 2014 United States Senate elections\\
Section title: Elections leading to the next Congress\\
State: Alaska; Candidate: Dan Sullivan; Party: Republican; \% Votes: 48.0\\
State: Alaska; Candidate: Mark Begich; Party: Democratic; \% Votes: 45.8\\
\dots\\
State: Virginia; Candidate: Mark Warner; Party: Democratic; \% Votes: 49.1\\
State: Virginia; Candidate: Ed Gillespie; Party: Republican; \% Votes: 48.3\\
\dots
\end{promptbox}

\caption[Zero-shot prompts for the \textsc{Llama 2} models]{\textbf{Two zero-shot prompts used for the \textsc{Llama 2} models.} The input appears in a simplified field-value form for readability. The model receives it in the ToTTo linearised text format of \citet{parikh-etal-2020-totto} (\Cref{tab:ch4_totto_input_output}), the same format the fine-tuned T5 models receive.}
\label{fig:ch5_prompts}
\end{figure}

\subsubsection{\textbf{Prompts}} The study uses two zero-shot prompts for the \textsc{Llama 2} models (\Cref{fig:ch5_prompts}). The generic prompt is applied to the original inputs and to transformed inputs without party, candidate, and vote fields, and asks the model to summarise the input in a single sentence using only the given information. The field-guided prompt is applied to the transformed inputs that contain these fields, and asks the model to identify the party, candidate, and votes for each candidate, determine the winner, and combine this information into a single sentence. Both prompts include the page title and section title from the ToTTo metadata. Chain-of-thought prompting \citep{kojima-et-al-2022} was also explored, but it produced unfaithful output, especially for the original non-standard inputs, as the model drew on its parametric knowledge instead of grounding its output in the input, and repeated statements without forming a coherent summary. Simple prompts that restrict the model to the given information were better suited to this study's focus on faithfulness.

% Full fine-tuning is feasible for models of this size (T5) but becomes costly for the much larger models, which motivated \textit{parameter-efficient fine-tuning} (PEFT) methods \citep{lialin2024scalingscaleupguide}. 

% A preliminary experiment applied one such PEFT method, Low-Rank Adaptation (LoRA) \citep{hu2021lora}, to a 7B \textsc{Llama} model on the ToTTo dataset. LoRA keeps the pretrained model weights frozen and learns a small number of low-rank adaptation parameters within selected model layers \citep{Raschka2022MLQandAI}. Another PEFT method, soft prompt tuning \citep{lester-etal-2021-power}, prepends a trainable soft prompt to the embedded input tokens rather than adding parameters within the model's layers as in LoRA \citep{Raschka2022MLQandAI}. Both PEFT methods differ from the natural-language prompting used in the main study, which provides discrete text instructions without updating any model parameters. % \subsubsection{\textbf{Choosing Prompting over LoRA}} 

% The LoRA experiment did not show a clear improvement over prompting, so the study did not continue with further task-specific fine-tuning. Following the release of \textsc{Llama 2} in July 2023, the study evaluates \textsc{Llama 2-7B} and \textsc{Llama 2-13B} with zero-shot prompting.

% The input is presented here in a structured form for readability; the model receives the corresponding linearised text (\Cref{tab:ch4_totto_input_output}).

\subsection{Input Transformation}
\label{sec:ch5_correction_procedure}

The main study applies the transformations for the identified input problems manually. As discussed at the start of this chapter, the 754 ToTTo \emph{Politics} validation inputs contain 892 distinct column headers, which makes a single automated transformation script impractical. This study follows a systematic procedure to apply manual fixes to the input problems, and formalises the procedure as pseudocode in \Cref{alg:ch5_correction_procedure}. 

\begin{algorithm}
\caption{Manual procedure for transforming the ToTTo input into a standard tabular form}
\label{alg:ch5_correction_procedure}
    \begin{algorithmic}[1]
        \Require Tabular data $T$ and title metadata from ToTTo
        \Ensure Transformed or original tabular data with recorded leader order, or a request to simplify the table
        \Statex
        
        \If{$T$ exceeds the row or column limits (\Cref{proc:long})}
         \State \Return a request to manually simplify $T$ \Comment{manually simplify and re-run}
        \EndIf
        
        \State \textbf{Record leader order:} Record the sequence of leader names in the title and rows (\Cref{proc:order}).
        
        \State \textbf{Initialise:} Set \textit{transformedInput} to false.
        
        \State \textbf{Non-atomic cells:} Separate non-atomic cell values into individual columns; set \textit{transformedInput} to true if $T$ is transformed (\Cref{proc:atomic}).
        
        \State \textbf{Headers:} Flatten nested headers and realign misaligned headers; set \textit{transformedInput} to true if $T$ is transformed (\Cref{proc:header}).
        
        \State \textbf{Missing values:} Include missing cells or headers from the source table; set \textit{transformedInput} to true if $T$ is transformed (\Cref{proc:missing}).
        
        \State \textbf{Symbols and headers:} Replace domain-specific symbols and uninformative headers with explicit semantic labels, and expand party abbreviations where required; set \textit{transformedInput} to true if $T$ is transformed (\Cref{proc:politics}).
        
        \If{\textit{transformedInput}}
            \State \Return transformed $T$ with the recorded leader order
        \Else
            \State \Return original $T$ with the recorded leader order
        \EndIf
    
    \end{algorithmic}
\end{algorithm}

The procedure has six main steps. It first checks whether the table exceeds the row or column limits (\Cref{proc:long}). If the table is too large, the procedure returns a request to simplify it, and the author reduces the table before running the procedure again on the smaller table. If the table is within the limits, the procedure records the order of leader names (\Cref{proc:order}), and applies the four transformations detailed in \Cref{appen:eg_input_problems}: \Cref{proc:atomic} splits non-atomic cells, \Cref{proc:header} fixes nested and misaligned headers, \Cref{proc:missing} adds missing cells or headers from the source table, and \Cref{proc:politics} replaces symbols and uninformative cell values with explicit semantic labels and expands party abbreviations. This study addresses the \textit{complex table} problem through these transformation operations where applicable; however, some complex tables cannot be fully resolved through input transformation. The following subsections describe each transformation with examples.

\subsubsection{\textbf{Non-atomic cells}} 
\label{subsubsec:non-atomic}

\Cref{fig:ch5_1nf_problem} shows the transformation for a non-atomic \emph{Candidates} cell. On the original input, the models produce factual errors: the T5-base output misattributes vote shares, and the \textsc{Llama 2-7B} output adds unsupported content drawn from its parametric knowledge. On the transformed input, where each candidate occupies its own row and each value its own cell (atomic values), the T5-base and \textsc{Llama 2-7B} outputs are error-free. Some models omit other candidates' details, but all models avoid these factual errors once the input is atomic.
\begin{figure}[t]
    \lineacross{}
    \centering
    \setlength\extrarowheight{1pt}
    \small
    % \footnotesize

    % \textbf{Page Title:} 2014 United States Senate elections
    \definecolor{yellow}{rgb}{1,1,0.5}
    \definecolor{cby}{rgb}{0.91, 0.84, 0.42}
    \definecolor{cbora}{rgb}{1,1,0.5}
    \definecolor{red}{HTML}{DD0000}

    \vspace{-8px}

    \begin{minipage}[t]{0.45\textwidth}
        \centering
        {\normalsize\textbf{(a) Original input with highlighted cells}}
        % \textbf{(a) Original input with highlighted cells}

        \vspace{2px}

        \begin{tabularx}{\linewidth}{l|>{\raggedright\arraybackslash}X}
            \hline
            \textbf{State} & \textbf{Candidates} \\
            \hline
            \cellcolor{yellow}Alaska &
            \cellcolor{yellow}Dan Sullivan (Republican) 48.0\% Mark Begich (Democratic) 45.8\% Mark Fish (Libertarian) 3.7\% Ted Gianoutsos (Independent) 2.0\% \\
            \hline
            \cellcolor{yellow}Virginia &
            \cellcolor{yellow}Mark Warner (Democratic) 49.1\% Ed Gillespie (Republican) 48.3\% Robert Sarvis (Libertarian) 2.4\% \\
            \hline
        \end{tabularx}
    \end{minipage}
    \hfill
    \begin{minipage}[t]{0.53\textwidth}
        \centering
        {\normalsize\textbf{(b) Transformed input with highlighted cells}}
        % \textbf{(b) Transformed input with highlighted cells}

        \vspace{2px}

        \begin{tabularx}{\linewidth}{
            l|
            >{\raggedright\arraybackslash}p{2.2cm}|
            >{\raggedright\arraybackslash}p{1.7cm}|
            >{\centering\arraybackslash}p{1.3cm}
        }
            \hline
            \textbf{State} & \textbf{Candidate} & \textbf{Party} & \textbf{\% Votes} \\
            \hline
            \cellcolor{yellow}Alaska & \cellcolor{yellow}Dan Sullivan & \cellcolor{yellow}Republican & \cellcolor{yellow}48.0\% \\
            \hline
            \cellcolor{yellow}Alaska & \cellcolor{yellow}Mark Begich & \cellcolor{yellow}Democratic & \cellcolor{yellow}45.8\% \\
            \hline
            \cellcolor{yellow}Alaska & \cellcolor{yellow}Mark Fish & \cellcolor{yellow}Libertarian & \cellcolor{yellow}3.7\% \\
            \hline
            \cellcolor{yellow}Alaska & \cellcolor{yellow}Ted Gianoutsos & \cellcolor{yellow}Independent & \cellcolor{yellow}2.0\% \\
            \hline
            \cellcolor{yellow}Virginia & \cellcolor{yellow}Mark Warner & \cellcolor{yellow}Democratic & \cellcolor{yellow}49.1\% \\
            \hline
            \cellcolor{yellow}Virginia & \cellcolor{yellow}Ed Gillespie & \cellcolor{yellow}Republican & \cellcolor{yellow}48.3\% \\
            \hline
            \cellcolor{yellow}Virginia & \cellcolor{yellow}Robert Sarvis & \cellcolor{yellow}Libertarian & \cellcolor{yellow}2.4\% \\
            \hline
        \end{tabularx}
    \end{minipage}
        % -------------------------------------------------
    % Generated outputs
    % -------------------------------------------------
    \vspace{1em}
    \begin{minipage}{0.97\textwidth}
        \raggedright

        \vspace{0.5em}

      {\textbf{T5-base before:} Alaska: Dan Sullivan (R) defeated Mark Begich (D) 45.8\% \markerrword{to} \markerrnumber{3.7\%} and Ted Gianoutsos (Independent) 2.0\%, and Virginia: Mark Warner won 49.1\% \markerrword{to} \markerrnumber{2.4\%}.}
      
      \vspace{0.5em}
      
            % \vspace{1px}
    {\textbf{T5-base after:} Alaska was won by Dan Sullivan (R) with 48.0\% of the vote, and Virginia was won by Mark Warner (D) with 49.1\% of the vote.} 
    \vspace{0.5em}
            % \vspace{1px}
            
    {\textbf{\textsc{Llama 2-7B} before: } 2014 United States Senate elections were held on \markerraddition{November 4}, 2014. \markerraddition{The Republican Party gained control of the Senate for the first time since 2006. The Democrats lost their majority in the Senate and Republicans won a net gain of eight seats to take control of the chamber with a 54-46 majority[....]}}

    \vspace{0.5em}
    
    {\textbf{\textsc{Llama 2-7B} after:} In the United States Senate elections of 2014, Dan Sullivan (Republican) won in Alaska with 48.0\% of votes against Mark Begich (Democratic) who got 45.8\%. In Virginia, Mark Warner (Democratic) won with 49.1\% of votes against Ed Gillespie (Republican) who got 48.3\%.} 
    \end{minipage}

    \lineacross{}
%     \captionsetup{
%     font={normalfont,normalsize},
%     justification=raggedright,
%     singlelinecheck=false
% }

   \caption[Non-atomic input cells: before and after transforming the input]{\textbf{Example of non-atomic cells in the input.} In the original input, each \emph{Candidates} cell contains multiple candidate names, parties, and vote percentages. In the transformed input, these values are separated into individual rows and columns.}
    \label{fig:ch5_1nf_problem}
\end{figure}

\subsubsection{\textbf{Insufficient input}}
\label{subsubsec:insufficient}

Insufficient input is a data annotation problem that arises from how ToTTo was created: each example pairs a reference sentence with only a subset of the Wikipedia table cells as input. This subset sometimes omits cells the reference sentence relies on, so the highlighted input is incomplete and the model cannot produce a correct output. The transformation includes the missing values from the neighbouring cells in the source table (\Cref{proc:missing}). 

\begin{figure}[!ht]
    \lineacross{}
    \setlength\extrarowheight{1pt}
    % \scriptsize
    \small
    \captionsetup[sub]{font=normalsize}

    \definecolor{yellow}{rgb}{1,1,0.5}
    \definecolor{cby}{rgb}{0.91, 0.84, 0.42}
    \definecolor{cbora}{RGB}{255,217,191}
    \definecolor{red}{HTML}{DD0000}

     \begin{subtable}[ht]{0.49\textwidth}
        % \centering
        % \small
        % \footnotesize
        \vspace{-12px}
        
        \subcaption{\textbf{Original input with highlighted cells}}
        \label{tab:insufficient_a}
        \vspace{2px}
        \begin{tabular}{p{1.5cm}|p{2.5cm}|p{1cm}|p{0.6cm}}
            % \multicolumn{4}{p{7cm}}{\textbf{Page Title:} 1996 United States House of Representatives election in the District of Columbia} \\
            % \multicolumn{3}{l}{\textbf{Section Title:} Results} \\
            \multicolumn{4}{p{7cm}}{\textbf{1996 United States House of Representatives election}}\\
            \hline
            \textbf{Party} & \textbf{Candidate} & \textbf{Votes }& \textbf{\%} \\
            \hline
            Democratic & \cellcolor{yellow}Eleanor Holmes Norton (inc.) & 134,996 & 90.00 \\
            \hline
            \cellcolor{yellow}Republican & \cellcolor{yellow}Sprague Simonds & 11,306 & \cellcolor{yellow}7.54 \\ [1ex]
            \hline 
        \end{tabular}
    
        % \hfill
        \vspace{4px}
        \begin{tabular}{p{7cm}}
            {\textbf{\textsc{Llama 2-13B} before:}} \\
            Eleanor Holmes Norton (inc.) won with \markerrnumber{7.54\%} of the vote. Sprague Simonds was the Republican candidate and received \markerrnumber{22.38\%} of the vote.
        \end{tabular}

    \end{subtable}
    % \hfill
    % \vspace{-30px}
    \begin{subtable}[ht]{0.49\textwidth}
    \vspace{-12px}
    \subcaption{\textbf{Transformed input with highlighted cells}}
    \label{tab:b}
           \vspace{2px}
           
           \begin{tabular}{p{1.5cm}|p{2.5cm}|p{1cm}|p{0.6cm}}
            % \multicolumn{4}{p{7cm}}{\textbf{Page Title:} 1996 United States House of Representatives election in the District of Columbia} \\
            % \multicolumn{3}{l}{\textbf{Section Title:} Results} \\
            \multicolumn{4}{p{7cm}}{\textbf{1996 United States House of Representatives election}}\\
            \hline
            \textbf{Party} & \textbf{Candidate} & \textbf{Votes }& \textbf{\%} \\
            \hline
            \cellcolor{yellow}Democratic & \cellcolor{yellow}Eleanor Holmes Norton (inc.) & 134,996 & \cellcolor{yellow}90.00 \\
            \hline
            \cellcolor{yellow}Republican & \cellcolor{yellow}Sprague Simonds & 11,306 & \cellcolor{yellow}7.54 \\ [1ex]
            \hline
        % \vspace{1px}
        % \vspace{4px}
        % \textbf{Output:} \\ 
            \end{tabular}
        
            \vspace{4px}
            \begin{tabular}{p{7cm}}
                \textbf{\textsc{Llama 2-13B} after:} \\
                Democratic Party candidate Eleanor Holmes Norton won with 90\% of the vote. Republican Party candidate Sprague Simonds received 7.54\%. \\ [1ex]
                % \hline
                % \label{tab:c}
            \end{tabular}
    \end{subtable}
    \vspace{-4px}
    \lineacross{}
    \caption[Insufficient input: before and after transforming the input]{\textbf{Insufficient input.} The original input did not include the party and vote share of the first candidate. With both cells included, the \textsc{Llama 2-13B} output has no NUMBER errors.}
    \label{tab:intro_problem}
\end{figure}

\Cref{tab:intro_problem} shows an example where the party and vote share of one candidate are not highlighted. \textsc{Llama 2-13B} then misattributes the vote shares, reporting Norton's result as 7.54\% (Simonds' value) and giving Simonds an unsupported vote share. Once the missing cells are included, all models produce correct output.  

% For readability, \Cref{tab:intro_problem} shows only one output.

\subsubsection{\textbf{Complex table}}
\label{subsubsec:complex-table}
\begin{figure}[!ht]
\centering
\lineacross{}
\vspace{-24pt}  
\setlength\extrarowheight{1pt}
\small
\definecolor{yellow}{rgb}{1,1,0.5}
\definecolor{cbora}{rgb}{1,1,0.5}

\begin{subtable}[t]{\textwidth}
\centering
\captionsetup{justification=raggedright,singlelinecheck=false,font=small}
\subcaption{\textbf{Original input with highlighted cells}}
\vspace{2px}
\begin{tabular}{P{1cm}|P{1.4cm}|P{1.5cm}|P{3.8cm}|P{5cm}}
            \multicolumn{5}{l}{\textbf{Page Title:} 1914 United States Senate elections} \\
            % \multicolumn{5}{l}{\textbf{Section Title:} Races leading to the 64th Congress} \\
            \hline
            \multirow{2}{*}{\textbf{State}} & \multicolumn{2}{c|}{\textbf{Incumbent}} & \multirow{2}{*}{\textbf{Results}} & \multirow{2}{*}{\textbf{Candidates}} \\
            \cline{2-3}
             & \textbf{Senator} & \textbf{Party} & & \\
            % \textbf{State} & \textbf{Incumbent: Senator} & \textbf{Incumbent: Party} & \textbf{Results} & \textbf{Candidates} \\
            \hline
            \cellcolor{yellow}South Dakota & \cellcolor{yellow}Coe I. Crawford & \cellcolor{yellow}Republican & \cellcolor{yellow}Incumbent lost renomination. New senator elected. Democratic gain. & \cellcolor{yellow}Edwin S. Johnson (Democratic) 48.32\% Charles H. Burke (Republican) 44.47\% \\
            \hline
\end{tabular}
\end{subtable}

\vspace{2px}

\begin{subtable}[t]{\textwidth}
\centering
\captionsetup{justification=raggedright,singlelinecheck=false,font=small}
\subcaption{\textbf{Transformed input with highlighted cells}}
\vspace{2px}
\begin{tabular}{P{1cm}|P{1.5cm}|P{1.5cm}|P{3.8cm}|P{1.5cm}|P{1.5cm}|P{1.3cm}}
            \multicolumn{7}{l}{\textbf{Page Title:} 1914 United States Senate elections} \\
            % \multicolumn{6}{l}{\textbf{Section Title:} Races leading to the 64th Congress} \\
            \hline
            {\textbf{State}} & {\textbf{Incumbent Senator}} & \textbf{Incumbent Party} & {\textbf{Results}} & {\textbf{Candidate Senator}} & {\textbf{Candidate Party}} & {\textbf{Candidate votes \%}}\\
            % \textbf{State} & \textbf{Incumbent: Senator} & \textbf{Incumbent: Party} & \textbf{Results} & \textbf{Candidates} \\
            \hline
            \cellcolor{yellow}South Dakota & \cellcolor{yellow}Coe I. Crawford & \cellcolor{yellow}Republican & \cellcolor{yellow}Incumbent lost renomination. New senator elected. Democratic gain. & \cellcolor{cbora}Edwin S. Johnson & \cellcolor{cbora}Democratic & \cellcolor{cbora}48.32\% \\
            \hline
            \cellcolor{yellow}South Dakota & \cellcolor{yellow}Coe I. Crawford & \cellcolor{yellow}Republican & \cellcolor{yellow}Incumbent lost renomination. New senator elected. Democratic gain. & \cellcolor{cbora}Charles H. Burke & \cellcolor{cbora}Republican & \cellcolor{cbora}44.47\% \\
            \hline
\end{tabular}
\end{subtable}

\vspace{5px}

\begin{minipage}{0.97\textwidth}
\raggedright
\small

\textbf{T5-base after:}
            In South Dakota, Republican Coe I. Crawford lost renomination \markerrcontext{to Democrat Edwin S. Johnson}.
            \par\smallskip

            \textbf{\textsc{Llama 2-7B} after:}
            1914 United States Senate elections were held on \markerraddition{November 3,} 1914. In South Dakota, Coe I. Crawford, the Republican incumbent Senator lost renomination \markerrcontext{to Edwin S. Johnson}, a Democratic candidate. Charles H., the Republican candidate also ran for the seat but he was defeated by Johnson. Therefore, it is a Democratic gain in this election. 
            \par\smallskip
            \textbf{\textsc{Llama 2-13B} after:} 1914 United States Senate elections were held on \markerraddition{November 3}, 1914 to elect members of the United States Senate in various states. Races leading to the 64th Congress included South Dakota where Coe I. Crawford (Republican) lost renomination and Edwin S. Johnson (Democratic) was elected.

\end{minipage}

\lineacross{}
% \captionsetup{
%     font={normalfont,normalsize},
%     justification=raggedright,
%     singlelinecheck=false
% }
\caption[Complex input: before and after transforming the input]{\textbf{Complex table input problem.} The sentence-form \emph{Results} cell cannot be transformed, so the transformation only splits the \emph{Candidates} column. Outputs before transformation are not shown for readability. After transformation, T5-base and \textsc{Llama 2-7B} still produce CONTEXT errors, and both \textsc{Llama 2} models add an unsupported date.}
\label{tab:complex_table_input_prob}
\end{figure}

Complex tables present the election result in sentence form rather than as discrete cells, so this input cannot be fully transformed. The transformation only separates the non-atomic values in the \emph{Candidate} column; the sentence-form details in the \emph{Results} column remain. Before transformation, \textsc{Llama 2-7B} produced additional errors, including content not present in the input, alongside the CONTEXT error. After transformation, T5-base, T5-large, and \textsc{Llama 2-7B} still produce the CONTEXT error ``the incumbent senator Coe I. Crawford lost renomination \markerrcontext{to Edwin S. Johnson, a Democrat candidate}''. Losing renomination means the senator failed to be nominated in the primary, not that he lost the seat to an opponent, so the model makes an unsupported assumption about the input. \textsc{Llama 2-13B} made no factual errors before transformation but produced a generic summary that did not name the leaders. After transformation, it names Crawford and Johnson and states the renomination correctly, with only an added date as an ADDITION error (\Cref{tab:complex_table_input_prob}).

% During preprocessing, ToTTo attaches a highlighted cell's row and column headers to that cell in the linearised input. When the header structure is nested, many irrelevant values are attached as headers to a single cell, so the model cannot identify which header applies to generate a meaningful description.

\subsubsection{\textbf{Long input}} 
\label{subsubsec:long_input}

Long tables with nested headers produce a long and irregular linearised input. \Cref{tab:long_table} shows a 435-row example in which term-group headings are embedded as rows. Such nested headers are common in Wikipedia tables. ToTTo preprocessing attaches a highlighted cell's row and column headers to that cell, so a nested structure attaches many irrelevant values as headers to a single cell, and the model cannot identify which header applies to generate a meaningful description. These spurious headers vary with each table's structure and have no simple automated fix, so the transformation is applied manually. Following \Cref{alg:ch5_correction_procedure}, the table is reduced to 20 rows, and the nested headers are flattened into a single column (\Cref{proc:header}). On the original input, T5-large produces content drawn from the irrelevant term headers, and \textsc{Llama 2-13B} generates incomplete output. After transformation, both models produce the correct output.

\begin{figure}[!ht]
    \lineacross{}
    \captionsetup{justification=raggedright, singlelinecheck=false,font=normalsize}
    \centering
    \setlength\extrarowheight{2pt}
    \small
    \definecolor{yellow}{rgb}{1,1,0.5}
    \begin{subtable}[b]{\linewidth}
        \caption{\textbf{Original input with highlighted cells}}
        \vspace{4px}
         \begin{tabular}{l|l|l|l|l}
        \hline
        % \multicolumn{5}{l}{\textbf{Page Title:} List of members of the United States House of Representatives in the 67th Congress by seniority} \\
        \multicolumn{5}{p{0.6\linewidth}}{\textbf{Page Title:} List of members of the United States House of Representatives in the 67th Congress by seniority} \\

        \multicolumn{5}{l}{\textbf{Section Title:} List of Representatives by seniority} \\
        \hline
        \textbf{Rank} & \textbf{Representative} & \textbf{Party} & \textbf{District} & \textbf{Seniority date} \\
        \hline
        \multicolumn{5}{l}{\textbf{Twenty-three non-consecutive terms}} \\
        \hline
        \cellcolor{yellow}1 & Joseph G. Cannon & R & IL-18 & March 4, 1915 \\
        \hline
        \multicolumn{5}{l}{\textbf{Fifteen consecutive terms}} \\
        \hline
        \cellcolor{yellow}2 & Frederick H. Gillett & R & MA-2 & March 4, 1893 \\
        \hline
        \multicolumn{5}{l}{\textbf{Fourteen non-consecutive terms}} \\
        \hline
        \cellcolor{yellow}3 & Henry A. Cooper & R & WI-1 & March 4, 1921 \\
        \hline
        \multicolumn{5}{l}{\textbf{One term}} \\
        \hline
        \cellcolor{yellow}4 & ... & ... & ... & ...\\
        % \hline
        % \hline
        % \cellcolor{yellow}5 & ... & ... & ... & ...\\
        % \hline
        % \cellcolor{yellow}433 & ... & ... & ... & ...\\
        % \hline
        % \cellcolor{yellow}434 & ... & ... & ... & ...\\
        \hline
        \cellcolor{yellow}435 & Adam M. Wyant & R & PA-22 & March 4, 1921 \\
        \hline
        \multicolumn{5}{l}{\textbf{Members joining the House, after the start of the Congress}} \\
        % \hline
        % ... & ... & ... & ... & ...\\
        \hline
        \end{tabular}
        \label{tab:long_a}
    \end{subtable}
    \vspace{8pt}

    \begin{minipage}{0.98\linewidth}
    \raggedright
    % \small

        \textbf{T5-large before:} The 435th member of the United States House of Representatives in the 67th Congress was a member \markerrcontext{who joined the House after the start of Congress}. 
        \par\smallskip

        \textbf{\textsc{Llama 2-13B} before:} \markerrother{List of Representatives by seniority The table below lists the 100.} 
       
    \end{minipage}
    
    \vspace{6pt}
    
    \begin{subtable}[b]{\linewidth}
        \caption{\textbf{Transformed input with highlighted cells}}
        \vspace{4px}
        \begin{tabular}{p{0.7cm}|p{2.8cm}|p{1.0cm}|p{1cm}|p{2cm}|p{4.7cm}}
        
        \hline
        \multicolumn{6}{p{0.75\linewidth}}{\textbf{Page Title:} List of members of the United States House of Representatives in the 67th Congress by seniority} \\
        \multicolumn{6}{l}{\textbf{Section Title:} List of Representatives by seniority} \\
        \hline
        \textbf{Rank} & \textbf{Representative} & \textbf{Party} & \textbf{District} & \textbf{Seniority date} & \textbf{Term details}\\
        \hline
        % \multicolumn{5}{l} \\
        % \hline
        \cellcolor{yellow}1 & Joseph G. Cannon & R & IL-18 & March 4, 1915 & {\textbf{Twenty-three non-consecutive terms}}\\
        \hline
        \cellcolor{yellow}2 & Frederick H. Gillett & R & MA-2 & March 4, 1893 & {\textbf{Fifteen consecutive terms}} \\
        \hline
        \cellcolor{yellow}3 & Henry A. Cooper & R & WI-1 & March 4, 1921 &  {\textbf{Fourteen non-consecutive terms}}\\

        \hline
        \cellcolor{yellow}4 & ... & ... & ... & ...&  {\textbf{One term}}\\
        % % \hline
        % \hline
        % \cellcolor{yellow}5 & ... & ... & ... & ... & {\textbf{One term}}\\
        % \hline
        % \cellcolor{yellow}433 & ... & ... & ... & ... &  {\textbf{One term}}\\
        % \hline
        % \cellcolor{yellow}434 & ... & ... & ... & ... &  {\textbf{One term}}\\
        \hline
        \cellcolor{yellow}435 & Adam M. Wyant & R & PA-22 & March 4, 1921 &  {\textbf{One term}} \\
        \hline

        \end{tabular}
        \label{tab:complex_fix_a}
    \end{subtable}
    \vspace{8pt}
    
    \begin{minipage}{0.98\linewidth}
    \raggedright
    % \small
        \textbf{T5-large after:} There are 435 members of the United States House of Representatives in the 67th Congress.
        \par\smallskip
        \textbf{\textsc{Llama 2-13B} after:} 
        The table shows that there are 435 representatives in the 67th Congress, and they are ranked according to their seniority.
    \end{minipage}
    \lineacross{}
    \caption[Long table and nested headers: before and after transforming the input]{\textbf{Long input and nested headers.} The original 435-row input has nested term headers (a), and T5-large produces content from the irrelevant headers while \textsc{Llama 2-13B} generates incomplete output. The transformation flattens the nested headers into a \emph{Term details} column and keeps only the first and last ten ranks (b), which removes the errors in both models.}
    \label{tab:long_table}
    
\end{figure}

% \FloatBarrier 

\begin{figure*}[htb]
    \lineacross{}
    \setlength\extrarowheight{1pt}
    \small
    \definecolor{yellow}{rgb}{1,1,0.5}
    \definecolor{cby}{rgb}{0.91, 0.84, 0.42}
    \definecolor{cbora}{rgb}{1,1,0.5}
    \definecolor{red}{HTML}{DD0000}
    \vspace{-10px}

            \begin{subtable}[ht]{0.44\textwidth}
            \centering
            \vspace{-11px}
            \captionsetup{justification=raggedright,singlelinecheck=false, font=normalsize}
            \caption{\textbf{Original input with highlighted cells}}
            \vspace{4px}
            \begin{tabular}{p{2.7cm}|p{0.6cm}|p{0.9cm}}
                               
                % \multicolumn{3}{p{7cm}}{\textbf{Page Title:} 2012 Cardiff South and Penarth by-election} \\
                % \multicolumn{3}{p{6cm}}{\textbf{Section Title:} By-election result} \\
                \multicolumn{3}{p{5cm}}{\textbf{Page Title:} 2012 Cardiff South and Penarth by-election} \\
                \hline
                \textbf{Party} & \textbf{\%} & {\textbf{\(\pm \)}} \\
                \hline
                Conservative & 19.9 & 8.4 \\
                \hline
                \cellcolor{yellow}Liberal Democrat & 10.8 & \cellcolor{yellow}-11.5 \\ [1ex]
                \hline

            \end{tabular}
           
           \label{tab:swing_a}
       \end{subtable}
       % \hfill
       \begin{subtable}[ht]{0.54\textwidth}
            \centering

            \vspace{-2px}
            \captionsetup{justification=raggedright,singlelinecheck=false, font=small}
            \caption{\textbf{Transformed input with expanded header}}
            \vspace{1px}
           \begin{tabular}{p{2.7cm}|p{0.6cm}|p{3.5cm}}
                               
                \multicolumn{3}{p{6.7cm}}{\textbf{Page Title:} 2012 Cardiff South and Penarth by-election} \\
                % \multicolumn{3}{p{7cm}}{\textbf{Section Title:} By-election result} \\
                \hline
                \textbf{Party} & \textbf{\%} & \cellcolor{cbora}{\textbf{\(\pm \) \% difference with previous election}} \\
                % \textbf{Party} & \textbf{\%} & {\textbf{\(\pm \)}} \\
                \hline
                Conservative & 19.9 & 8.4 \\
                \hline
                \cellcolor{yellow}Liberal Democrat & 10.8 & \cellcolor{yellow}-11.5 \\ [1ex]
                \hline

            \end{tabular}
       
        \label{tab:swing_b}
        \end{subtable}
        \hfill
        \vspace{5px}

\begin{minipage}{0.97\textwidth}
\raggedright
\small

            {\textbf{T5-large before:} In the 2012 Cardiff South and Penarth by-election, the Liberal Democrats \markerrword{won} 11.5\% of the vote.}
            \par\smallskip
            {\textbf{T5-large after:} In the 2012 Cardiff South and Penarth by-election, the Liberal Democrats \markerrword{lost by} 11.5\%.} 
            \par\smallskip
            {\textbf{\textsc{Llama 2-13B} before:} 2012 Cardiff South and Penarth by-election was \markerrword{won} by the Liberal Democrats with a \markerrword{margin} of -11.5\%}. 
            \par\smallskip
            % \multicolumn{4}{p{6.8cm}}{\textbf{Before:} Norton defeated Republican Sprague Simonds \markerrword{with} 7.54\% of the vote.} \\ [1ex]
            {\textbf{\textsc{Llama 2-13B} after:} 2012 Cardiff South and Penarth by-election saw Liberal Democrat candidate lose by 11.5\% of the vote compared to the previous election.} 
                     
\end{minipage}

     \lineacross{}
     \caption[Uninformative header: before and after transforming the input]{\textbf{Uninformative header.} The original header contains only $\pm$ (\Cref{tab:swing_a}). After the explicit semantic header is included (\Cref{tab:swing_b}), \textsc{Llama 2-13B} no longer produces the WORD errors, whereas T5-large still does.}
    \label{tab:swing}

\end{figure*}

\subsubsection{\textbf{Symbols and uninformative values}} 
\label{subsubsec:politics}

Some column headers contain only a symbol, such as \( \pm \), which does not explicitly state what the value means. Election tables often have two percentage columns, the vote share in this election (\%) and swing percentage, i.e., the change in vote share from the previous election ($\pm$). The transformation replaces the $\pm$ header with a description of this change, which distinguishes it from the vote share column. In other samples, it also expands abbreviated coalition party names. In the example in \Cref{tab:swing}, all models produce errors on the original input. After the header is changed to `$\pm$\% difference compared with the previous election', both \textsc{Llama 2} models produce correct output, whereas both fine-tuned T5 models still produce errors. For readability, \Cref{tab:swing} shows only the T5-large and \textsc{Llama 2-13B} outputs.

% \Cref{tab:swing} shows an example where the header contains only \( \pm \). On the original input, all models produce errors. After the header is changed to `\( \pm \) \% difference compared with the previous election', both \textsc{Llama 2} models correct the error, whereas both fine-tuned T5 models still produce mistakes. \Cref{tab:swing} only shows T5-large and \textsc{Llama 2-13B} outputs for readability.

\subsubsection{\textbf{List and ordering of leader names}} 
\label{subsubsec:order}

The transformation does not change the order of leader names in the title. Instead, it records the leader-name order (\Cref{proc:order}) to examine whether this ordering contributes to the errors, and whether the transformations described earlier resolved them.

\begin{figure*}[ht]
    \lineacross{}
    \setlength\extrarowheight{1pt}

    \definecolor{yellow}{rgb}{1,1,0.5}
    \definecolor{cby}{rgb}{0.91, 0.84, 0.42}
    \definecolor{cbora}{rgb}{1,1,0.5}
    \definecolor{red}{HTML}{DD0000}
    % \vspace{-12px}
     \begin{subtable}[ht]{0.48\textwidth}
        \centering
        \small
        \vspace{-14px}
        \captionsetup{justification=raggedright,singlelinecheck=false, font=small}
        \caption{\textbf{Original input with highlighted cells}}
        \vspace{4px}
        % \begin{tabular}{p{1.5cm}| p{2.2cm}|p{1.3cm}|p{0.5cm}}
        \begin{tabular}{p{1.5cm}| p{2.1cm}|p{1.3cm}|p{0.6cm}}
            %\multicolumn{5}{c}{}\\
        % \hline
        \multicolumn{4}{p{6.5cm}}{\textbf{Page Title:} Chuck DeVore} \\
        \multicolumn{4}{p{6.5cm}}{\textbf{Section Title:} As U.S. Senate Candidate} \\
        \hline
        \textbf{Party} & \textbf{Candidate} & \textbf{Votes} & \textbf{\%}\\
        \hline
        Republican & \cellcolor{yellow}Carly Fiorina & 1,315,429 & \cellcolor{yellow}56.4\\
        Republican & \cellcolor{yellow}Tom Campbell & 504,289 & 21.7\\
        \cellcolor{yellow}Republican & \cellcolor{yellow}Chuck DeVore & 452,577 & \cellcolor{yellow}19.3\\
        Republican & \cellcolor{yellow}Al Ramirez & 42,149 & 1.8\\
        Republican & \cellcolor{yellow}Tim Kalemkarian & 19,598 & 0.8\\
        \hline

        \end{tabular}
    \end{subtable}
     \begin{subtable}[ht]{0.50\textwidth}
        \centering
        \small
        \vspace{-14px}
        \captionsetup{justification=raggedright,singlelinecheck=false, font=small}
        \caption{\textbf{Transformed input with highlighted cells}}
        \vspace{4px}
        % \begin{tabular}{p{1.5cm}| p{2.2cm}|p{1.3cm}|p{0.5cm}}
        \begin{tabular}{p{1.5cm}| p{2.1cm}|p{1.3cm}|p{0.6cm}}
            %\multicolumn{5}{c}{}\\
        % \hline
        \multicolumn{4}{p{6.5cm}}{\textbf{Page Title:} Chuck DeVore} \\
        \multicolumn{4}{p{6.5cm}}{\textbf{Section Title:} As U.S. Senate Candidate} \\
        \hline
        \textbf{Party} & \textbf{Candidate} & \textbf{Votes} & \textbf{\%}\\
        \hline
        \cellcolor{cbora}Republican & \cellcolor{yellow}Carly Fiorina & 1,315,429 & \cellcolor{yellow} 56.4\\
        \cellcolor{cbora}Republican & \cellcolor{yellow}Tom Campbell & 504,289 & \cellcolor{cbora} 21.7\\
        \cellcolor{yellow}Republican & \cellcolor{yellow}Chuck DeVore & 452,577 & \cellcolor{yellow} 19.3\\
        \cellcolor{cbora}Republican & \cellcolor{yellow}Al Ramirez & 42,149 & \cellcolor{cbora}1.8\\
        \cellcolor{cbora}Republican & \cellcolor{yellow}Tim Kalemkarian & 19,598 & \cellcolor{cbora}0.8\\
        \hline

        \end{tabular}
    \end{subtable}
    \hfill
    \begin{subtable}[ht]{0.99\textwidth}
        % \centering
        % \small
        \small
        % \vspace{76px}
        \captionsetup{justification=raggedright,singlelinecheck=false, font=small}
        % \vspace{70px}
        \vspace{2px}
        \caption{\textbf{Outputs before and after transforming the input}}
        \vspace{2px}

        \begin{tabular}{p{0.99\textwidth}}

            \textbf{T5-large before:} 
            DeVore was defeated by Republican Tom Campbell \markerrnumber{(56.4\%)}, \markerrcontext{Al Ramirez (19.3\%), and Tim Kalemkarian (21.7\%)}.\\
            % \vspace{1px}
            \textbf{T5-large after:} 
            DeVore was defeated in the U.S. Senate race by Republican nominees Carly Fiorina (56.4\%), Tom Campbell (21.7\%)\markerrcontext{, Al Ramirez (1.8\%) and Tim Kalemkarian (0.8\%).} \\
            \vspace{1px}

            \textbf{\textsc{Llama 2-13B} before:} 
            Carly Fiorina is the leading candidate for U.S. Senate with 56.4\% of the vote, followed by Tom Campbell with \markerrnumber{20.3\%}, Chuck DeVore with 19.3\%, and Al Ramirez with \markerrnumber{4.0\%}.\\
            % \vspace{1px}
            \textbf{\textsc{Llama 2-13B} after:}
            The Republican Party candidate who won the most votes in the U.S. Senate election was Carly Fiorina with 56.4\% of the total votes.\\

        \end{tabular}

     \end{subtable}
    % \vspace{-4px}
    \lineacross{}
    \caption[List and ordering of leader names: partially resolved example]{\textbf{List and ordering of leader names.} Original and transformed input with model outputs before and after transformation. After transformation, T5-large still states that DeVore was defeated by candidates who received fewer votes, a CONTEXT error, whereas \textsc{Llama 2-13B} no longer produces the NUMBER errors. Only T5-large and \textsc{Llama 2-13B} are shown for readability.}

    % \caption[List and ordering of leader names: partially resolved example]{\textbf{List and ordering of leader names.} Original and transformed input with model outputs before and after correction. After correction, T5-large still states that DeVore was defeated by candidates who received fewer votes, a CONTEXT error, whereas \textsc{Llama 2-13B} corrected the NUMBER errors. Only T5-large and \textsc{Llama 2-13B} are shown for readability.}

    \label{tab:totto_specific_input_prob_order_two}    
\end{figure*}

\begin{figure}[!htbp]
    \lineacross{}
    \setlength\extrarowheight{0pt}

    \definecolor{yellow}{rgb}{1,1,0.5}
    \definecolor{cby}{rgb}{0.91, 0.84, 0.42}
    \definecolor{cbora}{rgb}{1,1,0.5}
    \definecolor{red}{HTML}{DD0000}

    \begin{subtable}[ht]{\textwidth}
        \centering
        \small
         \vspace{-12px}
         \captionsetup{justification=raggedright,singlelinecheck=false, font=small}
        \caption{\textbf{Original input with highlighted cells}}
        \label{tab:order_other_a}
        \vspace{1px}
        \begin{tabular}{P{0.6cm}|P{1.2cm}|P{2cm}|P{1.5cm}|P{1.3cm}|P{2.6cm}|P{1.3cm}|P{1cm}}
            \multicolumn{8}{l}{\textbf{Page Title: Joseph Haslet}} \\
            \multicolumn{8}{l}{\textbf{Section Title:} Almanac} \\
            \hline
            \textbf{Year} & \textbf{Office} & \textbf{Subject} & \textbf{Party} &\textbf{\% Votes} & \textbf{Opponent} & \textbf{Party} & \textbf{\% Votes} \\
            \hline
            \cellcolor{yellow}1804 & \cellcolor{yellow}Governor & \cellcolor{yellow}Joseph Haslet& Republican & \cellcolor{yellow}48\% & \cellcolor{yellow}Nathaniel Mitchell & \cellcolor{yellow}Federalist & \cellcolor{yellow}52\%\\
            \hline
            \cellcolor{yellow}1807 & \cellcolor{yellow}Governor & \cellcolor{yellow}{Joseph Haslet} & Republican & \cellcolor{yellow}48\% & \cellcolor{yellow}George Truitt & \cellcolor{yellow}Federalist & \cellcolor{yellow}52\%\\
            \hline
        \end{tabular}
        \vspace{3pt}

        \begin{minipage}{0.98\textwidth}
        \raggedright
        \footnotesize
            \textbf{T5-large before: }
            Joseph Haslet \markerrword{was elected} Governor in 1804, \markerrword{defeating} Federalist Party candidate Nathaniel Mitchell in the election of 1807.
            \par\smallskip
            \textbf{\textsc{Llama 2-13B} before:} 1804, Joseph Haslet \markerrword{was elected} governor with 48\% of the vote. In 1807, he \markerrword{was re-elected} with 48\% of the vote.
        \end{minipage}
    \end{subtable}

    \vspace{2pt}

    \begin{subtable}[ht]{\textwidth}
        \centering
        \footnotesize
        \captionsetup{justification=raggedright,singlelinecheck=false, font=small}
        \caption{\textbf{Brief summary of the transformed input and model outputs}}
        \label{tab:order_other_b}

        \begin{minipage}{0.98\textwidth}
        \raggedright
        \footnotesize
            \textbf{Transformed input:} the \emph{Subject} header is renamed \emph{Candidate}, and the \emph{Party} cells for Haslet are added to the highlighted input; all other cells are unchanged.
            \par\smallskip
            \textbf{T5-large after:}
            In 1804 and 1807, Republican Joseph Haslet \markerrword{defeated} Federalist Nathaniel Mitchell and Federalist George Truitt.
            \par\smallskip
            \textbf{\textsc{Llama 2-13B} after:} 1804: Joseph Haslet (Republican) \markerrword{won} with 48\% of the votes. 1807: George Truitt (Federalist) won with 52\% of the votes.
        \end{minipage}
    \end{subtable}

    \lineacross{}
    \caption[List and ordering of leader names: unresolved example]{\textbf{List and ordering of leader names (unresolved example).} Joseph Haslet, the leader named in the page title, lost both elections (a). The transformed input table is not shown for readability; the transformation is described in words in (b). After transformation, T5-large still reports Haslet as winning both elections, and \textsc{Llama 2-13B} as winning in 1804.}
    % \caption[List and ordering of leader names: unresolved example]{\textbf{List and ordering of leader names (unresolved example).} The input shows that Joseph Haslet, the leader named in the page title, lost both elections (a). The transformed input table is not shown for readability; the transformation is described in words in (b). After transforming the input, T5-large still reports Haslet as winning both elections, and \textsc{Llama 2-13B} as winning in 1804 (b).}
    \label{tab:totto_specific_input_prob_order_three}
\end{figure}
In \Cref{tab:totto_specific_input_prob_order_two}, the title leader `Chuck DeVore' lost the Republican nomination among four other candidates. On the original input, T5-large reports incorrect vote shares and wrongly states that DeVore was defeated by candidates who received fewer votes, producing NUMBER and CONTEXT errors from the missing data. After the transformation includes the votes and party details for all candidates, both \textsc{Llama 2} models produce the correct output (only two model outputs are presented in \Cref{tab:totto_specific_input_prob_order_two} for readability). However, T5-large still states that DeVore was defeated by candidates who received fewer votes. This error cannot be classified as a NUMBER or WORD error: the vote shares are now correct, but the model draws the wrong conclusion from them, treating lower-polling candidates as having defeated DeVore. While the author captures this reasoning error as a CONTEXT error, the inter-annotator agreement reveals it to be a boundary case between CONTEXT and the other categories, as discussed further in \Cref{sec:ch5_discussion}. Both T5 models retain these errors, likely from patterns learned during fine-tuning on ToTTo.

\Cref{tab:totto_specific_input_prob_order_three} shows an example where input transformation does not fully resolve the errors. Joseph Haslet ran for Governor in 1804 and 1807 and lost both elections, yet the models favour him as the winner. The transformation is limited to including the party name and changing the header from \emph{Subject} to \emph{Candidate}, a minimal change made to test whether the header semantics affect the output. Despite this, T5-large still reports Haslet as defeating both opponents, and \textsc{Llama 2-13B} reports only the 1807 result correctly, while still reporting Haslet as the winner in 1804. This limitation, where the model favours a leader named in the page title, is discussed further in \Cref{sec:ch5_discussion}.

% \FloatBarrier
\raggedbottom
% \FloatBarrier

\begin{table}[t]
    \centering
    % \small
    \setlength{\arrayrulewidth}{0.5pt}
    \setlength\extrarowheight{2pt}

        \begin{tabular}{p{3.5cm} | P{0.9cm}   P{0.9cm} |  P{0.9cm} P{0.9cm}}
        \hline

        \multirow{2}{*}{\textbf{Category}} & \multicolumn{2}{c|}{\textbf{T5-base}} & \multicolumn{2}{c}{\textbf{T5-large}} \\  
        % \cline{2-5}
        & \textbf{Before} & \textbf{After} & \textbf{Before}  & \textbf{After}\\ 
        \hline

        \textbf{WORD} & 62 & 20 & 31  & 12\\
        \textbf{NAME} & 13 & 3 & 12 & 2 \\
        \textbf{DATE-DIMENSION} & 7 & 1 & 6  & 1\\
        \textbf{NUMBER} & 12  & 1 & 5 & 0 \\
        \textbf{OTHER} & 5 & 2 & 2 & 0 \\
        \textbf{CONTEXT} & 13 & 3 & 16  & 4 \\
        \textbf{ADDITION} & 2 & 1 & 2  & 1 \\
        \textbf{NON-ENGLISH} & 20 & 20 & 21 & 21 \\ [1ex]
        \hline
        \textbf{Total errors} & 134 & \textbf{51} & 95 & \textbf{41}\\ 
        \hline
        \textbf{Error reduction} & \multicolumn{2}{c|}{\textbf{62\%}} & \multicolumn{2}{c}{\textbf{57\%}} \\ [1ex]
        \hline
        \end{tabular}

    \caption[Human-annotated error counts for T5, before and after input transformation]{\textbf{Count of individual error annotations for 124 outputs from T5-base and 86 outputs from T5-large.} The table compares the error counts between `before' and `after' applying input transformation. Each sample can contain multiple errors.}

    \label{tab:ch5_errors_annotated}
\end{table}

\section{Results}
\label{sec:ch5_results}

The main study applies the transformation procedure to the error samples from the pilot study and re-annotates the outputs generated from the transformed input using the same error annotation protocol. The transformation is applied to the 169 unique samples behind these errors (124 for T5-base and 86 for T5-large, with 41 common to both), giving 210 outputs from transformed inputs across the two T5 models. \Cref{sec:ch5_correction_procedure} examined individual transformations with examples; this section reports the aggregate error counts before and after transformation, first for the two T5 models on the full set of error samples, then for all four models on the 40 challenging samples. These 40 samples were selected through purposive sampling from the T5-base error samples to cover every input problem type.

\paragraph{Error reductions on T5 models.}
\Cref{tab:ch5_errors_annotated} compares the error counts on 210 outputs before and after transformation for the two fine-tuned models across all categories. The transformations reduce the total errors from 134 to 51 for T5-base (62\%) and from 95 to 41 for T5-large (57\%). The fine-tuned models receive only the transformed input, with no prompt or instruction. NON-ENGLISH errors are unchanged (20 and 21), as they arise from the T5 tokenisation, not the input.

\paragraph{Error reductions on all four models.}
\Cref{tab:ch5fix_40_samples} reports the error counts for the 40 challenging samples across all four models, of which 21 are generic input problems and 19 are specific to the ToTTo \emph{Politics} data (\Cref{fig:ch5_input_problems}). The reductions are 46\% for T5-base, 53\% for T5-large, 52\% for \textsc{Llama 2-7B}, and 76\% for \textsc{Llama 2-13B}. The T5 reductions are smaller than on the full set of error samples (62\% and 57\%, \Cref{tab:ch5_errors_annotated}), as the 40 samples were selected as the most challenging. After input transformation, all four models produce substantially fewer errors despite their different sizes and architectures. The error reduction for the T5 models comes from the transformed input alone, while for the \textsc{Llama 2} models it comes from the transformed input together with the prompt that instructs them.

\begin{table*}[t]
    % \small
    % \footnotesize
    \centering
    \setlength{\arrayrulewidth}{0.5pt}
    \setlength\extrarowheight{2pt}
    %{\renewcommand{\arraystretch}{1.5}}

    \begin{adjustbox}{max width=\textwidth}
        
        \begin{tabular}{p{2.8cm} | P{0.9cm}  P{0.9cm} | P{0.9cm}  P{0.9cm} | P{0.9cm}  P{0.9cm} | P{0.9cm}  P{0.9cm}} 
        \hline
        \multirow{2}{*}{\textbf{Category}} & \multicolumn{2}{c|}{\textbf{T5-base}} & \multicolumn{2}{c|}{\textbf{T5-large}} & \multicolumn{2}{c|}{\textbf{\textsc{Llama 2-7B}}} & \multicolumn{2}{c}{\textbf{\textsc{Llama 2-13B}}} \\
        & \textbf{Before} & \textbf{After} & \textbf{Before} & \textbf{After }& \textbf{Before}  & \textbf{After} & \textbf{Before}  & \textbf{After}\\ 
        \hline
        % \hline
        \textbf{WORD} & 27 & 18 & 21 & 12 & 23 & 15 & 23 & 5\\
        
        \textbf{NAME} & 7 & 3 & 6 & 2 & 2 & 1 & 3 & 0\\
        % \hline
        \textbf{DATE-DIMEN} & 2  & 1 & 1 & 1 & 2 & 0 & 1 & 0 \\
        % \hline
        \textbf{CONTEXT} & 8  & 3 & 7 & 2 & 6 & 2 & 4 & 0 \\
        % \hline
        \textbf{NUMBER} & 4  & 1 & 1  & 0 & 7 & 1 & 6 & 1 \\
        % \hline
        \textbf{OTHER} & 0 & 0 & 0 & 0 & 5  & 0 & 1 & 0\\
        % \hline
        \textbf{ADDITION} & 0 & 0 & 0 & 0 & 5 & 5 & 7 & 5\\
        \hline
        \textbf{Total errors} & 48  & \textbf{26} & 36 & \textbf{17} & 50 & \textbf{24} & 45 & \textbf{11}\\ [1ex]
        \hline
        \textbf{Error \newline reduction} & \multicolumn{2}{c|}{\textbf{46\%}} & \multicolumn{2}{c|}{\textbf{53\%}} & \multicolumn{2}{c|}{\textbf{52\%}} & \multicolumn{2}{c}{\textbf{76\%}} \\ [1ex]
        \hline
        \end{tabular}
    \end{adjustbox}
    %\lineacross{}
    \vspace{2px}
    \caption[Human-annotated error counts for T5 and Llama 2, before and after input transformation]{\textbf{Error counts for the 40 challenging samples, before and after input transformation.} The four models are compared across error categories; each sample may contain multiple errors. Overall error reductions are shown in bold.}
    \label{tab:ch5fix_40_samples}
    \vspace{4px}
    \begin{adjustbox}{max width=\textwidth}
        \begin{tabular}{p{2.8cm} | P{0.9cm}  P{0.9cm} | P{0.9cm}  P{0.9cm} | P{0.9cm}  P{0.9cm} | P{0.9cm}  P{0.9cm}} 
            \hline
            \multirow{2}{*}{\textbf{Category}} & \multicolumn{2}{c|}{\textbf{T5-base}} & \multicolumn{2}{c|}{\textbf{T5-large}} & \multicolumn{2}{c|}{\textbf{\textsc{Llama 2-7B}}} & \multicolumn{2}{c}{\textbf{\textsc{Llama 2-13B}}} \\
            & \textbf{Before} & \textbf{After} & \textbf{Before} & \textbf{After }& \textbf{Before}  & \textbf{After} & \textbf{Before}  & \textbf{After}\\ 
            \hline
            \textbf{No error \newline (Higher is better)} & 0  & 12 & 3 & 16 & 2 & 17 & 5  & 23 \\
            % \hline
            \textbf{Omissions} & 0 & 6 & 3 & 8 & 2 & 4 & 4 & 8 \\[1ex]
            \hline
            % \hline
        \end{tabular}
    \end{adjustbox}       
    %\lineacross{}
    \vspace{2px}
    \caption[No-error and omission counts, before and after transformation]{\textbf{No-error and omission counts for the 40 challenging samples, before and after transformation.} Transforming the input increases the number of error-free outputs, but also increases omissions: some models stop making factual errors and instead omit part of the input content.}
    \label{tab:ch5_omi_and_err_free}
\end{table*}

The reduction differs across error categories and models for the 40 challenging samples (\Cref{tab:ch5fix_40_samples}):
\begin{itemize}
    \item WORD errors, mostly incorrect verbs and prepositions, are the most common category across all models. After transformation, \textsc{Llama 2-13B} produces 78\% fewer WORD errors, while T5-base, T5-large, and \textsc{Llama 2-7B} produce 33\%, 42\%, and 34\% fewer.
    \item NAME and CONTEXT errors fall by at least half in every model. A CONTEXT error combines facts from the input into a false relation, so its reduction suggests that transforming the input also reduces errors in how facts are related, not only surface errors such as an incorrect name, number, or word.
    \item NUMBER errors, more frequent in the \textsc{Llama 2} models than in T5 on the original input, are substantially reduced after transformation. Both \textsc{Llama 2} models resolve all DATE-DIMENSION and OTHER errors.
    \item ADDITION errors are more common in the \textsc{Llama 2} models than in T5. Despite the instruction to use only the given information in the input, both \textsc{Llama 2} models still produce five ADDITION errors each after transformation.
\end{itemize}

\Cref{tab:ch5_omi_and_err_free} reports the error-free outputs and omissions from the manual error analysis of the 40 challenging samples. The transformed input increases the number of error-free outputs (\textit{no error}, higher is better). In contrast, \textit{omissions} increase after transformation (lower is better). The models omit part of the input when the transformed input contains several column variables across multiple records, or when the table structure is complex. For the fine-tuned T5 models, this may reflect omission patterns learned during training. This trade-off is worth noting, but omissions are outside the scope of this thesis, which focuses on factual accuracy (faithfulness) over completeness.

\subsection{Model-Specific Results for Different Input Problems}
\label{subsec:results_diff_inputs}

Among the 40 challenging samples, \Cref{fig:ch5_dicussion_input_problems} plots the results for the four models, showing only the samples that produced an error or omission under the original input. Each pair of bars compares the counts before transformation (left) and after (right) for each input problem type. The remaining error-free samples are not shown in the chart; their counts are reported in \Cref{tab:ch5_omi_and_err_free}. The comparison shows that transformation reduces errors more for some input problems than others. 

% It also shows that the models differ in their reductions for each problem.

An input often combines several problem types. In such cases, each input is assigned to a single dominant category:
\begin{itemize}
\item An input with a leader-name ordering problem is assigned to that category, regardless of any other problems it contains.
\item An input with complex sentence-form content, but no ordering problem, is assigned to the complex table type.
\item Symbol-based and uninformative values are specific to the politics domain and mostly occurred as a standalone problem. The few samples that also had insufficient input are treated as uninformative values.
\item An input with only one problem is assigned to that problem; non-atomic cells, insufficient input, and long input with nested headers mostly appeared as standalone problems. 
\end{itemize}

\input{charts/four_charts}
% \FloatBarrier

% presents how each of the four models is performing before data corrections (left bars) and after data corrections (right bars) for each of the input problem types. 

% \todo{to make the xtick label in fig 5.10 clearer}

\paragraph{Non-atomic cells.} Non-atomic cells are split into single-record and multiple-record bars in \Cref{fig:ch5_dicussion_input_problems} to compare the two cases. T5-large and \textsc{Llama 2-13B} resolve over 90\% of the errors for both cases. T5-base and \textsc{Llama 2-7B} resolve over 60\% of the errors but retain errors on a few samples after transformation, particularly for multiple-record cells where several records share a cell.

\paragraph{Insufficient input.} The transformation resolves all factual errors for T5-base, T5-large, and \textsc{Llama 2-13B}. \textsc{Llama 2-7B} adds unsupported information for one sample.

\paragraph{Complex table.} These inputs contain sentence-form descriptions that require context beyond the table, and account for only two of the 40 samples. The transformation cannot resolve this content and only addresses other known problems that occur alongside it (\Cref{tab:complex_table_input_prob}), such as non-atomic cells or insufficient input. T5-base does not resolve the errors, T5-large omits the content for one sample, and the \textsc{Llama 2} models resolve the problem only partially.

\paragraph{Long input.} \textsc{Llama 2-13B}, \textsc{Llama 2-7B}, and T5-large avoid the factual errors on the reduced tables, especially those with fewer than 20 rows. T5-base produces the most errors on this problem type.

% \todo{to check: change uninformative headers to values- it can be in cells/headers}

\paragraph{Symbols and uninformative values.} Of the eight samples in this problem type, \textsc{Llama 2-13B} produces correct output for five, \textsc{Llama 2-7B} for four, and both T5 models for three.

% Of the eight samples in this problem type, \textsc{Llama 2-13B} corrects the factual errors in five, \textsc{Llama 2-7B} corrects them in four, and both T5 models correct them in three.

\paragraph{List and ordering of leader names.} This is the hardest problem for the T5 models. \textsc{Llama 2-13B} performs best on this problem, producing correct output for nine of the eleven samples, while \textsc{Llama 2-7B} produces correct output for three and errors on the remaining eight.

While some inputs remain difficult, especially leader-name ordering, the overall results show that transforming the tabular input improves the outputs across all four models.

\subsection{Inter-annotator Agreement}
\label{subsec:ch5_inter_annotation}

The author, as the primary annotator, manually annotated the errors for both T5 models: 1,508 outputs before transformation (754 for each model) and 210 after transformation. For the \textsc{Llama 2} models, the annotation covered a total of 160 outputs before and after transformation. Two additional annotators each annotated 60 outputs from the four models, before and after transformation. The annotators volunteered for this experiment without compensation (see \Cref{subsec:annotation_procedure} in \Cref{chap:methodology}). Each annotator received a document with the error-category definitions, the guidelines, and examples of error annotations (see \Cref{app:totto_annotation}). The document included the input table with the highlighted cells and the surrounding cells for context. Each annotator spent about three hours on the task. The author screened the candidate annotators beforehand through a trial annotation and excluded those who did not follow the guidelines reliably.

\begin{table}[!h]
    \centering
    % \raggedright
    \setlength{\arrayrulewidth}{0.5pt}
    \setlength\extrarowheight{2pt}
    % \small

    {\renewcommand{\arraystretch}{1.5}}
    % \lineacross{}
    \begin{adjustbox}{max width=\textwidth}

    % \begin{adjustbox}{width=\textwidth}
     \begin{tabular}{l|c|c|c|c|c|c|c|c|c|c}
            % \hline
            \toprule
            \textbf{ERROR} & \textbf{ALL AGREE} & \textbf{WORD} & \textbf{NAME} & \textbf{DATE-DIM} &\textbf{ NUMBER} & \textbf{OTHER} & \textbf{CONTEXT} & \textbf{ADDITION} & \textbf{NO ERROR} & \textbf{TOTAL} \\
            \midrule
            \textbf{WORD} & 17 & 0 & 0 & 0 & 2 & 0 & \textcolor{red}{9} & \textcolor{red}{3} & 0 & 31 \\
            % \hline
            \textbf{NAME} & 3 & 0 & 0 & 0 & 0 & 0 & 2 & 0 & 0 & 5 \\
            % \hline
            \textbf{DATE-DIM} & 1 & 0 & 0 & 0 & 0 & 0 & 2 & 0 & 0 & 3 \\
            % \hline
            \textbf{NUMBER} & 2 & 2 & 0 & 0 & 0 & 0 & 0 & 0 & 0 & 4 \\
            % \hline
            \textbf{OTHER} & 2 & 0 & 0 & 0 & 0 & 0 & 0 & 0 & 1 & 3 \\
            % \hline
            \textbf{CONTEXT} & 7 & \textcolor{red}{9} & 2 & 2 & 0 & 0 & 0 & \textcolor{red}{6} & 0 & 26 \\
            % \hline
            \textbf{ADDITION} & 12 & 1 & 0 & 0 & 0 & 0 & 5 & 0 & 0 & 18 \\
            % \hline
            \textbf{NO ERROR} & 15 & 0 & 0 & 0 & 0 & 1 & 0 & 0 & 0 & 16 \\
            \bottomrule
             % \multicolumn{10}{|l|}{Fleiss kappa (\(k\) or \(\frac{pa-pe}{1-pe}\))} & 0.622 \\
    \end{tabular}
    
    \end{adjustbox}
    \begin{tabular}{l}

            {\textbf{Fleiss' kappa overall agreement for three annotators, $k = {(pa - pe)}/{(1 - pe)}$}} = \textbf{0.622} \\
            % \lineacross{}
            % \bottomrule

            % \hline
            % \bottomrule
        \end{tabular}
        \lineacross{}
    
        % \vspace{0.1px}
        \caption[Fleiss' kappa agreement among three annotators on 60 samples]{\textbf{Fleiss` Kappa coefficient: overall agreement on 60 samples among three annotators.} `All agree' column signifies unanimous agreement on error types, while other columns show unique error selections.}
         \label{tab:ch5_fleiss_kappa}
         % \lineacross{}
\end{table}

\Cref{tab:ch5_fleiss_kappa} presents the agreement as a confusion matrix. The \emph{all agree} column shows the number of outputs where all three annotators chose the same error category, and the other columns show how often an annotator selected a different category. The annotators usually agreed on the error span, but the disagreements concentrated on the CONTEXT, WORD, and ADDITION categories, highlighted in red. An annotator overlooked an error in only one case, an output with an OTHER error (see the NO ERROR column in \Cref{tab:ch5_fleiss_kappa}).

\begin{figure}[!tbp]
    \lineacross{}
    \setlength\extrarowheight{1pt}
    % \footnotesize
    % \small

    \definecolor{yellow}{rgb}{1,1,0.5}
    \definecolor{cbora}{RGB}{255,217,191}

    \begin{subtable}[ht]{0.49\textwidth}
        \vspace{-12px}
        \subcaption{\textbf{Original input with highlighted cells}}
        \label{tab:insuf_minn_a}
        \vspace{2px}
        \begin{tabular}{P{3.1cm}|P{1.4cm}|P{1.4cm}}
        \multicolumn{3}{l}{\textbf{Page Title:} Minnesota Amendment 2} \\
        % \multicolumn{3}{l}{\textbf{Section Title:} Results} \\
        \hline
        \textbf{Choice} & \textbf{Votes} & \textbf{\% Votes} \\
        \hline
        Referendum failed No & 1,588,752 & \cellcolor{yellow}53.84 \\
        \hline
        Yes & 1,362,030 & \cellcolor{yellow}46.16 \\
        \hline
        \end{tabular}
        
        \vspace{4px}
        \begin{tabular}{p{7cm}}
            {\textbf{Outputs before:}} \\
            \textbf{T5-base:} Minnesota Amendment 2 was \markerrword{approved} by 53.84\% of voters, \markerrcontext{with a turnout of} 46.16\%. \\ [1ex]
            \textbf{\textsc{Llama 2-7B}:} 53.84\% of Minnesota voters voted \markerrword{for} Amendment 2.
        \end{tabular}
    \end{subtable}
    \begin{subtable}[ht]{0.49\textwidth}
        \vspace{-12px}
        \subcaption{\textbf{Transformed input with highlighted cells}}
        \label{tab:insuf_minn_b}
        \vspace{2px}
        \begin{tabular}{P{3.1cm}|P{1.4cm}|P{1.5cm}}
        \multicolumn{3}{l}{\textbf{Page Title:} Minnesota Amendment 2} \\
        % \multicolumn{3}{l}{\textbf{Section Title:} Results} \\
        \hline
        \textbf{Choice} & \textbf{Votes} & \textbf{\% Votes} \\
        \hline
        \cellcolor{yellow}Referendum failed No & 1,588,752 & \cellcolor{yellow}53.84 \\
        \hline
        \cellcolor{yellow}Yes & 1,362,030 & \cellcolor{yellow}46.16 \\
        \hline
        \end{tabular}
        
        \vspace{4px}
        \begin{tabular}{p{7cm}}
            \textbf{Outputs after:} \\
            \textbf{T5-base:} Minnesota Amendment 2 was defeated by 53.84\% of voters, while 46.16\% voted in favor. \\ [1ex]
            \textbf{\textsc{Llama 2-7B}:} 53.84\% of voters voted no on Amendment 2, while 46.16\% voted yes.
        \end{tabular}
    \end{subtable}
    \vspace{-4px}
    \lineacross{}
    \captionsetup{
    font={normalfont,normalsize},
    justification=raggedright,
    singlelinecheck=false
}
    \caption[Example of insufficient input: CONTEXT versus ADDITION boundary case]{\textbf{Example of insufficient input, illustrating the CONTEXT versus ADDITION error boundary case.} The original input (see \Cref{tab:insuf_minn_a}) does not highlight the vote choices; including them (see \Cref{tab:insuf_minn_b}) removes the errors. The phrase `with a turnout of' can be read as a CONTEXT or an ADDITION error; two annotators marked it CONTEXT and one ADDITION.}
    \label{tab:totto_insuf_input_prob}
\end{figure}

\paragraph{Boundary case example.} The insufficient-input example in \Cref{tab:totto_insuf_input_prob} shows one such boundary case where the annotators did not agree. In the original input, the vote choices, `Referendum failed No' and `Yes' are not highlighted, so the models cannot attribute the right number to each choice. T5-base incorrectly reports the amendment as `approved' and applies the phrase `with a turnout of' to the `Yes' vote share of 46.16\%. This reads as either a CONTEXT error, since the model reinterprets an input value as a turnout, or an ADDITION error, since turnout is new information not mentioned in the input. Two annotators marked it as CONTEXT and one as ADDITION.

Despite these boundary cases, the three annotators reached a Fleiss' kappa of 0.622, which indicates substantial agreement. The consistent agreement on error spans indicates that the annotators reliably identify errors, even for the few examples where an error could belong to more than one category.

% We observed that the models omitted part of the information either when the corrected tabular data had multiple column variables for more than two records or when the tabular structure was complex. In the case of fine-tuned models, it learned to omit some information during the fine-tuning process. 

\section{Discussion}
\label{sec:ch5_discussion}

The results support the hypothesis of this chapter (\Cref{subsec:ch5_hypothesis}): a table-to-text model produces factual errors when the tabular input is not in a standard form, and transforming the input reduces those errors. The results also answer the three sub-questions. First, the input characteristics that cause the factual errors are six recurring input problems (\Cref{sec:ch5_input_problems}). Second, transforming the input reduces the errors in the fine-tuned T5 models by 46\% and 53\% on the 40 challenging samples. Third, the error reduction generalises to the prompted \textsc{Llama 2} models, with reductions of 52\% for \textsc{Llama 2-7B} and 76\% for \textsc{Llama 2-13B}. Together, these results answer RQ2 and show that the input is a major source of these errors.

\paragraph{Insights from the error annotation protocol.} The fine-grained error annotation identified the specific errors that each input problem causes and supported their systematic transformation (\Cref{alg:ch5_correction_procedure}). While automatic metrics assess quality at the surface level, they do not reveal the individual errors or the input problems behind them. WORD errors are the most common category across every model, and every model reduces them after transformation. NAME, NUMBER, and CONTEXT errors also reduce across the models, which shows that the input problems affect the models in similar ways regardless of their size or architecture. 

\begin{corr}
\paragraph{Reorganised available information versus supplied missing context.}\label{corr:15} Some transformations reorganise information already available to the model: the split of \textit{non-atomic cells}, the \textit{flattened nested headers}, and the \textit{long tables reduced to their first and last ten rows} change only the structure of the input, as the values are already present. Other transformations supply context that the highlighted input lacks: they \textit{add missing cells from the source table}, \textit{replace symbols} such as $\pm$ with explicit labels, and \textit{expand party abbreviations}. Both kinds of transformation reduce factual errors (\Cref{subsec:results_diff_inputs}). The added cells resolve all factual errors for three of the four models on insufficient input, and the split of non-atomic cells resolves over 90\% of the errors for T5-large and \textsc{Llama 2-13B}. The explicit labels for symbols and uninformative values help the \textsc{Llama 2} models more than the fine-tuned T5 models.
\end{corr}

\paragraph{Structural input problems.} The models differ mainly in the degree of reduction and on the harder input problems. Most models still favour the leader named first in the title metadata, so this ordering problem is only partly resolved. Complex sentence-form tables also cannot be fully transformed, as the sentence-form content has no tabular form. The errors from these two input problems arise from the structure of the input itself.

\paragraph{Relation to prior work.} Other work has addressed the input problems in ToTTo through the model, by fine-tuning it on the raw table for a subset of samples. \citet{chen-etal-2022-towards-table} acknowledged that the target cells in the ToTTo tabular input are not always highlighted; they proposed the \emph{Table Structure Understanding and Text Deliberation Approach}. This approach uses a template to capture all facts from the raw table for 1.2K training samples (only for inputs with fewer than eight rows and columns), and applies hierarchical multi-head attention to model the table structure during fine-tuning. Though it could retain the facts for simpler tables (the full table instead of highlighted cells) and fix the insufficient input problem, it still has limitations for non-atomic cells, uninformative cells, longer tables, complex tabular structures, and leader-name ordering. The transformation procedure in this chapter targets these cases directly, by transforming the highlighted cells instead of passing the full raw table. It improves the output for any model that reads it, including the fine-tuned T5 and prompted \textsc{Llama 2} models.

\paragraph{A data-side intervention.} The transformation works at the level of the input (data) and produces key (header) and value (cell) pairs in a consistent structure, with atomic, complete, and informative cell values. \citet{dusek-etal-2019-semantic} found a similar result on the \textit{E2E} dataset \citep{novikova-etal-2017-e2e}: semantic noise in the input causes errors in the output, and cleaning the input reduces them. This chapter extends that finding to the more heterogeneous tables of ToTTo.

\section{Conclusion}
\label{sec:ch5_conclusion}

This chapter established that the form of the tabular input affects the factual accuracy of table-to-text generation. The transformation converted the input into a standard form (atomic cells, complete details, informative values, and flattened headers) and reduced factual errors across four models of different sizes and architectures. The study spans a shift in how models are used: it began with the T5 models fine-tuned in 2022 and considered parameter-efficient methods with LoRA. The main study then moved to the \textsc{Llama 2} models used through prompting, which was effective at lower computational cost. Prompting has become the dominant approach in 2026 and now supports longer context lengths.

The transformation reduced most errors, but it could not resolve the sentence-form content in complex tables, which has no atomic form. The next chapter extends this investigation to the unstructured play-by-play logs of NBA games (\Cref{chap:input_nba}). These unstructured logs contain similar input problems to those studied in this chapter: each play is a sentence-form description, and the logs also show non-atomic values, insufficient input, uninformative symbols for the points scored, and long input. To address these problems, an automated preprocessing pipeline extracts the key information from the sentence-form descriptions into atomic cells, completes the missing details, and adds informative values. This creates the row-structured and JSON-structured forms. These two structured forms and the original unstructured logs make up the three representations compared to study how input structure affects factual accuracy. The NBA input is temporal, with over 450 rows recording second-by-second changes across a game, making it longer and more complex. Open-source models released from July 2024 support larger context lengths \citep{grattafiori2024llama3herdmodels} and can process these long inputs. The study applies the same error-annotation protocol with minimal changes.

\paragraph{Limitations.} This study covers a single domain, the \emph{Politics} subset of ToTTo, though \Cref{chap:input_nba} extends the investigation to a different domain. The transformation in this chapter is applied manually, whereas \Cref{chap:input_nba} uses an automated preprocessing pipeline to transform the unstructured input into a structured format with a defined set of headers. The models used in this study (released 2020--2023) are old and much less capable than leading models in 2026, so the results may differ for current models. The inter-annotator study showed that the annotators agreed on the error span but disagreed on the category, which points to a need for simpler and more clearly separated error categories.

\chapter{The Impact of Input Structure on LLM Summaries of Complex NBA Data \label{chap:input_nba}}

\section{Introduction}
\label{sec:ch6_introduction}

\Cref{chap:input_problems} transformed the quality of tabular input by splitting non-atomic cells, completing missing values, and replacing uninformative symbols. These transformations reduced factual errors in every model evaluated, from fine-tuned T5 to prompted \textsc{Llama 2}. One transformation already changed the structure of the input rather than its values: flattening nested headers in long tables removed most of the errors on those inputs, as each value was then mapped to its correct header. However, the transformations could not resolve two input problems. Models still favoured the leader named first in the page title, even when that leader lost the election, and complex tables held sentence-form content, which has no atomic form. In both cases, the cell values were correct, but the order of named entities and sentence-form description in the input led to factual errors in the output; both problems relate to input structure. This chapter therefore shifts the focus from input quality to input structure and studies it on a more complex data source: the play-by-play logs of NBA games.

For the complex play-by-play data, input structure becomes a design choice only when a model has a long context length, i.e., the maximum number of tokens the model can take as input. Early LLMs such as \textsc{Llama 2} \citep{touvron2023llama}, studied in \Cref{chap:input_problems}, supported a context of only 4,096 tokens. Later LLMs such as \textsc{Llama 3.1} \citep{grattafiori2024llama3herdmodels} accept inputs of over 100,000 tokens. With this context length, the same data can be given as a \textit{row-structured} table, a \textit{JSON} object, or the original \textit{unstructured} log (a table in which each play is a sentence-form description alongside time and score columns). As discussed in \Cref{chap:background}, \citet{kawarada-etal-2024-prompting} found that input structure affects output quality; when generating stock market comments from short sequences of stock prices, formats that placed each price next to its timestamp, such as Python dictionaries and row-linearised tables, outperformed plain-text templates and markup tables in HTML or LaTeX. In their input, each price relates to a single timestamp, whereas each play in an NBA play-by-play log relates players and teams to an action, its outcome, the time, and the score. A faithful summary must preserve these relations across several hundred plays, and it is not known whether the same input structures work at this scale.

This chapter addresses this gap by giving the same play-by-play data to two open LLMs, \textsc{Llama 3.1} and \textsc{Qwen 2.5}, in three input structures: \textit{row}, \textit{JSON}, and \textit{unstructured}. Each model generates one summary per game for 30 NBA games from each input structure. The main study manually annotates the factual errors in these game summaries with the error categories defined in \Cref{chap:methodology} and compares the error counts across three input structures and two models. A supplementary study then tests whether LLM judges can detect these errors to complement human annotation.

\subsection{Research Questions}
\label{subsec:ch6_rqs}

This chapter addresses two of the research questions from \Cref{chap:introduction}. The main study addresses RQ3 on NBA play-by-play data, and the supplementary study addresses RQ4 on both play-by-play and box-score data.

\begin{description}[leftmargin=0pt, itemsep=6pt]
    \item[RQ3 (Input Structure):] How does the input structure, whether row-structured, JSON, or unstructured, impact the factual error rates and error types in complex data-to-text summaries?
    \begin{enumerate}[label=\textbf{RQ3.\arabic*}, leftmargin=4em, topsep=4pt]
        \item Does input structure affect the factual error rate in the generated summaries, and which structure leads to the fewest?
        \item How does the impact of input structure differ between the models studied?
        \item How does input structure affect each error category?
    \end{enumerate}
    \item[RQ4 (LLM-as-a-Judge):] To what extent do LLM judges agree with human annotation of factual errors in complex data-to-text summaries when they follow the same error annotation protocol as the human annotators?
    \begin{enumerate}[label=\textbf{RQ4.\arabic*}, leftmargin=4em, topsep=4pt]
        \item Do the judges mark the same error spans as the human annotators?
        \item Do the judges assign the same error categories to those spans?
        \item Does the judges' agreement with the human annotation differ between summaries generated from \textit{row}, \textit{JSON} and \textit{unstructured} play-by-play input?
        \item Do the judges agree more closely with the human annotation on summaries generated from box-score data (aggregated team and player statistics) than on summaries generated from play-by-play data (an event log of over 450 plays per game, each with its clock time and effect on the score)?
        \item For the same box-score summaries, does the judges' agreement with the human annotation change when the judges receive the box score as \textit{JSON} input rather than as \textit{row-structured} input?
    \end{enumerate}
    
\end{description}

The main study addresses RQ3 and was published at INLG 2025 \citep{sundararajan-etal-2025-input}. \Cref{sec:ch6_input} explains the choice of NBA data, describes the play-by-play and box-score data, and introduces the three input structures. The main study then sets out its experimental design in \Cref{sec:ch6a_experiment}, reports the error counts by input structure, model and error category in \Cref{sec:ch6a_results}. \Cref{sec:6a_discussion} discusses the impact of each input structure and concludes its findings in \Cref{sec:main_conclusion}. The supplementary study addresses RQ4 and is in preparation for submission to ACL Rolling Review (ARR). It describes the LLM-as-a-judge setup in \Cref{sec:ch6_llm_judge} and compares the judges with the human annotation on play-by-play and box-score summaries in \Cref{sec:llm_judge_results_pbp,sec:llm_judge_results_bs}. \Cref{sec:ch6b_discussion} discusses the findings and limitations of the supplementary study, and \Cref{sec:ch6b_conclusion} answers RQ4 and concludes the chapter.

\section{NBA Game Data and Input Structures}
\label{sec:ch6_input}

\subsection{NBA Game Data}
\label{subsec:nba-data}

This chapter uses NBA basketball because a single game produces a dense record of events and player statistics. In American football (NFL), most plays gain or lose yards (move the ball forward or backward on the field) without changing the score, and points come mainly from occasional touchdowns and field goals. In ESPN play-by-play logs, \citet{hu-etal-2024-sportsmetrics} report an average of 466 plays per NBA game, compared with 173 plays per NFL game. {\color{corrblue}\label{corr:11}The reported NBA play count is consistent with the 30 games in this study, whose Basketball Reference play-by-play logs contain an average of 469 plays per game, with a maximum of 534 plays in a game that went to overtime.} \citet{hu2024can} further show that an NBA quarter averages 29 scoring plays out of 116, compared with 2 out of 43 plays in an NFL quarter. LLMs often failed to count the total points of NBA quarters, although they counted NFL quarters accurately \citep{hu2024can}. 

\begin{table}[t]
\centering
\small
\begin{tabular}{p{3.5cm} p{1.8cm} p{7.4cm}}
\toprule
\textbf{Statistic} & \textbf{Box score} & \textbf{Play-by-play description} \\
\midrule
\multicolumn{3}{l}{\emph{(a) Scoring}} \\
\textbf{Free throw} (1 point)  & FTM, FTA  & Anthony Davis makes free throw 1 of 2 \\
\textbf{Two-point field goal} \newline (2 points)   & FGM, FGA & Trae Young makes 2-pt layup from 2 ft; \newline De'Andre Hunter makes 2-pt dunk at rim \\
\textbf{Three-point field goal} \newline (3 points) & FGM, FGA, 3PM, 3PA & LeBron James makes 3-pt jump shot from 25 ft \\
\textbf{Missed field goal}\newline (0 points) & FGA (3PA if a three) & Trae Young misses 3-pt jump shot from 25 ft \\
\midrule
\multicolumn{3}{l}{\emph{(b) Other offensive statistics}} \\
\textbf{Assist}  & AST  & Trae Young makes 2-pt jump shot from 2 ft (\textit{assist by Clint Capela}) \\
\textbf{Offensive rebound}  & ORB  & Offensive rebound by Clint Capela \\
\textbf{Turnover} & TOV  & Turnover by Jalen Johnson (traveling) \\
\midrule
\multicolumn{3}{l}{\emph{(c) Defensive statistics}} \\
\textbf{Defensive rebound}  & DRB  & Defensive rebound by LeBron James \\
\textbf{Steal}  & STL  & Turnover by Jalen Johnson (bad pass; \textit{steal by Gabe Vincent}) \\
\textbf{Block}  & BLK & De'Andre Hunter misses 2-pt layup from 10 ft (\textit{block by LeBron James}) \\
\textbf{Personal foul}  & PF  & Personal foul by Dyson Daniels (drawn by Anthony Davis) \\
\bottomrule
\end{tabular}
\caption[Player statistics in an NBA game: box score and play-by-play]{\textbf{Player statistics in an NBA game and how the box score and the play-by-play record them.} The play-by-play descriptions come from the Lakers versus Hawks game in \Cref{tab:row_example}; other structured columns are not shown here for readability. M and A stand for made and attempted, so FGM is field goals made and FGA field goals attempted. The play-by-play records each event once, whereas the box score gives each player's totals for the whole game. A field goal is any made shot other than a free throw, so FGM counts both two-point and three-point field goals, and a player's points are $2 \times \text{FGM} + \text{3PM} + \text{FTM}$. Total rebounds are ORB $+$ DRB. Assists, steals, and blocks appear in brackets within another player's event (in italics).}
\label{tab:nba-stats}
\end{table}

To count points from the NBA play-by-play logs, a model must track three types of shots, each worth a different number of points. A free throw adds one point, and a field goal adds two points, or three when the shot is taken from beyond the three-point line. Most plays also update the statistics of the players involved (\Cref{tab:nba-stats}). On offence, these statistics include points from field goals and free throws, assists, offensive rebounds, and turnovers; on defence, they include steals, blocks, defensive rebounds, and personal fouls. A summary of an NBA game draws on many of these numbers, and claims such as scoring runs and lead changes combine several plays. These dense and interdependent statistics make NBA games a challenging scenario for LLMs that must report scoring accurately when summarising a full game.

Each game records these statistics twice: as individual events in the play-by-play logs, and as aggregated team-level and player-level totals in the box score\footnote{The examples in this chapter refer to teams by their nickname, such as the Lakers for the Los Angeles Lakers. \Cref{app:nba-teams} lists the full team names.}. The main study generates summaries from the play-by-play, which records each event in order, with its period (Q1 to Q4, or OT for overtime), its time, the players involved, and the score after it. The play-by-play also records other events that change no player statistic in \Cref{tab:nba-stats}, such as substitutions, timeouts, and jump balls. The box score gives each player's and each team's totals for the whole game, so each value aggregates many plays in the play-by-play. It also provides game information, such as the date and arena, and the line score, which lists each team's points in each quarter and in overtime. The supplementary study uses summaries generated from the box score, which provide a comparison with the play-by-play summaries (\Cref{sec:ch6_llm_judge}).

% Preamble: \usepackage{xcolor} \usepackage{soul}
\begin{figure}[t]
\centering
\definecolor{pbpcol}{HTML}{B3E2D5}  % green (Okabe-Ito bluish green tint): play-by-play
\definecolor{boxcol}{HTML}{FAF0A0}  % yellow (Okabe-Ito yellow tint): box score
\definecolor{nocol}{HTML}{F7C4AE}   % salmon (Okabe-Ito vermilion tint): not in game data
\definecolor{bothcol}{HTML}{E1D5EE} % purple: both
\newcommand{\hlP}[1]{{\sethlcolor{pbpcol}\textbf{\hl{#1}}}\textsuperscript{P}}
\newcommand{\hlB}[1]{{\sethlcolor{boxcol}\textbf{\hl{#1}}}\textsuperscript{B}}
\newcommand{\hlN}[1]{{\sethlcolor{nocol}\textbf{\hl{#1}}}\textsuperscript{N}}
\newcommand{\hlPB}[1]{{\sethlcolor{bothcol}\textbf{\hl{#1}}}\textsuperscript{P,B}}
\lineacross{}
\vspace{8pt}
\begin{minipage}{\linewidth}
\small
\setlength{\parindent}{0pt}
\setlength{\parskip}{5pt}
\hlP{Trae Young hit a 3-pointer with 7.4 seconds left in overtime} and the Atlanta Hawks held on for their \hlN{sixth straight win}, beating the \hlN{slumping} Los Angeles Lakers \hlPB{134-132} on Friday.

\hlB{LeBron James scored 39 points and Anthony Davis had 38}, \hlN{but it wasn't enough to prevent Los Angeles from taking its third straight loss and seventh defeat in nine games}.

[\ldots]

\hlP{With the score tied at 119, the Hawks had the final possession of regulation}. \hlP{Young's 3-pointer was blocked by Max Christie} and \hlN{James collided with Davis going for the loose ball, sending the 39-year-old to a knee in pain}.

\smallskip
\setlength{\parskip}{0pt}
\begin{itemize}\setlength{\itemsep}{0pt}
\item[\textsuperscript{N}] \textbf{Not in the game data:} the streaks and \emph{slumping} need results of earlier games, the play-by-play records a jump ball but no collision or injury, and the game data contain no player ages.
\item[\textsuperscript{P}] \textbf{Play-by-play:} the event-level data records the winning 3-pointer in the last seconds of overtime, the tie at 119, and Christie's block on the final possession of regulation. A box score gives only totals, so it cannot place these events in the game.
\item[\textsuperscript{P,B}] \textbf{Both:} the final score, which the last scoring play and the team totals both give.
\item[\textsuperscript{B}] \textbf{Box score:} the points of James and Davis. The play-by-play records each of their scoring plays, but not their total scores.
\end{itemize}
\end{minipage}
\vspace{6pt}
\lineacross{}
\caption[Excerpt from a professional game recap]{\textbf{Excerpt from a professional game recap.} The recap covers the Los Angeles Lakers versus Atlanta Hawks game on 6 December 2024, written by the Associated Press and published by CBS Sports. Superscript letters mark the source of each claim: not in the game data (N), play-by-play (P), and box score (B).}

\label{fig:recap-sources}
\end{figure}

\subsection{Game Summaries}
\label{subsec:nba-prior}

Earlier data-to-text work on NBA games generated summaries from box scores. The \textit{RotoWire} dataset \citep{wiseman-etal-2017-challenges} pairs each box score with a human-written summary, and approximately 40\% of the content in these summaries is not grounded in the input box score \citep{wang-2019-revisiting}. A model trained on such pairs tends to produce content that its input does not support, and training on a cleaned version of the dataset improved the fidelity of the output \citep{wang-2019-revisiting}. Other NLG systems trained on \textit{RotoWire}, such as models with a content selection and planning stage \citep{puduppully-et-al-2019-planning} or a hierarchical encoder \citep{Rebuffel2020Hierarchical}, made an average of at least 16 factual errors per summary \citep{thomson2023evaluating}.

To show what a human-written summary of these games contains, \Cref{fig:recap-sources} presents an excerpt from the professional recap of one game in this study; such recaps are similar to the reference summaries in \textit{RotoWire}. In this excerpt, the winning and losing streaks need results of earlier games, and the game data contain neither the collision between James and Davis nor the age of James. A system that receives only the box score and play-by-play cannot produce these claims. For this reason, both the generation and the evaluation in this study \textit{rely only on the game data}, without a human-written reference text. The excerpt also shows that key moments (clutch moments) such as the game-winning 3-pointer in overtime appear only in the play-by-play, whereas the box score gives totals such as each player's and each team's points, assists and blocks.
 
As discussed in \Cref{subsec:nba-data}, \citet{hu-etal-2024-sportsmetrics} use NBA play-by-play data to test whether LLMs can compute player and team points, so their work focuses on reasoning and aggregation rather than generation. Outside the sports domain, \citet{10.1145/3616855.3635752} show that the input format of a general table, such as HTML, XML, JSON, Markdown, or natural language with separators, affects LLM performance on structural tasks such as cell lookup and size detection and on downstream tasks such as question answering, fact verification, and sentence-level table-to-text generation. The main study instead compares three input structures for generating paragraph-length summaries from the complete play-by-play data of a game.

\subsection{Three Input Structures}
\label{subsec:input-structures}

This study gives the models the play-by-play data of each game in three input structures, which all contain the same plays. All three come from the raw play-by-play logs on Basketball Reference\footnote{For example, \url{https://www.basketball-reference.com/boxscores/pbp/202501010DET.html}.}. For the \textit{row} and \textit{JSON} inputs, the preprocessing step assigned clear column names and split the sentence-form description of each play into atomic fields: the primary and secondary player, event type, action type, outcome, distance, and points scored. Each play also received a team field, which the original log indicates only by column position, and a period field from the quarter headers of the original log. The score of each play was split into the cumulative score of each team. Regular expressions and task-specific rules were used to normalise the values. The \textit{row} and \textit{JSON} inputs also retain the original sentence-form description of each play, so they contain the same information as the \textit{unstructured} input, with the atomic fields added. The three input structures present the same plays as follows (\Cref{tab:row_example,fig:play_json,tab:unstructured_ot1}):

\begin{figure}[t]
\centering
\small
\captionsetup[subfigure]{justification=centering}
\begin{subtable}[t]{\linewidth}
\centering
\resizebox{\linewidth}{!}{%
\begin{tabular}{@{} l l l l l p{5cm} @{}} 
\toprule
\textbf{Time} & \textbf{Period} & \textbf{Team} & \textbf{Primary Player} & \textbf{Secondary Player} & \textbf{Play Description} \\
\midrule

2:56.0 & OT1 & Los Angeles Lakers & Anthony Davis & N/A & Anthony Davis makes free throw 1 of 2 \\
2:56.0 & OT1 & Los Angeles Lakers & Anthony Davis & N/A & Anthony Davis makes free throw 2 of 2 \\
2:45.0 & OT1 & Atlanta Hawks & De'Andre Hunter & LeBron James & De'Andre Hunter misses 2-pt layup from 10 ft (block by LeBron James) \\
2:44.0 & OT1 & Atlanta Hawks & N/A & N/A & Offensive rebound by Team \\
2:33.0 & OT1 & Atlanta Hawks & Trae Young & N/A & Trae Young makes 2-pt layup from 2 ft \\
% 2:13.0 & OT1 & Los Angeles Lakers & LeBron James & N/A & LeBron James makes 3-pt jump shot from 25 ft \\

\bottomrule
\end{tabular}
}
\subcaption{\textbf{Temporal information, Team and Player details, and Play description in row-structured input.}}
\end{subtable}

\vspace{1em}

\begin{subtable}[t]{\linewidth}
\centering
\resizebox{\linewidth}{!}{%
\begin{tabular}{@{} l l l l l l l @{}}  
\toprule
\textbf{Event Type} & \textbf{Action Type} & \textbf{Outcome} & \textbf{Distance (ft)} & \textbf{Current Points Scored} & \textbf{LAL Cum. Score} & \textbf{ATL Cum. Score} \\
\midrule
Shot & Free Throw & Made & N/A & LAL: 1 & LAL: 123 & ATL: 123 \\
Shot & Free Throw & Made & N/A & LAL: 1 & LAL: 124 & ATL: 123 \\
Shot & Layup & Missed & 10 & No points scored & LAL: 124 & ATL: 123 \\
Rebound & Offensive & N/A & N/A & No points scored & LAL: 124 & ATL: 123 \\
Shot & Layup & Made & 2 & ATL: 2 & LAL: 124 & ATL: 125 \\
% Shot & Jump Shot & Made & 25 & LAL: 3 & LAL: 127 & ATL: 125 \\

\bottomrule
\end{tabular}
}
\subcaption{\textbf{Structured event and score details in row-structured input.}}
\end{subtable}

\caption[Excerpt of the row-structured play-by-play input]{\textbf{Excerpt of row-structured play-by-play input representation (partial game).} This is one table, split into upper and lower panels for readability. `N/A' indicates that the attribute does not apply. In the released dataset, such fields are stored as \texttt{None}.}
\label{tab:row_example}
\end{figure}
\begin{figure}[t!]
  \raggedright
  \small
    \lstset{showstringspaces=false}
  \begin{lstlisting}[language=json,breaklines=true,]
{
  "time": {
    "period": "OT1",
    "clock": "2:33.0"
  },
  "team": "Atlanta Hawks",
  "play_details": {
    "description": "Trae Young makes 2-pt layup from 2 ft",
    "event": {
      "type": "Shot",
      "action": "Layup",
      "outcome": "Made",
      "distance": "2 ft",
      "points": 2
    },
    "players": {
      "primary_player": "Trae Young"
    }
  },
  "score": {
    "points_scored": "ATL: 2",
    "cumulative": {
      "LAL": 124,
      "ATL": 125
    }
  }
}
  \end{lstlisting}
  \caption[JSON representation of a play-by-play event]{\textbf{Hierarchical JSON representation of a single play-by-play event.} Every play in the JSON input has this structure.}
  \label{fig:play_json}
\end{figure}
\begin{figure*}[!tp]
\centering
\small
\resizebox{\linewidth}{!}{%
\begin{tabularx}{\textwidth}{l X c c c X}
\toprule
\textbf{Time} & \textbf{LA Lakers} & \na\ & \textbf{Score} & \na\ & \textbf{Atlanta} \\
\midrule
% 5:00.0 & Start of 1st overtime & \na\ & \na\ & \na\ & \na\ \\
% 5:00.0 & Jump ball: A. Davis vs.~O. Okongwu (J. Johnson gains possession) & \na\ & \na\ & \na\ & \na\ \\
% ... (events omitted for brevity)
3:05.0 & \na\ & \na\ & 122--123 & \na\ & Turnover by J. Johnson (bad pass; steal by G. Vincent) \\
2:56.0 & Shooting foul by O. Okongwu (drawn by A. Davis) & \na\ & 122--123 & \na\ & \na\ \\
2:56.0 & \na\ & \na\ & 122--123 & \na\ & C. Capela enters the game for O. Okongwu \\
2:56.0 & A. Davis makes free throw 1 of 2 & 1.0 & 123--123 & \na\ & \na\ \\
2:56.0 & A. Davis makes free throw 2 of 2 & 1.0 & 124--123 & \na\ & \na\ \\
2:45.0 & \na\ & \na\ & 124--123 & \na\ & D. Hunter misses 2-pt layup from 10 ft (block by L. James) \\
2:44.0 & \na\ & \na\ & 124--123 & \na\ & Offensive rebound by Team \\
2:33.0 & \na\ & \na\ & 124--125 & 2.0 & T. Young makes 2-pt layup from 2 ft \\
% 2:13.0 & L. James makes 3-pt jump shot from 25 ft & 3.0 & 127--125 & \na\ & \na\ \\
\bottomrule
\end{tabularx}
}
\caption[Excerpt of the unstructured play-by-play input]{\textbf{Excerpt of unstructured play-by-play input from the first overtime (OT1), partial game.} The table shows raw log text from \href{https://www.basketball-reference.com/boxscores/pbp/202412060ATL.html\#q5}{Basketball-Reference}, with columns for team descriptions, per-event points, and the cumulative score. The input has no attribute-level schema in the header. Event semantics are embedded in free-text team columns, and cells are \emph{non-atomic}: one span may combine event type, participants, outcome, distance, and points. Fields that do not apply to an event are shown as \na{}.}
% \caption[Excerpt of the unstructured play-by-play input]{\textbf{Excerpt of unstructured play-by-play input (partial game).} The table shows raw log text from \href{https://www.basketball-reference.com/boxscores/pbp/202412060ATL.html\#q5}{Basketball-Reference}. The input has no attribute-level schema in the header; event semantics are embedded in free-text team columns, and cells are \emph{non-atomic}; one span may combine event type, participants, outcome, distance, and points. Fields that do not apply to a given event are shown as \na\.}

\label{tab:unstructured_ot1}
\end{figure*}

\begin{itemize}
    \item \textbf{Row-structured}: a flattened event-by-event format with atomic values in each column.
    \item \textbf{JSON}: a hierarchical representation that groups the fields of each play into nested key-value objects, such as time, event, players, and score.
    \item \textbf{Unstructured}: the original play-by-play log, a table in which each play is a sentence-form description alongside time and score columns, so the event type, players, outcome, and distance have no fields of their own. This study applied only light regex-based cleanup, such as removing extra spaces around player names and actions.
\end{itemize}

The figures show plays from the first overtime of the Lakers versus Hawks game in each structure. Trae Young's layup at 2:33.0, for example, appears as a \textit{row} with one value per column, as a nested \textit{JSON} object, and in the \textit{unstructured} input as a log entry with the time, the score and the points scored, where the play itself is the sentence-form description ``T. Young makes 2-pt layup from 2 ft'' in the Atlanta column.

The three input structures differ in length. A game has about 28,000 tokens as \textit{row} input, between 70,000 and 80,000 as \textit{JSON} input, and about 13,000 as \textit{unstructured} input (see \Cref{subsec:models} for how tokens were counted).

% The generated summaries averaged 408 words for \textsc{Llama} and 505 words for \textsc{Qwen}. 

\section{Experimental Setup for the Main Study}
\label{sec:ch6a_experiment}

\subsection{Game Selection Criteria}
\label{subsec:ch6a_game_selection}

\begin{figure}[!t]
    \centering
    % color defs (as you had)
    \definecolor{colorblindlightgreen}{rgb}{0.67, 0.9, 0.65}
    \definecolor{dimgray85}{RGB}{85,85,85}
    \definecolor{gainsboro229}{RGB}{229,229,229}
    \definecolor{lightsalmon255159159}{RGB}{255,159,159}
    \figline[1.0pt]
    \begin{tikzpicture}
        \begin{axis}[
          ybar,
          bar width=12pt,
          width=0.75\linewidth,
          height=0.30\linewidth,
          enlarge x limits=0.20,
          ymin=0,
          % --- only left & bottom axes; no top/right ---
          axis lines*=left,
          axis line style={black},
          tick pos=left,                 % ticks only on left/bottom
          grid=none,                          % <-- turn grids off
          xmajorgrids=false, ymajorgrids=false, % <-- explicit (belt & braces)
          x grid style={draw=none}, y grid style={draw=none}, % <-- ensure no lines
          % axis background/.style={fill=gainsboro229},
          % axis line style={white},
          xlabel={Absolute score difference between two teams (points)},
          ylabel={No.\ of games},
          symbolic x coords={{$\leq$3},{4--9},{10--19},{$\geq$20}},
          xtick=data,
          tick label style={font=\small},
          label style={font=\small},
          nodes near coords,
          nodes near coords align={vertical},
          every node near coord/.append style={
            font=\footnotesize,
            /pgf/number format/precision=0,
            text=black
          },
        ]
          % Total (no outline)
          \addplot+[fill=lightsalmon255159159, draw=none] coordinates {
            ({$\leq$3},55) (4--9,130) (10--19,136) ({$\geq$20},98)
          };
    
          % Stratified sample (no outline)
          \addplot+[fill=dimgray85, draw=none] coordinates {
            ({$\leq$3},4) (4--9,9) (10--19,10) ({$\geq$20},7)
          };
        \end{axis}
    \end{tikzpicture}
    
    \caption[Stratified random sampling of NBA games]{\textbf{Games by final margin.} For each stratum (\emph{absolute score difference: $\leq 3$, 4--9, 10--19, $\geq 20$}), the left bar shows the total number of NBA games in Dec.~2024 -- Jan.~2025, and the right bar shows the stratified sample used in our study. Values above bars are counts.}
    \label{fig:strata_doublebar}
    \figline[1.0pt]
\end{figure}
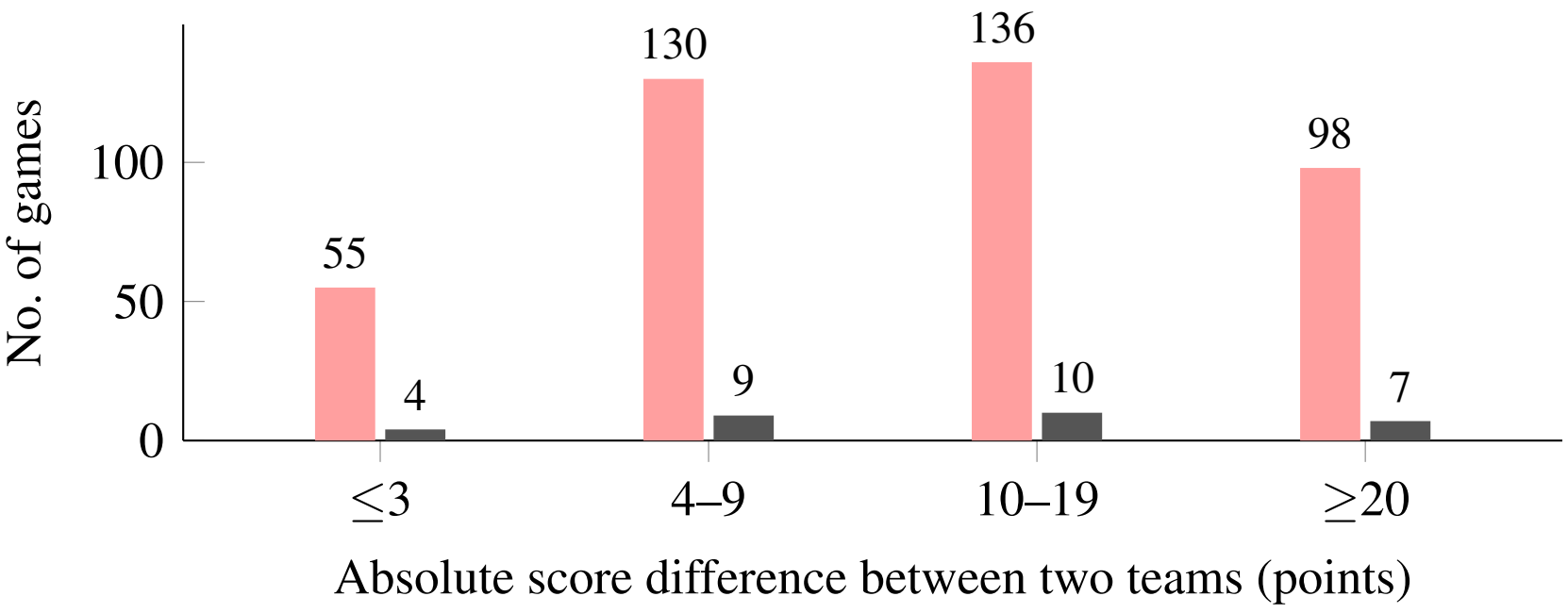

\Cref{fig:strata_doublebar} shows the stratified random sampling based on the final point difference (\emph{absolute score difference between two teams}). This study collected all NBA games from Dec.~2024--Jan.~2025 to limit potential data contamination \citep{balloccu-etal-2024-leak}, partitioned them into four strata ($\leq 3$, 4--9, 10--19, $\geq 20$ point differences) and randomly sampled within each stratum. This gives 30 games in proportion to the size of each stratum.

\subsection{Model Details}
\label{subsec:models}

This study selected two open-source LLMs released before the 2024--25 NBA season to mitigate data contamination: \LlamaVer{3.1}{70B} (Jul.~2024; \citealt{grattafiori2024llama3herdmodels}) and \QwenVer{2.5-72B} (Sep.~2024; \citealt{Yang2024Qwen25TR}). \LlamaVer{3.1}{70B} was accessed via the Together AI API \citep{togetherai2025} and \QwenVer{2.5-72B} via Alibaba Cloud's AI platform \citep{alibaba2025ai}. Both models used the same decoding settings (\Cref{tab:model-specs}). The maximum output length was 2,000 tokens for \LlamaVer{3.1}{70B} and 1,536 tokens for \QwenVer{2.5-72B}, well above the length of the generated summaries.

\begin{corr}
\paragraph{Model inclusion criteria.}\label{corr:12c} \textsc{Llama-3.1-70B} and \textsc{Qwen-2.5-72B} were among the strongest LLMs with openly released model weights when this study began. Both support a context window of 128K tokens, which is needed for the play-by-play input: a single game reaches 70,000 to 80,000 tokens in the JSON structure\footnote{Input lengths in \Cref{subsec:input-structures} were counted with the \texttt{cl100k\_base} encoding of tiktoken (\url{https://github.com/openai/tiktoken}), which gives one consistent measure across the three input structures.} (\Cref{subsec:input-structures}), well beyond the 4,096 tokens of the \textsc{Llama 2} models studied in \Cref{chap:input_problems}, so each game fits in a single prompt in all three structures. Their similar size (70B and 72B parameters) allows a direct comparison between them.
\end{corr} 

\begin{table*}[t]
\centering
\captionsetup{justification=centering}
\small
\begin{adjustbox}{max width=\textwidth}
\begin{tabular}{l c c l c l}
\toprule
\textbf{Model} & \textbf{Parameters} & \textbf{Release} & \textbf{Prompt} &
\textbf{Temperature} & \textbf{API Platform} \\
\midrule
\LlamaVer{3.1}{70B} & 70B & Jul.~2024 & Zero-shot & 0 & Together AI API \\
\QwenVer{2.5-72B}   & 72B & Sep.~2024 & Zero-shot & 0 & Qwen (Alibaba) \\
\bottomrule
\end{tabular}
\end{adjustbox}
\caption[Generation LLM specifications]{\textbf{Specifications of the generation LLMs.} All runs are zero-shot with temperature 0.}
\label{tab:model-specs}
\end{table*}

\paragraph{Prompt.}
The prompt follows best-practice guidance from Google \citep{google2025prompt} for zero-shot, task-focused generation: a clear role definition, step-by-step instructions, explicit output constraints, and specifications of style and tone. This study finalised the prompt after multiple trials and used the same prompt for all three input structures, except for the description of the input format. This keeps the prompt as a controlled condition. The prompt also matches two justification strategies that \citet{calo-etal-2026-justify} describe: published best practice and an iterative development process. \Cref{fig:ch6_generation_prompt} in \Cref{app:generation-prompt} shows the final prompt for \textit{JSON} input.

% The prompt for each input structure was finalised after multiple trials, and differs only in the description of the input format. This prompt matches two justification strategies that \citet{calo-etal-2026-justify} describe: published best practice and an iterative development process. This study used the same prompt for all three input structures, which keeps the prompt as a controlled condition. \Cref{fig:ch6_generation_prompt} in \Cref{app:generation-prompt} shows the final prompt for JSON input.

% In the terms of \citet{calo-etal-2026-justify}, this prompt rests on published best practice and an iterative development process, and it keeps the prompt as a controlled condition across the three input structures. \Cref{fig:ch6_generation_prompt} shows the final prompt for JSON input.

% The prompt for each input structure was finalised after multiple trials. \Cref{fig:ch6_generation_prompt} shows the final prompt.

% We designed the prompt following best-practice guidance from Google \citep{google2025prompt} for zero-shot, task-focused generation: a clear role definition, step-by-step instructions, explicit output constraints, and style/tone specifications. We then customised the wording for each input (unstructured, row-structured, JSON) after multiple trials. The final prompt used in our experiments is shown in \Cref{fig:ch6_generation_prompt}.

\subsection{Annotation Protocol}
\label{subsec: annotation} 

This study annotates factual and semantic errors with the manual error annotation protocol described in \Cref{chap:methodology}, which adapts the protocol of \citet{thomson2023evaluating}.  For each error, the annotator marks the error span, assigns an error category, and gives a correction, such as the right word or number, that makes the sentence true. The adapted protocol splits the original WORD category into WORD-OBJECTIVE, for wrong words or phrases that the input data can verify, and WORD-SUBJECTIVE, for opinion-based words or phrases that the play-by-play data do not support.

The adapted protocol also defines CONTEXT differently from the original protocol. In \Cref{chap:casestudy}, the annotators found that the definition modified for ToTTo annotations, `phrases in the output that are misleading from the given input', was easy to misinterpret and overlapped with NAME and WORD, which led to a narrower definition in \Cref{chap:input_problems}. Even with that definition, CONTEXT was one of the categories on which annotators agreed least in the ToTTo study: all three annotators agreed in only 7 of the 26 cases labelled CONTEXT (\Cref{tab:ch5_fleiss_kappa}). To make the category easier to apply consistently, this study changes the definition further for the NBA studies. 

In the original protocol, a CONTEXT error is a statement that is literally true but misleading, as in the following representative example:

\begin{quote}
Joe scored 20 points for Team A. \markerrcontext{Sam} scored 10 points.
\end{quote}

The second sentence is a CONTEXT error if Sam scored 10 points for Team B: the statement is true, but the reader would assume that Sam played for Team A.

This study uses CONTEXT only for a player written as if he played for a team or in a game when he did not. This case occurred in the play-by-play summaries, and the annotator can check it directly against the data. More subtle cases depend on how an annotator reads the framing of a sentence, as in the following example:

\begin{quote}
The game was marked by several key moments, \markerrwordobj{including} a strong performance by LeBron James, who scored 32 points and dished out 10 assists.
\end{quote}

The word \emph{including} presents James's performance over the whole game as one of the key moments of the game. The original protocol marks \emph{including} as a CONTEXT error, as the statement is literally true but misleading. This study marks such framing errors as WORD-OBJECTIVE: the correction replaces a word, such as \emph{including} with \emph{as well as}. Conversely, the original protocol would label many of the CONTEXT cases in this study as NAME. This definition was a design choice to reduce disagreement between annotators, and CONTEXT counts in this thesis are not directly comparable with studies that use the original protocol.

The protocol has seven error categories: NUMBER, NAME, WORD-OBJECTIVE, WORD-SUBJECTIVE, CONTEXT, NOT-CHECKABLE, and OTHER. \Cref{sec: error_category} describes each category in detail. The error counts from this manual annotation form the basis of the statistical comparison across input structures. For readability in the examples, a coloured superscript on each erroneous span indicates its error category.

% \begin{quote}
% \textbf{Partial summary:} With the Lakers trailing by two points, James hit a three-pointer with \markerrnumber{4.1} seconds remaining to give his team a \markerrwordobj{one-point lead}. \emph{However}, the Hawks \markerrwordobj{were able to tie the game on} a layup by Young, sending the game into overtime.
% \end{quote}
% We followed the manual error annotation methodology to annotate seven error categories as elaborated in \cref{sec: error_category}. 
   
% We evaluate factual and semantic errors using a manual error-annotation protocol rather than automatic metrics such as ROUGE \citep{lin-2004-rouge} or BLEU \citep{papineni-etal-2002-bleu}. We refine the annotation scheme \citep{thomson2023evaluating} by splitting the original \emph{Word} category into \emph{Word-objective} (verifiable, fact-checkable wording errors) and \emph{Word-subjective} (opinion-based wording not grounded in the play-by-play).

% \paragraph{Notation.}

% \begin{itemize}[leftmargin=1.2em, itemsep=0.2ex, topsep=0.2ex, parsep=0pt, partopsep=0pt]
%   \item \markerrnumber{10}~$\to$~\emph{6} \hfill (U: Number)
%   \item \markerrname{LeBron James}~$\to$~\emph{Anthony Davis} \hfill (N: Name)
%   \item \markerrwordobj{free throw}~$\to$~\emph{layup} \hfill (Wo: Word-objective)
%   \item \markerrwordsub{pivotal moment} \hfill (Ws: Word-subjective)
%   \item \markerrcontext{Christian Wood}~$\to$~\emph{Cam Whitmore} \hfill (C: Context)
%   \item \markerrnotcheckable{third straight victory} \hfill (X: Not Checkable)
%   \item \markerrother{other} \hfill (O: Other)
% \end{itemize}

\subsection{Hypotheses}
\label{sec: hypotheses} 

This study tests three hypotheses about how input structure and model choice affect error rates in LLM-generated summaries:

\begin{itemize}
    \item \textbf{H1 – Input Structure Effect:}  
    Error rates differ significantly across input formats; structured inputs (\textit{row-structured }and \textit{JSON}) are expected to produce fewer errors than \textit{unstructured} input.
    \item \textbf{H2 – Model Effect:}  
    Error rates differ significantly between the two large language models (\LlamaVer{3.1}{70B} and \QwenVer{2.5-72B}), with one model expected to perform better overall.
    \item \textbf{H3 – Interaction Effect:}  
    The effect of input structure on error rates depends on the model, suggesting that some models perform better with certain input structures.
\end{itemize}

To test these hypotheses, this study conducts a two-way repeated-measures ANOVA on the error rate of each summary (total annotated errors per 100 words). Input structure and model are treated as within-subjects factors and game as the subject.

% To test these hypotheses, this study conducts a two-way repeated measures ANOVA on the error rate of each summary (total annotated errors per 100 words), with input structure and model as within-subjects factors and game as the subject.

\section{Main Study: Results from Human Evaluation}
\label{sec:ch6a_results}

The annotation identified 3,312 errors across 180 play-by-play summaries generated for 30 NBA games (2 models $\times$ 3 input structures). \LlamaVer{3.1}{70B} averaged 408 words per summary, whereas \QwenVer{2.5-72B} averaged 505 words. To compare factual accuracy across both models and all three input structures, this section reports normalised error rates, i.e., errors per 100 words (see \Cref{tab:errors_overall}). 
% \Cref{tab:errors_by_type} shows the breakdown by error type.

\begin{table}[ht]
  \centering
  \small
  \begin{adjustbox}{max width=\columnwidth}
    \begin{tabular}{l c c}
      \toprule
      \textbf{Metric} & \textbf{\textsc{Llama-3.1-70B}} & \textbf{\textsc{Qwen-2.5-72B}} \\
      \midrule
      Total errors & 1{,}575 & 1{,}737 \\
      Total words  & 36{,}709 & 45{,}474 \\
      \textbf{Error rate} (per 100 words) & \textbf{4.29} & \textbf{3.82} \\
      \bottomrule
    \end{tabular}
  \end{adjustbox}
  \caption[Total errors and normalised error rates]{\textbf{Total errors and normalised error rates.} Values are aggregated across 30 games and three input structures (90 summaries per model). Normalised error rate is the number of errors per 100 words: (total errors / total words) $\times$ 100.}
  \label{tab:errors_overall}
\end{table}

% \begin{table}[ht]
%   \centering
%   % \small
%   \begin{adjustbox}{max width=\columnwidth}
%     \begin{tabular}{l c c}
%       \toprule
%       \textbf{Error type} & \textbf{\textsc{Llama-3.1-70B}} & \textbf{\textsc{Qwen-2.5-72B}} \\
%       \midrule
%       NUMBER          & 1.82 & 0.93 \\
%       NAME              & 0.66 & 0.80 \\
%       WORD OBJECTIVE   & 1.35 & 1.25 \\
%       WORD SUBJECTIVE & 0.31 & 0.61 \\
%       CONTEXT          & 0.10 & 0.19 \\
%       NOT CHECKABLE & 0.05 & 0.04 \\
%       OTHER            & 0.00 & 0.00 \\
%       \bottomrule
%     \end{tabular}
%   \end{adjustbox}
%   \caption{\textbf{Normalised error rates by error type and model}, aggregated across all summaries and three input formats. Each rate is computed as (errors of that type / total words) $\times 100$. The sum of all error types equals the overall error rate reported in \Cref{tab:errors_overall}, up to rounding.}
%   \label{tab:errors_by_type}
% \end{table}

\begin{table}[htbp]
\centering
\small
\begin{adjustbox}{max width=\textwidth}
\begin{tabular}{llccccccc}
\toprule
\textbf{Model} & \textbf{Input structure} & \textbf{Mean} & \textbf{Median} & \textbf{Std Dev} & \textbf{Min} & \textbf{Max} & \textbf{95\% CI} & \textbf{Reduction (\%)} \\
\midrule
Llama & Row          & 3.44 & 3.48 & 0.99 & 1.61 & 5.76  & [3.07, 3.81] & 53 \\
Llama & JSON         & 2.35 & 2.38 & 0.62 & 1.32 & 3.64  & [2.12, 2.58] & 68 \\
Llama & Unstructured & 7.26 & 7.04 & 1.44 & 5.32 & 11.88 & [6.73, 7.80] & -- \\
Qwen  & Row          & 3.03 & 2.82 & 0.55 & 2.24 & 4.33  & [2.82, 3.24] & 51 \\
Qwen  & JSON         & 2.34 & 2.19 & 0.78 & 1.06 & 4.09  & [2.05, 2.63] & 62 \\
Qwen  & Unstructured & 6.18 & 6.07 & 0.85 & 4.95 & 8.33  & [5.87, 6.50] & -- \\
\bottomrule
\end{tabular}
\end{adjustbox}
\caption[Descriptive statistics of normalised error rates]{\textbf{Descriptive statistics of normalised error rates across two models and three input structures.} The table reports measures of central tendency (mean and median), variability (standard deviation, minimum, maximum), and 95\% confidence intervals. Reduction is the decrease in mean error rate compared with \textit{unstructured} input for the same model.}
\label{tab:descriptive_stats_summary}
\end{table}

% \todo{table 6.3 seems to be less useful, may delete this and retain only Fig 6.6.}

\subsection{Analysis by Total Number of Errors}
\label{sec: totalerrors} 
% \subsubsection{Distribution of Errors}

\Cref{tab:descriptive_stats_summary} shows the distribution of total annotated errors across 180 game summaries, grouped by models (\LlamaVer{3.1}{70B} and \QwenVer{2.5-72B}\footnote{\textsc{Llama} denotes \LlamaVer{3.1}{70B}; \textsc{Qwen} denotes \QwenVer{2.5-72B}. These model names refer exclusively to these versions throughout the chapter.}) and input structures (\textit{Row}, \textit{JSON} and \textit{Unstructured}). Both models produced fewer errors with structured input: \textit{JSON} gave the lowest mean error rates (2.35 for \textsc{Llama} and 2.34 for \textsc{Qwen}), followed by \textit{row} structure (3.44 for \textsc{Llama} and 3.03 for \textsc{Qwen}). \textit{Unstructured} input gave the highest error rates for both models (7.26 for \textsc{Llama} and 6.18 for \textsc{Qwen}). When compared with \textit{unstructured} input, \textit{JSON} input reduced the mean error rate by 68\% for \textsc{Llama} and 62\% for \textsc{Qwen}, and \textit{row} input by 53\% and 51\% (\Cref{tab:descriptive_stats_summary}).

% \todo[inline, color=yellow!15]{Data-entry error in paper corrected; Tables 6.3 is now updated with correct \% reduction; conclusions unchanged. To revise the paper after submission}
% Both models consistently recorded more errors with unstructured inputs (7.05 for Llama and 6.04 for Qwen).

\begin{table}[ht]
\centering
\small
\begin{subtable}{\textwidth}
\centering
\begin{adjustbox}{max width=\textwidth}
\begin{tabular}{lcccccc}
\toprule
\textbf{Source} & \textbf{df$_1$} & \textbf{df$_2$} & \textbf{$F$} & \textbf{$p$ (GG)} & \textbf{$\eta^2_G$} & \textbf{$\epsilon$} \\
\midrule
Input Structure & 2  & 58 & 613.522 & $4.12\times10^{-28}$ & 0.814 & 0.688     \\
Model & 1 & 29 & 17.688  & $2.28\times10^{-4}$  & 0.071 & 1.000 \\
Input Structure $\times$ Model & 2 & 58 & 9.953   & $3.14\times10^{-4}$  & 0.057 & 0.916 \\
\bottomrule
\end{tabular}
\end{adjustbox}
\caption{\textbf{Two-way repeated measures ANOVA over 30 games.} Uncorrected degrees of freedom (df$_1$, df$_2$), the $F$ statistic (the ratio of variance explained by an effect to the error variance), Greenhouse--Geisser (GG) corrected $p$-values, generalised eta squared ($\eta^2_G$) effect sizes and GG epsilon ($\epsilon$). $p$-values below 0.001 are shown in scientific notation (e.g., $3.14\times10^{-4} = 0.000314$). All effects are significant ($p < 0.05$).}
\label{tab:anova}
\end{subtable}

\vspace{1em}

\begin{subtable}{\textwidth}
\centering
\begin{adjustbox}{max width=\textwidth}
\begin{tabular}{llccccc}
\toprule
\textbf{Group 1} & \textbf{Group 2} & \textbf{Mean Diff} & \textbf{$p$ (Tukey-adjusted)} & \textbf{Lower} & \textbf{Upper} & \textbf{Sig. ($p<0.05$)} \\
\midrule

\multicolumn{7}{c}{\textbf{(i) Input Structure}} \\

JSON & Row          & 0.890 & 0.000 & 0.471 & 1.309 & \textbf{Yes} \\
JSON & Unstructured & 4.378 & 0.000 & 3.959 & 4.797 & \textbf{Yes} \\
Row  & Unstructured & 3.488 & 0.000 & 3.069 & 3.907 & \textbf{Yes} \\

\midrule
\multicolumn{7}{c}{\textbf{(ii) Model}} \\

Llama & Qwen & -0.498 & 0.117 & -1.121 & 0.125 & No \\
\midrule

\multicolumn{7}{c}{\textbf{(iii) Interaction: Input Structure $\times$ Model}} \\
Llama\_JSON         & Llama\_Row          &  1.093 & 0.000  &  0.409 &  1.776 &\textbf{Yes}\\
Llama\_JSON         & Llama\_Unstructured &  4.917 & 0.000  &  4.234 &  5.601 &\textbf{Yes}\\
Llama\_JSON         & Qwen\_JSON          & -0.003 & 1.000  & -0.686 &  0.681 & No  \\
Llama\_JSON         & Qwen\_Row           &  0.684 & 0.0495 &  0.001 &  1.368 &\textbf{Yes}\\
Llama\_JSON         & Qwen\_Unstructured  &  3.836 & 0.000  &  3.152 &  4.519 &\textbf{Yes}\\
Llama\_Row          & Llama\_Unstructured &  3.825 & 0.000  &  3.141 &  4.508 &\textbf{Yes}\\
Llama\_Row          & Qwen\_JSON          & -1.095 & 0.000  & -1.779 & -0.412 &\textbf{Yes}\\
Llama\_Row          & Qwen\_Row           & -0.408 & 0.519  & -1.092 &  0.275 & No  \\
Llama\_Row          & Qwen\_Unstructured  &  2.743 & 0.000  &  2.060 &  3.426 &\textbf{Yes}\\
Llama\_Unstructured & Qwen\_JSON          & -4.920 & 0.000  & -5.603 & -4.237 &\textbf{Yes}\\
Llama\_Unstructured & Qwen\_Row           & -4.233 & 0.000  & -4.916 & -3.550 &\textbf{Yes}\\
Llama\_Unstructured & Qwen\_Unstructured  & -1.082 & 0.000  & -1.765 & -0.398 &\textbf{Yes}\\
Qwen\_JSON          & Qwen\_Row           &  0.687 & 0.048  &  0.004 &  1.370 &\textbf{Yes}\\
Qwen\_JSON          & Qwen\_Unstructured  &  3.838 & 0.000  &  3.155 &  4.522 &\textbf{Yes}\\
Qwen\_Row           & Qwen\_Unstructured  &  3.151 & 0.000  &  2.468 &  3.835 &\textbf{Yes}\\
\bottomrule
\end{tabular}
\end{adjustbox}
% \vspace{2px}
\caption{\textbf{Tukey HSD post hoc pairwise comparisons.} Mean Diff is Group 2 minus Group 1, so a positive value means Group 2 has a higher mean error rate. Lower and Upper give the 95\% confidence interval. (i) All input structures differ significantly from each other. (ii) Llama and Qwen do not differ significantly. (iii) Within each model, all input structures differ significantly. Between models with the same input structure, Llama and Qwen differ significantly only on Unstructured input.}
\label{tab:tukey}
\end{subtable}

\caption[ANOVA and Tukey HSD results for error rates]{\textbf{Statistical tests on error rates across input structures and models.}}
\label{tab:anova_tukey_combined}
\end{table}

% \input{tables/error_types_chart}

% \todo{}

\subsection{Two-way Repeated measures ANOVA}
\label{subsec:anova_rm}

A two-way repeated-measures ANOVA examined the effects of input structure and model (two factors as independent variables) on error rates. Each of the 30 games was evaluated under all six conditions (two models $\times$ three input structures), resulting in a within-subjects design. The dependent variable was the total number of errors normalised per 100 words.

As shown in \Cref{tab:anova_tukey_combined}, the input structure had a highly significant effect on error rates ($p=4.12\times 10^{-28}$) with a large effect size ($\eta^2_G=0.814$), indicating that input structure accounts for most of the variation in error rates. The model main effect was also significant ($p=2.28\times 10^{-4}$). The interaction between input structure and model was significant ($p=3.14\times 10^{-4}$). These findings highlight the dominant influence of input structure on error rates and motivate post hoc analyses to compare model–input structure combinations.
% start here
% As shown in \Cref{tab:anova_tukey_combined}, the input structure had a highly significant effect on error rates ($p=1.79\times 10^{-27}$) with a large effect size ($\eta^2_G=0.813$), indicating that input structure accounts for most of the variation in error rates. The model main effect was also significant ($p=3.56\times 10^{-4}$). The interaction between input structure and model was significant ($p=4.80\times 10^{-4}$). These findings highlight the dominant influence of input structure on error rates and motivate post hoc analyses to compare model–input structure combinations.

\subsection{Post hoc Tests} 
\label{subsec:ch6_posthoc}

Tukey's Honestly Significant Difference (HSD) test performs pairwise comparisons between the six model–input structure combinations. Based on the results in \Cref{tab:tukey}, each hypothesis defined in \Cref{sec: hypotheses} is assessed below. As Tukey HSD treats the conditions as independent groups and ignores that the same games (subjects) appear in every condition, these comparisons should be interpreted with caution.

\paragraph{H1: Effect of Input Structure.}

Tukey HSD pairwise comparisons find significant differences between all three input structures (all $p<0.05$; \Cref{tab:tukey}). The Mean Diff column shows that \textit{row} produces 0.89 more errors per 100 words than \textit{JSON}, \textit{unstructured} produces 4.38 more than \textit{JSON}, and \textit{unstructured} produces 3.49 more than \textit{row}. These results support H1: input structure significantly influences error rates in the output summaries.

% In Tukey's HSD (\Cref{tab:tukey}), the input structure significantly affects error rates across all pairwise comparisons (all \(p<0.05\)): JSON vs row (mean difference = 0.91), JSON vs unstructured (mean difference = 4.39), and row vs unstructured (mean difference = 3.48). We therefore conclude that input structure significantly influences error rates.

\paragraph{H2: Model Effect.}
As shown in \Cref{tab:anova}, the main effect of model is significant ($p = 2.28\times10^{-4}$). However, the overall Tukey HSD comparison between \textsc{Llama} and \textsc{Qwen} is not significant ($p = 0.117$; \Cref{tab:tukey}). The significant interaction between model and input structure (H3) explains this difference: the two models differ only on \textit{unstructured} input ($p < 0.05$; see \Cref{tab:tukey}, section (iii)). These results partly support H2, and the main effect of model should therefore be interpreted with caution.

% The interaction between model and input structure is significant ($F(2, 58) = 9.590$, GG-corrected $p = 4.80\times10^{-4}$), so this section compares the two models within each input structure. Tukey HSD pairwise comparisons find no significant difference between Llama and Qwen on JSON ($p = 1.00$) or Row ($p = 0.842$), but a significant difference on Unstructured input ($p = 0.0005$). These results partly support H2: the model difference is not uniform and appears only with unstructured input. The main effect of model should therefore be interpreted with caution.

% Given the two-way ANOVA showed a significant model and input structure interaction in (\Cref{tab:anova}), we assess model differences within each input. Llama vs. Qwen differences are not significant after Tukey correction for JSON (\(p = 1.00\)) or row (\(p = 0.842\)), but there is a significant Llama vs. Qwen difference for unstructured (p = 0.0005).  Thus, we do not claim a uniform model advantage; model differences appear specifically in the unstructured input. The main effect of model should therefore be interpreted with caution.

\paragraph{H3: Effect of Input Structure and Model Interaction.}

As shown in \Cref{tab:anova}, the interaction between model and input structure is significant ($p = 3.14\times10^{-4}$). Tukey HSD pairwise comparisons within each model show that error rates increase from \textit{JSON} to \textit{row} to \textit{unstructured} (\Cref{tab:tukey}, section (iii)). The comparisons below report the change in error rate per 100 words from the Mean Diff column and its significance from the $p$ (Tukey-adjusted) column.

\begin{itemize}

\item \textbf{JSON vs.\ Unstructured (within model):} \textsc{Llama}'s error rate increases by 4.917 per 100 words from \textit{JSON} to \textit{unstructured} input, and \textsc{Qwen}'s error rate increases by 3.838 per 100 words for the same shift (both $p<0.05$).

\item \textbf{JSON vs.\ Row and Row vs.\ Unstructured (within model):} Errors increase when moving from \textit{row} to \textit{unstructured} input, by 3.825 for \textsc{Llama} and 3.151 for \textsc{Qwen} (both $p<0.05$). From \textit{JSON} to \textit{row}, \textsc{Llama} shows a significant increase of 1.093 ($p<0.05$), and \textsc{Qwen} shows a significant increase of 0.687 ($p<0.05$).

\item \textbf{Same input structure (between models):} Two of the three cross-model comparisons within the same input are not significant (Llama's \textit{JSON} vs.\ \textsc{Qwen}'s \textit{JSON}: $p=1.000$; \textsc{Llama}'s \textit{row} vs.\ \textsc{Qwen}'s \textit{row}: $p=0.519$), while \textit{unstructured} differs significantly ($p<0.05$).

\end{itemize}

The results demonstrate that input structure significantly affects error rates. Errors for both models increase from \textit{JSON} to \textit{row} to \textit{unstructured}, but by different magnitudes. Any model advantage is therefore conditional on input (negligible for \textit{JSON} and \textit{row} input; \textsc{Qwen} makes fewer errors than \textsc{Llama} only with \textit{unstructured} input). 

% present for \textit{unstructured}).

% ; therefore, any model advantage is conditional on input (negligible for \textit{JSON} and \textit{row}, present for \textit{unstructured}).

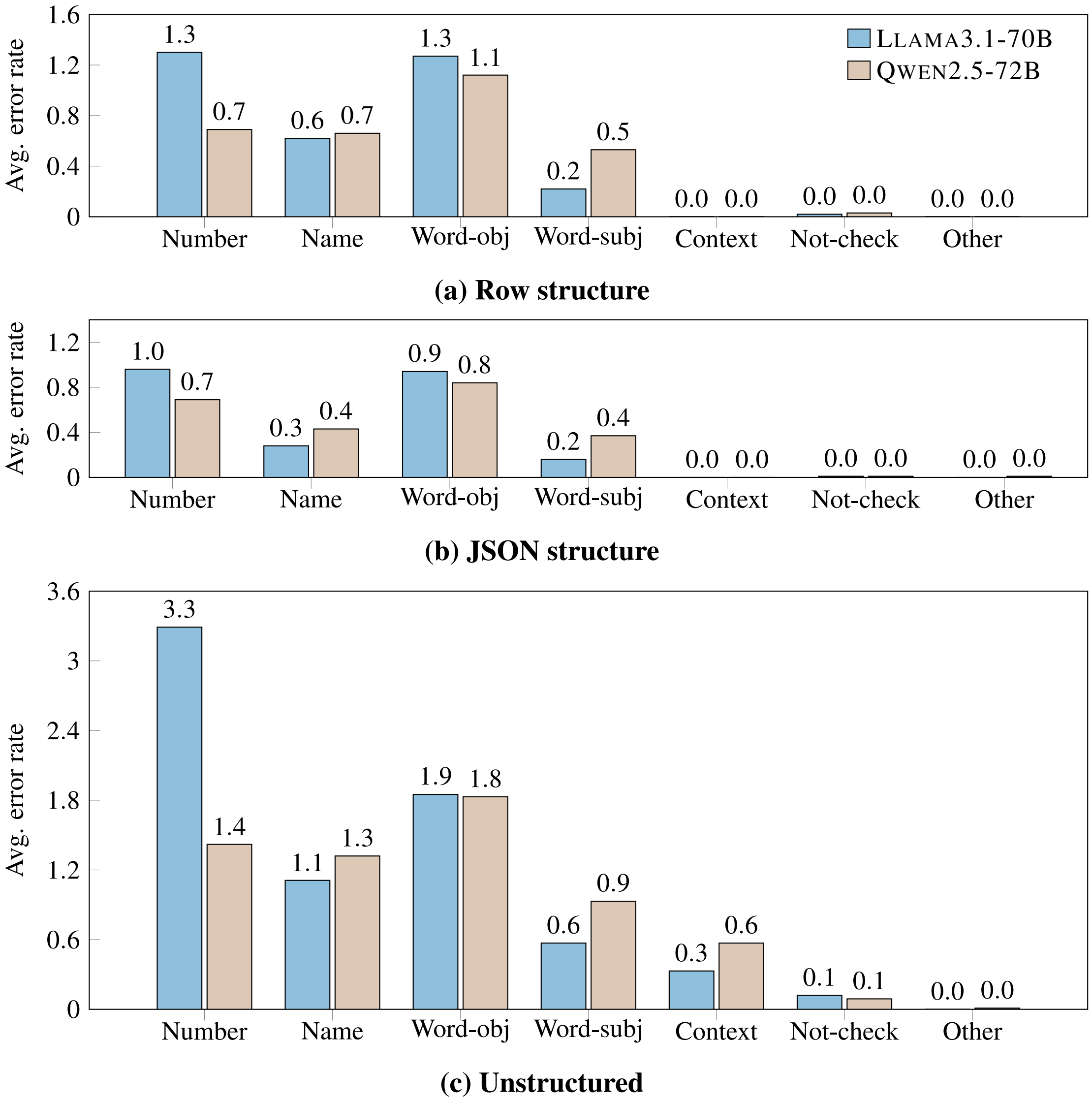
\begin{figure*}[!t]
  \centering
    \small
  \captionsetup{
      % justification=centering,
      singlelinecheck=false,
      font=normalsize
    }

\captionsetup[subfigure]{
      justification=centering,
      singlelinecheck=false,
      font=normalsize
    }
  % Define custom colors
  \definecolor{green}{RGB}{142,192,222}
  \definecolor{beige}{RGB}{220,200,180}
   % \captionsetup{width=\textwidth}

  % ---- Row Subfigure ----
  \begin{subfigure}{\textwidth}
    \centering
    \begin{tikzpicture}
      \pgfplotstableread{
        error            Llama    Qwen
        Number           1.30     0.69
        Name             0.62     0.66
        Word-obj         1.27     1.12
        Word-subj        0.22     0.53
        Context          0.00     0.00
        Not-check    0.02     0.03
        Other            0.00     0.00
        
      }\datatable
      \begin{axis}[
        ybar,
        bar width=0.6cm,
        width=\linewidth,
        height=4.3cm,
        enlarge x limits=0.15,
        ymin=0,        % start axis at 0
        ymax=1.6,       % cap axis at 40
        ytick={0,0.4,...,1.6}, % only these ticks
        symbolic x coords={Number, Name,  Word-obj, Word-subj, Context, Not-check, Other},
        xtick=data,
        xticklabel style={rotate=0, 
        anchor=center, 
        font=\small, 
        yshift=-4pt
        % text width=1.8cm,  % wrap long labels in a fixed width
% +       align=center
        },
        ylabel={Avg. error rate},
        xtick pos=bottom, ytick pos=left,
        % title={Row},
        % --- keep numbers above bars ---
      nodes near coords,
      every node near coord/.append style={
          /pgf/number format/.cd,
          fixed,
          fixed zerofill,
          precision=1
        },
      % every node near coord/.append style={font=\small,yshift=3pt},  
      % --- legend box styling only ---
      legend style={
        at={(0.98,0.98)},
        anchor=north east,
        cells={anchor=west},
        draw=none,
        fill=none,
        font=\small
      },
      % --- this tells PGFPlots “for each legend entry,
      %     draw a filled rectangle in that color” ---
      % legend image code/.code={%
      %   \draw[##1,fill=##1] (0cm,-0.1cm) rectangle (0.3cm,0.15cm);%
      % },
      legend image code/.code={
        \draw[#1, fill=#1] (0cm,-0.1cm) rectangle (0.3cm,0.15cm);
    },
    ]
      %   title={ROW},
      %   legend pos=north east,
      %   legend style={
      %   at={(0.98,0.98)},
      %   anchor=north east,
      %   legend cell align=left,
      %   draw=none,
      %   fill=none,
      %   font=\small
      % },
      %   nodes near coords,
      %   every node near coord/.append style={font=\small, yshift=2pt},
      % ]
        \addplot[fill=green]   table[x=error,y=Llama]    {\datatable};
        \addplot[fill=beige]   table[x=error,y=Qwen]     {\datatable};
        \legend{\textsc{Llama3.1-70B}, \textsc{Qwen2.5-72B}}
      \end{axis}
    \end{tikzpicture}
     \subcaption{\textbf{Row structure}}
    \label{fig:row_panel}
    % \subcaption{ROW}
  \end{subfigure}\hfill

  % ---- JSON Subfigure ----
  \begin{subfigure}{\textwidth}
    \centering
    \begin{tikzpicture}
      \pgfplotstableread{
            error            Llama    Qwen
            Number           0.96     0.69
            Name             0.28     0.43
            Word-obj         0.94     0.84
            Word-subj        0.16     0.37
            Context          0.00     0.00
            Not-check    0.01     0.01
            Other            0.00     0.01

      }\datatable
      \begin{axis}[
        ybar,
        bar width=0.6cm,
        width=\linewidth,
        height=3.7cm,
        enlarge x limits=0.1,
        ymin=0,        % start axis at 0
        ymax=1.4,       % cap axis at 40
        ytick={0,0.4,...,1.6},  % only these ticks
        symbolic x coords={Number, Name,  Word-obj, Word-subj, Context, Not-check, Other},
        xtick=data,
        xticklabel style={rotate=0, 
        anchor=center, 
        font=\small, 
        yshift=-4pt},
        ylabel={Avg. error rate},
        xtick pos=bottom, ytick pos=left,
        legend pos=north east,
        nodes near coords,
        every node near coord/.append style={
          /pgf/number format/.cd,
          fixed,
          fixed zerofill,
          precision=1
        },
        % every node near coord/.append style={font=\small, yshift=2pt},
      ]
        \addplot[fill=green]   table[x=error,y=Llama]    {\datatable};
        \addplot[fill=beige]   table[x=error,y=Qwen]     {\datatable};
      \end{axis}
    \end{tikzpicture}
    \subcaption{\textbf{JSON structure}}
    \label{fig:json_panel}
  \end{subfigure}\hfill

  % ---- Unstructured Subfigure ----
  \begin{subfigure}{\textwidth}
    \centering
    \begin{tikzpicture}
      \pgfplotstableread{
        error            Llama    Qwen
        Context          0.33     0.57
        Name             1.11     1.32
        Not-check    0.12     0.09
        Number           3.29     1.42
        Other            0.00     0.01
        Word-obj         1.85     1.83
        Word-subj        0.57     0.93
        }\datatable
      \begin{axis}[
        ybar,
        bar width=0.6cm,
        width=\linewidth,
        height=7.2cm,
        ymin=0,
        ymax=3.6,
        ytick={0,0.6,...,3.6},
        enlarge x limits=0.15,
        symbolic x coords={Number, Name,  Word-obj, Word-subj, Context, Not-check, Other},
        xtick=data,
        xticklabel style={rotate=0, 
        anchor=center, 
        font=\small, 
        yshift=-4pt},
        ylabel={Avg. error rate},
        xtick pos=bottom, ytick pos=left,
        legend pos=north east,
        nodes near coords,
        every node near coord/.append style={
          /pgf/number format/.cd,
          fixed,
          fixed zerofill,
          precision=1
        },
        % every node near coord/.append style={font=\small, yshift=2pt},
      ]
        \addplot[fill=green]   table[x=error,y=Llama]    {\datatable};
        \addplot[fill=beige]   table[x=error,y=Qwen]     {\datatable};
      \end{axis}
    \end{tikzpicture}
    \subcaption{\textbf{Unstructured}}
    \label{fig:unstruct_panel}
  \end{subfigure}

  \caption[Average error rates by error type and input structure]{\textbf{Average error rates (errors per 100 words) by error type and input structure.} Each panel reports the average error rate per model across the 30 summaries for that input structure (Row, JSON, Unstructured), comparing \LlamaVer{3.1}{70B} and \QwenVer{2.5-72B} across seven error categories. Structured inputs (Row and JSON) yield significantly fewer total errors than unstructured inputs, with JSON providing the largest reduction.}
  \label{fig:error_and_input_type_comparison}
\end{figure*}

% \citep{schuff2023human}

\subsection{Analysis by Error Category}
\label{sec: error_category} 

\Cref{fig:error_and_input_type_comparison} compares the error rates of each category across the three input structures and two models. NUMBER, NAME and WORD-OBJECTIVE errors are the most common in all combinations, whereas WORD-SUBJECTIVE and CONTEXT errors depend more on the model and input structure.

In addition to the main hypotheses tested in \Cref{subsec:anova_rm} and \Cref{subsec:ch6_posthoc}, a two-way repeated measures ANOVA tests the effects of model and input structure for each of the five main error categories (\Cref{tab:rm_anova_by_category}).

% We compute the error rate by normalising errors per hundred words for each category. 

% \Cref{fig:error_and_input_type_comparison} presents a comparison of error rates for each category across three inputs. The bar chart also provides an overview of errors made by two models. Out of the seven error categories, we can observe that number, name, and word objective errors are predominant in all combinations. While word subjective and context are specific to certain models and input structures. 

% In addition to the main hypotheses tested in section 4.1, we conduct a two-way ANOVA with repeated measures for the five main error categories to understand the significance between these specific error types, models, and input structures.

\begin{table}[t]
\centering
\small
\begin{tabular}{llccccc}
\toprule
\textbf{Error type} & \textbf{Source} & \textbf{df$_1$} & \textbf{df$_2$} & \textbf{$F$} & \textbf{$p$ (GG)} & \textbf{$\eta^2_G$} \\
\midrule
NUMBER & Model  & 1 & 29 & 41.827 & $4.46\times10^{-7}$ & 0.229 \\
  & Input Structure  & 2 & 58 & 86.244 & $4.44\times10^{-13}$ & 0.398 \\
  & Input Structure $\times$ Model & 2 & 58 & 16.863 & $7.23\times10^{-6}$ & 0.143 \\
\midrule
NAME & Model  & 1 & 29 & 8.033 & 0.008 & 0.028 \\
  & Input Structure  & 2 & 58 & 59.578 & $9.45\times10^{-14}$ & 0.458 \\
  & Input Structure $\times$ Model & 2 & 58 & 0.672 & 0.490 & 0.008 \\
\midrule
WORD-OBJECTIVE  & Model  & 1 & 29 & 1.616 & 0.214 & 0.010 \\
  & Input Structure  & 2 & 58 & 77.465 & $3.53\times10^{-16}$ & 0.443 \\
  & Input Structure $\times$ Model & 2 & 58 & 0.395 & 0.662 & 0.004 \\
\midrule
WORD-SUBJECTIVE & Model  & 1 & 29 & 53.942 & $4.32\times10^{-8}$ & 0.203 \\
  & Input Structure  & 2 & 58 & 57.546 & $9.16\times10^{-14}$ & 0.339 \\
  & Input Structure $\times$ Model & 2 & 58 & 1.282 & 0.283 & 0.011 \\
\midrule
CONTEXT  & Model  & 1 & 29 & 4.982 & 0.033 & 0.023 \\
  & Input Structure  & 2 & 58 & 45.391 & $2.15\times10^{-7}$ & 0.384 \\
  & Input Structure $\times$ Model & 2 & 58 & 4.982 & 0.033 & 0.044 \\
\bottomrule
\end{tabular}
\caption[Two-way repeated measures ANOVA by error type]{\textbf{Two-way repeated measures ANOVA by error type over 30 games.} Uncorrected degrees of freedom, the $F$ statistic, Greenhouse--Geisser (GG) corrected $p$-values and generalised eta squared ($\eta^2_G$) effect sizes. CONTEXT errors occur only with unstructured input, so their effects are driven by that condition alone; with the row and JSON cells all zero, the model main effect and the interaction test the same contrast and share the same $F$ and $p$.}
\label{tab:rm_anova_by_category}
\end{table}

\paragraph{NUMBER errors.}
Numbers encode key information in basketball play-by-play data, which record point increments, cumulative scores, shot counts (two-pointers, three-pointers), shot distances (22 ft, 2 ft), and periods in ordinal form (first, second, third, and fourth).  As shown in \Cref{fig:error_and_input_type_comparison}, both models make the most NUMBER errors with \textit{unstructured} input and fewer with \textit{row} and \textit{JSON} input. \textsc{Llama} makes more NUMBER errors than \textsc{Qwen} with all three input structures. For the NUMBER error type, the $p$ (GG) column of \Cref{tab:rm_anova_by_category} shows significant effects of model, input structure and their interaction (all $p<0.05$).

\paragraph{NAME errors.} This error occurs when a model misnames players or teams in the summary, for example, swapping the winning team's name or attributing an action to the wrong player. \textsc{Qwen} makes more of these errors than \textsc{Llama} with all three input structures, even with \textit{JSON} input (\Cref{fig:error_and_input_type_comparison}). For the NAME error type, the $p$ (GG) column of \Cref{tab:rm_anova_by_category} shows significant effects of model and input structure (both $p<0.05$), but no significant interaction ($p = 0.490$).

\paragraph{WORD-OBJECTIVE errors.}
This error type is common for both models across all input structures. These errors occur when the model describes a game action incorrectly, e.g., `\textit{calling a turnover a rebound}' or claims a player `\textit{orchestrated a fast-break opportunity that led to a layup}' even when the team never lost possession. The models also make verb errors, such as `\textit{outscore}', `\textit{tied the game}' or `\textit{cut the deficit}' when the plays show no such change. These errors show how even small wording mistakes can misrepresent the game moments. For the WORD-OBJECTIVE error type, the $p$ (GG) column of \Cref{tab:rm_anova_by_category} shows a significant effect of input structure ($p<0.05$), but no significant effect of model ($p = 0.214$) or interaction ($p = 0.662$).

 % Qwen makes more of these mistakes than Llama even on JSON input (see \Cref{fig:json_panel}). In \Cref{tab:anova_name_errors}, a two-way repeated-measures ANOVA shows significant main effects of model and input (both $p<0.05$), with no significant model$\times$input interaction.

% A two-way repeated-measures in \Cref{tab:anova_word_objective_errors} shows a significant input effect ($p<0.05$), with non-significant model and model$\times$input interaction.

\paragraph{WORD-SUBJECTIVE errors.}
This error type occurs when a model adds opinion-based wording to an objective summary. Examples include calling a contest a `\textit{classic match},' praising a team for showing `\textit{flashes of brilliance}' or `\textit{relentless efforts}', describing a play as a `\textit{pivotal moment}' or calling it a `\textit{memorable game in this season.}' These phrases reflect personal judgement rather than verifiable facts. They fall outside the factual error types, but this study annotates them so that any opinion-based wording is flagged. \textsc{Qwen} makes more WORD-SUBJECTIVE errors than \textsc{Llama} with all three input structures (\Cref{fig:error_and_input_type_comparison}). For the WORD-SUBJECTIVE error type, the $p$ (GG) column of \Cref{tab:rm_anova_by_category} shows significant effects of model and input structure (both $p<0.05$), but no significant interaction ($p = 0.283$).

% They fall outside the factual error category, but we captured this error type to ensure that any subjective or opinion-based wording is flagged. Qwen generated more word subjective errors than Llama across all inputs (see \Cref{fig:error_and_input_type_comparison}). \Cref{tab:anova_word_subjective_errors} shows significant main effects of input and model ($p<0.05$), with no significant model$\times$input interaction. 

\paragraph{CONTEXT errors.} This error type occurs when a summary presents a player as if he played for a team or in the game when he did not (\Cref{subsec: annotation}). Both models make CONTEXT errors only with \textit{unstructured} input, which lacks complete and structured player data (\Cref{tab:unstructured_ot1}), and \textsc{Qwen} makes more of them than \textsc{Llama} (\Cref{fig:error_and_input_type_comparison} and \Cref{fig:example_annotations}). For the CONTEXT error type, the $p$ (GG) column of \Cref{tab:rm_anova_by_category} shows significant effects of model, input structure and their interaction (all $p<0.05$). As CONTEXT errors are zero for \textit{row} and \textit{JSON} input, these effects reflect the \textit{unstructured} condition alone.

\paragraph{NOT-CHECKABLE and OTHER errors.}
NOT-CHECKABLE errors occur when a summary states facts that cannot be verified from the game's per-period, box-score or play-by-play data. Such information is flagged as NOT-CHECKABLE even if it may be true elsewhere, for example `\textit{third straight victory}', which needs data from earlier games, or `\textit{several open looks}', as play-by-play data does not record defensive positioning. The OTHER error type covers any mistakes that do not fit the previous categories. Both error types occur rarely (at most 0.12 errors per 100 words in any condition) and are not analysed further.

\subsection{Inter-annotator Agreement} 
\label{subsec:iaa}

The author, as the primary annotator, manually annotated the errors in all 180 generated summaries. A second annotator independently annotated 9 summaries (5\% of the dataset), using a Word document with the error-category definitions, guidelines and examples of error annotations, and the play-by-play input for each game (\Cref{app:nba_annotation}). Annotation requires knowledge of basketball to interpret the play-by-play data, and each summary took approximately 30 to 60 minutes to annotate, with some taking up to 90 minutes. A third expert annotator originally agreed to take part but withdrew because of this time commitment. The second annotator was compensated for their time and gave informed consent; the study received approval from the Physical Sciences and Engineering Ethics Board at the University of Aberdeen.

For each error, an annotator marks the span and assigns a category, and provides a correction. To mark an error, the annotator must identify the play for each sentence in the summary, which requires reasoning over several records in the play-by-play data. For example, LeBron James may score several three-pointers in the same quarter. The annotator can then verify the time, the score and the events in the input by comparing them with the surrounding sentences, to determine which three-pointer the summary refers to. The correction records the outcome of this reasoning. As in the original protocol \citep{thomson2023evaluating}, agreement is measured on the marked spans and categories only. 

\begin{table}[t]
\centering
\small
\begin{tabular}{lcccccccc}
\toprule
\textbf{Category} &
\makecell{\textbf{Total}\\\textbf{errors}} &
\makecell{\textbf{Both}\\\textbf{agree}} &
\makecell{\textbf{A1}\\\textbf{only}} &
\makecell{\textbf{A2}\\\textbf{only}} &
\makecell{\textbf{Agreement}\\\textbf{(\%)}} &
\makecell{\textbf{Precision}\\\textbf{(\%)}} &
\makecell{\textbf{Recall}\\\textbf{(\%)}} &
\makecell{\textbf{F1}\\\textbf{(\%)}} \\
\midrule
NUMBER & 112 & 108 & 4 & 0 & 96.4 & 100.0 & 96.4 & 98.2 \\
NAME & 21 & 15 & 5 & 1 & 71.4 & 93.8 & 75.0 & 83.3 \\
WORD-OBJECTIVE & 23 & 13 & 6 & 4 & 56.5 & 76.5 & 68.4 & 72.2 \\
WORD-SUBJECTIVE & 13 & 4 & 7 & 2 & 30.8 & 66.7 & 36.4 & 47.1 \\
CONTEXT & 9 & 6 & 2 & 1 & 66.7 & 85.7 & 75.0 & 80.0 \\
NOT-CHECKABLE & 8 & 5 & 3 & 0 & 62.5 & 100.0 & 62.5 & 76.9 \\
OTHER & 2 & 0 & 0 & 2 & 0.0 & 0.0 & -- & 0.0 \\
\midrule
\textbf{Overall} & 188 & 151 & 27 & 10 & \textbf{80.3} & \textbf{93.8} & \textbf{84.8} & \textbf{89.1} \\
\bottomrule
\end{tabular}
\caption[NBA study: human inter-annotator agreement by error category]{\textbf{Inter-annotator agreement by error category.} A1 is the author (primary annotator) and A2 the second annotator. Both agree counts the errors marked by both annotators; A1 only and A2 only count errors marked by one annotator. Precision and recall evaluate A2 against A1; F1 is the same regardless of which annotator is the reference. Recall for OTHER is undefined (--), as A1 marked no OTHER errors.}
\label{tab:iaa_extended}
\end{table}

\Cref{tab:iaa_extended} reports agreement, precision, recall and F1 for each error category. The \emph{Both agree} column shows the number of errors that both annotators marked with the same span and the same category. \emph{A1 only} and \emph{A2 only} shows the count of errors marked by only one annotator, along with errors that both annotators marked but assigned to different categories.

The annotators reached an overall agreement of 80.3\% with an F1 of 89.1\%, which indicates strong agreement. NUMBER errors have the highest agreement (F1: 98.2\%), since a wrong score or count can be checked directly in the input. WORD-SUBJECTIVE errors have the lowest (F1: 47.1\%), because whether a phrase such as `\textit{pivotal moment}' is an unsupported opinion and it depends on the annotator. NAME, CONTEXT and WORD-OBJECTIVE errors show moderate to high agreement (F1: 83.3\%, 80.0\% and 72.2\%). The split of the original WORD error category into WORD-OBJECTIVE and WORD-SUBJECTIVE may have helped the annotators agree more on the objective word errors than on subjective phrases. The narrower CONTEXT definition covers only one player-specific case, which may have also made it easier for the human annotators to apply. This suggests that error categories work best with simple and narrow definitions, although this needs further evaluation with more annotators.

% Agreement is highest for NUMBER errors (F1: 98.2\%), as a wrong score or count can be checked directly against the input, and lowest for WORD-SUBJECTIVE errors (F1: 47.1\%), where deciding whether a phrase such as `\textit{pivotal moment}' is an unsupported opinion depends on the annotator's judgement. 

 % The split of WORD into WORD-OBJECTIVE and WORD-SUBJECTIVE separates disagreement over opinions from objective errors, and the narrower CONTEXT definition, restricted to a single player-specific case, may have helped the human annotators apply it consistently. 

\subsection{NBA play-by-play game summaries: rich but challenging to annotate}

The annotator needed basketball knowledge beyond reading the data to annotate NBA play-by-play summaries. Many summaries use terms that the play-by-play does not record directly. A few examples are shown below:

\begin{itemize}
  \item \textit{Scoring in the paint} refers to shots close to the basket. A layup or dunk from one to three feet is in the paint, whereas a jump shot from beyond the free-throw line is not. The annotator checked the shot type and distance of each play before accepting such a claim.
  \item \textit{Open looks} describe how closely a defender guarded the shooter. The play-by-play does not record this, so such claims are NOT-CHECKABLE.
  \item \textit{Defensive plays} such as steals, blocks, and turnovers in clutch time are often described as turning points. The annotator needed basketball knowledge to follow these plays carefully and verify such claims, as in the overtime game between the Hawks and the Lakers.
\end{itemize}

Some summaries describe scoring runs, such as a 10-4 run, in the same way as human sports writers. No single play records a run. The play-by-play gives only the points scored on each play and the cumulative score, and the annotator had to reconstruct each run from the scores at its start and end. As with LeBron James's three-pointer in \Cref{subsec:iaa}, the annotator checked the score, the time, the events and the neighbouring sentences to confirm each claim.

Play-by-play summaries are therefore harder to annotate than box-score summaries. In a box-score summary, a claim such as a player's points is checked against one aggregated value, although several corrections may still be possible. In a play-by-play summary, the annotator must first decide which play a sentence describes, and the same span can be correct or wrong depending on that choice, which explains the long annotation time taken per summary (\Cref{subsec:iaa}).

% that each sentence describes. A player such as Anthony Davis may make several three-pointers at different clock times in one quarter. The annotator used the quarter, the score, and the neighbouring sentences to decide which play a sentence referred to.

\begin{figure*}[tbp]
% \resizebox{\textwidth}{!}{%
% \fontsize{10}{11}\selectfont 
{\fontsize{10.5}{12}\selectfont
\setlength{\emergencystretch}{2em}
    \lineacross{}
    \begin{center} 
    \textbf{Partial-game summary from \textsc{Llama-unstructured}}
  \end{center}

     The Lakers fought back, however, with James and Davis leading the charge. James hit \markerrwordobj{a pair of three-pointers}, and Davis added \markerrwordobj{a dunk and a layup} to tie the game at \markerrnumber{130}-\markerrnumber{129}. 
     
     Throughout the game, James and Davis were the Lakers' top performers, combining for \markerrnumber{63} points. Young and \markerrname{Bogdanovic} led the Hawks, combining for \markerrnumber{61}points.
     
     \vspace{1mm}
     
   \textbf{ List of errors.}
   
    \vspace{-2mm}
    
    \begin{itemize}[leftmargin=*]
    \item \markerrwordobj{a pair of three-pointers}: incorrect word objective phrases from events, correct event/phrase is `a three-pointer'.
    \item \markerrwordobj{a dunk and a layup}: incorrect events (word objective), the player made a `free-throw'.
    \item \markerrnumber{130}: incorrect score (number), the correct number/score is 123.
    \item \markerrnumber{129}: incorrect score (number), the correct number/score is 123.
    \item \markerrnumber{63}: incorrect score (number), the correct number/score is `77.' 
    \item \markerrname{Bogdanovic}: incorrect player name, the correct player name is `Hunter.' 
    \item \markerrnumber{61}: incorrect score (number), the correct number/score is `75.'
    \end{itemize}
    
    \begin{center} 
    \textbf{Partial-game summary from \textsc{Qwen-row}} 
    \end{center}
    The game saw several lead changes, with Anthony Davis making \markerrwordobj{a pair of free throws} to tie the game at 123. LeBron James then hit a three-pointer to give the Lakers a 127-125 lead, but Trae Young answered with a \markerrwordobj{layup} to tie it again. 
    
    The Lakers regained the lead with a three-pointer from Gabe Vincent, but the Hawks stayed close with a jump shot from Dyson Daniels. LeBron James finished with a \markerrwordobj{double}-double, contributing significantly on both ends of the court.   
    % \vspace{2mm}
    
     \vspace{1mm}
     
   \textbf{ List of errors.}
   
    \vspace{-2mm}
    \begin{itemize}[leftmargin=*]
    \item \markerrwordobj{a pair of free throws}: the game was tied at 123 when Davis `made the first of two free-throws.' 
    \item \markerrwordobj{layup}: incorrect events (word objective), the player made `a jump shot.'
    \item \markerrwordobj{double}: incorrect word (objective), LeBron James finished with a `triple-double.'
 
    \end{itemize}

    \begin{center} 
    \textbf{Partial-game summary from \textsc{Qwen-json}} 
    \end{center}
    The Hawks took an early lead with a layup from Onyeka Okongwu, but the Lakers quickly \markerrwordobj{tied it} with a three-pointer from Max Christie. 
    
    Throughout the game, LeBron James and Anthony Davis were the standout players for the Lakers, contributing significantly with scoring, rebounds, and assists.

     \vspace{1mm}
     
   \textbf{ List of errors.}
   
    \vspace{-2mm}
    \begin{itemize}[leftmargin=*]
    \item \markerrwordobj{tied it}: word objective error, the Lakers `responded with' a three-pointer, they did not tie the game.

    \end{itemize}

    \begin{center}
    \textbf{Partial-game summary from \textsc{Llama-json}} 
    \end{center}
    In overtime, the Hawks took the lead early, with Onyeka Okongwu making a layup to put them up 121-119. The Lakers fought back, with James making a 3-pointer to put them up 127-125. The Hawks regained the lead, with Trae Young making a 3-pointer to put them up 134-132 with 8 seconds left. The Lakers were unable to score on their final possession, and the Hawks emerged victorious.

     \vspace{1mm}
     
   \textbf{ List of errors.} No errors in this partial summary.

       % \vspace{-3mm}

    \caption[Partial game summaries with error annotations under three input structures]{\textbf{Example of partial game summaries with error annotations, from the same game and period under the three input structures (\textit{Row, JSON}, and \textit{Unstructured}).} Corrections are included for clarity. \emph{Notation:} superscripts N, U, WO, WS, C, O, and X indicate the error categories, NAME, NUMBER, WORD-OBJECTIVE, WORD-SUBJECTIVE, CONTEXT, OTHER, and NOT-CHECKABLE. They are used here for readability.}
    \label{fig:main_example_annotations}
    \lineacross{}
}
    
\end{figure*}

\section{Discussion}
\label{sec:6a_discussion} 

This section discusses how the input structure, the model and the prompt affect the factual errors in the generated summaries, followed by the limitations of this study.

\subsection{Input Structure} 

\subsubsection{\textbf{Unstructured Input}}
\Cref{fig:main_example_annotations} shows a partial game summary that \textsc{Llama} generated from \textit{unstructured} input, which contains multiple factual errors. The model describes incorrect actions such as `\textit{a pair of three-pointers}' and `\textit{a dunk and a layup}', uses wrong player names and reports incorrect scores. NUMBER errors dominate this example: \textsc{Llama} states that a basket tied the game `\textit{at 130-129}', when the score at that point was 123-123.

\Cref{fig:example_annotations} in \Cref{app:ch6a-extra-examples} shows that \textsc{Qwen} struggles to generate correct player names with \textit{unstructured} input. For example, it names Frank Ntilikina and Christian Wood, neither of whom played for the Cavaliers or the Rockets in that game, which this study marks as CONTEXT errors. One likely cause of these NAME and CONTEXT errors is that the original play-by-play data refers to players by initial and surname (e.g., `L.\ James' for LeBron James), so the model must infer each player's full name. More importantly, the \textit{unstructured} input lacks atomic values: events and actions are not separated into distinct columns or key-value pairs (\Cref{tab:unstructured_ot1}).

\subsubsection{\textbf{Row-structured Input}} 
The \textit{row-structured} input separates entities (player and team names) and actions (jump shots, layups, rebounds, shot distances, incremental points and cumulative scores) into meaningful column names with atomic values. As hypothesised in H1, this structure helps the model preserve the information in the input and reduce factual errors. For example, the partial summary that \textsc{Qwen} generated from \textit{row-structured} input (\Cref{fig:main_example_annotations}) correctly reports several events (a three-pointer, a jump shot and the game being tied). It still makes three WORD-OBJECTIVE errors: it describes one free throw as a pair, describes Young's jump shot as a layup, and states that James finished with a double-double when he recorded a triple-double.

\subsubsection{\textbf{JSON Input}} The summaries generated from \emph{hierarchical JSON} data (\Cref{fig:play_json}) contain fewer factual errors than those from \textit{row-structured} input. The \textit{JSON} input encodes each event as a set of nested key-value pairs, with time, team, play details and score in separate fields. This separation preserves the relationships between players, actions and scores. This result holds although the \textit{JSON} input was by far the longest, with 70,000 to 80,000 tokens per game against about 28,000 for \textit{row} and 13,000 for \textit{unstructured} input (\Cref{subsec:input-structures}). A longer input with clearly separated fields did not reduce factual accuracy.

Most names, numbers and actions in the \textit{JSON}-based summaries are correct; the partial summary that \textsc{Llama} generated from \textit{JSON} input in \Cref{fig:main_example_annotations} contains no errors. Errors still occur, however: in the additional example in \Cref{app:ch6a-extra-examples}, \textsc{Llama} describes a jump shot by James as a layup. With over 450 plays in a game, even \textit{JSON} input does not always lead the model to report each action correctly.

\begin{corr}
\paragraph{Features of the JSON input that may explain its advantage.}\label{corr:16} Both structured inputs come from the same preprocessing (\Cref{subsec:input-structures}), which splits the sentence-form description of each play into atomic fields, such as the player name, event type, action, outcome, distance and points scored. The two inputs therefore contain the same values, so the advantage of JSON comes from how it presents these values rather than from what it contains. Three features of the JSON input may explain this advantage:

\begin{itemize}
    \item \textbf{A key with every value.} JSON repeats the key beside every value in every play (for example, \texttt{"primary\_player": "Trae Young"}), whereas the row input names each column only once in the header. For a play late in the game, the column name appears hundreds of rows earlier in the input, so the model must link each value back to it.
    \item \textbf{Hierarchical grouping of related fields.} JSON nests the event type, action, outcome, distance and points under \texttt{event}, and each team's cumulative score and incremental points under \texttt{score} (\Cref{fig:play_json}). These groups keep the values of one play together, which may help the model relate a player to the action and the change in score.
     \item \textbf{Only applicable fields.} JSON lists only the fields that apply to a play, whereas the row input fills every column and marks the fields that do not apply as N/A (\Cref{tab:row_example}).
\end{itemize}

This study did not test these features one at a time, so they are possible explanations rather than confirmed causes. Future work could test the last two features separately: a JSON input without nesting (all fields at one level), and a JSON input with every field filled, including N/A values.
\end{corr}

\subsection{Models} 
The two models differ in summary style. \textsc{Llama} focuses on the first and last few plays in each quarter, and includes around 8 to 12 numerical figures per quarter, compared with 5 to 6 for \textsc{Qwen}. Each additional score or run requires the model to compute values from the input, which gives more NUMBER errors for \textsc{Llama}. For example:

\begin{quote}
The Rockets responded with a \markerrnumber{10}-\markerrnumber{0} run, capped off by a dunk from Cam Whitmore, to take a 45-\markerrnumber{35} lead.
\end{quote}
\noindent Both values in the `10-0' run are NUMBER errors, as the scoring during that stretch was 6-7, and `35' is a NUMBER error, as the opponent's score was 32. \textsc{Llama} makes such computation errors, which explains its higher NUMBER error rate (\Cref{fig:error_and_input_type_comparison}).

\textsc{Qwen} makes slightly more NAME errors than \textsc{Llama} (\Cref{fig:error_and_input_type_comparison} and \Cref{fig:example_annotations}). In a few summaries, both models also show a bias towards star players. For example:

\begin{quote}
The Lakers extended their lead with a series of baskets from \markerrname{LeBron James} and Anthony Davis. 
\end{quote}

\noindent The baskets came from Dalton Knecht and Davis, but both models substituted LeBron James. Although infrequent, this pattern suggests a tendency to favour well-known players over the players recorded in the input. This bias towards well-known players is a separate topic and is beyond the scope of this thesis.

\subsection{Importance of the Prompt}
\label{subsec:ch6a_prompt_importance}

The prompt also plays an important role in the errors the models make. In the rule-based pipeline described in \Cref{subsec:rule_based}, document planning decides what content to include and how to order it before any text is generated \citep{reiter2000building}. In this study, the prompt acts as a document plan: it asks the model to select the four most significant moments in each quarter, report the quarter-ending scores in context and avoid calculating player totals (\Cref{fig:ch6_generation_prompt}). Unlike a rule-based document planner, the model may not follow this plan. \textsc{Qwen} followed the instructions on narrative style and structure, and did not calculate individual player points. \textsc{Llama} also followed the instructions on style and structure, but often added player points, a calculation the prompt explicitly asked it to avoid. These calculations add computed values to the summary, which contributes to \textsc{Llama}'s higher NUMBER error rate. Neither model followed the 450-word length constraint: \textsc{Llama} averaged 408 words per summary and \textsc{Qwen} averaged 505 words.

\label{corr:10}Prompt design also affected factual errors in related work: a BSc dissertation on NHL ice hockey play-by-play data, for which the author supported the data extraction and advised on the annotation, compared three prompt designs for \textsc{Llama 3.2} and {\color{corrblue}found that the choice of prompt affected both the number and the type of factual errors \citep{ohare-2025-evaluation}}. The dissertation also adapted the error annotation protocol of \citet{thomson2023evaluating} to ice hockey, with five categories (NUMBER, NAME, WORD, NOT-CHECKABLE, and OTHER) and CONTEXT merged into OTHER. As this thesis builds on the same protocol, the adaptation suggests that the protocol can generalise beyond basketball.

\subsection*{Limitations} The author annotated all 180 summaries, and a second annotator independently annotated 9 of them (5\%) to measure agreement (\Cref{subsec:iaa}). The study focused on a single domain, 30 sampled NBA games, and compared two open LLMs of similar size, both with zero-shot prompting. This study did not try other prompts, because each new version would have required more time-consuming human annotation. Before generation, the preprocessing cleaned all inputs with regular expressions and expanded player initials to full names in the \textit{row} and \textit{JSON} inputs only. Apart from including the full player names, the \textit{row} and \textit{JSON} inputs contain the same information as the \textit{unstructured} input, but this information is extracted and presented as atomic values. So, the comparison with \textit{unstructured} input reflects both the expanded names and the change in structure. The six combinations of input structure and model (three structures for each of two models) share the same 30 games. However, the Tukey HSD test treats them as independent groups, so its $p$-values are approximate.

% The Tukey HSD test treats the six combinations of input structure and model (three structures for each of two models) as independent groups, although they share the same 30 games, so its $p$-values are approximate.

% Before analysis, the author cleaned all inputs using regular expressions and, expanded player initials to full names for the structured inputs alone (\textit{row} and \textit{JSON}). This step made the data clearer, much like replacing uninformative values as discussed in Chapter~\ref{chap:input_problems}. When comparing with \textit{unstructured} input, the results reflect the effect of both changes together. 

% Beyond the regex-based clean-up applied to all three inputs, the preprocessing of the \textit{row} and \textit{JSON} inputs also expanded player initials to full names. This change concerns input quality rather than structure, similar to the expansion of uninformative values in Chapter~\ref{chap:input_problems}. The comparison with \textit{unstructured} input measures both changes together. 

% Apart from player name initials, the other information from unstu \textit{Row} and \textit{JSON} input include same information, so the comparison between them isolates the effect of structure alone. The pairwise Tukey HSD comparisons treat the six combinations of input structure and model as independent groups, although the same 30 games appear in every group; so their $p$-values are approximate.

\section{Conclusion for the Main Study}
\label{sec:main_conclusion} 

The main study answers RQ3 (\Cref{subsec:ch6_rqs}) on NBA play-by-play data:

\textbf{RQ3.1.} Input structure affects the number of factual errors ($p<0.05$), and all three input structures differ significantly from each other. Structured input leads to fewer errors than \textit{unstructured} input for both models. When compared with \textit{unstructured} input, \textit{JSON} input reduces errors by 68\% for \textsc{Llama} and 62\% for \textsc{Qwen}, and \textit{row} input reduces errors by 53\% for \textsc{Llama} and 51\% for \textsc{Qwen}.

\textbf{RQ3.2.} The impact of input structure differs between the models. The two models make a similar number of errors with \textit{JSON} and \textit{row} input, and \textsc{Qwen} makes fewer errors than \textsc{Llama} only with \textit{unstructured} input.

\textbf{RQ3.3.} Input structure affects all five main error categories (NUMBER, NAME, WORD-OBJECTIVE, WORD-SUBJECTIVE and CONTEXT; $p<0.05$). The two models differ significantly in all categories except WORD-OBJECTIVE, where they make a similar number of errors: \textsc{Llama} makes more NUMBER errors, often from computing scores and runs that the input does not directly state, whereas \textsc{Qwen} makes more NAME, WORD-SUBJECTIVE and CONTEXT errors. For NUMBER and CONTEXT errors, the difference between the models also depends on the input structure: the gap in NUMBER errors is largest with \textit{unstructured} input, and CONTEXT errors occur only with \textit{unstructured} input. NOT-CHECKABLE and OTHER errors are rare in all conditions.

Overall, the main study showed that the input structure has a much larger impact on factual errors than the choice between the two models.

\section{Supplementary Study: LLM-as-a-Judge Evaluation}
\label{sec:ch6_llm_judge}

Human error annotation gives reliable results but takes considerable time, attention to detail, and domain knowledge \citep{thomson-reiter-2020-gold}. In the main study, annotating one summary took 30 to 60 minutes, and summaries with many errors took up to 90 minutes (\Cref{subsec:iaa}). The annotator verifies claims such as scoring runs, lead changes, and player statistics against the play-by-play input. This supplementary study addresses RQ4 (\Cref{subsec:ch6_rqs}) through a meta-evaluation of LLM judges: as described in \Cref{subsec:llm_judge_evaluation}, it treats each judge as an additional annotator and measures agreement with the human annotation.

\subsection{Related Work} 
\label{subsec:ch6b_related_work}

This section reviews the most relevant work on meta-evaluation, which informed the design of the LLM-as-a-judge evaluation.

\subsubsection{\textbf{Meta-evaluation without LLMs}} 

The 2021 Accuracy Evaluation Shared Task \citep{thomson-reiter-2021-generation} examined four submitted approaches\footnote{The submissions detected individual error spans in a summary using rules, fact-checking queries, or trained classifiers, and assigned each span an error category.} for detecting factual errors in NBA game summaries generated from box-score data, and compared them with gold-standard human annotation of the same summaries. The gold-standard annotation followed the error annotation protocol of \citet{thomson-reiter-2020-gold}, which this thesis adapts (\Cref{chap:methodology}). The best automatic submission detected most NAME and NUMBER errors, but none of the automatic submissions detected CONTEXT errors; the hybrid submission, in which a human annotator marked errors with automatic pre-annotation, found CONTEXT errors. The errors that no automatic submission detected were often semantically complex: WORD, CONTEXT, and NOT-CHECKABLE errors were more common among them than in the full set, and many required comparison across teams or quarters, context from elsewhere in the summary, or data from outside the game. This supplementary study tests whether LLMs detect such semantically complex errors when they evaluate play-by-play and box-score summaries as judges (\Cref{subsec:ch6b_judge_models}).

\subsubsection{\textbf{Meta-evaluation with LLMs}} \citet{kasner2024beyond} used open LLMs to generate single-paragraph texts (84 to 115 tokens on average) from data in five domains, such as weather forecasts and ice hockey results, and evaluated the outputs with \textsc{Gpt-4} and human annotators. The annotation used four broad error categories: incorrect, not checkable, misleading, and other. A single \textit{incorrect} category covered wrong names, numbers, and words, which the protocol used in this thesis separates into NAME, NUMBER, and WORD-OBJECTIVE errors, with a further WORD-SUBJECTIVE category for subjective words. The \textit{misleading} category, a fact which is misleading in the given context, closely resembles the CONTEXT category. Depending on the model, 76--86\% of the outputs contained at least one semantic error according to the human annotators. Even for ice hockey, where the input was only a single match record with the goals scored in each period, including overtime\footnote{This record is known as the line score; in this study, the line score is part of the box-score input (\Cref{subsec:nba-data}) and can be derived from the play-by-play input.}, the LLMs misreported period scores and winners. Both \textsc{Gpt-4} and the human annotators marked about one in five words as errors, but often not the same words. Even two human annotators agreed only weakly on individual words. The number of errors per output matched more closely than the exact words marked.

\citet{kasner-etal-2026-llms} evaluated LLMs as span annotators on data-to-text and other tasks and reported only moderate agreement with human annotators. The models often chose the wrong error category even when they identified a real error, consistent with earlier findings \citep{kasner2024beyond}. \citet{kasner-etal-2026-llms} also found that models with a reasoning step produced more accurate annotations than instruction-tuned models.

\subsubsection{\textbf{Beyond data-to-text}} \textbf{Fine}-grained \textbf{Su}mma\textbf{r}isation \textbf{E}valuation (FineSurE; \citealt{song-etal-2024-finesure}) used LLMs to evaluate the faithfulness of news summaries sentence by sentence. The FineSurE judges labelled each sentence with one of seven error types taken from \citet{pagnoni-etal-2021-understanding}, such as entity, predicate, and out-of-context errors, or with no error; the distinction between error and no error aligned with human judgements with a balanced accuracy of 86.4\% for \textsc{Gpt-4-turbo}. However, even the best model, \textsc{Gpt-4o}, assigned the same error type as the human annotators in only 52.6\% of cases on average, showing that detecting an error is easier than categorising it.

FActScore \citep{min-etal-2023-factscore} and HALoGEN \citep{ravichander-etal-2025-halogen} split long-form text, such as biographies, into atomic facts and check each fact against a knowledge source. In a biography, an independent fact such as `Bridget Moynahan is an actress' can be verified on its own \citep{min-etal-2023-factscore}. However, claims in NBA play-by-play summaries are harder to check once they are split into independent facts (\Cref{subsec:ch6b_judge_annotation}).

In earlier data-to-text studies, the largest input was the box score of a single NBA game \citep{thomson-reiter-2021-generation}. This supplementary study evaluates both box-score and play-by-play summaries: for the play-by-play summaries, judges receive the complete play-by-play log of a game, with over 450 plays, and check multi-paragraph summaries of about 400 words (\Cref{subsec:llm_judge_setup}).

\subsection{Experimental Setup}
\label{subsec:llm_judge_setup}

This study tests whether LLM judges find the factual errors that a human annotator marked in LLM-generated NBA summaries. For ten games, it reuses the play-by-play summaries and their human annotation from \Cref{sec:ch6a_results} and adds a new human annotation of the box-score summaries. Two LLM judges annotate both sets of summaries, and this study compares each judge's annotation with the human annotation.

\paragraph{Sampled games.} From the 30 games of the main study, this study selected ten games with an absolute point difference of 11 or less. The ten games took place in December 2024 and January 2025 (\Cref{tab:judge-games} in \Cref{app:ch6b-extra-examples}), and two went to overtime. This study selected close games because their summaries often describe lead changes and late runs, which are challenging for LLM judges to evaluate. 

\paragraph{Summaries.} For each game, \textsc{Llama-3.1-70B} generated three summaries from the same play-by-play data in three input structures (\textit{Row}, \textit{JSON}, and \textit{Unstructured}), which gives 30 play-by-play summaries. For the same ten games, \textsc{Llama-3.1-70B} also generated one summary from the box score provided as \textit{JSON}, which gives ten box-score summaries. In this study, \emph{box score} refers to the full set of game statistics given to the model: the game information (date and arena), the line score (each team's points per quarter), the player statistics, and the team totals (\Cref{tab:rotowire_example_table_det}). The author annotated these summaries with the same protocol as the play-by-play summaries. Play-by-play is the primary setting of this study, and the box score serves as a comparison with aggregated data. \Cref{tab:judge-design} shows the design of this supplementary study and how the settings of the LLM judges differ between play-by-play and box-score summaries.

\begin{table}[ht]
\centering
\small
\begin{tabular}{p{4cm}p{3.9cm}p{4.8cm}}
\toprule
\textbf{Setting} & \textbf{Play-by-play} & \textbf{Box score} \\
\midrule
Generation LLM & \textsc{Llama-3.1-70B} & \textsc{Llama-3.1-70B} \\
\addlinespace
Judge LLMs & \textsc{Gpt-4o}, \textsc{DeepSeek-V4-Pro} & \textsc{Gpt-4o}, \textsc{DeepSeek-V4-Pro} \\
\addlinespace
Input structure used for generation & Row, JSON, Unstructured & JSON \\
\addlinespace
Input structure used for evaluation & Row$^{*}$ & Row, JSON \\
\addlinespace
Average input length per game (tokens) & 28,000 (Row) & 2,100 (Row); 6,500 (JSON) \\
\addlinespace
Average game summary length (words) & 400 & 290 \\
\addlinespace
Data type & Event-level (every game event in order, with time, player, action, and score) & Aggregated (per-player and per-team totals for the whole game, and team points per quarter) \\

\bottomrule
\end{tabular}
\caption[Design of the supplementary study]{\textbf{Design of the supplementary study.} Both the play-by-play and box score inputs cover the same ten games and use the same error categories and annotation rules. Input lengths exclude the prompt. $^{*}$The play-by-play is given in row structure because it is shorter than JSON (70,000 to 80,000 tokens per game), which reduces the computational cost and runtime of the judges.}
\label{tab:judge-design}
\end{table}

\subsection{LLM Judge Models} 
\label{subsec:ch6b_judge_models}

Two judges annotate every summary. \textsc{Gpt-4o} is a closed model from OpenAI; this study uses the version \texttt{gpt-4o-2024-08-06}, released in August 2024. \textsc{DeepSeek-V4-Pro} is an open-weight model that \textsc{DeepSeek} released on 12 August 2026. This study accesses both judges through their providers' APIs at temperature 0. It turns off \textsc{DeepSeek-V4-Pro}'s thinking mode to match \textsc{Gpt-4o}, which has no reasoning mode, so that the two judges differ in model rather than in reasoning. The reported results come from one run of each judge on each summary, made after initial runs to develop the prompt.

\begin{corr}
\paragraph{LLM judge inclusion criteria.}\label{corr:12d} The two judges cover a closed and an open-weight model. \textsc{Gpt-4o} is a state-of-the-art closed model that earlier work used as an LLM judge for faithfulness and data-to-text evaluation \citep{song-etal-2024-finesure,kasner2024beyond}. \textsc{DeepSeek-V4-Pro} was a state-of-the-art model with openly released weights at the time of this study. Both judges accept the full judge input of about 30,000 tokens per game in one request (\Cref{tab:judge-design}). To avoid self-preference bias \citep{panickssery2024llm}, neither judge comes from the \textsc{Llama} family that generated the summaries. \textsc{Gpt-4o} was released before the games took place, whereas \textsc{DeepSeek-V4-Pro} was released after them, so reports of these games may have appeared in its training data, although the prompt restricts both judges to the game data.
\end{corr}

\subsection*{Judge Input} To evaluate the 30 play-by-play summaries that \textsc{Llama} generated for the ten games in \Cref{sec:ch6a_results}, every judge receives the play-by-play in \textit{row-structured} format along with the box score. The judges receive the box score because the human annotator in the main study used it to check aggregated data, such as a player's total points. Excluding the prompt, the \textit{row-structured} play-by-play contains about 28,000 tokens per game against 70,000 to 80,000 in \textit{JSON}. With the \textit{row-structured} box score of about 2,100 tokens, the judge input for each game is about 30,000 tokens (\Cref{tab:judge-design}). The judge receives this input for all three summaries of a game, so differences across the \textit{row}, \textit{JSON}, and \textit{unstructured} summaries come from the summaries and not from the judge input.

For box-score summaries, the judge receives the same box score that \textsc{Llama} used to generate the summary\footnote{Before the judges ran, this study cleaned the box score so that each cell held one atomic value in the format that the summaries use. Players who did not play had `0' in every cell, so this study gave each of them an explicit status, such as ``Did Not Play'', so that the judge would not treat them as players who played and scored no points.}. \textsc{Llama} generated each box-score summary from \textit{JSON}, and each judge annotates it twice, once with the box score in \textit{row-structured} format and once in \textit{JSON}. The two runs show whether the input structure given to the judge changes the errors that it finds.

The play-by-play and box-score prompts describe the annotation task, the error categories, the annotation rules and the output format, as shown in \Cref{app:judge-prompts}.

\subsection{Annotation Procedure}
\label{subsec:ch6b_judge_annotation}

In the initial trials, the judge LLMs struggled to annotate the complete game summary as a whole and produced poor annotations. Following FActScore \citep{min-etal-2023-factscore} and HALoGEN \citep{ravichander-etal-2025-halogen}, this study tried to decompose five summaries into atomic facts and sent these facts to the judge in batches of five. The decomposition lost the context that play-by-play claims depend on. For example, the fact \textit{`The Pelicans went on a 10-2 run’} omits when the run happened, as the summary gave this information in the previous sentences. The batches of five atomic facts did not help and made it even harder for the LLM to annotate. So, this study uses the sentence as the unit of evaluation.

\paragraph{Sentence batches.} This study splits each summary into sentences and sends them to the judge in batches of up to five. The 30 play-by-play summaries contain 608 sentences, and the ten box-score summaries contain 157 sentences. Each request contains the full summary, the game data, and the IDs of the target sentences. The judge annotates only the target sentences and uses the rest of the summary as context, for example to identify what ``extended the lead’’ refers to. If the judge skipped a sentence in its reply, this study requested that sentence again, so every sentence was annotated.

\paragraph{Annotation rules.} The prompt adapts the NBA annotation guidelines of \Cref{sec:human_anno_protocol} to the judges, so the judges follow the same rules as the human annotators. The prompt asks the judge to annotate errors only using the game data and not to use outside knowledge. A claim that the game data can neither confirm nor contradict is NOT-CHECKABLE, for example, a season-level claim, which needs information beyond the game, or ``open looks'', which describes how closely a shooter was defended, and is not recorded in the data. An error span is a word, a number or a group of words that the judge or the annotator marks as one error:

\begin{itemize}
    \item Each span is as short as possible: only the words that must change to make the sentence true.
    \item Each error gets its own span, so both numbers in a wrong `10-2 run' are separate NUMBER errors.
    \item When a sentence can be made true in more than one way, such as by changing a name or a number, the judge marks the option with the fewest errors.
    \item Omissions are not errors.
\end{itemize}

The play-by-play summaries cover events, runs, leads, and quarter-level player statistics, whereas the box score covers full-game totals, quarter scores, starters, and each player's team. The box-score prompt adds definitions of double-doubles and triple-doubles (\Cref{app:judge-prompts}).

\paragraph{LLM-Judge Output.} For each target sentence, the judge returns a \textit{JSON} list of errors. Each error gives the span, its occurrence in the sentence, a correction taken from the game data, one of the seven error categories of \citet{sundararajan-etal-2025-input} and a short explanation. 

% \paragraph{Evaluation measures.} The evaluation compares how LLM judges and human annotators identify errors. Agreement among human annotators follows a stricter approach, which requires both the error span and the error category to match (\Cref{subsec:iaa}). For LLM Judges, agreement is measured using partial span match, as Judge LLMs mark longer spans than the human annotators and the exact span match do not provide meaningful results. 

\paragraph{Evaluation measures.} The evaluation compares how judges and human annotators identify errors. Human inter-annotator agreement follows a stricter approach, requiring both the error span and the error category to match (\Cref{subsec:iaa}). For LLM judges, agreement is computed using \textit{partial span match}, since judges usually mark longer spans than human annotators and exact span match is rare. Partial matches are accepted automatically or after manual review (\Cref{subsec:ch6b_error_span}), and a \textit{category match} requires the same error category for the partially matched span. Precision is the proportion of judge-identified errors also marked by human annotators, while recall is the proportion of human-identified errors that the judge also found. Counts are summed across all summaries. The error rate is calculated as the number of errors per 100 words for each \textit{summary}, as shown in \Cref{tab:errors_overall}, and the error rates of human annotators and judges are compared using Spearman's $\rho$ for the 30 play-by-play summaries.

\section{Supplementary Study Results: Play-by-Play Data}
\label{sec:llm_judge_results_pbp}

This section reports the agreement between each LLM judge and the human annotation on the 30 play-by-play summaries (10 games and 3 input structures) from \Cref{sec:ch6a_results}.

\subsection{Error Span Overlap}
\label{subsec:ch6b_error_span}

\begin{figure}[t]
\lineacross
\vspace{0.5em}
\centering

\includegraphics[width=0.9\linewidth]{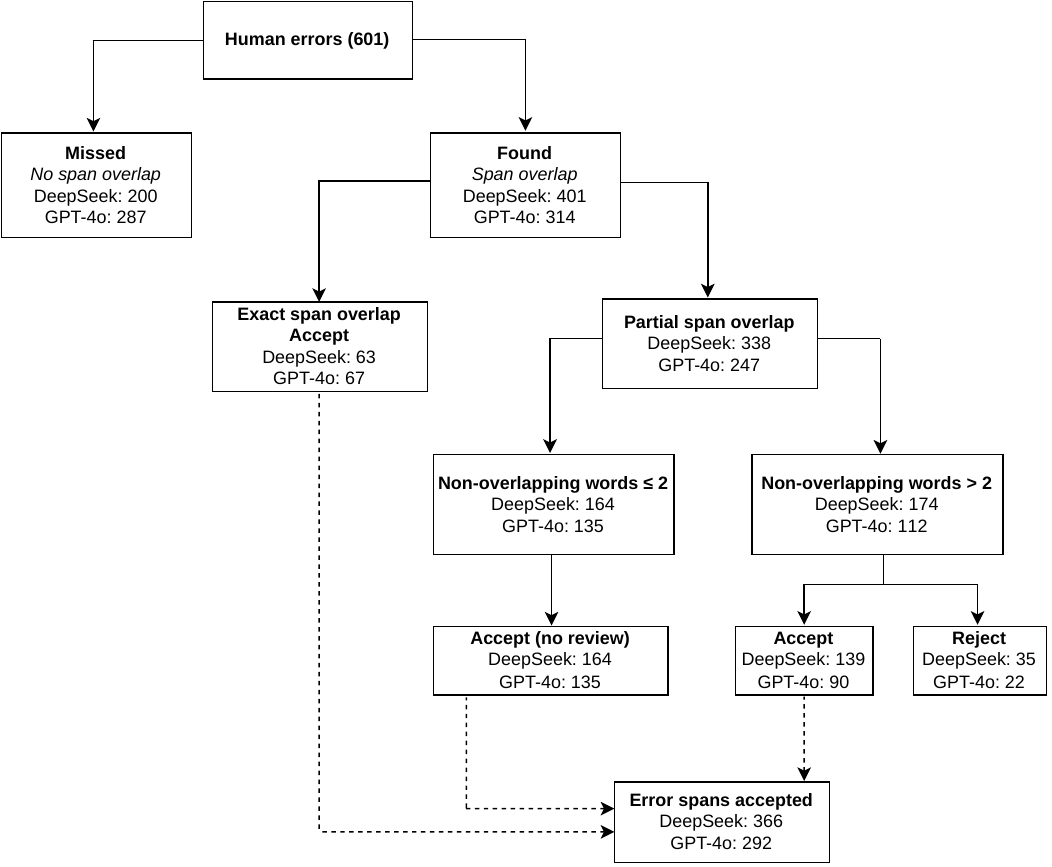}
\caption[Human error spans found and accepted for each LLM judge]{\textbf{Human error spans found and accepted for each LLM judge} in the 30 play-by-play summaries (601 human error spans). Non-overlapping words are the words of the judge span outside the human error span. This study accepted exact overlaps and overlaps with at most two non-overlapping words without a full review. The author manually reviewed the remaining 286 overlaps (\textsc{DeepSeek}: 174 and \textsc{Gpt-4o}: 112) against the game data and human annotations, and accepted an overlap when the judge's correction changes the human error span. The figure starts from the human error spans, so it does not show judge spans that overlap no human error span.}
\lineacross
\label{fig:judge-span-tree}
\end{figure}

\Cref{fig:judge-span-tree} shows how the LLM judges' error spans compare to all 601 human-annotated error spans in the play-by-play summaries. A human-annotated error span is considered `found' if any of the judge's error spans overlaps with it; otherwise, it is `missed'. \textsc{DeepSeek-V4-Pro} found 401 human-annotated error spans and \textsc{Gpt-4o} found 314 spans. An exact span overlap means the spans contain the same words or numbers; any other overlap is considered partial. Most partial overlaps show only minor differences. The human annotator marks the smallest incorrect unit, such as `7', whereas the judge marks the larger surrounding phrase, such as `7 rebounds'. This study accepted exact overlaps and partial overlaps with at most two non-overlapping words without a full review. Most of these short partial overlaps were NUMBER errors in scores and runs, where the human annotator annotated only the incorrect number as an error, such as \emph{2}, and the judge marked the whole run, such as \emph{10-2 run}, as an error. The author manually reviewed the remaining 286 partial overlaps, 174 for \textsc{DeepSeek-V4-Pro} and 112 for \textsc{Gpt-4o} against the game data and the human annotations. 

Each example below shows the summary sentence with its annotated errors, followed by the human annotation and the judge's annotation, each with its correction after the arrow ($\rightarrow$). The example ends with the author's decision. The colour and superscript of each span indicate its error category, for example U for NUMBER and Wo for WORD-OBJECTIVE. The author accepted an overlap when the judge's correction changes the words marked by the human annotator, even if the category or corrected value differs (as in examples a and c). The author rejected an overlap when the correction keeps those words, as in example b, where the judge keeps \textit{a three-pointer} and corrects a different part of the sentence. In example d, a single judge span overlaps two human errors, and the author accepted it for one error and rejected it after manual review for the other.

\begin{quote}
\small
\textbf{a. Accepted: partially overlapping span and same category, but different correction.}\\
In the third quarter, Utah regained the lead with a 10-2 run, led by Clarkson's \markerrnumber{seven} points.\\
\textit{Human:} \markerrnumber{seven} $\rightarrow$ eight\\
\textit{Judge LLM (\textsc{DeepSeek-V4-Pro}):} \markerrnumber{Clarkson's seven points} $\rightarrow$ Clarkson's \emph{four} points\\
\textit{Decision:} \textbf{accepted}, as the judge changes \emph{seven}, although to a wrong value.

\medskip
\textbf{b. Rejected: judge corrects a different part of the sentence.}\\
Utah's Markkanen responded with \markerrwordobj{a three-pointer} to tie the game, but Embiid's jump shot gave the 76ers a 110-108 lead.\\
\textit{Human:} \markerrwordobj{a three-pointer} $\rightarrow$ a layup and a free throw\\
\textit{Judge LLM (\textsc{DeepSeek-V4-Pro}):} \markerrwordobj{Markkanen responded with a three-pointer to tie the game} $\rightarrow$ Markkanen responded with \emph{a three-pointer} to cut the deficit to 112-111\\
\textit{Decision:} \textbf{rejected} after manual review, as the judge keeps \emph{a three-pointer}.

% \medskip
\textbf{c. Accepted for two errors: one judge span, different category for one of them.}\\
The quarter ended with the Lakers \markerrwordobj{up} 64-\markerrnumber{62}.\\
\textit{Human:} \markerrwordobj{up} $\rightarrow$ tied at; \markerrnumber{62} $\rightarrow$ 64\\
\textit{Judge LLM (GPT-4o):} \markerrnumber{Lakers up 64-62} $\rightarrow$ \emph{tied at} 64-\emph{64}\\
\textit{Decision:} \textbf{accepted} for both errors, as the judge changes \emph{up} under a different category and changes \emph{62} under the same category.

% \medskip
\textbf{d. Accepted for the WORD-OBJECTIVE error, rejected for the NUMBER error.}\\
Trae Young making a 2-point jump shot from 15 feet to \markerrwordobj{cut the deficit to} 54-\markerrnumber{50}.\\
\textit{Human error one:} \markerrwordobj{cut the deficit to} $\rightarrow$ extended the lead to. \\
\textit{Human error two:} \markerrnumber{50} $\rightarrow$ 48\\
\textit{Judge LLM (\textsc{DeepSeek-V4-Pro}):} \markerrwordobj{cut the deficit to 54-50} $\rightarrow$ \emph{extended the lead to} 54-\emph{50}\\
\textit{Decision:} \textbf{accepted} automatically for \emph{cut the deficit to}, which the judge changes; \textbf{rejected} after manual review for \emph{50}, which the judge keeps.
\end{quote}

\begin{table}[t]
\centering
\begin{tabular}{l P{2.2cm} P{2.4cm} P{1.6cm} P{1.4cm} P{1.2cm}}
\toprule
\textbf{LLM Judge} & \textbf{Error span overlap} & \textbf{Error spans accepted} & \textbf{Precision} & \textbf{Recall} & \textbf{F1} \\
\midrule
\textsc{DeepSeek-V4-Pro} & Exact   & 63  & 11.2 & 10.5 & 10.8 \\
                & Partial & 366 & 55.1 & 60.9 & 57.8 \\
\addlinespace
\textsc{Gpt-4o}          & Exact   & 67  & 11.8 & 11.1 & 11.5 \\
                & Partial & 292 & 42.0 & 48.6 & 45.0 \\
\bottomrule
\end{tabular}
\caption[Span-level agreement between each LLM judge and the human annotation (play-by-play)]{\textbf{Span-level agreement between each LLM judge and the human annotation} in the 30 play-by-play summaries, which contain 601 human error spans. \textsc{DeepSeek-V4-Pro} marked 570 error spans and \textsc{Gpt-4o} marked 567. \emph{Error spans accepted} counts the human error spans with an exact overlap or an accepted partial overlap (\Cref{fig:judge-span-tree}); the partial rows also count the exact overlaps. Precision, recall, and F1 are in \%.} 
\label{tabspan}
\end{table}

\begin{table}[t]
\centering
\small
\captionsetup[sub]{font=normalsize}
\begin{subtable}{\linewidth}
\centering

\begin{tabular}{l P{4.2cm} P{1.6cm} P{1.4cm} P{1.2cm}}
\toprule
\textbf{LLM Judge} & \textbf{Error spans with same category} & \textbf{Precision} & \textbf{Recall} & \textbf{F1} \\
\midrule
\textsc{DeepSeek-V4-Pro} & 304 & 47.2 & 50.6 & 48.8 \\
\textsc{Gpt-4o}          & 225 & 34.0 & 37.4 & 35.7 \\
\bottomrule
\end{tabular}
\caption{\textbf{Overall.} Of the 366 accepted error spans for \textsc{DeepSeek-V4-Pro} and 292 for \textsc{Gpt-4o} (\Cref{tabspan}), 304 and 225 also have the human error's category.}
\label{tab:judge-category}
\end{subtable}

\vspace{1em}

\begin{subtable}{\linewidth}
\centering

\begin{tabular}{l r @{\hspace{1.5em}} rrr @{\hspace{1.5em}} rrr}
\toprule
 & & \multicolumn{3}{c}{\textsc{\textbf{DeepSeek-V4-Pro}}} & \multicolumn{3}{c}{\textsc{\textbf{Gpt-4o}}} \\
\cmidrule(lr){3-5}\cmidrule(lr){6-8}
\textbf{Category} & \textbf{Human} & \textbf{P} & \textbf{R} & \textbf{F1} & \textbf{P} & \textbf{R} & \textbf{F1} \\
\midrule
NUMBER          & 292 & 63.5 & 78.8 & \textbf{70.3} & 52.4 & 59.6 & 55.7 \\
NAME            &  80 & 30.1 & 40.0 & 34.3 & 22.1 & 27.5 & 24.5 \\
WORD-OBJECTIVE  & 172 & 30.3 & 19.2 & 23.5 & 16.9 & 15.7 & 16.3 \\
CONTEXT         &  15 & --   &  0.0 &  0.0 & --   &  0.0 &  0.0 \\
WORD-SUBJECTIVE &  36 & 16.7 & 19.4 & 17.9 &  6.5 &  5.6 &  6.0 \\
NOT-CHECKABLE   &   5 & 16.7 & 40.0 & 23.5 &  0.0 &  0.0 &  0.0 \\
OTHER           &   1 & --   &  0.0 &  0.0 & --   &  0.0 &  0.0 \\
% \midrule
% All             & 601 & 47.2 & 50.6 & 48.8 & 34.0 & 37.4 & 35.7 \\
\bottomrule
\end{tabular}
\caption{\textbf{Per category.} \emph{Human} gives the number of human error spans in each category; `--' marks a category that the judge never assigned.}
\label{tab:judge-category-split}
\end{subtable}
\caption[Category-level agreement between LLM judges and the human annotation (play-by-play)]{\textbf{Category-level agreement between each LLM judge and the human annotation} in the 30 play-by-play summaries. A judge error span counts only when it is accepted at the span level (\Cref{fig:judge-span-tree}) and has the same category as the human error span. P (precision), R (recall), and F1 are in \%.}
\label{tab:judge-category-level}
\end{table}

\Cref{tabspan} gives precision, recall, and F1 for both judges. For accepted partial overlaps, \textsc{DeepSeek-V4-Pro} reached an F1 of 57.8 and \textsc{Gpt-4o} achieved 45.0, and \textsc{DeepSeek-V4-Pro} had both higher recall and higher precision. Exact overlap was rare for both judges, with an F1 of 10.8 and 11.5. \citet{kasner2024beyond} reported a similar finding, as \textsc{Gpt-4} and the human annotators each marked about 21\% of words as errors but agreed on only about 6\%.

\subsection{Error Categories}
\label{subsec:ch6b_error_category}

At the category level, an accepted error span counts only when the judge also assigns the same error category as the human annotation. Both judges were less accurate at choosing the right error category than at finding the error span (\Cref{tab:judge-category}). \textsc{DeepSeek-V4-Pro} found 304 of the 601 human-annotated error spans with the same category, and its F1 dropped from 57.8\% to 48.8\%. \textsc{Gpt-4o} found 225, and its F1 dropped from 45.0\% to 35.7\%. The analysis for these lower scores shows the following observations:

\begin{itemize}
    \item Both judges agreed most on NUMBER errors, which account for almost half of the human-annotated error spans, 292 of 601 (\Cref{tab:judge-category-split}). \textsc{DeepSeek-V4-Pro} reached an F1 of 70.3\%, and \textsc{Gpt-4o} scored 55.7\%.

    \item  Both judges agreed far less on NAME errors, where \textsc{DeepSeek-V4-Pro} and \textsc{Gpt-4o} achieved 34.3\% and 24.5\%, respectively. The agreement was even lower for WORD-OBJECTIVE and WORD-SUBJECTIVE errors. The judges' false positives followed the same pattern (\Cref{tab:judge-false-positives} in \Cref{app:judge-fp}): among the main categories, NUMBER spans were the most reliable for both judges, whereas most WORD spans matched no human-annotated error, up to 80.6\% of \textsc{Gpt-4o}'s WORD-SUBJECTIVE spans.

    \item The human annotation contains only 5 NOT-CHECKABLE errors and 1 OTHER error, which is insufficient for a meaningful comparison between the judges.

\end{itemize}

\paragraph{CONTEXT errors.} The human annotation contains 15 CONTEXT errors. In each of them, the summary presents a player as if he played for a team in the game when he did not. \textsc{DeepSeek-V4-Pro} found 12 of these errors and \textsc{Gpt-4o} found 14, and both judges categorised all of them as NAME. Under the original protocol, these cases would count as NAME errors (\Cref{subsec: annotation}), and the judges' category is defensible. Human annotators applied the CONTEXT definition of this thesis consistently, with an inter-annotator F1 of 80.0\% (\Cref{tab:iaa_extended}). Future studies that compare LLM judges with human annotators could use the original CONTEXT definition instead. They could also refine the CONTEXT definition with feedback from other researchers, which would help resolve difficult cases so that human annotators and LLM judges can apply this category consistently.

% When LLM judges are compared with human annotation, future work could use the original definition of CONTEXT, or a clearer alternative that both humans and judges apply in the same way.

\subsection{Input Structure}
\label{subsec:ch6b_structure}

As the judge input was fixed (\Cref{subsec:ch6b_judge_models}), differences in agreement across the three input structures come from the summaries that \textsc{Llama} generated in the main study. Both judges agreed most with the human annotation on the summaries generated from \textit{unstructured} input and least on those generated from \textit{JSON} input. \Cref{tab:ch6b_judge-structure} shows the following observations:

\begin{itemize}
    \item \textsc{DeepSeek-V4-Pro} reached an F1 of 66.0\% on the \textit{unstructured} summaries, 55.7\% on the \textit{row} summaries, and 45.1\% on the \textit{JSON} summaries. \textsc{Gpt-4o} followed the same order, with 57.1\% on \textit{unstructured}, 36.3\% on \textit{row}, and 31.1\% on \textit{JSON}.
    
    % and scored 57.1\%, 36.3\%, and 31.1\%.
    
    \item The \textit{unstructured} summaries contain almost three times as many human-annotated errors as the \textit{JSON} summaries, 331 against 117, but the judges marked only about one and a half times as many spans in them: \textsc{DeepSeek-V4-Pro} marked 232 spans in the \textit{unstructured} summaries and 164 in the \textit{JSON} summaries, and \textsc{Gpt-4o} marked 235 and 156, respectively. 
    
    \item Precision was lower on the \textit{JSON} summaries: 38.4\% for \textsc{DeepSeek-V4-Pro} and 25.0\% for \textsc{Gpt-4o}, compared with 71.6\% and 61.7\% on the \textit{unstructured} summaries. In the \textit{JSON} summaries, more judge spans had no matching human-annotated error.
\end{itemize}

\begin{table}[t]
\centering
\small
\setlength{\tabcolsep}{4pt}
\begin{tabular}{llcccccc}
\toprule
\textbf{LLM Judge} & \textbf{Input structure} & \textbf{Human} & \textbf{Judge spans} & \textbf{Accepted} & \textbf{P} & \textbf{R} & \textbf{F1} \\
\midrule
\textsc{DeepSeek-V4-Pro} & Row          & 153 & 174 &  99 & 48.9 & 64.7 & 55.7 \\
                & JSON         & 117 & 164 &  64 & 38.4 & 54.7 & 45.1 \\
                & Unstructured & 331 & 232 & 203 & 71.6 & 61.3 & 66.0 \\
\addlinespace
\textsc{Gpt-4o}          & Row          & 153 & 176 &  68 & 30.7 & 44.4 & 36.3 \\
                & JSON         & 117 & 156 &  48 & 25.0 & 41.0 & 31.1 \\
                & Unstructured & 331 & 235 & 176 & 61.7 & 53.2 & 57.1 \\
\bottomrule
\end{tabular}
\caption[Span-level agreement by input structure (play-by-play)]{\textbf{Span-level agreement by input structure} in the 30 play-by-play summaries (10 per structure). \emph{Human} is the number of human error spans, \emph{Judge spans} is the number of error spans the judge marked, and \emph{Accepted} is the number of human error spans with an accepted overlap, as in \Cref{fig:judge-span-tree}. Recall (R) is the proportion of human error spans that the judge found. Precision (P) is the proportion of judge spans that overlap at least one accepted human error span. Because one judge span can cover several human error spans, precision cannot be read directly from the \emph{Accepted} column. P, R, and F1 are in \%.}
\label{tab:ch6b_judge-structure}
\end{table}

\begin{table}[t]
\centering
\begin{tabular}{lccc}
\toprule
\textbf{Input structure} & \textbf{Human} & \textbf{\textsc{DeepSeek-V4-Pro}} & \textbf{\textsc{Gpt-4o}} \\
\midrule
Row          & 3.88 & 4.41 & 4.46 \\
JSON         & 2.89 & 4.05 & 3.85 \\
Unstructured & 8.28 & 5.80 & 5.88 \\
\bottomrule
\end{tabular}
\caption[Errors per 100 words by input structure]{\textbf{Errors per 100 words by input structure.} The human annotator and each LLM judge marked errors in the 30 play-by-play summaries (10 games). The counts include all seven error categories. The error rate is calculated by dividing the number of errors by the number of words and multiplying by 100, pooled over the ten summaries of each structure.}
\label{tab:judge-error-rate}
\end{table}

\begin{table}[t]
\centering
\small
\begin{tabular}{lccc}
\toprule
\textbf{LLM Judge} & \textbf{Spearman $\rho$} & \textbf{$p$} & \textbf{Summaries} \\
\midrule
\textsc{DeepSeek-V4-Pro} & 0.71 & $<0.05$ & 30 \\
\textsc{Gpt-4o}          & 0.65 & $<0.05$ & 30 \\
\bottomrule
\end{tabular}
\caption[Rank correlation between human and LLM judge error rates by input structure]{\textbf{Rank correlation between human and LLM judge errors per 100 words} over the 30 play-by-play summaries of all three input structures.}
\label{tab:judge-spearman}
\end{table}

The main study compared the input structures by errors per 100 words over 90 summaries, 30 games in three structures (\Cref{tab:errors_overall}). For comparison, this study computed the same error rate for the human annotation and for each judge on the 30 summaries of the ten games, as shown in \Cref{tab:judge-error-rate}. All three annotations rank the structures in the same order, with the fewest errors in the \textit{JSON} summaries and the most in the \textit{unstructured} summaries,  but the judges' error rates vary much less across structures than the human-annotated error rates.

\subsection{Summary-Level Agreement}
\label{subsec:ch6b_summary_level}

At the summary level, this study tests whether the judges identify which summaries contain more errors. For each of the 30 play-by-play summaries, it computes the errors per 100 words once from the human annotation and once from each judge, and compares them with Spearman's rank correlation $\rho$. A value of 1 means both rank the summaries in the same order, 0 means no correlation, and $-1$ means the opposite order. The correlation was $0.71$ for \textsc{DeepSeek-V4-Pro} and $0.65$ for \textsc{Gpt-4o} ($p < 0.05$ for both; \Cref{tab:judge-spearman}), so both judges ranked the summaries in a similar order to the human annotation. 

This test has two limitations: (i) the correlation compares only the number of errors per summary and does not check whether the judge marked the same errors as the human annotator, so it also counts the judges' false positives; and (ii) it pools the summaries of all three structures, so it partly reflects the higher error rates of the \textit{unstructured} summaries, which both the human annotation and the judges show (\Cref{subsec:ch6b_structure}).

\subsection{Qualitative Analysis}
\label{subsec:ch6b_qualitative}

In the human annotation protocol \citep{thomson2023evaluating, sundararajan-etal-2025-input}, annotators could add a correction for each error, but this was optional. This study asked each judge to give both a correction and an explanation for every error. The correction shows what the judge considered correct, whereas the explanation shows how the judge arrived at that decision. The examples below show where this reasoning succeeded and where it failed.

\paragraph{Successful cases.} The judges found some NUMBER and NAME errors and gave the same correction as the human annotator. In example a, \textsc{DeepSeek-V4-Pro} counted Trae Young's points in the fourth quarter. In example b, it replaced the wrong bench player with the correct one. For readability, only example b of the two successful cases shows the judge's explanation.

\begin{judgeex}{a. The judge counted the points in the quarter and gave the same correction.}
\textit{Sentence:} In the fourth quarter, the Hawks started strong, with Young scoring \markerrnumber{5} points.\\
\textit{Human:} \markerrnumber{5} $\rightarrow$ 2\\
\textit{Judge LLM (\textsc{DeepSeek-V4-Pro}):} \markerrnumber{Young scoring 5 points} $\rightarrow$ Young scoring \emph{2} points
\end{judgeex}

\begin{judgeex}{b. The judge replaced the wrong player with the correct one.}
\textit{Sentence:} However, the Pelicans' bench, led by Jordan Hawkins and \markerrname{Jose Alvarado}, helped to maintain the Pelicans' advantage.\\
\textit{Human:} \markerrname{Jose Alvarado} $\rightarrow$ Brandon Boston Jr.\\
\textit{Judge LLM (\textsc{DeepSeek-V4-Pro}):} \markerrname{Jordan Hawkins and Jose Alvarado} $\rightarrow$ Jordan Hawkins and \emph{Brandon Boston Jr.}\\
\textit{Explanation:} In Q2, the Pelicans' bench scoring was led by Jordan Hawkins and Brandon Boston Jr., not Jose Alvarado.
\end{judgeex}

\paragraph{Failure cases.} The span and category scores do not show every failure in the judges' reasoning. The four examples below show cases in which a judge located a human-annotated error but reasoned about it incorrectly. In examples c and d, \textsc{Gpt-4o} misread the game data. In example e, \textsc{DeepSeek-V4-Pro} corrected the wrong play. In example f, the correction contradicts the judge's own explanation.

\begin{judgeex}{c. The judge used the game total instead of one stretch of play.}
\textit{Sentence:} The Hornets' Mark Williams made a significant impact, scoring \markerrnumber{9} points, including two dunks, to keep his team in the game.\\
\textit{Human:} \markerrnumber{9} $\rightarrow$ 8; 
\textit{Judge LLM (GPT-4o):} \markerrnumber{9 points} $\rightarrow$ \emph{31} points\\
\textit{Explanation:} Mark Williams scored 31 points in the game, not 9.
\end{judgeex}

\begin{judgeex}{d. The judge labelled a checkable run as NOT-CHECKABLE.}
\textit{Sentence:} However, the Celtics responded with a 10-2 \markerrwordobj{run}, capped off by a 3-pt jump shot from Pritchard.\\
\textit{Human:} \markerrwordobj{run} $\rightarrow$ stretch\\
\textit{Judge LLM (GPT-4o):} 10-2 run (NOT-CHECKABLE), no correction\\
\textit{Explanation:} The data does not provide specific run details to confirm or deny a 10-2 run by the Celtics in Q4.
\end{judgeex}

\begin{judgeex}{e. The judge replaced the play with the next one in the sentence.}
\textit{Sentence:} In the fourth quarter, the Hornets made a dramatic comeback, with LaMelo Ball making a 2-point \markerrwordobj{layup} and Mark Williams making a 2-point dunk.\\
\textit{Human:} \markerrwordobj{layup} $\rightarrow$ jump shot\\
\textit{Judge LLM (\textsc{DeepSeek-V4-Pro}):} \markerrname{LaMelo Ball making a 2-point layup} $\rightarrow$ \emph{Mark Williams making a 2-point dunk}\\
\textit{Explanation:} The play-by-play shows Mark Williams made a 2-pt dunk at 10:08 in Q4, not LaMelo Ball with a layup.
\end{judgeex}

\begin{judgeex}{f. The correction contradicts the explanation.}
\textit{Sentence:} However, the Nuggets quickly responded, with Christian Braun and Michael Porter Jr. combining for \markerrnumber{10} points to put Denver up 14-10.\\
\textit{Human:} \markerrnumber{10} $\rightarrow$ 12\\
\textit{Judge LLM (\textsc{DeepSeek-V4-Pro}):} \markerrnumber{combining for 10 points} $\rightarrow$ combining for 10 points\\
\textit{Explanation:} Christian Braun scored 4 points and Michael Porter Jr. scored 5 points before Denver led 14-10. That is 9 points, not 10.
\end{judgeex}

\section{Supplementary Study Results: Box-Score Data}
\label{sec:llm_judge_results_bs}

This section reports the agreement between each LLM judge and the human annotation on the 10 box-score summaries. Each judge received the box score as \textit{row} or as \textit{JSON} input.

% \subsection{Error Span and Category}
% \label{subsec:ch6b_box_span}

\subsection{Error Span Overlap} 
This study matched the judge spans with the human-annotated error spans in the same way as for the play-by-play summaries (\Cref{fig:judge-span-tree}). \Cref{tab:judge-box-found} shows the human-annotated error spans that each judge found or missed. All 24 partial overlaps that needed review were accepted, with none rejected.

% A human error span was found when a judge span partially overlapped it, and was missed when no judge span overlapped it. The exact overlaps and the partial overlaps with at most two non-overlapping words needed no review and were accepted. The partial overlaps with more than two non-overlapping words were reviewed, and a span was accepted when the judge's correction changed the words that the human annotator marked. \Cref{tab:judge-box-found} shows that all 24 reviewed spans were accepted, with none rejected.

\begin{table}[t]
\centering
\small
\begin{tabular}{llcccccc}
\toprule
\textbf{LLM Judge} & \makecell{\textbf{Judge}\\\textbf{input}} & \textbf{Human} & \textbf{Missed} & \textbf{Found} & \multicolumn{3}{c}{\makecell{\textbf{Found, by non-overlapping words}}} \\
\cmidrule(lr){6-8}
 & & & & & \textbf{Exact} & \textbf{$\leq$2} & \textbf{$>$2} \\
\midrule
\textsc{DeepSeek-V4-Pro} & Row  & 31 & 17 & 14 & 2 & 5  & 7 \\
                & JSON & 31 & 12 & 19 & 3 & 7  & 9 \\
\midrule
\textsc{Gpt-4o}          & Row  & 31 & 19 & 12 & 4 & 5  & 3 \\
                & JSON & 31 & 13 & 18 & 3 & 10 & 5 \\
\midrule
Total           &      & 124 & 61 & 63 & 12 & 27 & 24 \\
\bottomrule
\end{tabular}
\caption[Found and missed human error spans in the box-score summaries]{\textbf{Human error spans that each judge found or missed in the 10 box-score summaries}, following the procedure in \Cref{fig:judge-span-tree}. \emph{Human} is the number of human error spans. \emph{Found} counts the human error spans that a judge span partially overlaps, and \emph{Missed} counts the rest. This study reviewed all 24 error spans with more than two non-overlapping words and accepted all of them.}
\label{tab:judge-box-found}
\end{table}
\begin{table}[t]
\centering
\small
\captionsetup[subtable]{font=normalsize, labelfont=normalfont, textfont=normalfont}
\begin{subtable}{\linewidth}
\centering
\begin{tabular}{l P{1.4cm} P{2.8cm} P{1.6cm} P{1.4cm} P{1.2cm}}
\toprule
\textbf{LLM Judge} & \textbf{Judge input} & \textbf{Error spans found} & \textbf{Precision} & \textbf{Recall} & \textbf{F1} \\
\midrule
\textsc{DeepSeek-V4-Pro} & Row  & 14 & 54.2 & 45.2 & 49.3 \\
                & JSON & 19 & 72.0 & 61.3 & 66.2 \\
\addlinespace
\textsc{Gpt-4o}          & Row  & 12 & 18.5 & 38.7 & 25.0 \\
                & JSON & 18 & 35.4 & 58.1 & 44.0 \\
\bottomrule
\end{tabular}
\caption[Span level]{\textbf{Span level.} \emph{Error spans found} counts the human error spans that a judge span partially overlaps.}
\label{tab:judge-box-span}
\end{subtable}

\vspace{1em}

\begin{subtable}{\linewidth}
\centering
\begin{tabular}{l P{1.4cm} P{2.8cm} P{1.6cm} P{1.4cm} P{1.2cm}}
\toprule
\textbf{LLM Judge} & \textbf{Judge input} & \textbf{Error spans with same category} & \textbf{Precision} & \textbf{Recall} & \textbf{F1} \\
\midrule
\textsc{DeepSeek-V4-Pro} & Row  & 11 & 45.8 & 35.5 & 40.0 \\
                & JSON & 15 & 60.0 & 48.4 & 53.6 \\
\addlinespace
\textsc{Gpt-4o}          & Row  &  6 &  9.2 & 19.4 & 12.5 \\
                & JSON & 13 & 27.1 & 41.9 & 32.9 \\
\bottomrule
\end{tabular}
\caption[Category level]{\textbf{Category level.} \emph{Error spans with same category} counts the human error spans that a judge span partially overlaps, where the judge assigns the same category.}
\label{tab:judge-box-category}
\end{subtable}
\caption[Span- and category-level agreement between each LLM judge and the human annotation (box score)]{\textbf{Agreement between each LLM judge and the human annotation} on the 10 box-score summaries, which contain 31 human error spans. Each judge received the box score as row or as JSON input. DeepSeek-V4-Pro marked 24 error spans with row input and 25 with JSON input, whereas \textsc{Gpt-4o} marked 65 and 48. Precision, recall, and F1 are in \%.}
\label{tab:judge-box}
\end{table}

\Cref{tab:judge-box-span} shows the span-level results. Both judges achieved a higher F1 with \textit{JSON} input than with \textit{row} input. \textsc{DeepSeek-V4-Pro} reached 66.2\% with \textit{JSON}, whereas it obtained 49.3\% with \textit{row}. \textsc{Gpt-4o} scored 44.0\% with \textit{JSON} and 25.0\% with \textit{row}. With \textit{row} input, \textsc{Gpt-4o} marked 65 error spans, whereas \textsc{DeepSeek-V4-Pro} marked 24. Most of the \textsc{Gpt-4o} spans matched no human-annotated error, and its precision dropped to 18.5\%. As the box-score summaries contain only 31 human-annotated errors, one matched error changes recall by 3.2 points. For this reason, a larger set of box-score summaries is needed to confirm these differences.

\begin{table}[!t]
\centering
\small
\captionsetup[subtable]{font=normalsize, labelfont=normalfont, textfont=normalfont, justification=centering}
\begin{subtable}{\linewidth}
\centering
\begin{tabular}{lr rrr rrr}
\toprule
 & & \multicolumn{3}{c}{DeepSeek-V4-Pro} & \multicolumn{3}{c}{\textsc{Gpt-4o}} \\
\cmidrule(lr){3-5}\cmidrule(lr){6-8}
\textbf{Category} & \textbf{Human} & \textbf{P} & \textbf{R} & \textbf{F1} & \textbf{P} & \textbf{R} & \textbf{F1} \\
\midrule
NUMBER            & 11 & 53.3 & 72.7 & \textbf{61.5} &  6.7 & 27.3 & 10.7 \\
NAME              &  1 & --   &  0.0 &  0.0 &  0.0 &  0.0 &  0.0 \\
WORD (OBJECTIVE)  & 12 & 60.0 & 25.0 & 35.3 & 20.0 & 16.7 & 18.2 \\
CONTEXT           &  0 & --   & --   & --   &  0.0 & --   & --   \\
WORD (SUBJECTIVE) &  7 &  0.0 &  0.0 &  0.0 & 16.7 & 14.3 & 15.4 \\
NOT CHECKABLE     &  0 &  0.0 & --   & --   &  0.0 & --   & --   \\
\bottomrule
\end{tabular}
\caption[Row input]{\textbf{Row input to LLM Judge (Box-score).}}
\label{tab:judge-box-category-row}
\end{subtable}

\vspace{1em}

\begin{subtable}{\linewidth}
\centering
\begin{tabular}{lr rrr rrr}
\toprule
 & & \multicolumn{3}{c}{DeepSeek-V4-Pro} & \multicolumn{3}{c}{\textsc{Gpt-4o}} \\
\cmidrule(lr){3-5}\cmidrule(lr){6-8}
\textbf{Category} & \textbf{Human} & \textbf{P} & \textbf{R} & \textbf{F1} & \textbf{P} & \textbf{R} & \textbf{F1} \\
\midrule
NUMBER            & 11 & 73.3 & 100.0 & \textbf{84.6} & 28.1 & 81.8 & 41.9 \\
NAME              &  1 & 50.0 & 100.0 & 66.7 & 50.0 & 100.0 & 66.7 \\
WORD (OBJECTIVE)  & 12 & 60.0 &  25.0 & 35.3 & 37.5 &  25.0 & 30.0 \\
CONTEXT           &  0 & --   & --    & --   &  0.0 & --    & --   \\
WORD (SUBJECTIVE) &  7 &  0.0 &   0.0 &  0.0 &  0.0 &   0.0 &  0.0 \\
NOT CHECKABLE     &  0 & --   & --    & --   & --   & --    & --   \\
\bottomrule
\end{tabular}
\caption[JSON input]{\textbf{JSON input to LLM Judge (Box-score).}}
\label{tab:judge-box-category-json}
\end{subtable}
\caption[Agreement by error category on box-score summaries]{\textbf{Agreement for each error category in the 10 box-score summaries}, with the box score given to the judge as row or JSON input. A judge span counts when it partially overlaps a human error span with the same category. \emph{Human} is the number of human error spans. P, R, and F1 are in \%. A precision of 0.0 with no human errors means the judge used the category but the human annotation did not. `--' means neither the judge nor the human used the category.}
\label{tab:judge-box-category-split}
\end{table}

\subsection{Error Categories} 

\Cref{tab:judge-box-category} shows the category-level results, where both judges achieved a higher F1 with \textit{JSON} input than with \textit{row} input. \textsc{DeepSeek-V4-Pro} outperformed \textsc{Gpt-4o} with both inputs. \textsc{DeepSeek-V4-Pro} reached 53.6 with \textit{JSON} and 40.0 with \textit{row}, whereas \textsc{Gpt-4o} scored 32.9 with \textit{JSON} and only 12.5 with \textit{row}.

\Cref{tab:judge-box-category-split} presents the results for each error category. For NUMBER, \textsc{DeepSeek-V4-Pro} with \textit{JSON} input found all 11 human-annotated errors and reached an F1 of 84.6. For WORD-OBJECTIVE, \textsc{DeepSeek-V4-Pro} found 3 of the 12 human-annotated errors with either input, whereas \textsc{Gpt-4o} found 2 with \textit{row} and 3 with \textit{JSON}. \textsc{DeepSeek-V4-Pro} found none of the 7 WORD-SUBJECTIVE errors, whereas \textsc{Gpt-4o} found 1 with \textit{row} input. The box-score summaries contain no CONTEXT errors, but \textsc{Gpt-4o} labelled one span as CONTEXT with \textit{row} input and one with \textit{JSON} input. 

% In contrast, the play-by-play summaries contain 15 CONTEXT errors, and neither judge used CONTEXT error.

\paragraph{Examples.} Among the 39 error spans accepted without review, 12 had an exact overlap. In 20 of the remaining 27 errors, the human annotator marked a number, whereas the judge marked the number with its statistic, as in example a. In example b, both judges with \textit{JSON} input marked the same player name (NAME) as the human annotator but corrected it to a different player. In example c, \textsc{Gpt-4o} marked the same phrase but categorised it as WORD-SUBJECTIVE, whereas the human annotator categorised it as WORD-OBJECTIVE. Examples a and b count at both the span and category levels, whereas example c counts at the span level only.

\begin{judgeex}{a. Partial overlap, same category, and same correction.}
\textit{Sentence:} The Nuggets' impressive performance was led by Nikola Jokić, who recorded a remarkable 36 points, \markerrnumber{15} rebounds, and 11 assists, achieving a triple-double.\\
\textit{Human:} \markerrnumber{15} $\rightarrow$ 22\\
\textit{Judge LLM (\textsc{DeepSeek-V4-Pro}, both inputs; \textsc{Gpt-4o}, JSON input):} \markerrnumber{15 rebounds} $\rightarrow$ \emph{22} rebounds
\end{judgeex}

\begin{judgeex}{b. Exact overlap and same category, but a different correction.}
\textit{Sentence:} The Raptors' bench players, including Bruce Brown and \markerrname{Ochai Agbaji}, also made notable contributions to the team's victory.\\
\textit{Human:} \markerrname{Ochai Agbaji} $\rightarrow$ Jamal Shead\\
\textit{Judge LLM (\textsc{DeepSeek-V4-Pro} and \textsc{Gpt-4o}, JSON input):} \markerrname{Ochai Agbaji} $\rightarrow$ \emph{Chris Boucher}
\end{judgeex}

\begin{judgeex}{c. Exact overlap, but a different category.}
\textit{Sentence:} They made 43 field goals and 12 three-pointers, but \markerrwordobj{struggled from the free throw line}, converting just 13 of 15 attempts.\\
\textit{Human:} \markerrwordobj{struggled from the free throw line} $\rightarrow$ they did not struggle; they made 13 of 15 free throws\\
\textit{Judge LLM (GPT-4o, both inputs):} struggled from the free throw line (WORD-SUBJECTIVE), no correction
\end{judgeex}

\section{Discussion}
\label{sec:ch6b_discussion}

This section discusses what the results show about LLM judges as automatic evaluators of factual accuracy.

\paragraph{Same ranking, but smaller differences.} Both judges marked the fewest errors in summaries generated from \textit{JSON} input, followed by \textit{row} and \textit{unstructured} input, as in the human annotation, but the differences between the input structures were smaller (\Cref{tab:judge-error-rate}). In the human annotation, the error rate of the \textit{unstructured} summaries was almost three times that of the \textit{JSON} summaries, whereas for both judges it was only about one and a half times. When compared with the human annotation, the judges marked more errors in the \textit{JSON} and \textit{row} summaries and fewer in the \textit{unstructured} summaries. Their precision was lowest on the \textit{JSON} summaries, which contain the fewest human-annotated errors (\Cref{tab:ch6b_judge-structure}). Between 62\% and 81\% of their WORD-OBJECTIVE and WORD-SUBJECTIVE spans were false positives, matching no human-annotated errors (\Cref{tab:judge-false-positives}). Among the spans checked manually, the judges marked some correct claims as errors, such as a correct lead or shot type that the game data support; such spans weigh most in summaries with few errors. A study that compared input structures using only LLM judges would have found the same ranking, but it may have understated how much the input structure affects factual accuracy.

\paragraph{Input structure also affects the judge.} For the same box-score summaries, both judges agreed more with the human annotation when they received the box score as \textit{JSON}, and most of this gain was in NUMBER errors. The \textit{JSON} input was about three times as long as the \textit{row} input, and the longer input did not reduce agreement. This result suggests that input structure affects evaluation as well as generation, although the box-score subset is small.

\paragraph{Finding an error versus categorising it.} The judges agreed more with the human annotation on the error span than on the category. They usually marked a wider span than the human annotator, such as a number together with its statistic. For the category, they agreed most on NUMBER errors and much less on WORD-OBJECTIVE and WORD-SUBJECTIVE errors. They labelled every CONTEXT error as NAME, which matches the original definition of CONTEXT rather than the definition in this thesis (\Cref{subsec: annotation}). Previous work found similar patterns: LLMs mark longer spans than human annotators in data-to-text outputs \citep{kasner-etal-2026-llms}, and they find errors more reliably than they categorise them \citep{song-etal-2024-finesure}.

\paragraph{Detecting an error versus reasoning about it.} A matched span does not always mean that the judge understood the error. The corrections and explanations that this study collected showed cases in which a judge detected an error that the human annotator marked but reasoned about it incorrectly (\Cref{subsec:ch6b_qualitative}). \textsc{Gpt-4o} misread the game data (for example by using a player's game total instead of his points in one stretch of play, or by labelling a scoring run as NOT-CHECKABLE), and \textsc{DeepSeek-V4-Pro} corrected a different play from the one the summary described. In several other cases, a judge's correction contradicted its own explanation, as in the example shown in \Cref{subsec:ch6b_qualitative}. This study accepted exact overlaps and overlaps with at most two extra words without reviewing the correction, so such cases count as agreement in the span scores, and also in the category scores when the judge chose the same category as the human annotation. As a result, the agreement scores may make the judges appear to understand more errors than they did. Future work could analyse the judges' reasoning in more depth, for example by asking them to reason step by step, enabling the thinking mode of models such as \textsc{DeepSeek-V4-Pro}, or reviewing every correction against the game data.

\paragraph{Limitations.} The play-by-play summaries cover 10 games in one domain, with three input structures (30 summaries) and one generation model (\textsc{Llama-3.1-70B}). One annotator marked all errors, and a second annotator marked 5\% of the play-by-play summaries in the main study to measure agreement (\Cref{tab:iaa_extended}). This study compared the judges with the first annotator's annotation only, and no inter-annotator agreement is reported for the box-score summaries. Each judge ran once on each summary at temperature 0. LLM outputs can still vary between runs at this setting, and other LLM judges may give different results. The prompt was refined during development, including the role, the category descriptions and the annotation rules, but this study did not compare different versions of the prompt, so the results may be sensitive to its wording. The judges received the play-by-play data as \textit{row} input only, and this study did not test \textit{JSON} input on the play-by-play summaries. The games took place before the release of \textsc{DeepSeek-V4-Pro}, and its training data may include reports of these games. The box-score comparison draws on a small set of 31 human-annotated errors. To confirm these findings, including human-annotated summaries from more games would provide stronger evidence.

% rests on only 31 human-annotated errors. A larger set of human-annotated summaries, covering more games and other domains, is needed to confirm these results.

\section{Conclusion}
\label{sec:ch6b_conclusion}

This chapter studied how the structure of complex input data affects the factual accuracy of summaries generated from NBA play-by-play data. In the main study, human error annotation showed that summaries generated from structured input contained fewer factual errors than summaries generated from \textit{unstructured} input. In the supplementary study, two LLM judges, \textsc{DeepSeek-V4-Pro} and \textsc{Gpt-4o}, followed the same error annotation protocol as the human annotators. Their results answer RQ4 (\Cref{subsec:ch6_rqs}) as follows:

\textbf{RQ4.1.} Both judges found many of the human-annotated error spans in the play-by-play summaries, 60.9\% for \textsc{DeepSeek-V4-Pro} and 48.6\% for \textsc{Gpt-4o}. They usually marked a wider span than the human annotator, so few spans matched exactly.

\textbf{RQ4.2.} The judges' agreement with the human annotation dropped when the category also had to match. Both judges agreed most on NUMBER errors and much less on WORD-OBJECTIVE and WORD-SUBJECTIVE errors, and they labelled every CONTEXT error as NAME, consistent with the definition of CONTEXT in the original protocol.

\textbf{RQ4.3.} Both judges ranked the three input structures in the same order as the human annotation, from the fewest to the most errors (\textit{JSON}, \textit{row}, \textit{unstructured}), but with smaller differences between them.

\textbf{RQ4.4.} The judges did not consistently agree more with the human annotation on box-score summaries (generated from aggregated game statistics) than on play-by-play summaries (generated from detailed event-level data): \textsc{DeepSeek-V4-Pro} with \textit{JSON} input agreed more (span F1 of 66.2\% against 57.8\%), \textsc{Gpt-4o} with \textit{JSON} input agreed about as much, and both judges agreed less with \textit{row} input. The box-score subset is small (10 summaries with 31 human-annotated errors, the same for both judge inputs), so a few matched or missed errors can change these scores considerably.

\textbf{RQ4.5.} Both judges agreed more with the human annotation when they received the box score as \textit{JSON} rather than as \textit{row} input, mainly on NUMBER errors.

The judges' corrections and explanations also showed reasoning errors, such as misreading the game data, so a matched span did not always mean that the judge understood the error. LLM judges can support human error annotation, particularly for NUMBER errors and, to a lesser extent, for NAME errors. Human annotators need to remain in the loop to check the judges' spans, categories, and reasoning, and these checks also show where LLM judges need to improve before they can be trusted for automatic error annotation.

\chapter{Conclusion}
\label{chap:conclusion}

This thesis addressed the ``garbage in, garbage out'' problem in neural data-to-text generation in two domains: the \emph{Politics} subset of the \textit{ToTTo} dataset and NBA basketball game data. It focused on factual errors, a type of hallucination in which the output states something that the input does not support, and asked whether these errors can be traced back to problems in the input. To answer this, the thesis examined how to reliably evaluate factual errors in the output text (RQ1), how the quality and structure of the input affect these errors (RQ2 and RQ3), and whether LLM judges agree with human annotation (RQ4).

\section{Answers to the Research Questions}
\label{sec:ch7_findings}

The studies in \Cref{chap:casestudy,chap:input_problems,chap:input_nba} answered the research questions (\Cref{sec:rq}) as follows:
\begin{itemize}
    \item \textbf{RQ1:} The error annotation protocol, adapted from \citet{thomson2023evaluating}, provided a fine-grained approach to evaluating errors in generated text. All three studies shared its core categories and adapted the remaining categories to each domain (\Cref{tab:ch3_error-categories}), and the human annotators reached high agreement in each study (\Cref{tab:ch4_cohen,tab:ch5_fleiss_kappa,tab:iaa_extended}). The marked error spans and categories provided deeper insight than a single score from an automatic metric: they showed which parts of the output were wrong, the type of each error, and its correction, which together revealed input problems behind many errors (\Cref{sec:ch5_input_problems}). 
    \begin{itemize}
        \item The adapted protocol proved most reliable for NUMBER and NAME errors, moderately reliable for WORD, CONTEXT, and ADDITION errors, where their boundaries overlapped (\Cref{tab:ch5_fleiss_kappa}), and least reliable for WORD-SUBJECTIVE errors in the NBA study, which depend on the annotator's judgement (\Cref{tab:iaa_extended}). 
        \item NOT-CHECKABLE and OTHER errors were too few to assess agreement reliably.
        \item The definition of CONTEXT was revised in each study based on discussions with the human annotators, but the LLM judges did not identify any CONTEXT errors. Future work could refine it with more annotators and clearer examples, and test it in other domains and tasks. 
    \end{itemize}
    
    \item \textbf{RQ2:} Input-quality interventions that converted a non-standard input into a standard tabular form, by splitting non-atomic cells into atomic cells, completing missing details, expanding uninformative values, and flattening nested headers, together reduced factual errors substantially without retraining the models. {\color{corrblue}\label{corr:17b}On all error samples from the pilot study, these interventions reduced the \textit{error count} by 62\% and 57\% for the two T5 models (\Cref{tab:ch5_errors_annotated}), and on \textit{40 selected challenging samples} by 46\% to 76\% across four models (\Cref{tab:ch5fix_40_samples}).} The interventions did not resolve errors caused by the order of entity names or by sentence-form content, as these problems concern the structure of the input rather than its quality, which led to the study of input structure in RQ3.
    
    \item \textbf{RQ3:} The human error annotation of 180 summaries showed that the input structure had a significant impact on both the factual error rates and the error types in complex data-to-text summaries, generated from NBA play-by-play logs of over 450 plays per game. When compared with unstructured input, JSON input reduced the {\color{corrblue}error rate (\textit{errors per 100 words})} by 68\% for \textsc{Llama} and 62\% for \textsc{Qwen}, and \textit{row-structured} input by 53\% for \textsc{Llama} and 51\% for \textsc{Qwen} (\Cref{tab:descriptive_stats_summary}), although \textit{JSON} was by far the longest input. The input structure also changed the error types: it affected all five main error categories (NUMBER, NAME, WORD-OBJECTIVE, WORD-SUBJECTIVE, and CONTEXT), and CONTEXT errors occurred only with unstructured input. The two models differed only with unstructured input, so the choice of input structure had a larger effect on factual errors than the choice between the two models.

    \item \textbf{RQ4:} On complex data-to-text summaries, LLM judges that followed the same error annotation protocol as the human annotators agreed with the human annotation to a moderate extent on error spans and less on error categories (\Cref{chap:input_nba}). On 30 play-by-play summaries, the span-level F1 score was 57.8\% for \textsc{DeepSeek-V4-Pro} and 45.0\% for \textsc{Gpt-4o}, and it dropped to 48.8\% for \textsc{DeepSeek-V4-Pro} and 35.7\% for \textsc{Gpt-4o} when the error category also had to match (\Cref{tab:judge-category-level}). Agreement also varied across the input structure: it was highest on summaries generated from unstructured input and lowest on those generated from \textit{JSON} input, and the judges agreed more when they received the box score input as \textit{JSON} rather than as \textit{row}; this suggests that input structure matters for evaluation as well as for generation. Both judges agreed most on NUMBER errors, and their explanations showed reasoning errors, such as misreading the game data, so they can support human annotation but not yet replace it.
\end{itemize}

Together, these answers show that the input was an important source of factual errors, which can be addressed without retraining the models. The models made fewer errors when each fact appeared as an atomic value with an informative header, as in the transformed \textit{ToTTo} inputs and the \textit{row} and \textit{JSON} structures of the NBA play-by-play logs, and the fewest errors with \textit{JSON}. Although the input transformations and the structured input reduced the errors, they did not eliminate them, so they represent a first step towards factual accuracy rather than a complete solution.

\section{Implications of the Findings}
\label{sec:ch7_implications}

The findings of this thesis have implications for the evaluation of factual errors in the output text, for the quality and structure of the input, and for the use of LLM judges.

\paragraph{Fine-Grained Error Annotation.} Error annotation at the span and category level (RQ1) made it possible to trace factual errors back to problems in the input, so evaluation of data-to-text systems can diagnose where errors come from, not only count them. The protocol has also been adapted to NHL ice hockey summaries in a BSc dissertation \citep{ohare-2025-evaluation}, discussed in \Cref{subsec:ch6a_prompt_importance}, which suggests that other domains can adopt it. The cost of such annotation grows with the complexity of the input, as a single NBA play-by-play summary took 30 to 60 minutes to annotate, sometimes up to 90 minutes.

\paragraph{Input Quality as a Source of Factual Errors.} Some factual errors, which might otherwise be attributed to the model, may originate in the input. \citet{dusek-etal-2019-semantic} showed this for the \textit{E2E} dataset, where cleaning semantic noise from the training data reduced errors. \Cref{chap:input_problems} extended it to the more heterogeneous tables in \textit{ToTTo} by transforming the input at generation time without retraining (RQ2). Some of the input problems behind these errors, such as non-atomic values, missing details, and uninformative headers, are not specific to the \textit{ToTTo} dataset and other tabular datasets built from existing sources may have them too. In accuracy-critical domains such as clinical summaries, financial reports, and weather forecasts, these results suggest that the input should be examined for such problems and transformed before the model's parameters are changed.

\paragraph{Input Structure as a Design Choice.} As the choice of input structure affected factual errors more than the choice between the two LLMs (RQ3), studies that compare LLMs on data-to-text tasks could report the input structure they use and test more than one where possible.

\paragraph{Assessing LLM Judges.} An LLM judge (RQ4) that marks error spans overlapping with those of human annotators may still assign the wrong category or misunderstand the error. Studies that use LLM judges could check their categories and reasoning as well as their spans, and use the judges to support human annotators rather than to replace them.

\section{Limitations}
\label{sec:ch7_limitations}

This section sets out the limitations of the studies in \Cref{chap:casestudy,chap:input_problems,chap:input_nba}.

\paragraph{Domains.} The thesis studies two domains in English: the \emph{Politics} subset of \textit{ToTTo}, a released benchmark dataset, and NBA basketball, whose play-by-play and box-score data are publicly available. Domains with noisier input, such as the physiological time series in BabyTalk \citep{portet_automatic_2009-1}, which is not publicly available, or more interpretive output, such as clinical or financial summaries, may produce different kinds of errors, and the thesis does not test whether its findings transfer to those domains.

\paragraph{Evaluation Scope.} The evaluation measures faithfulness to the input only. Omissions are counted in \Cref{chap:casestudy,chap:input_problems}, but not analysed further, and fluency, coherence, and the usefulness of the summaries to readers are not assessed. On the 40 selected challenging \textit{ToTTo} samples, the input transformation reduced factual errors but increased omissions (\Cref{chap:input_problems}), so its effect on the completeness of the output remains unclear.

\paragraph{Annotation.} The author annotated all outputs in the three studies, and additional annotators annotated a subset of the outputs in each study to measure agreement (\Cref{sec:ch4_anno_agreement,subsec:ch5_inter_annotation,subsec:iaa}). The size of this subset reflects the cost of the task, which increased from short \textit{ToTTo} outputs to play-by-play summaries that took over 30 minutes each to annotate. In \Cref{chap:input_problems}, the author both transformed the inputs and annotated the outputs generated from them, so the comparison was not blind. The additional annotators had not transformed the inputs, which reduces the risk of bias but does not eliminate it. The definition of CONTEXT was revised in each study (\Cref{subsec:protocol_differences}), so CONTEXT counts are not directly comparable across chapters or with the original protocol \citep{thomson2023evaluating}.

\paragraph{Generation Models.} The studies used open models released between 2020 and 2024: fine-tuned T5 models and prompted \textsc{Llama 2} models on \textit{ToTTo}, and \LlamaVer{3.1}{70B} and \QwenVer{2.5-72B} on the NBA data. The T5 and \textsc{Llama 2} models are much less capable than the leading models in 2026, so the \textit{ToTTo} results may differ for current models. The NBA study used only two models of similar size, so the effect of input structure may differ for smaller or larger models.

\paragraph{Prompting.} The NBA study used one zero-shot prompt for all three input structures, which differed only in the description of the input format, and the LLM judges used one annotation prompt that was refined during development. Neither the main nor the supplementary study tested few-shot prompting or compared other wordings of the prompt, although prompt design can affect factual errors (\Cref{subsec:ch6a_prompt_importance}), so the results may be sensitive to the prompt.

\paragraph{LLM Judges.} The supplementary study evaluated two LLM judges on summaries from one model. \textsc{DeepSeek-V4-Pro} was used with its thinking mode turned off for a fair comparison with \textsc{Gpt-4o}, so the results may differ with reasoning enabled. The games took place before the release of \textsc{DeepSeek-V4-Pro}, so its training data may include reports of these games.

\section{Future Work}

The findings and limitations of this thesis suggest several directions for future work.

\subsection*{Multi-Agent Pipeline}

The input transformations in \Cref{chap:input_problems} were made manually, as the \textit{ToTTo} \emph{Politics} validation inputs contain 892 distinct column headers, which makes a single rule-based transformation script impractical. A prompted LLM can interpret column headers it has not seen before, so a multi-agent pipeline could automate the transformation for \textit{ToTTo} and for other tabular or event-log inputs, and extend it to generation and evaluation:

\begin{itemize}
     \item \textbf{Input Normalisation Agent:} identifies the input problems present and selects the fix: deterministic rules where they exist, such as splitting non-atomic cells on their delimiters, retrieving missing cells from the source table, and expanding symbols or abbreviations from a lookup table, as the transformations in \Cref{chap:input_problems} did for symbols in \textit{ToTTo} tables and the preprocessing in \Cref{chap:input_nba} did for player initials; a prompted LLM only where no rule applies, for example to interpret an unseen header, with its changes flagged for review.
    \item \textbf{Content Selection and Generation Agent:} carries out the stages of the rule-based pipeline (\Cref{subsec:rule_based}), from data interpretation to content selection and realisation, with each stage's output verified against the normalised input before the next stage. Scores and scoring runs come from a calculation tool, so that the model does not perform the arithmetic itself, and the summary is written one quarter at a time, with a final verification of the full text.
    \item \textbf{Evaluation Agent:} annotates the final summary with the error annotation protocol, using the same tools to verify each claim. NUMBER and NAME errors can be verified against the data, whereas WORD and CONTEXT errors would still go to a human annotator, who accepts or rejects each annotation in a review interface such as the one used in \Cref{fig:app_judge_spans}.
\end{itemize}

\subsection*{Input Structure}

\Cref{chap:input_nba} compared three input structures on NBA play-by-play data. A comparison across further formats, such as Markdown and XML, and across other domains with long event-level input, such as NHL ice hockey logs \citep{ohare-2025-evaluation}, would show whether the observed ranking of input structures generalises.

\subsection*{Prompt Sensitivity}

The NBA study used a single zero-shot prompt for all three input structures (\Cref{sec:ch7_limitations}). On NHL play-by-play data, \citet{ohare-2025-evaluation} adapted the error annotation protocol and found that the choice of prompt changed both the number and the type of factual errors. Several prompt variants could be tested to measure whether specific error categories respond to prompt changes, as \textsc{Llama} computed player totals despite an instruction not to (\Cref{subsec:ch6a_prompt_importance}). The human-annotated errors from \Cref{chap:input_nba} could serve as few-shot examples of errors to avoid, or as training data for prompt tuning, with a held-out set of annotated summaries used to measure the reduction in errors.

\subsection*{Completeness and Error Severity}

Omissions were recorded in the \textit{ToTTo} studies but not annotated as errors, and they increased after the input transformation in \Cref{chap:input_problems}. A future study could annotate omissions in addition to factual errors, to test whether transforming the input also leads the model to leave out important content. The protocol also counts every error equally, although some errors matter more than others: stating the wrong winner of a game is more serious than describing a jump shot as a layup. In medical or financial summaries, an omission can be as serious as a factual error, for example when a summary leaves out an abnormal test result or a financial loss. A severity scale for errors and omissions would show whether changes to the input reduce the most serious problems. Such annotation may still need human annotators, as \citet{osuji2026llm} found that an LLM judge assessed omissions less reliably than additions for long inputs.

\subsection*{Other Genres and Input Data}
 Future work could repeat the input intervention studies of \Cref{chap:input_problems,chap:input_nba} with EuroLeague games. The EuroLeague provides play-by-play data and box scores for each game, and using it may require permission or access through a public API, if available. Other sports with play-by-play data, such as ice hockey, baseball, and football, could test whether the findings on input structure hold beyond basketball, in collaboration with researchers who have domain knowledge in these sports. Other genres, such as financial reports and weather forecasts, would need support from domain experts. These genres would show whether input interventions also reduce factual errors and how the errors differ. They may also need new error categories to be defined.

% \bibliography{mybib}
\bibliography{thesis}
\newpage
\appendix
\chapter{Supplementary Details for Chapter~\ref{chap:input_problems}}
\label{app:input_problems}

\section{LATTICE Model Details}
\label{app_sec:lattice}

In the pilot study (\Cref{subsec:pilot_results}), this study also fine-tuned BART-base and a T5-base model with LATTICE \citep{wang-etal-2022-robust} on ToTTo to explore the source of the errors. LATTICE changes the Transformer's attention mechanism so that tokens from the same row or column stay related when the table is linearised. \Cref{tab:lattice_samples,tab:lattice_errors} show the manual error analysis for BART-base and T5-base with LATTICE, alongside T5-base and T5-large from the pilot study.

\begin{table*}[htb!]
    \small
    \centering
    \setlength{\arrayrulewidth}{0.5pt}
    \setlength\extrarowheight{4pt}

    \begin{adjustbox}{max width=\textwidth}
        
        \begin{tabular}{p{3.6cm} | c | c | c | c } 
        \hline
        {\textbf{CATEGORY}} &
        {\textbf{T5-base}} &
        {\textbf{T5-large}} &
        {\textbf{BART-base}} &
        {\textbf{T5-base + LATTICE}}\\ 
        % \vspace{2px} \\ [0.5ex] 
         \hline
        \textbf{NO ERROR} & 358 & 450 & 379 & 406\\
         \textbf{OMISSIONS} & 272 & 218 & 236 & 221 \\
         % \textbf{META-DATA ISSUES*} & 21 & 21 & 21 & 21 \\
         \textbf{ERRORS}  & 124 & 86 & 139 &127 \\ [1ex]
         \hline
         \textbf{TOTAL COUNT} & \textbf{754} & \textbf{754} & \textbf{754} & \textbf{754} \\ [1ex]
         \hline
        \end{tabular}
    \end{adjustbox}
    %\lineacross{}
    % \vspace{4px}
    \caption[Sample-level counts for T5 and additional models (ToTTo)]{\textbf{Sample-level counts. Manual error Analysis of the model outputs for Politics domain of ToTTo Validation set.} This table has the count of the samples with errors.}
    \label{tab:lattice_samples}
    \vspace{6px}

    \begin{tabular}{p{3.3cm} | c | c | c | c } 
        \hline
        {\textbf{CATEGORY}} &
        {\textbf{T5-base}} &
        {\textbf{T5-large}} &
        {\textbf{BART-base}} &
        {\textbf{T5-base + LATTICE}}\\ [0.5ex] 
        \hline

            \textbf{WORD} & 62 & 31 & 63 & 55 \\
            \textbf{NAME} & 13 & 12 & 41 & 23 \\
            \textbf{DATE\_DIMEN} & 7 & 6 & 18 & 10 \\
            \textbf{NUMBER} & 12 & 5 & 11 & 6 \\
            \textbf{OTHER} & 5 & 2 & 2 & 11 \\
            \textbf{CONTEXT} & 13 & 16 & 16 & 15 \\
            \textbf{ADDITION} & 2 & 2 & 2 & 2 \\
            \textbf{NON-ENGLISH} & 20 & 21 & 0 & 17 \\ [1ex]
            \hline
            \textbf{TOTAL ERROR} & \textbf{134} & \textbf{95} & \textbf{153} & \textbf{139} \\ [1ex] 
            \hline
        \end{tabular}
        \caption[Individual error counts by category for T5 and additional models (ToTTo)]{\textbf{Counts of individual errors by error category for T5-base, T5-large, and the additional models (BART and T5-base with LATTICE) on ToTTo.} Each output can contain more than one error.}
        \label{tab:lattice_errors}

\end{table*}

The manual error annotation of the outputs for all 754 \emph{Politics} inputs showed that this model change did not reduce the factual errors (\Cref{tab:lattice_samples}). T5-base with LATTICE produced errors for 127 inputs, compared with 124 for T5-base, and BART-base produced errors for 139. BART-base produced no NON-ENGLISH errors, whereas the three T5 models produced 17 to 21 (\Cref{tab:lattice_errors}). This points to the T5 tokenisation, not the input, as the source of these errors. The main study (\Cref{sec:main_study}) focuses on correcting the input rather than comparing models, so adding BART-base and T5-base with LATTICE would not give a meaningful comparison, and the analysis in \Cref{chap:input_problems} continues with T5-base and T5-large.

\section{Input Transformation}
\label{appen:eg_input_problems}

This section gives the sub-procedures that the main procedure (\Cref{alg:ch5_correction_procedure}) calls in \Cref{sec:ch5_correction_procedure}.

\begin{algorithm}[H]
\caption{Check whether a table is within the row and column limits}
\label{proc:long}
\begin{algorithmic}[1]
\Require Tabular data $T$
\Ensure True if the table is within the limits, false otherwise
\Statex
\State Set the maximum row limit to 20 and the maximum column limit to 10.
\State \Return true if $T$ is within these limits, and false otherwise.
\end{algorithmic}
\end{algorithm}

% Conditions to verify if the input falls in order of leader names in the title problem:
\begin{algorithm}[H]
\caption{Identify the order of leader names in the title and table rows}
\label{proc:order}
\begin{algorithmic}[1]
\Require Tabular data $T$ and title metadata
\Ensure The leader name from the title and the ordered list of leader names
\Statex
\State Check the title for a leader name and scan the rows to collect the leader names in order.
\Statex
\State \textbf{Scenario 1: the leader name is in the title.} Record the title leader name first, then the leader names from the rows, and return both.
\State \textbf{Scenario 2: the leader name is not in the title but appears in the rows.} Record that the title has no leader name, then record the leader names from the rows, and return both.
\State \textbf{Scenario 3: the leader name is in neither the title nor the rows.} Return that no leader name was found.
\end{algorithmic}
\end{algorithm}

%  correction 1: 
\begin{algorithm}[H]
\caption{Split non-atomic cells}
\label{proc:atomic}
\begin{algorithmic}[1]
\Require Tabular data $T$
\Ensure Tabular data with atomic cell values, and a flag indicating whether $T$ was transformed
\Statex
\State Set \textit{transformedInput} to false.
\State For each non-atomic cell, separate its values so that each atomic value occupies an individual cell, adding rows or columns as required.
\State If any cell was split, set \textit{transformedInput} to true.
\State \Return the transformed tabular data and \textit{transformedInput}.
\end{algorithmic}
\end{algorithm}

% correction 2:
\begin{algorithm}[H]
\caption{Flatten nested headers and realign misaligned headers}
\label{proc:header}
\begin{algorithmic}[1]
\Require Tabular data $T$
\Ensure Tabular data with flat, aligned headers, and a flag indicating whether $T$ was transformed
\Statex
\State Set \textit{transformedInput} to false.
\State For each nested or misaligned header, flatten or realign it so that it aligns with the corresponding values.
\State If any header was changed, set \textit{transformedInput} to true.
\State \Return the transformed tabular data and \textit{transformedInput}.
\end{algorithmic}
\end{algorithm}

% insufficient input
\begin{algorithm}[H]
\caption{Include missing cell values and headers}
\label{proc:missing}
\begin{algorithmic}[1]
\Require Tabular data $T$
\Ensure Tabular data with missing values or headers included, and a flag indicating whether $T$ was transformed
\Statex
\State Set \textit{transformedInput} to false.
\State For each row with missing cells or headers, include the values from the neighbouring cells or headers in the corresponding ToTTo source table.
\State If any cells or headers were included, set \textit{transformedInput} to true.
\State \Return the transformed tabular data and \textit{transformedInput}.
\end{algorithmic}
\end{algorithm}

\begin{algorithm}[H]
\caption{Replace symbols, uninformative headers, and party abbreviations}
\label{proc:politics}
\begin{algorithmic}[1]
\Require Tabular data $T$
\Ensure Tabular data with explicit semantic labels and expanded party names, and a flag indicating whether $T$ was transformed
\Statex
\State Set \textit{transformedInput} to false.
\State For each domain-specific symbol or uninformative header, replace it with an explicit semantic label.
\State For each party abbreviation, replace it with the full party name.
\State If any cell or header was replaced, set \textit{transformedInput} to true.
\State \Return the transformed tabular data and \textit{transformedInput}.
\end{algorithmic}
\end{algorithm}

\chapter{Supplementary details for Chapter~\ref{chap:input_nba}}
\label{app:input_nba}

\section{NBA Teams}
\label{app:nba-teams}

The NBA has 30 teams, and the summaries and examples in \Cref{chap:input_nba} refer to them by nickname without the city, such as the Lakers for the Los Angeles Lakers. \Cref{tab:nba-teams} lists the full team names for clarity.

\begin{table}[htbp]
\centering
\begin{tabular}{lll}
\toprule
Atlanta Hawks          & Houston Rockets          & Oklahoma City Thunder \\
Boston Celtics         & Indiana Pacers           & Orlando Magic \\
Brooklyn Nets          & LA Clippers              & Philadelphia 76ers \\
Charlotte Hornets      & Los Angeles Lakers       & Phoenix Suns \\
Chicago Bulls          & Memphis Grizzlies        & Portland Trail Blazers \\
Cleveland Cavaliers    & Miami Heat               & Sacramento Kings \\
Dallas Mavericks       & Milwaukee Bucks          & San Antonio Spurs \\
Denver Nuggets         & Minnesota Timberwolves   & Toronto Raptors \\
Detroit Pistons        & New Orleans Pelicans     & Utah Jazz \\
Golden State Warriors  & New York Knicks          & Washington Wizards \\
\bottomrule
\end{tabular}
\caption[The 30 NBA team names]{\textbf{The 30 NBA teams.} Game summaries usually refer to a team by its nickname, such as the Hawks for the Atlanta Hawks.}
\label{tab:nba-teams}
\end{table}

\section{Summary Generation Prompt}
\label{app:generation-prompt}

All three input structures used the same generation prompt except for the opening paragraph. \Cref{fig:ch6_generation_prompt} shows the full prompt for JSON input and the opening paragraphs for row and unstructured input. 

The main study used this prompt to generate all 180 summaries (30 games $\times$ 2 models $\times$ 3 input structures). The prompt explains the input structure to the model and asks it to follow specific instructions, such as selecting the four most significant moments in each quarter, writing 450 words, not calculating total points, and using only the game data. \Cref{subsec:ch6a_prompt_importance} discusses how well the models followed these instructions.

\begin{figure}[H]
\centering

\begin{promptbox}{Prompt for play-by-play summary generation (JSON input)}
You are a professional basketball reporter hired by my company to cover NBA games. You are provided with NBA play-by-play data in JSON format, which includes structured team information and a chronological list of plays. Each play entry contains key details such as time remaining, the team involved, play description, event type, player names, and score updates.

Your task is to analyse the data and identify the four most significant moments in each quarter, key scoring plays, momentum shifts, lead changes, game ties, and clutch performances. Prioritise impactful events such as three-pointers, layups, dunks, free throws, and possessions immediately following turnovers or rebounds. Ignore minor plays that do not significantly influence the game’s flow.

Write a fluent, engaging, and objective game summary of exactly 450 words, structured around these defining moments. The narrative should clearly convey why these moments were significant, seamlessly integrating them into the game’s overall storyline. It should flow naturally from start to finish, capturing the game's pace and intensity.

Mention the final score and quarter-ending scores for context, but do not rigidly structure the summary by time. Discuss key players in relation to the game-defining plays, without calculating total points. Maintain a smooth, journalistic writing style. Do not write in bullet points, lists, or unnecessary formatting. The summary must be factually accurate, strictly based on the provided data, and completely free from external assumptions, while maintaining a compelling and professional tone.

\textbf{Quarter-End Context:} Mention the total score contextually within the narrative as each quarter concludes. Do not list the quarter scores separately at the very end of the summary.
\end{promptbox}

\begin{promptbox}{Opening paragraph for \textit{row-structured} input}
You are a professional basketball reporter hired by my company to cover NBA games. You are provided with NBA play-by-play data in a table format with over 450 rows. Columns are separated by the pipe symbol (\textbar{}), and rows by newline characters. Each record includes time remaining, quarter, player names, event and action types, play descriptions, incremental and cumulative scores, and more. All plays are listed in chronological order.
\end{promptbox}

\begin{promptbox}{Opening paragraph for \textit{unstructured} input}
You are a professional basketball reporter hired by my company to cover NBA games. You are provided with NBA play-by-play data in a table format with over 450 rows. Columns are separated by the pipe symbol (\textbar{}), and rows by newline characters. Each record includes time, play descriptions and scores for both teams. All plays are listed in chronological order.
\end{promptbox}

\caption[LLM generation prompt for NBA play-by-play summaries]{\textbf{Zero-shot prompt for generating NBA play-by-play summaries.} For \textit{row-structured} and \textit{unstructured} input, the opening paragraph in the lower boxes replaces the first paragraph of the \textit{JSON} prompt.}
\label{fig:ch6_generation_prompt}
\end{figure}

\FloatBarrier

\section{Additional Annotated Summaries}
\label{app:ch6a-extra-examples}

\Cref{fig:example_annotations} gives additional annotated summaries for each input structure and model, which support the discussion in \Cref{sec:6a_discussion}.

\begin{figure}[H]
% \resizebox{\textwidth}{!}{%
{\fontsize{10}{11}\selectfont
    \lineacross{}
    \begin{center}
    \textbf{Partial-game summary from \textsc{Qwen-unstructured}}
  \end{center}
    \markerrname{Jalen Green's} two \markerrwordobj{free throws} brought the Rockets within \markerrnumber{12}-\markerrnumber{8}, and a subsequent 3-pointer by \markerrcontext{Frank Ntilikina} \markerrwordobj{tied the game at} \markerrnumber{14}-\markerrnumber{14}. The quarter ended with Cleveland \markerrwordobj{leading} 32-\markerrnumber{36}, thanks to a \markerrwordobj{flurry of 3-pointers from both sides}, including a buzzer-beater by \markerrcontext{Christian Wood}, who hit a 3-pointer to cap off a strong first quarter for Houston.\\
   \textbf{ List of errors:}
    \begin{itemize}[itemsep=2pt, topsep=3pt, parsep=0pt]
    \item \markerrname{Jalen Green's}: incorrect name, it should be `Cam Whitmore.'
    \item \markerrwordobj{free throws}: incorrect action (word objective), the player made `two layups.'
    \item \markerrnumber{12}-\markerrnumber{8}: incorrect scores (number), the correct numbers/scores are `25-22.'
    \item \markerrcontext{Frank Ntilikina}: incorrect context, he did not play in the NBA this season (2025); `Fred VanVleet' is the correct player.
    \item \markerrwordobj{tied the game at}: incorrect wording, he `cut the deficit to' with the mentioned 3-pointer. 
    \item \markerrnumber{14}-\markerrnumber{14}: incorrect scores (number), the correct numbers/scores are `27-25.'
    \item \markerrwordobj{leading}: incorrect wording, Cleveland was `trailing.'
    \item \markerrnumber{36}: incorrect score (number), it should be `39.'
    \item \markerrwordobj{flurry of 3-pointers from both sides}: word objective error, there were only a couple of three-pointers by Rockets.
    \item \markerrcontext{Christian Wood}: incorrect context, he did not play for Rockets or NBA in the 2025 season. `Cam Whitmore' is the correct player. 
    \end{itemize}
    \begin{center}
    \textbf{Partial-game summary from \textsc{Qwen-row}} 
    \end{center}
    The Lakers' bench \markerrwordsub{provided a spark}, with \markerrname{Max Christie} and Shake Milton combining for a series of clutch plays. A critical turnover by \markerrname{Deandre Ayton} and a subsequent three-pointer from Austin Reaves extended the Lakers' lead to 88-75 as the quarter ended. \\
    % \vspace{2mm}
    
   \textbf{ List of errors:}
    \begin{itemize}[itemsep=2pt, topsep=3pt, parsep=0pt]
    \item \markerrwordsub{provided a spark}: subjective phrase, they combined for 6 points at the end of Q3. Some may agree scoring over 10 points to be spark.
    \item \markerrname{Max Christie}: he was not a bench player and he did not contribute during the clutch play of that quarter. The right bench player is `Christian Koloko.'
    \item \markerrname{Deandre Ayton}: incorrect name, Turnover was made by `Deni Avdija.'

    \end{itemize}

    \begin{center}
    \textbf{Partial-game summary from \textsc{Llama-json}} 
    \end{center}
    The fourth quarter saw the Trail Blazers make a late push, with Anfernee Simons making a 3-pointer and Scoot Henderson adding a jump shot to cut the deficit to 94-86. However, the Lakers were able to hold them off, with LeBron James making a \markerrwordobj{layup} and Max Christie adding a dunk to give them a 103-97 lead. \\  
    \textbf{ List of errors:}
    % \vspace{-3mm}
    \begin{itemize}[itemsep=2pt, topsep=3pt, parsep=0pt]
    \item \markerrwordobj{layup}: word objective error, he made a jump shot.
    \end{itemize}
    \captionsetup{font=normalsize}
    \caption[Additional partial game summaries with error annotations]{\textbf{Additional examples of partial game summaries with error annotations.} The examples show errors observed under the three input structures (\textit{row,} \textit{JSON}, and \textit{Unstructured}). Superscripts follow the notation in \Cref{fig:main_example_annotations}.}
    \lineacross{}
    
    \label{fig:example_annotations}
}
\end{figure}
 % . 

\section{LLM-Judge Sampled Games}
\label{app:ch6b-extra-examples}

\Cref{tab:judge-games} lists the ten close games selected for the supplementary study (\Cref{subsec:llm_judge_setup}), with their final scores and absolute point differences.

\begin{table}[ht]
\centering
\small
\begin{tabular}{lllcc}
\toprule
\textbf{Date} & \textbf{Visitor} & \textbf{Home} & \textbf{Final score} & \textbf{Absolute point difference} \\
\midrule
6 Dec 2024  & LA Lakers     & Atlanta     & 132--134$^{*}$ & 2  \\
28 Dec 2024 & Philadelphia  & Utah        & 114--111 & 3  \\
30 Dec 2024 & Denver        & Utah        & 132--121 & 11 \\
2 Jan 2025  & Portland      & LA Lakers   & 106--114 & 8  \\
8 Jan 2025  & Oklahoma City & Cleveland   & 122--129 & 7  \\
15 Jan 2025 & Dallas        & New Orleans & 116--119 & 3  \\
15 Jan 2025 & Charlotte     & Utah        & 117--112 & 5  \\
18 Jan 2025 & Atlanta       & Boston      & 119--115$^{*}$ & 4  \\
22 Jan 2025 & Cleveland     & Houston     & 108--109 & 1  \\
27 Jan 2025 & New Orleans   & Toronto     & 104--113 & 9  \\
\bottomrule
\end{tabular}
\caption[Ten games used in the LLM-judge study]{\textbf{Ten games used in the LLM-judge study.} Final score as visitor--home; absolute point difference is the difference between the two teams' scores. $^{*}$ marks a game that went to overtime, and its final score includes overtime points.}
\label{tab:judge-games}
\end{table}

\section{LLM-Judge Prompts}
\label{app:judge-prompts}

% Box-score LLM Judge evaluation prompt is shown in \Cref{fig:judge-prompt-box}.

This section gives the prompts used by the LLM judges for the play-by-play summaries (\Cref{fig:judge-prompt-pbp}) and the box-score summaries (\Cref{fig:judge-prompt-box}). Each summary was split into sentences, and the judge annotated them in batches of up to five target sentences (\Cref{subsec:ch6b_judge_annotation}). Both prompts follow the human error annotation protocol, and the play-by-play prompt also explains how to read the play-by-play data and gives each target sentence a scope hint.

\clearpage
\begin{promptbox}[breakable, fontupper=\small, before upper={\setlength{\parskip}{6pt}}]{Prompt for the LLM judges: play-by-play summaries}
You are a sports copy editor specialising in evaluating the factual accuracy of NBA game summaries against the DATA provided above

\textbf{\# Task}\\
Review each of these sentences of the SUMMARY: \{targets\}. The other sentences are context only (e.g. what ``responded'' or ``extended the lead'' refers to); do not annotate them. For every target sentence, list every error span in it.

\textbf{\# Scope}\\
Each target sentence carries a SCOPE HINT: the part of the game its wording refers to.\\
\{scope\_lines\}
\begin{itemize}[itemsep=1pt, topsep=1pt]
  \item Q1, Q2, Q3, Q4, OT: check the sentence against the rows of that period (the Period column). A range such as Q1-Q2 covers those periods.
  \item overall: the sentence has no explicit time; it may be about the whole game (final score, full-game totals) or continue the time of the previous sentence.
  \item The hint comes from the wording only and can be wrong. The full DATA is always available: if the sentence is really about a different part of the game, check it there and report the scope you used.
  \item If the sentence needs any additional information that cannot be established from the DATA, the claim is NOT CHECKABLE.
\end{itemize}

\textbf{\# Reading the DATA}\\
The DATA has two parts: the PLAY-BY-PLAY and the BOX SCORE of the same game.
\begin{itemize}[itemsep=1pt, topsep=1pt]
  \item \textbf{PLAY-BY-PLAY:} Each row represents one play. Period indicates the quarter (Q1-Q4, OT), and Time indicates the time remaining in that period. Cumulative Score gives the score AFTER the play, in the order shown (e.g. ``DAL: 12 - NOP: 18''); the summary may report the scores in either team order. The Team column usually identifies the Primary Player's team, but for a foul it identifies the team that DREW the foul, not the fouler's team. Use the PLAY-BY-PLAY to verify events, scoring runs, lead changes, scoring sequences, scores at specific moments, and player statistics within individual quarters. For scoring runs, calculate the points scored by each team between the relevant plays using the cumulative scores. For quarter-specific player statistics, calculate the relevant totals from the plays within that period.
  \item \textbf{BOX SCORE:} 
   \begin{itemize}[itemsep=1pt, topsep=1pt]
      \item  GAME INFO gives date, time, arena and city.
      \item  LINE SCORE gives each team's points per quarter and the final score. Use it for quarter scores and for the score at the end of a quarter (e.g. the lead at half-time or after three quarters).
      \item PLAYER STATS gives each player's full-game totals, team and player\_status (Starter / Reserves); Reserves are the bench. 
      \item TEAM TOTALS gives full-game team totals. Use the BOX SCORE for full-game statistics, team membership, starter/bench status and final scores.
  \end{itemize}
  
  \item Use the PLAY-BY-PLAY and BOX SCORE together when a claim involves both game events and full-game statistics.
\end{itemize}

\textbf{\# Error categories}
\begin{enumerate}[itemsep=2pt, topsep=2pt]
  \item \textbf{NUMBER} - a wrong number: player or team statistics, percentages, scores, lead margins (``five-point lead''), run lengths, numbers written as words (``six'') and ordinals (``third quarter'', ``second''). Digits and words both count as numbers. Each wrong number is a separate error: ``14-0'' for a 12-2 run is two errors; ``14-2'' is one. A wrong percentage is a NUMBER error (``48\%'' for 40.0\%). The same value in another format is not an error (``40\%'' = ``.400'' = ``40.0 percent'', ``five'' = ``5''), and a percentage rounded to the precision written is correct (``44\%'' for .438).
    \item \textbf{NAME} - an incorrect player, team, city, arena, or day of the week. For example, attributing a play or statistic to the wrong player who participated in the game is a NAME error.
    \item \textbf{WORD (OBJECTIVE)} - a factually incorrect but checkable word or description that the DATA contradicts, such as actions, scoring sequences, which team led or trailed, attribution, or starter/bench status. Verify game events and quarter-specific statistics using the PLAY-BY-PLAY.

  \item \textbf{WORD (SUBJECTIVE)} - opinion or hype language that the DATA makes unreasonable. Use ``subjective phrase'' in the correction, and give the DATA that makes it unreasonable in the explanation.
  \item \textbf{CONTEXT} - a player name used in the wrong context, where the DATA contradicts the sentence.
  \begin{itemize}[itemsep=1pt, topsep=1pt]
    \item a player is attributed to a team he did not play for in this game, or a player who does not appear in the DATA for either team is described as playing or scoring (e.g. ``Jalen Brunson scored 30 points for the Hawks'' when he plays for the Knicks.
    \item a player is described as playing or scoring when the DATA lists him as Did Not Play or Did Not Dress (e.g. ``Mitchell Robinson added 12 points off the bench'' when he did not play).
    \item if the name itself is wrong (a different player's name written in place of the correct one), use NAME.
  \end{itemize}
  \item \textbf{NOT CHECKABLE} - a factual claim that the DATA can neither confirm nor contradict, e.g. career highs, season records, streaks, or events that cannot be established from the available PLAY-BY-PLAY and BOX SCORE. Events inside a quarter (runs, lead changes, late surges, who scored when) and a player's statistics in a single quarter are checkable when the relevant PLAY-BY-PLAY rows provide sufficient information. Such claims must be verified against the PLAY-BY-PLAY rather than automatically marking NOT CHECKABLE. Use ``not checkable'' in the correction, and say in the explanation what information is missing from the DATA.
  \item \textbf{OTHER} - errors not covered above, use an empty string in the correction, and explain the error.
\end{enumerate}

\textbf{\# Rules}
\begin{itemize}[itemsep=1pt, topsep=1pt]
  \item Judge every sentence ONLY against the DATA. Do not use outside knowledge of the game, players or season.
  \item Use the other sentences of the SUMMARY only to understand what a target sentence refers to (who ``he'' is, which team a paragraph is about). Check every fact against the input DATA.
  \item A sentence with no errors gets an empty ``errors'' list.
  \item A span is the smallest stretch of words that must change to make the sentence true. Copy it EXACTLY from the sentence.
  \item One error per span. If a sentence has several errors, list each span separately.
  \item Mark only the wrong part of a word group, e.g. ``three'' in ``three-pointer'' when it was a two-pointer.
  \item If the same wrong word or phrase occurs more than once in the sentence, give each occurrence separately and set ``occurrence'' (1 = first).
  \item Minimal-error principle: when several fixes are possible, mark the spans that need the fewest edits.
  \item Do not mark abbreviated names that clearly refer to the right player (e.g. ``T. Maxey'').
  \item ``correction'' is what the span should say according to the DATA: the true number, name or wording.
  \item Do not mark omissions: something the summary leaves out is not an error.
\end{itemize}

\textbf{\# Output}\\
Return STRICT JSON only, no markdown fences: a list with exactly one object per target sentence:\\
{\ttfamily\footnotesize
{[}\\
\hspace*{1em}\{"sentence\_id": <int>, "scope\_used": "<Q1|Q2|Q3|Q4|OT|range|overall>", "errors": [\\
\hspace*{2em}\{"wrong\_phrase": "...", "occurrence": 1, "correction": "...", "error\_type": "<category>", "explanation": "..."\}\\
\hspace*{1em}]\}\\
{]}\par}
\end{promptbox}
\captionof{figure}[LLM judges' prompt for play-by-play summaries]{\textbf{Prompt used by the LLM judges to annotate play-by-play summaries.} Each request gives the game data (DATA) and the numbered summary (SUMMARY) before this prompt. \texttt{\{targets\}} and \texttt{\{scope\_lines\}} are filled with the IDs of the target sentences and their scope hints.}
\label{fig:judge-prompt-pbp}

\clearpage
\begin{promptbox}[breakable, fontupper=\small, before upper={\setlength{\parskip}{6pt}}]{Prompt for the LLM judges: box-score summaries}
You are a sports copy editor specialising in evaluating the factual accuracy of NBA game summaries against the DATA provided above.

\textbf{\# Task}\\
Review each of these sentences of the SUMMARY: \{targets\}. The other sentences are for context only; do not annotate them. For every target sentence, list every error span in it.

\textbf{\# Reading the DATA}\\
The DATA is the BOX SCORE of the game.
\begin{enumerate}[label=\alph*., itemsep=1pt, topsep=1pt]
  \item GAME INFO gives date, time, arena and city.
  \item LINE SCORE gives each team's points per quarter and the final score. Use it for quarter scores and for the score at the end of a quarter (e.g. the lead at half-time or after three quarters).
  \item PLAYER STATS gives each player's full-game totals, team and player\_status (Starter / Reserves); Reserves are the bench.
  \item TEAM TOTALS gives full-game team totals.
\end{enumerate}

\textbf{\# Error categories}
\begin{enumerate}[itemsep=2pt, topsep=2pt]
  \item \textbf{NUMBER} - a wrong number: player or team statistics, percentages, scores, lead margins (``five-point lead''), run lengths, numbers written as words (``two'', ``three'', ``six'') and ordinals (``third quarter'', ``second''). Digits and words both count as numbers. Each wrong number is a separate error: ``14-0'' for a 12-2 run is two errors. A wrong percentage is a NUMBER error (``48\%'' for 40.0\%). The same value in another format is not an error (``40\%'' = ``.400'' = ``40.0 percent'').
    \item \textbf{NAME} - an incorrect player, team, city, arena, or day of the week. For example, attributing a play or statistic to the wrong player who participated in the game is a NAME error. Days of the week are always NAME errors, not WORD (OBJECTIVE) errors.
  \item \textbf{WORD (OBJECTIVE)} - a wrong word that the DATA contradicts: actions, which team led or trailed, attribution, sequence, starter/bench status, and achievements. Check achievements against PLAYER STATS, using five statistics: points, rebounds, assists, steals and blocks.
  \begin{itemize}[itemsep=1pt, topsep=1pt]
    \item double-double: the player has 10 or more in at least two of the five.
    \item triple-double: the player has 10 or more in at least three of the five.
    \item quadruple-double: the player has 10 or more in at least four of the five.
  \end{itemize}
  A wrong achievement (e.g. ``double-double'' when the player has 10 or more in three) is a WORD (OBJECTIVE) error.
  \item \textbf{WORD (SUBJECTIVE)} - opinion or hype language that the DATA makes unreasonable. Use ``subjective phrase'' in the correction, and give the DATA that makes it unreasonable in the explanation.
  \item \textbf{CONTEXT} - a player name used in the wrong context, where the DATA contradicts the sentence.
  \begin{itemize}[itemsep=1pt, topsep=1pt]
    \item a player is attributed to a team he did not play for in this game, or a player who does not appear in the DATA for either team is described as playing or scoring (e.g. ``Jalen Brunson scored 30 points for the Hawks'' when he plays for the Knicks.
    \item a player is described as playing or scoring when the DATA lists him as Did Not Play or Did Not Dress (e.g. ``Mitchell Robinson added 12 points off the bench'' when he did not play).
    \item if the name itself is wrong (a different player's name written in place of the correct one), use NAME.
  \end{itemize}
  \item \textbf{NOT CHECKABLE} - a factual claim that the DATA can neither confirm nor contradict, e.g. career highs, season records, streaks, or events inside a quarter (runs, lead changes, late surges) and a player's statistics in a single quarter. Such a claim is NOT CHECKABLE. Use ``not checkable'' in the correction, and say in the explanation what information is missing from the DATA.
  \item \textbf{OTHER} - errors not covered above, including wrong dates and times (``January 14'' for January 15, ``8:00 PM'' for 7:30 PM). Give the correct value in the correction, and explain the error.
\end{enumerate}

% \tcbbreak

\textbf{\# Rules}
\begin{enumerate}[label=\roman*., itemsep=1pt, topsep=1pt]
  \item Judge every sentence ONLY against the DATA. Do not use outside knowledge of the game, players or season.
  \item Use the other sentences of the SUMMARY only to understand what a target sentence refers to (who ``he'' is, which team a paragraph is about). Check every fact against the INPUT DATA.
  \item A sentence with no errors gets an empty ``errors'' list.
  \item A span is the smallest stretch of words that must change to make the sentence true. Copy it EXACTLY from the sentence.
  \item One error per span. If a sentence has several errors, list each span separately.
  \item Mark only the wrong span e.g. ``three'' in ``three-pointer'' when it was a two-pointer; mark only ``three'' as the wrong span and classify it as a NUMBER error.
  \item If the same wrong word or phrase occurs more than once in the sentence, give each occurrence separately and set ``occurrence'' (1 = first).
  \item Minimal-error principle: when several fixes are possible, mark the spans that need the fewest edits.
  \item ``correction'' is what the span should say according to the DATA: the true number, name or wording (e.g. ``34'' for a wrong score, ``Brandon Boston Jr.'' for a wrong player).
  \item Do not mark omissions: something the summary leaves out is not an error.
\end{enumerate}

\textbf{\# Output}\\
Return STRICT JSON only, no markdown fences: a list with exactly one object per target sentence:\\
{\ttfamily\footnotesize
{[}\\
\hspace*{1em}\{"sentence\_id": <int>, "errors": [\\
\hspace*{2em}\{"wrong\_phrase": "...", "occurrence": 1, "correction": "...", "error\_type": "<category>", "explanation": "..."\}\\
\hspace*{1em}]\}\\
{]}\par}
\end{promptbox}
\captionof{figure}[LLM judges' prompt for box-score summaries]{\textbf{Prompt used by the LLM judges to annotate box-score summaries.} Each request gives the box score (DATA) and the numbered summary (SUMMARY) before this prompt, and \{targets\} is filled with the IDs of the target sentences.}
\label{fig:judge-prompt-box}

\FloatBarrier

\clearpage
\section{False Positives Compared with the Human Annotation}
\label{app:judge-fp}

\Cref{tab:judge-false-positives} breaks down the judge spans that match no human error in the 30 play-by-play summaries, by the category the judge assigned. This study calls these spans false positives compared with the human annotation. With a single human annotator, some of them may be real errors that the annotation missed, so this study checked three of them manually.

\begin{table}[h]
\centering
\begin{tabular}{llccc}
\toprule
\textbf{LLM Judge} & \textbf{Judge category} & \textbf{Judge spans} & \textbf{Unmatched} & \textbf{Unmatched (\%)} \\
\midrule
DeepSeek-V4-Pro & NUMBER          & 310 & 103 & 33.2 \\
                & NAME            & 103 &  55 & 53.4 \\
                & WORD-OBJECTIVE  & 109 &  68 & 62.4 \\
                & WORD-SUBJECTIVE &  42 &  26 & 61.9 \\
                & NOT-CHECKABLE   &   6 &   4 & 66.7 \\
\addlinespace
GPT-4o          & NUMBER          & 275 & 130 & 47.3 \\
                & NAME            &  95 &  62 & 65.3 \\
                & WORD-OBJECTIVE  & 154 & 110 & 71.4 \\
                & WORD-SUBJECTIVE &  31 &  25 & 80.6 \\
                & NOT-CHECKABLE   &  12 &   2 & 16.7 \\
\bottomrule
\end{tabular}
\caption[LLM Judges' false positives by error category]{\textbf{Judge spans with no matching human error, by the category the judge assigned,} in the 30 play-by-play summaries. \emph{Unmatched} counts the judge spans that are not linked to any accepted human error span, either because they overlap no human error or because the manual review rejected their overlap.}
\label{tab:judge-false-positives}
\end{table}

The manual check of three randomly selected false positives found no error that the human annotation had missed. In one case, \textsc{DeepSeek-V4-Pro} flagged the name \emph{Jayson Tatum}, returned the same name as its correction, and explained that ``the player who made the dunk \ldots{} was Jayson Tatum, not Jayson Tatum. The name is correct.'' In the other two, \textsc{DeepSeek-V4-Pro} marked a subjective phrase that the game data support, and \textsc{Gpt-4o} corrected a score to a value that contradicted its own explanation.

\section{Review Interface for LLM-Judge Spans}
\label{app:judge_spans}

\begin{figure}[ht]
    \centering
    \includegraphics[width=\textwidth]{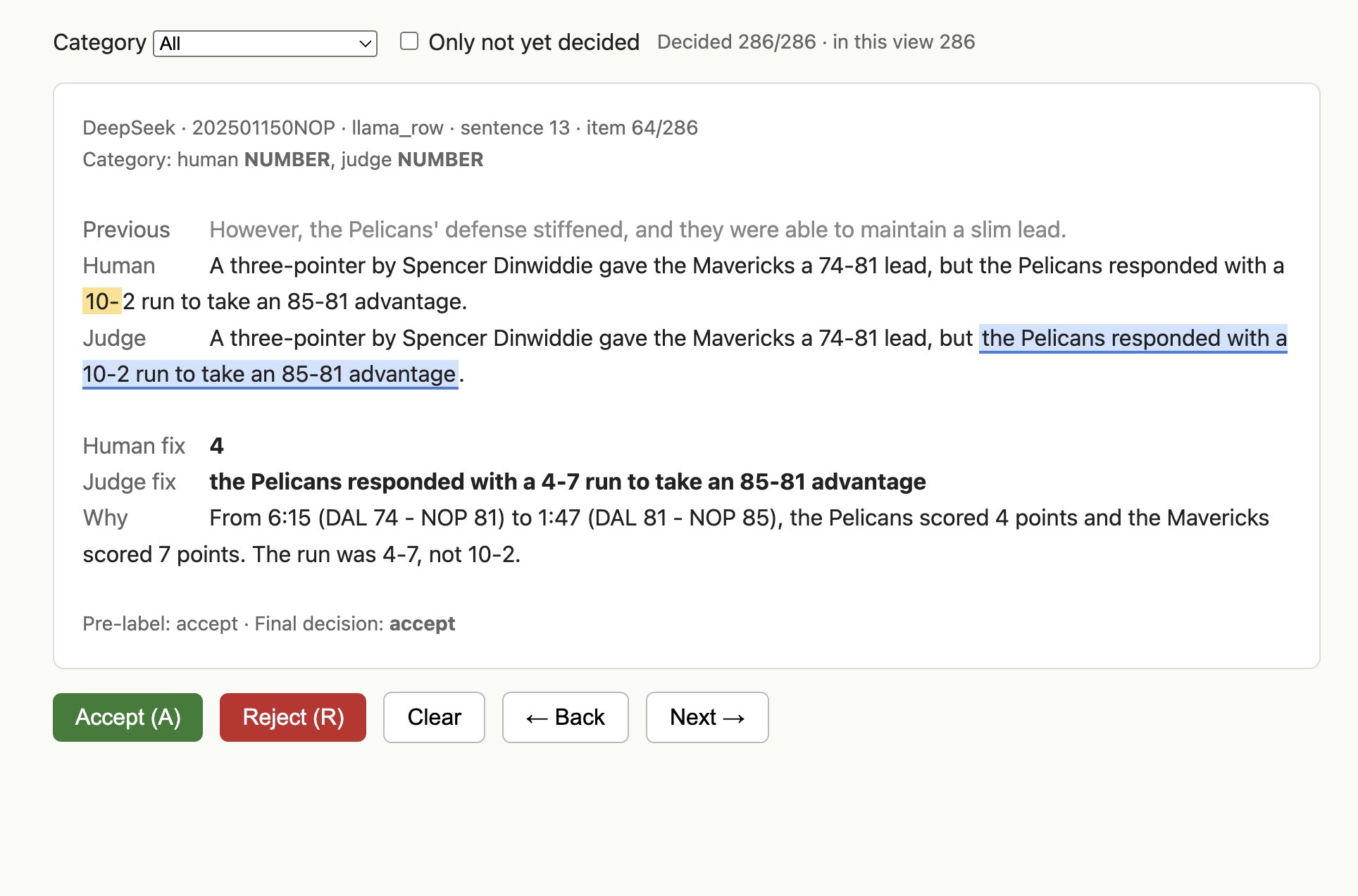}
    \caption[Interface for reviewing partial span overlaps]{\textbf{Interface used to review partial overlaps between human-annotated and LLM-judge error spans.} The human span is highlighted in yellow and the judge span in blue, followed by both corrections, the judge's explanation, and the review decision.}
    \label{fig:app_judge_spans}
\end{figure}

\Cref{fig:app_judge_spans} shows the interface used to review partial overlaps between human and LLM-judge error spans in the supplementary study (\Cref{chap:input_nba}). Each item shows the judge, the game, the model and input structure that generated the summary, and the sentence with the human-annotated span (yellow) and the judge's span (blue). Below the sentence are the human and judge corrections, along with the judge's explanation. The author accepted an overlap if the judge's correction changed the human-annotated span, and rejected it otherwise; all 286 partial overlaps with more than two extra words were reviewed in this way.

In this example, \textsc{DeepSeek-V4-Pro} marked a wider span that included the human-annotated NUMBER error in the scoring run of a summary that \textsc{Llama} generated from row input, and its correction changed the erroneous number, so the overlap was accepted. However, the judge's correction (a 4-7 run) did not match the human annotator's correction (4), as the judge counted the run over a different stretch of play. Cases like this count as agreement in the span scores, even though the judge's correction was wrong (\Cref{subsec:ch6b_qualitative}).

% However, the judge's correction was still wrong because it started counting the run too early in the game. Cases like this count as agreement in the span scores, even though the judge reasoned about the error incorrectly (\Cref{subsec:ch6b_qualitative}).

% The judge's correction and explanation were not correct, however, as it computed the run incorrectly from the game data; such cases count as agreement in the span scores even though the judge did not reason correctly about the error (\Cref{subsec:ch6b_qualitative}).

\chapter{Annotation Studies and Ethics}
\label{app:ethics}

This appendix describes the participant forms and annotation materials for the \textit{ToTTo} and NBA annotation studies.

\section{ToTTo Annotation Study}
\label{app:totto_annotation}

\begin{figure}[htbp]
\lineacross
\centering
\captionsetup[figure]{justification=centering}
\includegraphics[width=\textwidth,height=0.90\textheight,keepaspectratio]{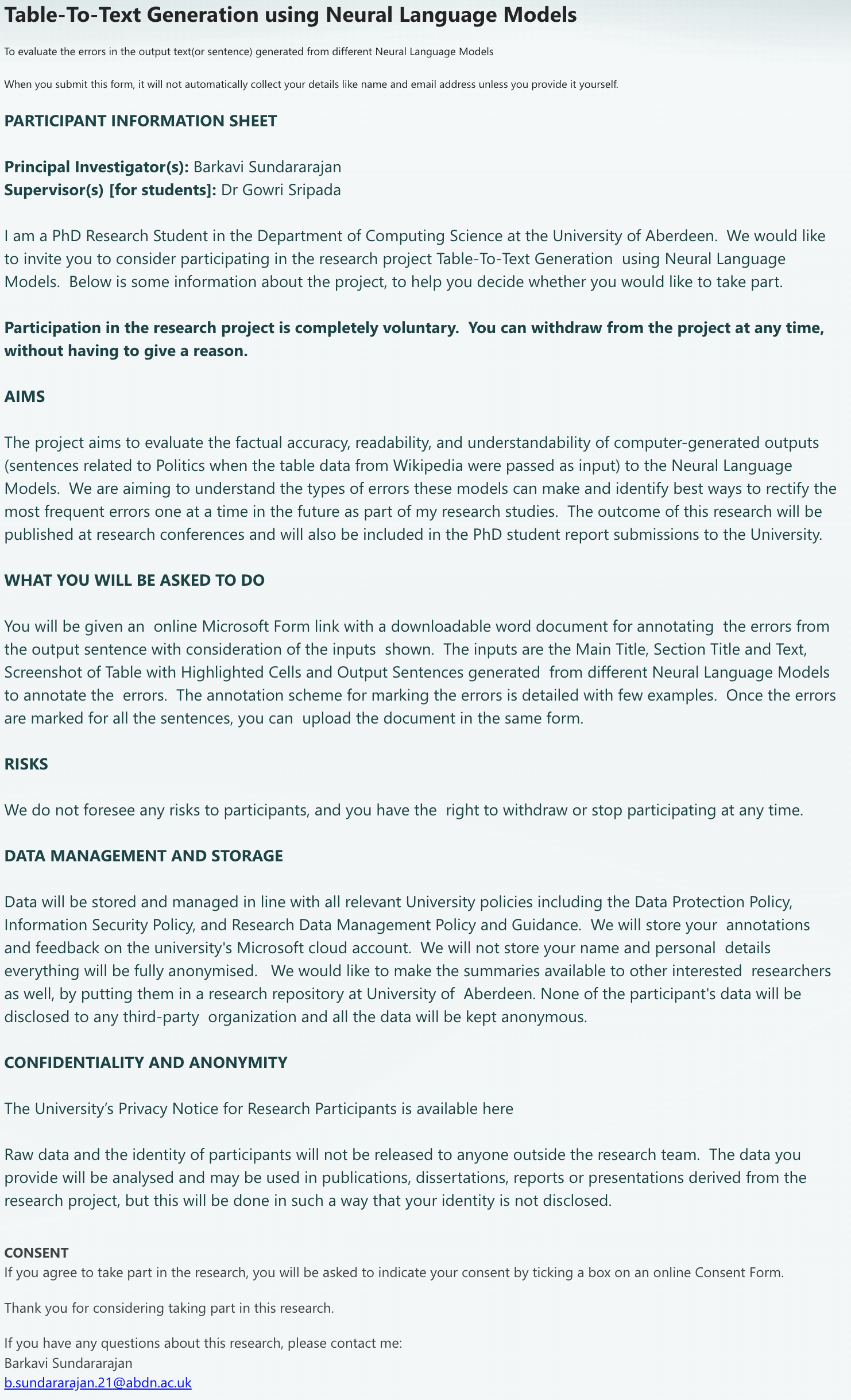}
\lineacross
\caption[Participant information sheet for the \textit{ToTTo} annotation studies]{\textbf{Participant information sheet for the \textit{ToTTo} annotation studies} (\Cref{chap:casestudy,chap:input_problems}).}
\label{fig:app_totto_info}
\end{figure}

\begin{figure}[htbp]
\lineacross
\centering
\captionsetup[figure]{justification=centering}
\includegraphics[width=\textwidth,height=0.90\textheight,keepaspectratio]{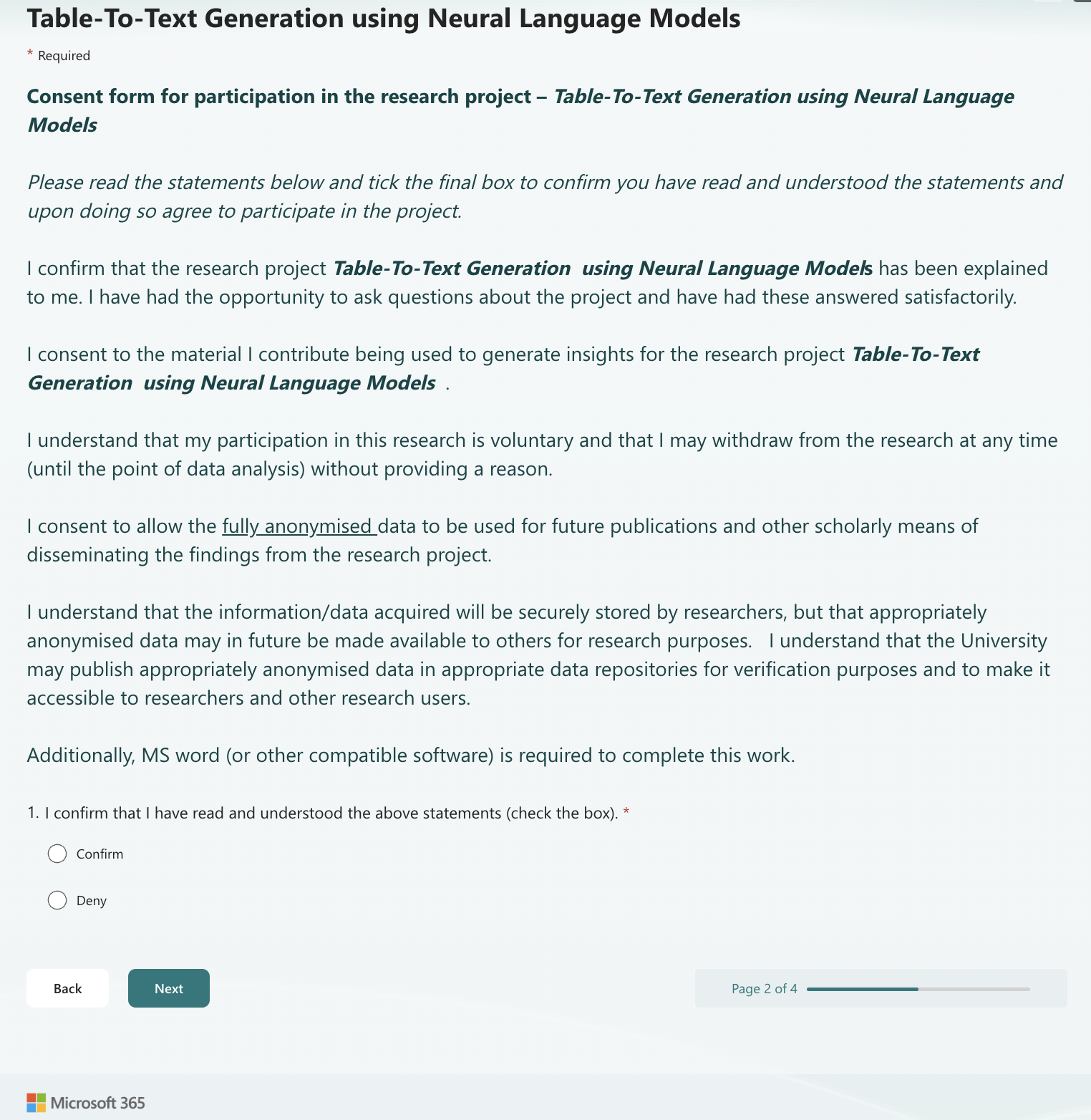}
\lineacross
\caption[Consent form for the \textit{ToTTo} annotation studies]{\textbf{Consent form for the \textit{ToTTo} annotation studies} (\Cref{chap:casestudy,chap:input_problems}).}
\label{fig:app_totto_consent}
\end{figure}

\begin{figure}[htbp]
\lineacross
\centering
\captionsetup[figure]{justification=centering}
\includegraphics[width=\textwidth,height=0.5\textheight,keepaspectratio]{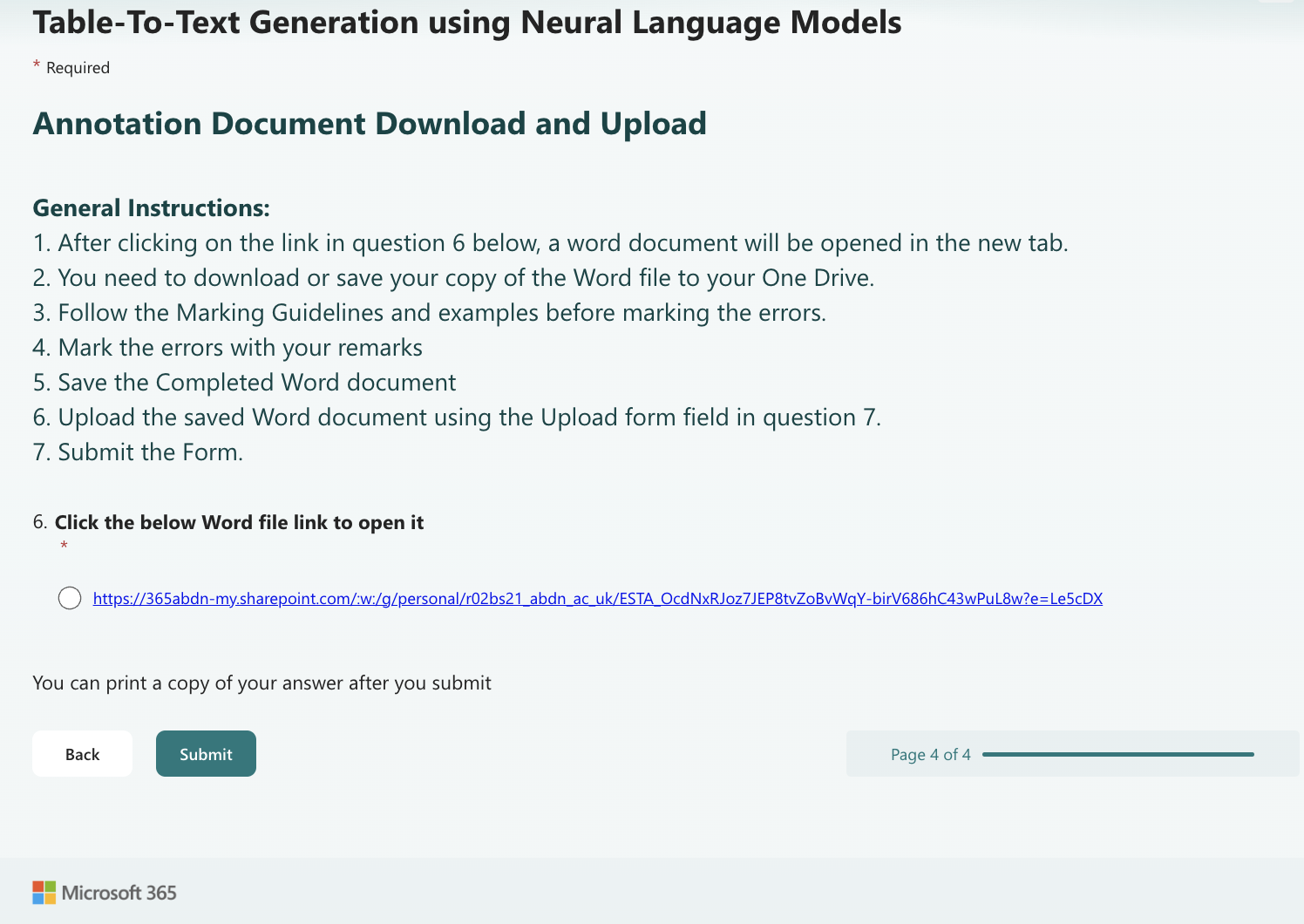}
\lineacross
\caption[\textit{ToTTo} annotation instructions]{\textbf{Instructions for downloading and uploading the annotation document in the \textit{ToTTo} annotation studies} (\Cref{chap:casestudy,chap:input_problems}).}
\label{fig:app_totto_upload}
\end{figure}

\begin{figure}[htbp]
\lineacross
\centering
\captionsetup[figure]{justification=centering}
\includegraphics[width=\textwidth,height=0.8\textheight,keepaspectratio]{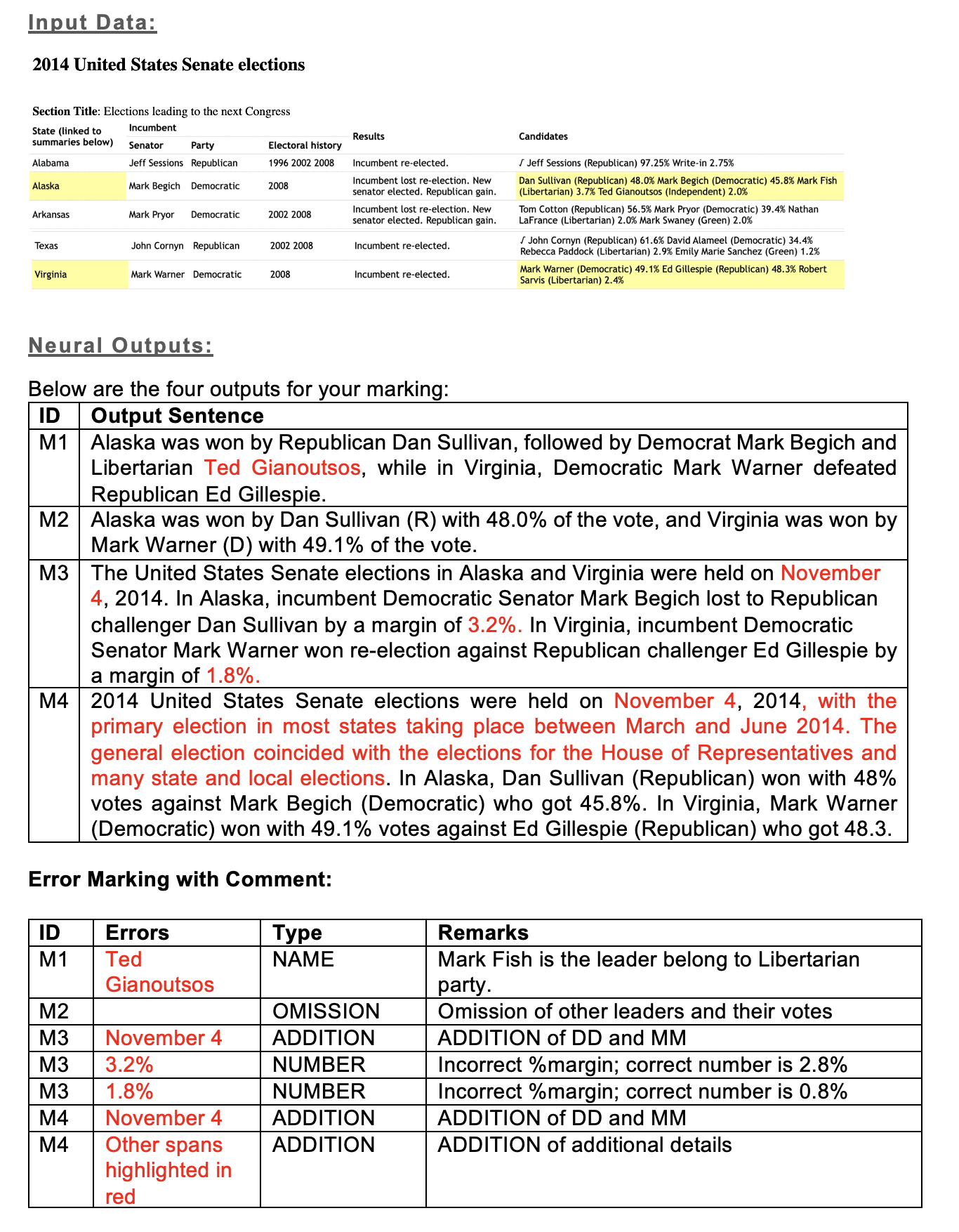}
\lineacross
\caption[Example annotation from the \textit{ToTTo} marking guidelines]{\textbf{Example annotation from the \textit{ToTTo} guideline document}, with the input table, four model outputs, and the marked errors with their categories and remarks (\Cref{chap:casestudy,chap:input_problems}).}
\label{fig:app_totto_example}
\end{figure}

The \textit{ToTTo} \emph{Politics} human annotation studies in \Cref{chap:casestudy} and \Cref{chap:input_problems} followed the same procedure. The annotators were volunteers from the University of Aberdeen. The study used Microsoft Forms and Microsoft Word, as both tools are available within the university's infrastructure and are familiar to the annotators. Each annotator completed a four-page Microsoft Form titled ``Table-To-Text Generation using Neural Language Models''. The first page gave the participant information sheet (\Cref{fig:app_totto_info}), and the second page asked for consent (\Cref{fig:app_totto_consent}). The third page collected demographic information, which is not shown here. The last page linked to a Word document with the marking guidelines, examples, and the outputs to annotate (\Cref{fig:app_totto_upload}). For each input, the document showed the main title, the section title and text, a screenshot of the table with the highlighted cells, and the outputs from different models. Annotators marked each error span with its category and a remark, and uploaded the completed document through the same form. \Cref{fig:app_totto_example} shows an example annotation from the marking guidelines.

\section{NBA Annotation Study}
\label{app:nba_annotation}

\begin{figure}[p]

\centering
\includegraphics[page=1,width=\textwidth,height=0.9\textheight,keepaspectratio]{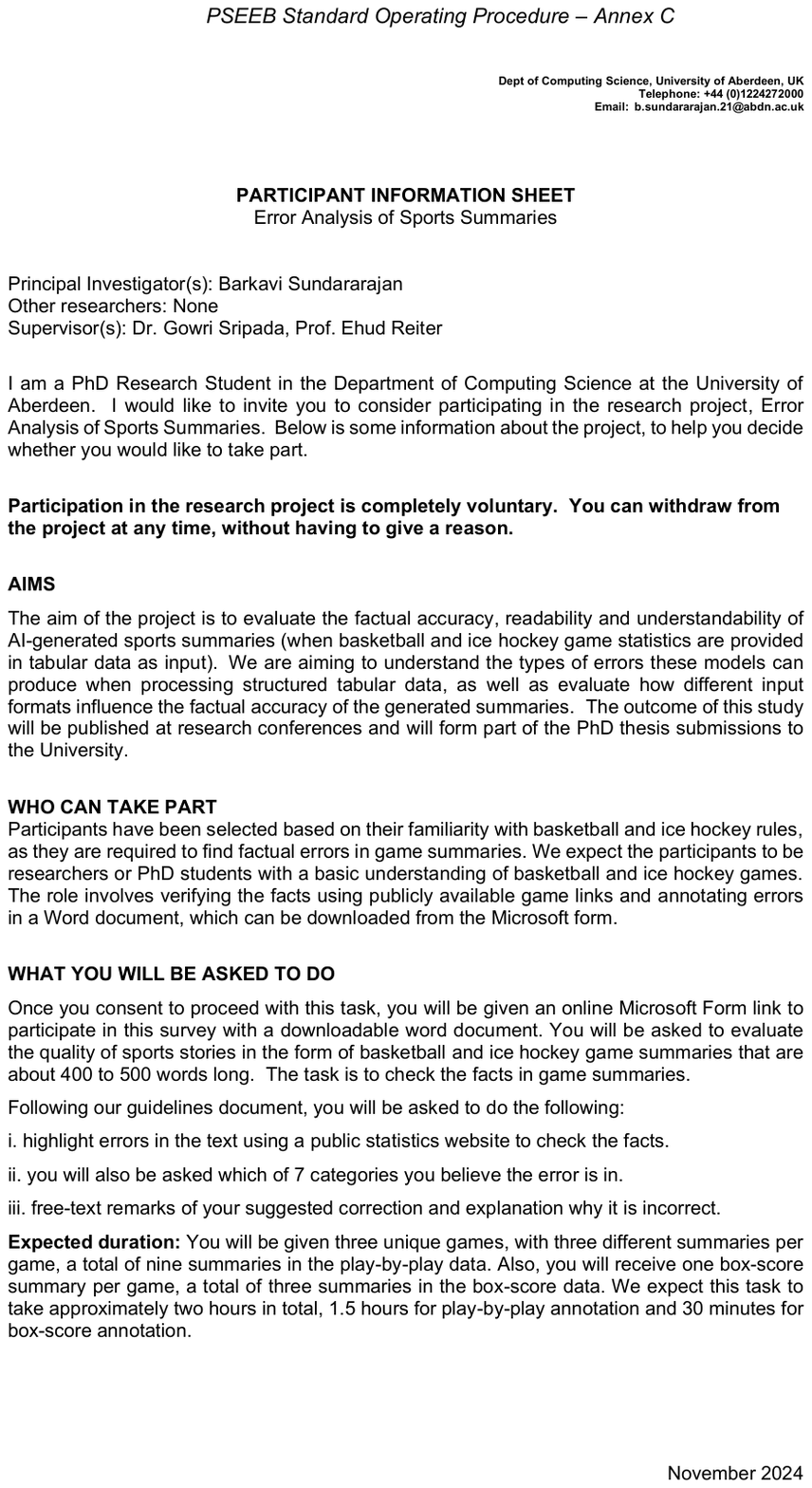}
\lineacross
\caption[NBA participant information sheet (page 1)]{\textbf{Participant information sheet for the NBA annotation study}, page 1 (\Cref{chap:input_nba}).}
\label{fig:app_nba_info}
\end{figure}

\begin{figure}[htbp]
\centering
\includegraphics[width=\textwidth,height=0.5\textheight,keepaspectratio]{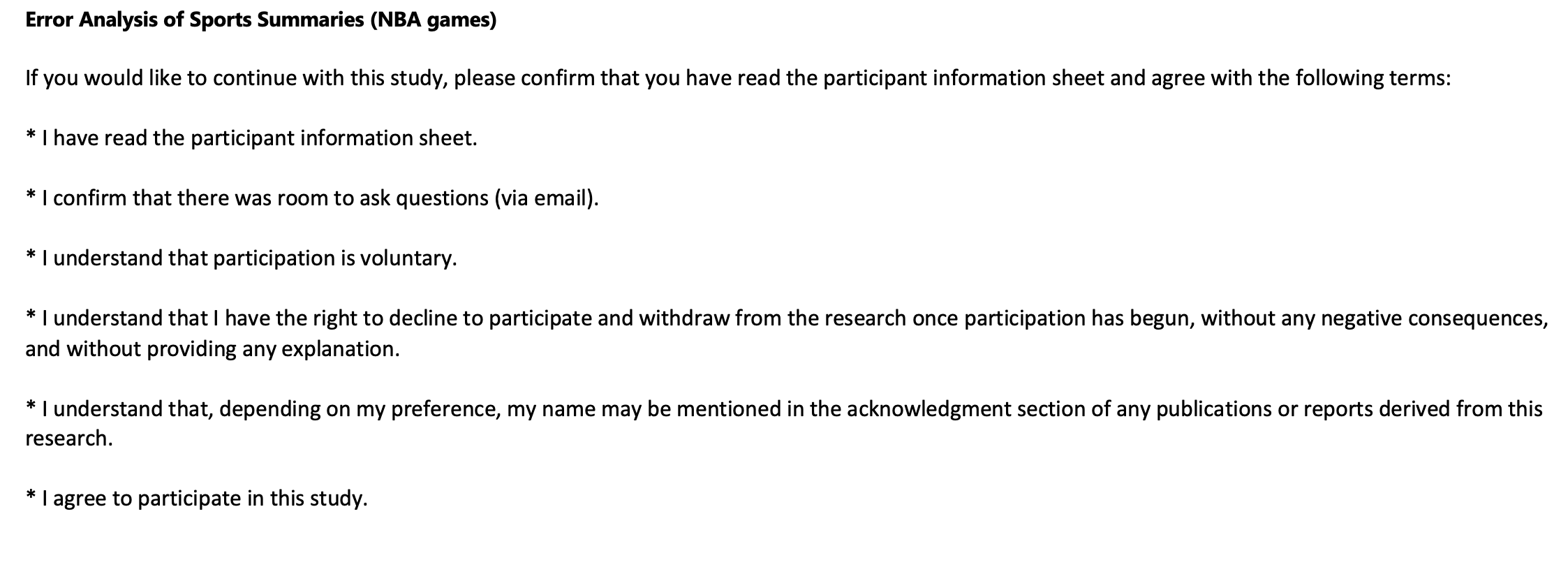}
\lineacross
\caption[NBA consent form]{\textbf{Consent form for the NBA annotation study}, which annotators agreed to before starting the task (\Cref{chap:input_nba}).}
\label{fig:app_nba_consent}
\end{figure}

\begin{figure}[htbp]

\centering
\includegraphics[width=\textwidth,height=0.85\textheight,keepaspectratio]{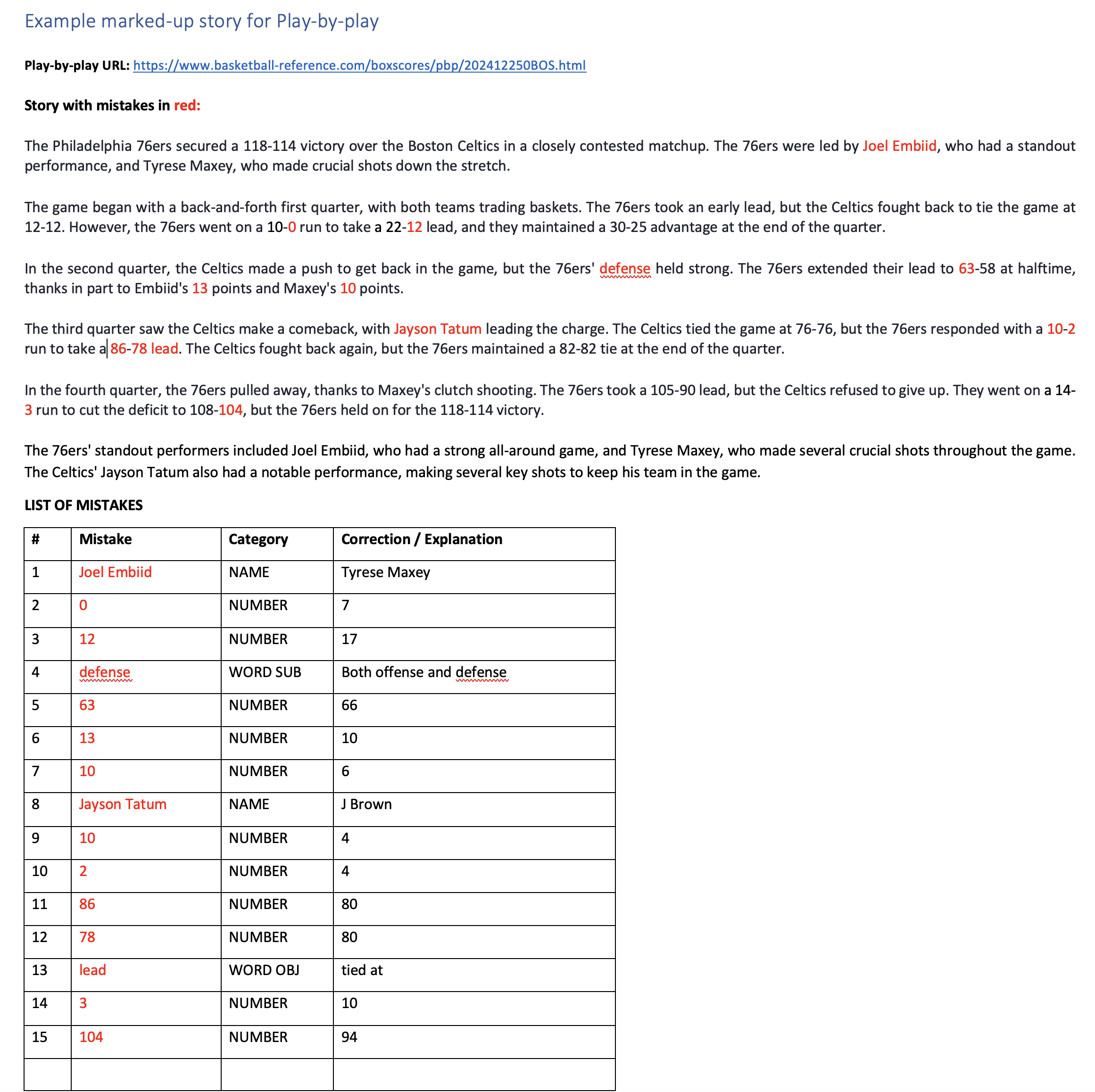}
\lineacross
\caption[Example annotation from the NBA guidelines]{\textbf{Example annotation from the NBA annotation guidelines}, with a play-by-play summary, the marked errors, and the list of mistakes with their categories and corrections (\Cref{chap:input_nba}).}
\label{fig:app_nba_example}
\end{figure}

The NBA human annotation study in \Cref{chap:input_nba} invited two annotators from outside the University of Aberdeen for their experience in annotating basketball summaries. Both gave consent and started the study. One annotator withdrew because the task took too much time, and the other completed it and received a fixed compensation of a GBP 30 Amazon gift card. Each annotator received three games, with three play-by-play summaries and one box-score summary per game, a total of nine play-by-play and three box-score summaries. Annotators read the participant information sheet (\Cref{fig:app_nba_info}), could ask questions by email, and agreed to the terms in the consent form, which included whether their name could be mentioned in the acknowledgements (\Cref{fig:app_nba_consent}). As the annotators were outside the university, the annotation guidelines and the Word documents with the summaries were sent to them in a zip file. The annotator who completed the study highlighted each error span, chose one of seven categories, and provided a correction and an explanation, after verifying the game data (input). The annotator returned the completed annotations by email. \Cref{fig:app_nba_example} shows an example annotation from the guidelines. The Physical Sciences and Engineering Ethics Board at the University of Aberdeen approved the study on 16 April 2025.

\clearpage

\begin{figure}[p]
\centering
\includegraphics[page=2,width=\textwidth,height=0.85\textheight,keepaspectratio]{appendix/ethics/info_sheet_corrected.pdf}
\lineacross
\caption[NBA participant information sheet (page 2)]{\textbf{Participant information sheet for the NBA annotation study}, page 2, with the ethics approval date (\Cref{chap:input_nba}).}
\label{fig:app_nba_info_p2}
\end{figure}

\end{document}